\documentclass[a4paper,fleqn]{cas-dc}

\usepackage[numbers]{natbib}

\usepackage[T1]{fontenc}
\usepackage[utf8]{inputenc}
\usepackage{fix-cm}
\usepackage{amsmath,amssymb,amsfonts}

\usepackage{graphicx}
\usepackage{booktabs}
\usepackage{listings}
\usepackage{multirow}
\usepackage[table]{xcolor}
\usepackage{array}
\usepackage{fontawesome}
\usepackage{adjustbox}
\usepackage{xspace}
\usepackage{paralist}
\usepackage{soul}
\usepackage{subcaption}
\usepackage{rotating}
\usepackage{float}

\usepackage{tikz}
\usetikzlibrary{positioning}
\usepackage{tikz-network}
\usepackage{pgfmath} \usetikzlibrary{decorations.pathreplacing} \usetikzlibrary {shapes.arrows, shadings, arrows.meta} \usetikzlibrary{shapes.geometric} 
\usetikzlibrary{shapes.symbols} 

\usepackage{siunitx}
\newcommand{\pima}{{\texttt{PIMA}}\xspace}
\newcommand{\liver}{{\texttt{LIVER}}\xspace}
\newcommand{\diabetes}{{\texttt{DIABETES}}\xspace}
\newcommand{\stroke}{{\texttt{STROKE}}\xspace}
\newcommand{\covid}{{\texttt{COVID}}\xspace}

\newcommand{\rf}{{\texttt{RF}}\xspace}
\newcommand{\xgb}{{\texttt{XGB}}\xspace}
\newcommand{\cb}{{\texttt{CB}}\xspace}
\newcommand{\ebm}{{\texttt{EBM}}\xspace}

\newcommand{\lime}{{\texttt{LIME}}\xspace}
\newcommand{\shap}{{\texttt{SHAP}}\xspace}
\newcommand{\dalex}{{\texttt{DALEX}}\xspace}

\newcommand{\rag}{{\texttt{RAG}}\xspace}
\newcommand{\llm}{{\texttt{LLM}}\xspace}
\newcommand{\llama}{{\texttt{LLAMA2}}\xspace}
\newcommand{\mixtral}{{\texttt{MIXTRAL}}\xspace}
\newcommand{\meditron}{{\texttt{MEDITRON}}\xspace}

\newcommand{\mixtralrag}{{\mixtral~\rag}\xspace}
\newcommand{\mixtralllm}{{\mixtral~\llm}\xspace}
\newcommand{\llamarag}{{\llama~\rag}\xspace}
\newcommand{\llamallm}{{\llama~\llm}\xspace}
\newcommand{\meditronllm}{{\meditron~\llm}\xspace}

\newcommand{\method}{{\normalfont\scshape TRIAGE}\xspace}

\newcommand{\revtab}{\color{black}}
\newcommand{\rev}[1]{{\color{black}#1}}

\begin{document}
\let\WriteBookmarks\relax
\def\floatpagepagefraction{1}
\def\textpagefraction{.001}
\shorttitle{\method: Trustworthy Retrieval-based Interpretability with Abstention for Grounded Explanations in CDSS}
\shortauthors{Mannocci et~al.}

\title [mode = title]{\method: Trustworthy Retrieval-based Interpretability with Abstention for Grounded Explanations in Clinical Decision Support System}                      
\tnotemark[1]

\tnotetext[1]{This is the preprint version of the article published in Artificial Intelligence in Medicine. Please cite the published version: Lorenzo Mannocci, Francesca Naretto, Anna Monreale. 2027. \textit{TRIAGE: Trustworthy Retrieval-based Interpretability with Abstention for Grounded Explanations in Clinical Decision Support System}. \textbf{Artificial Intelligence in Medicine}, 185, 103606. ~DOI:~\href{https://doi.org/10.1016/j.artmed.2026.103606}{10.1016/j.artmed.2026.103606}}

\author[1]{Lorenzo Mannocci}[orcid=0000-0002-5556-3746]
\cormark[1]
\ead{lorenzo.mannocci@di.unipi.it}
\credit{Conceptualization, Data curation, Formal analysis, Investigation, Methodology, Software, Validation, Visualization, Writing – original draft, Writing – review \& editing.}

\affiliation[1]{organization={University of Pisa},
                country={Italy}}

\author[1]{Francesca Naretto}[orcid=0000-0003-1301-7787]
\ead{francesca.naretto@unipi.it}
\credit{Conceptualization, Methodology, Supervision, Writing – original draft, Writing – review \& editing.}

\author[1]{Anna Monreale}[orcid=0000-0001-8541-0284]
\ead{anna.monreale@unipi.it}
\credit{Conceptualization, Funding acquisition, Methodology, Project administration, Resources, Supervision, Writing – review \& editing. }

\cortext[cor1]{Corresponding author}

\begin{abstract}
The ability to explain Artificial Intelligence systems is increasingly important in healthcare, where predictive models support high-stakes decisions but can remain difficult for clinicians to interpret. Traditional explanation methods provide useful insights, but their outputs may still be difficult to understand. Large Language Models can address this limitation by generating natural-language explanations, but introduce risks related to hallucinations and limited traceability. Retrieval-Augmented Generation can mitigate some of these risks by grounding generation in external medical knowledge. In this work, we propose \method, a modular framework for explainable clinical decision support combining traditional Machine Learning models and feature-based explainers with a generative enhancer and a selector governing the final output. The selector abstains when the available evidence is insufficient or conflicting. We evaluate \method on five healthcare classification datasets, comparing black-boxes, local explainers, and enhancer configurations. Our results show that traditional Machine Learning models provide more reliable predictions and explanations. Traditional black-box models achieve stronger performance on the disease class than LLM- or RAG-based enhancers, reaching a best average F1-score of 0.673 compared with 0.476. Sensitivity and ablation analyses further show that the selector regulates the contribution of the different components: stricter enhancer consistency requirements generally shift the system toward the traditional pipeline, while removing this criterion increases enhancer exposure and can reduce predictive performance.
\end{abstract}


\begin{keywords}
    explainable AI \sep
    human computer interaction \sep
    retrieval-augmented generation \sep
    large language models\sep
    clinical decision support system.
\end{keywords}

\maketitle

\section{Introduction}
\label{sec:introduction}

Artificial Intelligence (AI) has rapidly evolved into a crucial component of decision-support systems across several application domains, including healthcare~\cite{shaheen2021applications}, finance~\cite{cao2022ai}, law enforcement~\cite{raaijmakers2019artificial}, and the judicial system~\cite{nowotko2021ai}. As predictive models increasingly influence decisions with substantial human impact, the need to explain their outputs has become more important, leading to the development of Explainable Artificial Intelligence (XAI)~\cite{guidotti2018survey,giannotti2023explainable}. XAI aims to make AI systems more interpretable, transparent, and trustworthy, enabling domain experts and end users to understand, assess, and challenge automated decisions~\cite{doshi2017towards,miller2019explanation}. This need is not only methodological, but also regulatory. In fact, the European Union’s AI Act~\cite{eu2024ai}, one of the first comprehensive legal frameworks for AI, explicitly emphasizes the need for explainability in high-risk systems, requiring that their outputs be understandable and verifiable to support accountability and fairness.

This issue is particularly relevant in healthcare, where predictive models are increasingly used to assist clinicians in disease detection, prognosis estimation, treatment recommendation, and patient monitoring~\cite{shaheen2021applications}. Similar concerns arise in other high-stakes settings, such as judicial risk assessment~\cite{nowotko2021ai}. Although these systems can achieve strong predictive performance, they often operate as black-boxes, making it difficult for experts to verify their reasoning or detect biases and spurious patterns. As a result, even accurate models may remain difficult to trust in practice. Moreover, explanations produced by XAI techniques are not always easy to interpret for end users outside computer science, such as physicians, lawyers, or policymakers~\cite{conati2021toward}. For instance, feature-based or rule-based explanations may rely on numerical thresholds or patterns that do not align with conventional domain knowledge, thereby risking confusion rather than increasing trust. In this context, both local explanation methods~\cite{lundberg2017unified,guidotti2024stable} and inherently interpretable models~\cite{guidotti2018survey} can play an important role, although their outputs may still remain too technical for non-expert users.

To address this gap, Large Language Models (LLMs) have recently been proposed as interfaces for explainability, thanks to their ability to transform technical model outputs into more natural and human-like explanations~\cite{bilal2025llms}. In healthcare, for example, an LLM can reformulate a feature importance explanation into a structured narrative that better matches a clinician’s reasoning process~\cite{ichmoukhamedov2024good,mavrepis2024xai}. More recent studies have also explored the possibility of using LLMs not only to translate explanations into natural language, but also to enrich them with contextual information extracted from their pre-trained knowledge~\cite{park2025synergistic}. However, this opportunity comes with substantial risks. LLMs may generate inaccurate, misleading, or unsupported statements, a phenomenon widely referred to as hallucination~\cite{ji2023survey}. In addition, their responses are often not directly traceable to external sources, which limits transparency and weakens their suitability in high-risk domains~\cite{li2023survey}.

In high-stakes settings such as healthcare, these risks suggest that explainability systems should not always expose generated predictions and explanations unconditionally. In some cases, abstaining from returning unsupported or conflicting outputs may be preferable to providing explanations that could mislead clinicians or create a false perception of reliability~\cite{hendrickx2024machine,drapal2024meta}.

A promising direction to mitigate these limitations is Retrieval-Augmented Generation (RAG)~\cite{lewis2020retrieval}. By grounding the generation process in external, domain-specific knowledge, RAG can reduce hallucinations and increase the factual reliability of generated explanations~\cite{gao2023retrieval,ji2023survey}. In healthcare, this is particularly valuable because explanations should not only be understandable, but also aligned with accepted medical knowledge and practices. RAG therefore addresses two key needs at once: it supports more human-readable explanations while also improving their traceability and domain grounding. Early evidence in this direction suggests that combining XAI and retrieval-based generation is a promising strategy for clinical decision support~\cite{mannocci2026rag}.

These considerations motivate the design of a framework for clinical decision support. In this setting, strong predictive performance alone is not sufficient: when the available evidence is weak or conflicting, abstaining may be preferable instead of returning an uncertain prediction. Moreover, in clinical decision support, providing an explanation together with the prediction is important to allow clinicians to assess not only the model’s output, but also the factors that contributed to it. Traditional XAI methods provide structured information about model behavior, but their outputs may remain difficult to interpret for users without a machine learning background. Natural language generation can complement these explanations, but also introduces additional reliability concerns. Therefore, a clinical decision-support framework should not only combine predictive models, XAI, and generative explanations, but also explicitly regulate when their outputs should be presented to the user.

In this work, we propose \method, a modular framework for Trustworthy Retrieval-based Interpretability with Abstention for Grounded Explanations in Clinical Decision Support Systems (CDSS). \method combines four components: \emph{(i)} a traditional black-box classifier, \emph{(ii)} a local XAI method providing feature-based explanations, \emph{(iii)} an enhancer based on either LLM or retrieval-based generation, and \emph{(iv)} a selector acting as a governance layer over the final output. The selector represents the central component of \method and combines prediction agreement, confidence signals, and explanation consistency to determine which predictions and explanations should be returned, or whether the system should abstain when the available evidence is insufficient or conflicting. In this perspective, abstention is not treated as a failure condition, but as an explicit mechanism for controlling the output of the decision-support process.

For these reasons, the main objective of this work is not to replace traditional predictive models and XAI methods with generative components, but to investigate whether they can complement each other within a selectively governed clinical decision-support framework. To this end, our experimental analysis evaluates the predictive and explanatory capabilities of the individual components and, most importantly, the behavior of the selector. 
\rev{We evaluate the role of the selector by analyzing predictive performance, coverage, abstention, as well as explanation usage. In addition, sensitivity and ablation analyses allow us to investigate how the individual selector criteria affect these outcomes.}

\paragraph{Contributions.}
The main contributions of this work can be summarized as follows:
\begin{enumerate}
    \item We propose \method, a modular framework for explainable clinical decision support that combines black-box classifiers, local XAI methods, retrieval-enhanced generative components, and a selector acting as a governance layer over the final output.
\item We introduce an \emph{enhancer neighborhood consistency} score to evaluate whether the enhancer produces stable predictions across similar synthetic instances. The score is then used by the selector to support its decisions.

    \item We design a selector strategy that combines prediction agreement, black-box confidence, enhancer consistency, and explanation agreement to regulate which predictions and explanations are presented to the user, with the possibility of abstaining when the available evidence is insufficient or conflicting.

    \item We provide an experimental evaluation across multiple healthcare datasets, predictive models, XAI methods, and enhancer configurations, including sensitivity and ablation analyses to investigate the behavior and contribution of the different components and signals of \method.
\end{enumerate}

\paragraph{Paper organization.}
The remainder of the paper is organized as follows. Section~\ref{sec:method} presents \method, including the black-box model, the XAI component, the enhancer, and the selector. Section~\ref{sec:experimental_setting} details the experimental setting, datasets, implementation choices, and evaluation protocol. Section~\ref{sec:results} reports the experimental results. Section~\ref{sec:discussion_future_work} discusses the main findings and outlines directions for future research. Finally, Section~\ref{sec:conclusion} concludes the paper.

\paragraph{Code availability.}
The code used in this work is publicly available on \url{https://doi.org/10.5281/zenodo.24788661}. \section{Related Work}
\label{sec:related_work}

Since \method is designed as a modular framework integrating multiple components, including predictive models, local explainers, LLM-based enhancement, retrieval grounding, and selector-based governance, its related work naturally spans several interconnected research directions.

First, we review methods for explaining predictive models, distinguishing between post-hoc local explanations and interpretable-by-design approaches, since both are considered in our experiments. Second, we discuss natural language and human-centered explanations, which motivate the use of LLMs for generating explanations in natural language. Third, we discuss retrieval-grounded explanation generation in clinical settings, which represents the research direction most closely related to the retrieval-based component of \method. Finally, we review recent literature on LLM-as-a-judge evaluation, which motivates the validation strategy adopted in this work for assessing the quality and grounding of the generated explanations. 

These directions reflect the main design choices underlying \method: a predictive module supported by XAI methods or explainable-by-design models~\cite{guidotti2018survey,doshi2017towards}, a generative layer to improve explanation accessibility~\cite{burton2023natural,zytek2024llms}, and a retrieval-based mechanism to improve grounding and reliability~\cite{lewis2020retrieval,gao2023retrieval}. The following subsections review these research directions and discuss their relation to \method.

\subsection{Explaining predictive models: post-hoc and interpretable-by-design approaches}
\label{subsec:posthoc_xai}
A large part of the XAI literature focuses on explaining predictive models either \emph{after} training, with post-hoc methods, or \emph{by construction}, using inherently interpretable models~\cite{guidotti2018survey,bodria2023benchmarking}. 
Post-hoc methods explain the behavior of a trained predictive model without modifying its structure, while interpretable-by-design approaches aim to construct models whose decision process is interpretable by construction. Among post-hoc methods, feature importance-based explanations are among the most widely adopted approaches, especially for tabular data, as they identify which input variables contribute most to a specific prediction.

In this work, we focus on local feature importance-based methods. Among the many approaches proposed in the literature, we consider LIME, which explains individual predictions by approximating the local behavior of a black-box model exploiting a surrogate interpretable model, fitted on perturbed samples around the instance of interest~\cite{ribeiro2016why}. Another popular approach is SHAP, which instead relies on Shapley values from cooperative game theory to assign each feature a contribution score, while satisfying theoretical properties such as local accuracy and consistency~\cite{lundberg2017unified}. Last but not least, DALEX provides a unified framework for model inspection and local explanation generation, supporting feature attribution analyses through a model-agnostic perspective~\cite{biecek2018dalex}.
These methods differ not only in the way explanations are generated, but also in their strengths and limitations.
LIME is flexible and model-agnostic, but its explanations may be unstable due to the random perturbation process used to fit the local surrogate model. SHAP provides stronger theoretical guarantees, even if its computational cost can become significant depending on the approximation strategy employed. DALEX offers a unified and model-agnostic framework for explanation generation and model inspection, but its explanation quality depends on the underlying explanation techniques it integrates.

On the other hand, interpretable-by-design models provide transparency directly through their structure. Examples include decision trees, rule lists, and generalized additive models. A relevant example in this family is the Explainable Boosting Machine (EBM), a modern interpretable-by-design extension of generalized additive models in which the prediction is expressed as an additive combination of learned feature-wise and, optionally, pairwise contribution functions~\cite{nori2019interpretml,lou2013accurate}. This makes EBM inherently interpretable, since the effect of each feature can be inspected directly without relying on a separate post-hoc explainer.

In this work, we consider different instantiations of \method, based either on local feature-importance explanations, such as LIME or SHAP, or on interpretable-by-design models, such as EBM. These explanatory components are then complemented by a generative layer aimed at improving explanation readability and contextualization.

\subsection{Natural language and human-centered explanations}
\label{subsec:nlx_human_centered}

In the previous section we described the main technical approaches used to generate explanations for predictive models. However, in healthcare settings, producing an explanation is not sufficient by itself, since explanations must also be aligned with the needs of clinicians. For this reason, recent XAI research has increasingly focused not only on how explanations are generated, but also on how they are communicated and understood by human users.

Human-centered XAI emphasizes that explanations should be designed around the needs, expertise, and context of users~\cite{amershi2019guidelines,ehsan2020human,eiband2018bringing,wolf2019explainability}. Prior work has shown that explanations are not universally effective: their usefulness depends on the audience, the task, and the form in which information is presented~\cite{miller2019explanation}. In the context of healthcare, this means that explanations should be compatible with clinical reasoning and should avoid overloading users with technical artifacts, such as raw feature weights or complex plots.

Several works investigate how LLMs can enhance explanation quality by converting technical XAI outputs into natural language explanations. Early approaches frame this problem as a data-to-text generation task. For instance,~\citet{burton2023natural} introduce a dataset and generation pipeline for translating feature importance explanations from methods such as LIME, SHAP, Integrated Gradients, and Layer-wise Relevance Propagation into textual explanations of classification decisions.~\citet{zytek2024llms} study the use of LLMs for ``explaining explanations'', focusing on the transformation of SHAP explanations into more natural, human-readable narratives and proposing evaluation dimensions such as soundness, completeness, fluency, and context-awareness. Similarly, \textit{self-explanations} aim to express model reasoning directly in natural language to support user understanding~\cite{huang2023can}. Complementary work such as T-FIX studies the evaluation of LLM-generated explanations through expert alignment, highlighting that fluent explanations should also reflect criteria considered relevant by domain experts~\cite{havaldar2025tfix}.

More recent works explore adaptive and narrative-style explanations that combine predictions, feature attributions, and counterfactuals~\cite{martens2025tell,ichmoukhamedov2024good}. \citet{martens2025tell} propose narrative-driven XAI, where LLMs generate stories from SHAP values and counterfactual explanations, showing that users often find narrative explanations easier to understand than traditional plots. Similarly, x-[plAIn]~\cite{mavrepis2024xai} uses a customized LLM to generate concise, audience-specific summaries of XAI methods. Narrative explanations are also being explored across different data modalities, including tabular data~\cite{burton2023natural,zytek2024llms}, graphs~\cite{giorgi2024natural,pan2024tagexplainer}, and images~\cite{wojciechowski2024faithful}. In the visual domain, \citet{tekkesinoglu2024feature} use LLMs to translate feature-importance information into conversational explanations for scene understanding. A related research direction is conversational XAI, where users interact with predictive models through natural language questions. Systems such as TalkToModel~\cite{slack2023explaining} and ECHO~\cite{vanbrabant2025echo} demonstrate how LLMs can support interactive explanation workflows involving predictions, feature importance, counterfactuals, model inspection, and data querying. These approaches highlight the potential of natural language interfaces for making explanations more adaptive and user-centered.

These works suggest that LLMs can make explanations more accessible and closer to natural human communication. At the same time, they also highlight an important issue: generating fluent explanations does not guarantee that the produced content is faithful to the underlying model, consistent with the available evidence, or free from hallucinations. \method follows this research direction, but differs from existing approaches in an important aspect. In our framework, the LLM-based enhancer is not treated as an autonomous explanation component, but as part of a broader decision pipeline. The outputs generated by the enhancer are evaluated together with the black-box predictions and explanations, and the final decision is regulated by a selector with an abstention mechanism.

In the healthcare domain, modular LLM-based architectures have also been explored to support medical consultation.~\citet{ren2024healthcare} propose Healthcare Copilot, a framework designed to enhance general-purpose LLMs for medical consultation without requiring model fine-tuning. The architecture separates the consultation process into dialogue, memory, and processing components, supporting patient interaction, the management of current and historical patient information, and the generation of consultation summaries and reports. This work demonstrates the potential of modular architectures for structuring LLM-based healthcare support and improving inquiry capability, conversational fluency, response accuracy, and safety. However, its objective differs from ours: Healthcare Copilot focuses on conversational medical consultation, whereas \method integrates an LLM-based enhancer with a traditional ML/XAI pipeline for structured clinical prediction and explanation, with an explicit selector regulating the information exposed in the final output.

\subsection{Retrieval-grounded explanations in clinical decision support}
\label{sec:rag_grounded_xai}

While the previous research directions analyzed focus on explanation generation and interaction, another important challenge concerns the reliability of the content generated by LLMs. In particular, they may produce fluent but unsupported explanations, especially in complex domains, such as healthcare. In this context, Retrieval-Augmented Generation (RAG) has emerged as a promising strategy~\cite{lewis2020retrieval}. Instead of relying only on parametric knowledge stored in the model, retrieval-based generation conditions the output on relevant external documents. This can help mitigate hallucination and unsupported reasoning by grounding outputs in trusted sources, improving factual accuracy, transparency, and traceability~\cite{garigliotti2024explaining}. In clinical decision support, this is especially important because explanations should be aligned with medical knowledge and traceable to reliable sources.

Recent work has started to connect retrieval-based generation with explainability. \citet{tekkesinoglu2024feature} propose traceable question answering, where an LLM generates explanations grounded in an external knowledge repository containing model outputs, feature importance values, contrastive cases, and alternative probabilities. In the clinical domain, \citet{park2025synergistic} combine LLMs with knowledge graphs to improve XAI-based clinical decision support, while MedRAG provides a framework for retrieval-augmented generation in medicine~\cite{xiong2024benchmarking}. 
Our previous preliminary study~\cite{mannocci2026rag} introduced the general idea of combining a traditional machine learning pipeline with a retrieval-enhanced LLM to support interactive explanations in clinical decision support. The present work builds on this initial architecture extending it. In particular, the selector and its abstention mechanism are introduced in this work to explicitly govern the contribution of the different components. The present framework further introduces the selector signals based on black-box confidence, enhancer neighborhood consistency score, prediction agreement, and cross-explanation agreement.
\method builds on retrieval-grounded explanation research but extends it in two ways. First, it integrates retrieval-based generation into a XAI pipeline combining black-box prediction, local explanation, enhancer generation, and selection. This design is motivated by evidence that classical ML models remain more stable than zero-shot LLMs on structured clinical prediction tasks~\cite{ghaffarzadeh2025large}; therefore, the LLM/retrieval component is used as an enhancer rather than as a replacement for the predictive model. Second, \method does not assume that generated explanations are automatically reliable. Instead, the selector determines whether the generated explanation should be shown, suppressed, or accompanied only by the traditional model explanation.

To provide a clear positioning of \method with respect to the existing literature, Table~\ref{tab:related_work_comparison} summarizes the approaches that are most closely related to our framework along the most relevant methodological dimensions for this work. We remind the reader that the considered approaches address partially different objectives, rely on different experimental settings and assumptions. For these reasons, the comparison is only qualitative.  
In the table, we distinguish whether an approach uses XAI information to support the generation process (\emph{XAI-informed generation}), produces explanations in natural language, incorporates external knowledge to ground the generated content, and is specifically designed or evaluated in the clinical domain.
Two additional dimensions concern the treatment of the reliability of generated explanations. We use \emph{explanation reliability assessment} to indicate whether an approach explicitly evaluates a generated natural language explanation against the XAI information, model output, or supporting evidence, considering properties such as faithfulness, accuracy, completeness or consistency. This distinction is important because evaluating an explanation in terms of readability, usability, or user preference does not necessarily establish whether its content faithfully reflects the underlying predictive model or the available supporting evidence, which is instead our main objective. As summarized in Table~\ref{tab:related_work_comparison}, some existing approaches explicitly assess these properties, while others primarily focus on generating explanations that are accessible, contextualized, or useful to the target audience.

Finally, we consider whether reliability information is used operationally through a \emph{reliability-based selection or abstention} mechanism. Abstention itself is not a new concept in machine learning~\cite{hendrickx2024machine}. More recently, abstention has also received increasing attention in the context of LLMs as a mechanism for reducing unsupported answers and hallucinations~\cite{Wen2024TheAO}. However, its integration with LLM-enhanced XAI pipelines remains little explored. In particular, among the closely related approaches considered, reliability assessment is used for evaluation or validation rather than as an operational signal regulating whether the generated explanation should contribute to the final output.

As shown in Table~\ref{tab:related_work_comparison}, several existing approaches address individual or partially overlapping dimensions considered in \method. However, among these works, \method is the only approach that brings all these dimensions together in a unified framework. We do not claim novelty for the individual components themselves, but rather for their joint integration in the clinical domain.

\begin{table*}[t]
\centering
\caption{Qualitative comparison of the approaches most closely related to \method, focusing on the integration of XAI, natural language explanations, external knowledge, and reliability mechanisms.
\checkmark~indicates that the corresponding dimension is explicitly
addressed by the approach, $\circ$ indicates that it is partially addressed
(or mainly considered during evaluation), and -- indicates that it is not
a primary component of the approach.}
\label{tab:related_work_comparison}
\resizebox{\textwidth}{!}{\begin{tabular}{lcccccc}
\toprule
\textbf{approach} &
\textbf{\begin{tabular}[c]{@{}c@{}}XAI-informed\\generation\end{tabular}} &
\textbf{\begin{tabular}[c]{@{}c@{}}natural language\\explanation\end{tabular}} &
\textbf{\begin{tabular}[c]{@{}c@{}}external-knowledge\\grounding\end{tabular}} &
\textbf{\begin{tabular}[c]{@{}c@{}}clinical\\domain\end{tabular}} &
\textbf{\begin{tabular}[c]{@{}c@{}}explanation\\reliability assessment\end{tabular}} &
\textbf{\begin{tabular}[c]{@{}c@{}}reliability-based selection /\\abstention\end{tabular}} \\
\midrule

\citet{burton2023natural} & \checkmark & \checkmark & -- & -- & $\circ$ & -- \\

\citet{zytek2024llms} & \checkmark & \checkmark & -- & -- & \checkmark & -- \\

\citet{martens2025tell} & \checkmark & \checkmark & -- & -- & -- & -- \\

\citet{mavrepis2024xai} (x-[plAIn]) & \checkmark & \checkmark & -- & -- & -- & -- \\

\citet{tekkesinoglu2024feature} & \checkmark & \checkmark & \checkmark & -- & $\circ$ & -- \\

\citet{park2025synergistic} & $\circ$ & \checkmark & \checkmark & \checkmark & $\circ$ & -- \\

\citet{ren2024healthcare} (Healthcare Copilot) & -- & \checkmark & -- & \checkmark & $\circ$ & -- \\

\citet{mannocci2026rag} & \checkmark & \checkmark & \checkmark & \checkmark & $\circ$ & -- \\

\midrule
\textbf{\method} & \checkmark & \checkmark & \checkmark & \checkmark & \checkmark & \checkmark \\

\bottomrule
\end{tabular}}
\end{table*} 
\subsection{LLM-as-a-judge validation}
\label{sec:related_llm_judge}

Recent advances in large language models have also motivated their use as evaluators of generated content. This paradigm, commonly referred to as \emph{LLM-as-a-judge}, has emerged as a scalable alternative to human evaluation for open-ended natural language generation tasks. In this setting, an LLM receives a structured prompt describing the evaluation criteria together with the generated content, and returns numerical scores or pairwise preferences.

Several works have shown that LLM-based evaluators can correlate well with human judgments when assessing dimensions such as coherence, helpfulness, factual consistency, and explanation quality. G-Eval~\cite{liu2023g} introduced one of the first systematic frameworks for rubric-guided LLM evaluation, demonstrating improved alignment with human evaluation compared to traditional overlap-based metrics. Recently, JudgeLM~\cite{zhu2025judgelm} and Prometheus~\cite{kim2024prometheus} further explored the use of fine-tuned and instruction-guided LLM evaluators, highlighting both the potential and the limitations of automated LLM-based assessment.

At the same time, recent literature has emphasized that LLM-based evaluators are not free from bias. In particular, studies have highlighted issues related to self-preference bias, model-family bias, verbosity bias, and prompt sensitivity~\cite{zhu2025judgelm,huang2023can}. These limitations are crucial in the context of explainable AI, where explanations may appear convincing despite lacking true faithfulness to the underlying model reasoning. Recent works on LLM-generated explanations have indeed shown that natural language explanations can be highly plausible while still being weakly grounded or inconsistent with the actual decision process~\cite{ajwani2024llm,slack2023explaining}. For this reason, current trends in LLM-as-a-judge evaluation recommend structured rubric-based prompting and the use of evaluation dimensions tailored to the target task.

In healthcare and explainable AI, the use of LLMs for explanation generation and evaluation is attracting increasing attention~\cite{bilal2025llms,zytek2024llms,martens2025tell}. However, evaluating generated clinical explanations remains challenging due to the absence of ground-truth references and the difficulty of jointly assessing linguistic quality and faithfulness. In this context, LLM-as-a-judge evaluation provides a scalable way to assess dimensions such as faithfulness, consistency, grounding, and clarity. Motivated by these considerations, \method adopts a rubric-based LLM-as-a-judge framework to evaluate both the generated explanations and the grounding quality of the retrieved evidence. The judge model receives a structured prompt containing explicit evaluation criteria together with the generated explanation and the retrieved context, and returns rubric-based scores reflecting the quality of the output. \section{Method}
\label{sec:method}
\def\fontElement{\normalsize}
\def\fontText{\Large}
\def\fontTitle{\LARGE}

\def\lenArrow{1}
\def\wArrow{1}
\def\yTextShift{3pt}
\def\yLines{2.3}
\def\xBase{-1.2}

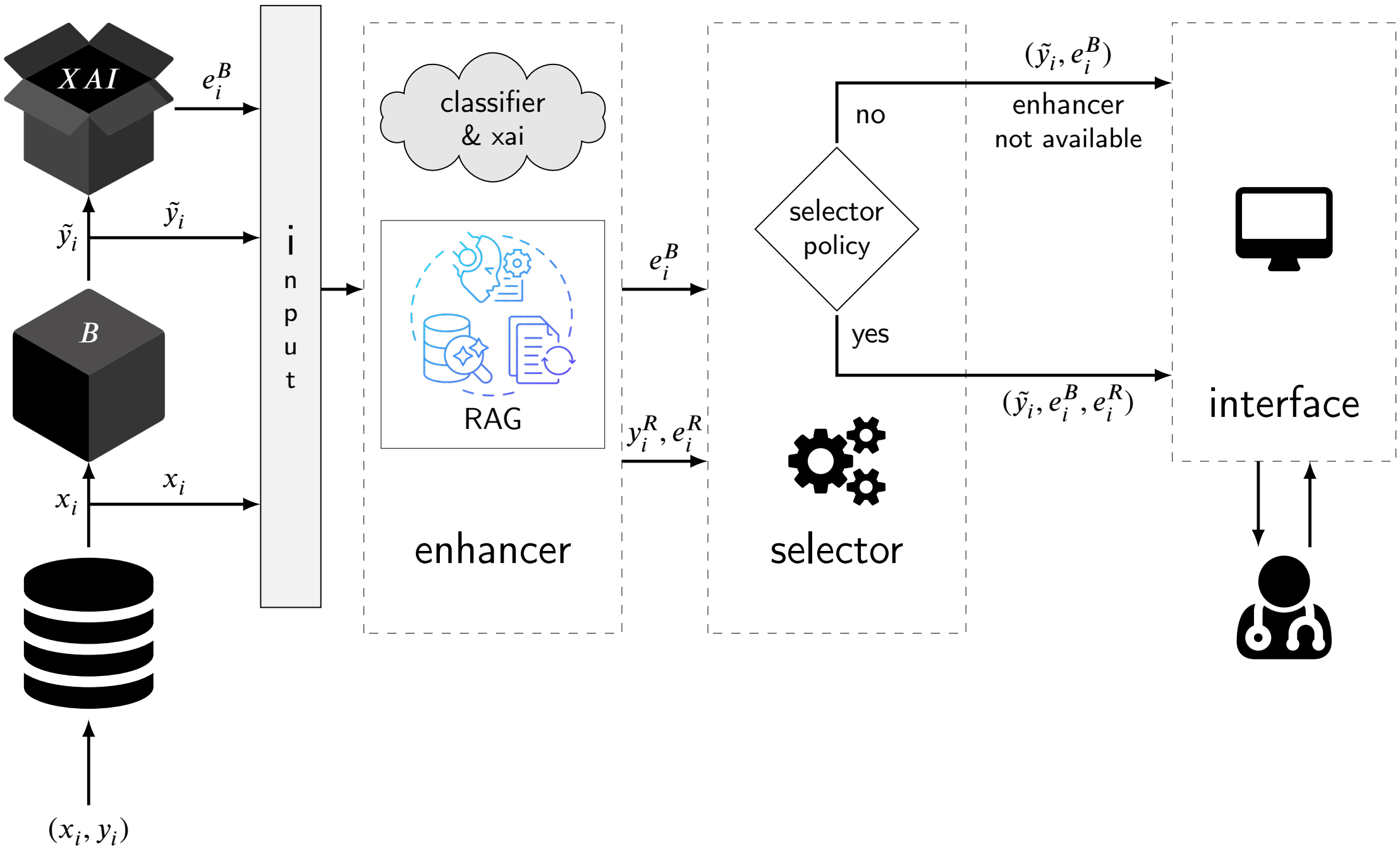
\begin{figure*}[!htbp]
    \centering
    \scalebox{0.9}{    
        \begin{tikzpicture}[inner sep=0pt, outer sep=0pt]

\draw[line width=\wArrow, ->, -latex] (\xBase,-1 -\lenArrow) -- (\xBase,-1) 
    node[pos=0, yshift=-0.3cm] {\fontElement $(x_i, y_i)$};

\node at (\xBase,0) {\fontsize{50}{30}\selectfont \faDatabase};

\draw[line width=\wArrow, ->, -latex] (\xBase, 1) -- (\xBase,1+\lenArrow) 
    node[midway, left, xshift=-\yTextShift] {\fontElement $x_i$};
    
\draw[line width=\wArrow, ->, -latex] 
    (\xBase, 1+0.5*\lenArrow) -- (\xBase + 2*\lenArrow, 1+0.5*\lenArrow) node[midway, above, yshift=\yTextShift] {\fontElement $x_i$};

\node at (\xBase, 2+\lenArrow) {\includegraphics[width=2cm]{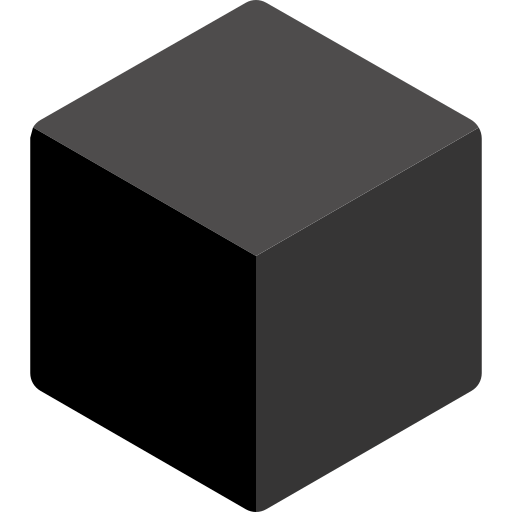}};
    \node at (\xBase,2.5+\lenArrow) [white] {\fontElement $B$};

\draw[line width=\wArrow, ->, -latex] 
    (\xBase, 3+\lenArrow+0.1) -- (\xBase, 3+2*\lenArrow+0.1) 
    node[midway, left, xshift=-\yTextShift] {\fontElement $\tilde{y_i}$};

\draw[line width=\wArrow, ->, -latex] 
    (\xBase, 3+1.5*\lenArrow+0.1) -- (\xBase+2*\lenArrow, 3+1.5*\lenArrow+0.1) node[midway, above, yshift=\yTextShift] {\fontElement $\tilde{y_i}$};

\node at (\xBase, 4+2*\lenArrow+0.1) {\includegraphics[width=2cm]{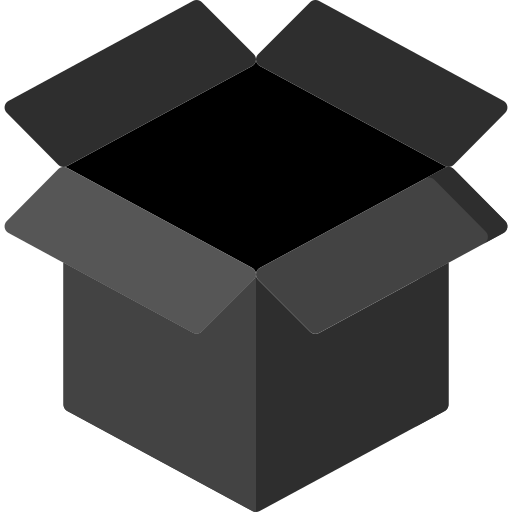}};
    \node at (\xBase,4+2*\lenArrow+0.1+ 0.35) [white] {\fontElement $XAI$};

\draw[line width=\wArrow, ->, -latex] 
    (\xBase+1, 4+2*\lenArrow+0.1) -- (\xBase+1+\lenArrow, 4+2*\lenArrow+0.1) node[midway, above, yshift=\yTextShift] {\fontElement $e^B_i$};

\draw[black,line width=0.1, dashed] 
    (2*\lenArrow, 1-\lenArrow) 
    rectangle (5*\lenArrow, 4+3*\lenArrow+0.1);

\node[draw=black, fill=gray!10, minimum width=0.7cm, minimum height=7cm, align=center] at (\xBase+1+\lenArrow+0.35,3.8)
    {\fontText i\\n\\p\\u\\t};

\draw[line width=\wArrow, ->, -latex] 
    (\xBase+1+\lenArrow+0.7, 4) -- (\xBase+1+\lenArrow+0.7+0.5*\lenArrow, 4);

    \node at (3.5,1) {\fontText enhancer};
    
\node at (3.5*\lenArrow, -\yLines+5.2+0.8) {\includegraphics[width=2cm]{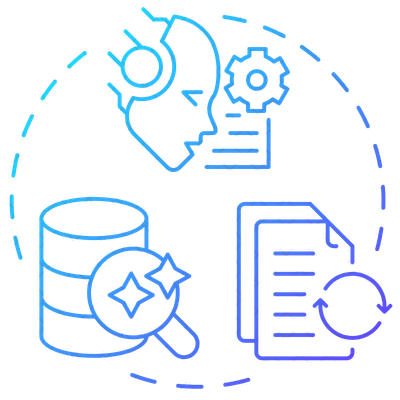}};
    \node at (3.5,-\yLines+0.8+4) {\fontElement RAG};

\draw[black,line width=0.1] 
    (2.5*\lenArrow-0.3,-\yLines+0.8 + 6.3) 
    rectangle (4.5*\lenArrow+0.3, -\yLines+4.45);

    \node[
        shape=cloud, 
        draw=black, 
        fill=gray!20, cloud puffs=10, 
        cloud ignores aspect, 
        minimum width=2.65cm, 
        minimum height=1.5cm, 
        align=center
    ] at (3.5*\lenArrow,6) {\fontElement classifier \\ \& xai};
    
\draw[line width=\wArrow, ->, -latex] 
    (5*\lenArrow, 2) -- (6*\lenArrow, 2) node[midway, above, yshift=\yTextShift] {\fontElement $y_i^R, e_i^R$};

\draw[line width=\wArrow, ->, -latex] 
    (5*\lenArrow, 4) -- (6*\lenArrow, 4) node[midway, above, yshift=\yTextShift] {\fontElement $e_i^B$};

\draw[black,line width=0.1, dashed] (6*\lenArrow, 1-\lenArrow) rectangle (9*\lenArrow,4+3*\lenArrow+0.1);
 
\node [align=center] at (7.5*\lenArrow,1)  {\fontText selector};

\node at (7.5*\lenArrow, 2) {\fontsize{30}{30}\selectfont \faCogs};
    
\node[draw, diamond, minimum size=1.9cm, align=center] at (7.5*\lenArrow, 4.7) {\fontElement selector \\ policy};

    \draw[line width=\wArrow, ->, -latex] 
    (7.5*\lenArrow, 5.7) -- 
    (7.5*\lenArrow, 5.7+0.7*\lenArrow) -- 
    (11.4*\lenArrow, 5.7+0.7*\lenArrow) 
    node[pos=0.1, below, yshift=-\yTextShift-6] {\fontElement no} 
    node[pos=0.69, above, yshift=\yTextShift] {\fontElement $(\tilde{y_i}, e_i^B)$} 
    node[pos=0.69, below, yshift=-\yTextShift, align=center] {\fontElement enhancer \\ not available};
    
    \draw[line width=\wArrow, ->, -latex] 
    (7.5*\lenArrow, 2.7+\lenArrow) -- 
    (7.5*\lenArrow, 2.7+\lenArrow-0.7*\lenArrow) -- 
    (11.4*\lenArrow, 2.7+\lenArrow-0.7*\lenArrow)
    node[pos=0.1, above, yshift=\yTextShift+6] {\fontElement yes} 
    node[pos=0.69, below, yshift=-\yTextShift] {\fontElement $(\tilde{y_i}, e_i^B, e_i^R)$};

    \draw[black,line width=0.1, dashed] (11.4*\lenArrow,2) rectangle (14*\lenArrow, 4+3*\lenArrow+0.1);
 
\node at (12.7*\lenArrow, 4.7) {\fontsize{30}{30}\selectfont \faDesktop};
\node [align=center] at (12.7*\lenArrow,2.7)  {\fontText interface};

\node at (12.7*\lenArrow, 0.3) {\fontsize{40}{30}\selectfont \faUserMd};
    
\draw[line width=\wArrow, -latex] 
    (12.7*\lenArrow-0.3, 2) -- 
    (12.7*\lenArrow-0.3, 1);

\draw[line width=\wArrow, latex-] 
    (12.7*\lenArrow+0.3, 2) -- 
    (12.7*\lenArrow+0.3, 1);

\end{tikzpicture}
    }
\caption{Overall architecture of \method, a clinical decision-support framework integrating a black-box predictive model, a local explainer, an enhancer based on LLM or retrieval-augmented generation, and a selector acting as a governance layer. The enhancer produces both predictions and natural-language explanations, while the selector regulates the final output according to prediction agreement, confidence estimation, explanation consistency, and abstention.}
\label{fig:method}
\end{figure*} 
In light of the growing need for human-centered explanations and the impressive capabilities of LLMs to generate human-like responses, important challenges arise, particularly when these models produce convincing yet incorrect answers or exhibit hallucinations. Such behaviors can compromise the reliability of explanations and erode user trust. To address these concerns, we propose \method, a framework that combines traditional predictive models and local explainers with a retrieval-based enhancement module and a selector acting as a governance layer. 
The retrieval component allows the generative model to condition its outputs on relevant medical documents retrieved from the corpus. In \method, this retrieved information supports the generation of predictions and explanations, while the selector regulates the outputs presented to the user.
Figure~\ref{fig:method} illustrates the overall architecture of~\method and the interaction among its components. Given an input instance, the black-box model produces a prediction, which is accompanied by a feature-based explanation generated by the local explainer. The enhancer processes the same instance using the retrieved information to produce an additional prediction and an explanation. These outputs are then evaluated exploiting three signals: black-box confidence, enhancer neighborhood consistency score, and explanation agreement. Finally, the selector combines these signals with the agreement between the two predictions to regulate the final output. It determines whether to rely on the black-box or enhancer prediction, which explanations should be presented, or whether to abstain when the selector requirements are not satisfied. The following subsections describe each component and the corresponding signals in detail.

\subsection{Black-box model and explainer}
A classification task is formally defined as follows. Given a dataset $D = \{ (x_i, y_i) \}_{i=1}^n$, where $X = \{ x_1, x_2, \dots, x_n \}$ represents the input feature vectors, with $x_i \in \mathbb{R}^d$ for each $i$, and $d$ being the dimensionality of the input space, and $Y = \{ y_1, y_2, \dots, y_n \}$ is the corresponding target vector, where each $y_i \in \{ 1, 2, \dots, C \}$ represents a class label for the $i$-th data point. The goal is to learn a mapping  $f: X \to \tilde{Y},$ where $\tilde{Y}$ is the predicted class label set. The model used to perform the classification is a black-box classifier $B$, such that the predicted output $ \tilde{y_i}^{B} = B(x_i) $ is generated for each input $x_i$. This predicted label $\tilde{y_i}^{B}$ is then compared with the true label $y_i$ for evaluation of the model’s performance.

A local explainer is defined as a function that takes as input a specific instance $x_i$ and its predicted label $\tilde{y_i}^{B}$, and outputs an explanation $e_i^{B}$. Formally, the local explainer is $\phi^{B}:(X, \tilde{Y}^{B}) \to E $, where $E$ is the explanation set. An explanation $e_i^{B} \in E$ aims to provide insight into the reasoning of the black-box classifier $B$ for the prediction $\tilde{y_i}^{B}$ of the specific instance $x_i$. This explanation can take various forms, such as feature importance, decision rules or exemplars.  In this work, we focus specifically on feature importance-based explanations.

\subsection{Enhancer}
Within \method, the enhancer is a Retrieval-Augmented Generative (RAG) module designed to perform \textit{classification and explanation}. Given an input instance $x_i$, the enhancer produces both a predicted label $\tilde{y_i}^{R}$ and an associated explanation $e_i^R$, leveraging the knowledge of the RAG module.
In practice, RAG allows the enhancer to condition its outputs on retrieved domain-specific information, with the aim of providing additional grounding for the generated explanations and reducing the dependence on the model's parametric knowledge.
In particular, the retrieval component identifies relevant documents from the corpus based on the input instance, and the generative model conditions its output on both the input features and the retrieved evidence.

Formally, the enhancer can be defined as a function
\begin{equation}
R: X \to (\tilde{Y}^R, E^R),
\end{equation}
where, for each input $x_i$, the module returns a predicted label $\tilde{y_i}^R$ and an explanation $e_i^R$. The explanation is expressed in natural language and provides a rationale supporting the prediction, grounded in the retrieved medical knowledge.

In \method, the enhancer represents an alternative source of both prediction and explanation with respect to the black-box model and its associated local explainer.

\subsection{Selector}

The central component of \method is the \textit{selector}, which acts as a governance layer determining if and which predictions and explanations are presented to the end user. In practice, instead of assuming that either the black-box model or the enhancer is reliable, the selector evaluates their outputs and determines whether sufficient evidence supports a decision. Thus, for each input instance \(x_i\), the selector receives the black-box prediction \(\tilde{y}_i^{B}\), the enhancer prediction \(\tilde{y}_i^{R}\), and their associated explanations, \(e_i^{B}\) and \(e_i^{R}\). The role of the selector is to determine (i) which prediction should be returned and (ii) whether the corresponding explanations are sufficiently supported to be presented.
In contrast to standard pipelines that always return a prediction, the selector introduces an explicit abstention mechanism, prioritizing reliability over coverage and reducing the risk of exposing unsupported predictions or misleading explanations. The selector relies on multiple signals: black-box and enhancer neighborhood consistency score, and explanation agreement. For each input record, these signals are combined to regulate the final output according to the selector policy. 

In the following sections, we define the black-box confidence and enhancer neighborhood consistency score. Then, in Section~\ref{sec:selector_implementation}, we describe the selector strategy adopted in this work.

\subsection{Black-box confidence}
To estimate the reliability of the black-box prediction for a specific instance \(x_i\), \method defines a confidence score based on the class probabilities returned by the classifier. Let $ \mathbf{p}_i = \bigl(p_{i,1}, p_{i,2}, \dots, p_{i,C}\bigr)$
be the vector of posterior probabilities produced by the black-box classifier \(B\) for the input \(x_i\), where \(p_{i,c} \in [0,1]\) denotes the probability assigned to class \(c\), and \(\sum_{c=1}^{C} p_{i,c} = 1\). The predicted label is defined as
$
\tilde{y}_i^{B} = \arg\max_{c \in \{1,\dots,C\}} p_{i,c}.
$
We then define the black-box confidence for the instance \(x_i\) as the probability associated with the predicted class:
\begin{equation}
c_i^{B} = p_{i,\tilde{y}_i^{B}} = \max_{c \in \{1,\dots,C\}} p_{i,c}.
\end{equation}
In other words, \(c_i^{B}\) measures how strongly the classifier supports the prediction for the instance \(x_i\). In practice, this corresponds to the maximum probability returned by the \texttt{predict\_proba} function. Within \method, this confidence score is used by the selector as one of the signals for deciding whether the generated output is sufficiently reliable.

\subsection{Enhancer neighborhood consistency score}
\label{sec:enhancer_confidence}
Unlike the black-box classifier, the enhancer does not directly provide calibrated class probabilities that can be used as confidence estimates. For this reason, we define an \emph{enhancer neighborhood consistency} score, based on the stability of the enhancer predictions over a neighborhood of synthetic samples.

Let \(G\) denote a generative model trained on the training set, and let $
X^{s} = \{x_1^s, x_2^s, \dots, x_m^s\}$
be a synthetic dataset generated by \(G\), where \(m\) is the number of synthetic samples. For each test instance \(x_i\), we identify a neighborhood
$
N_k(x_i) = \{x_{i,1}^s, x_{i,2}^s, \dots, x_{i,k}^s\} \subseteq X^{s}
$
consisting of the top-\(k\) synthetic samples that are most similar to \(x_i\) according to a similarity function \(s(\cdot,\cdot)\), e.g., cosine similarity. The enhancer is then queried on each neighbor \(x_{i,j}^s\), producing the set of predictions
$
\hat{Y}_i^{R} =
\{\tilde{y}_{i,1}^{R}, \tilde{y}_{i,2}^{R}, \dots, \tilde{y}_{i,k}^{R}\}.
$

Let \(\tilde{y}_i^{R}\) denote the enhancer prediction for the original test instance \(x_i\). We define the enhancer neighborhood consistency score as the proportion of synthetic neighbors whose predicted label agrees with the prediction obtained for the original sample:
\begin{equation}
c_i^{R} =
\frac{1}{k}\sum_{j=1}^{k}
\mathbb{I}\!\left(
\tilde{y}_{i,j}^{R} = \tilde{y}_i^{R}
\right).
\end{equation}
where \(\mathbb{I}(\cdot)\) is the indicator function, equal to \(1\) when the condition is true and \(0\) otherwise. Therefore, \(c_i^{R} \in [0,1]\) measures the local consistency of the enhancer around \(x_i\): high values indicate stable predictions across similar synthetic samples, while low values indicate greater variability. Within \method, this score is used by the selector together with the black-box confidence and the explanation-consistency signal to determine the final output. However, this score should not be interpreted as a way to estimate the predictive confidence or the uncertainty of the enhancer, but rather as a measure of the local consistency of the enhancer predictions.

\subsection{Explanation agreement}
\label{sec:explanation_agreement}
Unlike predictions, for which we can define a confidence score, evaluating the reliability of explanations is more challenging. For this reason, \method defines an explanation-level consistency signal based on the agreement between the feature importance explanations produced by the local explainer $\phi^{B}$ and those generated by the enhancer $R$. This signal is then used by the selector to regulate the final output and determine whether the generated explanations should be presented to the user.

Formally, for each instance \(x_i\), the local explainer $\phi^{B}$ produces a ranking of features according to their importance for the prediction \(\tilde{y}_i^{B}\), while the enhancer explanation $E^R$ is composed of an ordered list of the features considered most relevant for the prediction \(\tilde{y}_i^{R}\). Let $ \pi_i^{B} =
(f_{i,1}^{B}, f_{i,2}^{B}, \dots, f_{i,d}^{B}) $ denote the feature ranking produced by the local explainer, and let
$ \pi_i^{R} = (f_{i,1}^{R}, f_{i,2}^{R}, \dots, f_{i,d}^{R}) $ denote the ranking returned by the enhancer. Since the most relevant information is typically concentrated in the highest-ranked positions, we compare the top-\(k\) features of the two rankings.

To quantify the agreement between the two explanations, \method computes a ranking similarity score \(rs(\cdot,\cdot)\). The explanation agreement score for the instance \(x_i\) is defined as
\begin{equation}
s_i^{\mathrm{exp}}
=
\mathrm{rs}\!\left(
\pi_{i,k}^{B},
\pi_{i,k}^{R}
\right).
\end{equation}

Higher values of \(s_i^{\mathrm{exp}}\) indicate stronger agreement between the explanations produced by the local explainer and the enhancer. Within \method, this score is used by the selector as an explanation-level consistency signal.

\subsection{Selector strategy}
\label{sec:selector_implementation}

The selector operates as a rule-based decision module that regulates the final output of \method. For each instance \(x_i\), the selector determines whether the system should return the prediction generated by the black-box model, the prediction generated by the enhancer, or abstain from producing any output. In addition, the selector determines whether the corresponding explanations should be presented to the user.

To support this decision process, the selector receives the black-box prediction $\tilde{y}_i^{B}$, the enhancer prediction $\tilde{y}_i^{R}$, the black-box confidence $c_i^{B}$, the enhancer neighborhood consistency score $c_i^{R}$, and the explanation agreement score $s_i^{\mathrm{exp}}$.
The selector relies on three thresholds: a black-box confidence threshold $\tau_{B}$, an enhancer neighborhood consistency threshold $\tau_{R}$, and an explanation-agreement threshold $\tau_{\mathrm{exp}}$. We define the following Boolean indicators:
\begin{equation}
h_i^{B} = \mathbb{I}(c_i^{B} \geq \tau_{B}),
\end{equation}
\begin{equation}
h_i^{R} = \mathbb{I}(c_i^R \geq \tau_{R}),
\end{equation}
\begin{equation}
h_i^{\mathrm{exp}} = \mathbb{I}(s_i^{\mathrm{exp}} \geq \tau_{\mathrm{exp}}),
\end{equation}
together with the agreement indicator between black-box and enhancer predictions:
\begin{equation}
a_i = \mathbb{I}(\tilde{y}_i^B = y_i^R).
\end{equation}

The selector can produce four decision outcomes:
\begin{itemize}
    \item \textbf{full output}: a prediction is returned together with both the model explanation and the enhancer explanation;
    \item \textbf{model-only explanation}: a prediction is returned together with the model explanation only;
    \item \textbf{enhancer-only explanation}: a prediction is returned together with the enhancer explanation only;
    \item \textbf{abstain}: no prediction and no explanation are presented to the user.
\end{itemize}

The adopted policy is intentionally conservative. When the black-box and the enhancer agree, the selector may return their shared prediction, but the enhancer explanation is shown only when it is sufficiently supported by explanation agreement. When the two predictors disagree, the selector only exposes the output of the component that is confident, while suppressing the explanation of the other one. If the evidence is weak or contradictory, the selector abstains.

Table~\ref{tab:selector_policy} summarizes the rule set adopted in this work.
\begin{table*}[!htbp]
    \centering
    \caption{
        Rule-based selector policy adopted in \method. 
        For each instance \(x_i\), the selector combines the prediction-agreement indicator \(a_i\), the black-box confidence indicator \(h_i^{B}\), the enhancer neighborhood consistency indicator \(h_i^{R}\), and the explanation-agreement indicator \(h_i^{\mathrm{exp}}\) to determine whether predictions and explanations should be shown or withheld. 
        Depending on the available evidence, the selector may return the shared prediction together with both explanations (\textbf{full output}), expose only the black-box or enhancer explanation, or abstain entirely when the evidence is insufficient, uncertain, or contradictory.
    }
    \label{tab:selector_policy}

    \setlength{\tabcolsep}{6pt}
    \scalebox{1}{
        \begin{tabular}{ccccl}
            \toprule
            \(\mathbf{a_i}\) &
            \(\mathbf{h_i^{B}}\) &
            \(\mathbf{h_i^{R}}\) &
            \(\mathbf{h_i^{\mathrm{exp}}}\) &
            \textbf{decision outcome} \\
            \midrule

            yes & high & high & high & shared prediction + model explanation + enhancer explanation (\textbf{full output}) \\

            yes & high & high & low & shared prediction + model explanation only (\textbf{model-only explanation}) \\

            yes & high & low & high & shared prediction + model explanation + enhancer explanation (\textbf{full output}) \\

            yes & high & low & low & shared prediction + model explanation only (\textbf{model-only explanation}) \\

            yes & low & high & high & shared prediction + model explanation + enhancer explanation (\textbf{full output}) \\

            yes & low & high & low & \textbf{abstain} \\

            yes & low & low & -- & \textbf{abstain} \\

            no & high & low & -- & black-box prediction + model explanation only (\textbf{model-only explanation}) \\

            no & low & high & -- & enhancer prediction + enhancer explanation only (\textbf{enhancer-only explanation}) \\

            no & high & high & -- & \textbf{abstain} \\

            no & low & low & -- & \textbf{abstain} \\

            \bottomrule

            \multicolumn{5}{l}{
            \scriptsize
            \(a_i\): prediction agreement indicator;
            \(h_i^{B}\): black-box confidence indicator;
            \(h_i^{R}\): enhancer neighborhood consistency indicator;
            \(h_i^{\mathrm{exp}}\): explanation-agreement indicator.
            }

        \end{tabular}
    }
\end{table*} 
A few aspects of this policy are worth highlighting. First, in the agreement case (\(a_i=1\)), the selector is more permissive: if the shared prediction is supported by at least one confident component and the enhancer explanation is coherent with the trusted local explainer (\(h_i^{\mathrm{exp}}=1\)), then both explanations are shown. If the shared prediction is supported by a confident black-box but the enhancer explanation is not sufficiently supported by explanation agreement, the selector still returns the prediction, but suppresses the enhancer explanation. Second, in the disagreement case (\(a_i=0\)), the selector becomes stricter: it only returns the output of the single confident component, and abstains whenever both components are either simultaneously confident but conflicting, or both uncertain.

Therefore, abstention plays a central role in the design of \method. Rather than always forcing a prediction, the selector suppresses the output whenever the available evidence is insufficient, contradictory, or unsupported by explanation agreement. This mechanism reduces the risk of exposing unreliable predictions or hallucinated explanations to the end user, and acts as a safeguard for the overall decision-support pipeline. \section{Experimental setting}
\label{sec:experimental_setting}

This section describes the experimental setting adopted to evaluate \method. The evaluation is organized around the main components of the framework: the datasets and preprocessing pipeline, the black-box classifiers, the local explanation methods, the enhancer configurations, the synthetic-neighborhood strategy used to estimate enhancer neighborhood consistency score, the selector policy, and the final LLM-as-a-judge validation. For each component, we report both the implementation choices and the corresponding evaluation criteria, so as to make explicit how the different parts of \method are instantiated and assessed in the experiments.

\paragraph{Software and hardware.}
All experiments were implemented in Python 3.12.0 on Ubuntu 22.04. The main software libraries included scikit-learn 1.5.2, XGBoost 3.0.2, CatBoost 1.2.8, InterpretML 0.6.10, SHAP 0.47.2, LIME 0.2.0.1, PyTorch 2.6.0, and Transformers 4.44.2. Synthetic data generation was implemented using CTGAN 0.11.1 and SDV 1.32.1. The computational infrastructure was equipped with two Intel Xeon Platinum 8480CL processors, 2 TiB of RAM, and eight NVIDIA H100 GPUs with approximately 80 GB of memory each, with CUDA 12.0.

\subsection{Data and preprocessing}
\label{sec:data_prep}
We evaluated \method on five publicly available healthcare binary classification datasets: \textit{Pima Indians Diabetes Database} (\pima)\footnote{\url{https://www.kaggle.com/datasets/uciml/pima-indians-diabetes-database} {\scriptsize(accessed: 03/12/2026)}}, \textit{Liver Disease} (\liver)\footnote{\url{https://www.kaggle.com/datasets/abhi8923shriv/liver-disease-patient-dataset} {\scriptsize(accessed: 03/12/2026)}}, \textit{Stroke Prediction Dataset} (\stroke)\footnote{\url{https://www.kaggle.com/datasets/fedesoriano/stroke-prediction-dataset} {\scriptsize(accessed: 03/12/2026)}}, \textit{COVID-19} (\covid)\footnote{\url{https://www.kaggle.com/datasets/einsteindata4u/covid19} {\scriptsize(accessed: 03/12/2026)}}, and \textit{Diabetes Health Indicators} (\diabetes)\footnote{\url{https://www.kaggle.com/datasets/alexteboul/diabetes-health-indicators-dataset} {\scriptsize(accessed: 03/12/2026)}}. These datasets were selected to cover different clinical prediction tasks, feature spaces, and levels of class imbalance, thus providing a heterogeneous benchmark for assessing both predictive performance and explanation quality. An overview of their size, dimensionality, and class distribution after preprocessing is reported in Table~\ref{tab:datasets_overview}. As can be observed, the considered datasets vary substantially in both scale and imbalance ratio, ranging from relatively small datasets such as
\pima and \covid to larger datasets such as \liver and \diabetes, with particularly pronounced class imbalance on \diabetes and \stroke.

Before model training, all datasets were preprocessed to ensure consistency and suitability for the downstream classification, explanation, and enhancement pipeline of \method. In particular, preprocessing included dataset-specific cleaning operations such as renaming and harmonizing columns, handling missing values through statistical imputation, removing non-informative identifiers, and encoding categorical attributes into numerical form when required. For some datasets, additional transformations were applied to reduce redundancy, merge related attributes, or discard variables and instances with excessive missingness.

\rev{For \liver, we additionally performed an exact-duplicate
audit and removed duplicate feature vectors and records
with identical features but conflicting labels before
the train/test split. A further de-duplication step was
performed after imputation. The resulting dataset contains
\num{19075} observations, compared with \num{30691} in the original
source. Further details on the duplicate analysis and
dataset provenance are provided in
Appendix~\ref{sec:app_liver_validation}.}

After dataset-specific preprocessing, we applied an additional preparation step for the black-box classification task. First, each dataset was split into training and test sets using a stratified 80/20 partition, preserving the original class distribution in both subsets. \rev{A fixed random seed of $42$ was used for the train/test split.} The test set was kept separate from model training and validation and used for the final evaluation. For models requiring normalized inputs, feature scaling was applied through standardization. Since the considered datasets exhibit different levels of class imbalance, we also adopted dataset-dependent resampling strategies on the training set only: oversampling was used for \pima, \stroke, \liver, and \covid, while undersampling was used for \diabetes. This design choice was intended to mitigate imbalance effects while preserving an untouched test set for evaluation. In the case of \diabetes, an additional optional sampling step was introduced on the test set to make the experimental evaluation computationally manageable on the largest dataset. \rev{The same random seed of $42$ was used for this sampling step.}

For model validation and hyperparameter selection, we additionally performed stratified 5-fold cross-validation on the training partition, without involving the held-out test set. \rev{A fixed random seed of $42$ was used for the black-box classifiers.} The cross-validation results, reported as mean $\pm$ standard deviation across the five validation folds, are provided in Table~\ref{tab:blackbox_cross_validation} within Appendix~\ref{sec:app_blackbox_cross_validation}, providing an assessment of model stability across different validation folds. The hyperparameters selected for each black-box model and dataset through this procedure are reported in Tables~\ref{tab:rf_hyperparameters},~\ref{tab:ebm_hyperparameters},~\ref{tab:cb_hyperparameters}, and~\ref{tab:xgb_hyperparameters} within Appendix~\ref{sec:app_blackbox_hyperparameters}.

\begin{table}[!htbp]
    \caption{
        Overview of the datasets used in the experimental evaluation after preprocessing. 
        For each dataset, the table reports the total number of samples (\textit{nRows}), the size of the test split used in the experiments (\textit{nTest}), the number of input features (\textit{nColumns}), and the class distribution for the negative class (\textit{class 0}) and the positive class (\textit{class 1}). Across all datasets, \textit{class 1} consistently denotes the presence of the target disease or medical condition.
        }
    \label{tab:datasets_overview}
    \centering
    \setlength{\tabcolsep}{5pt}
    \scalebox{0.90}{
    \begin{tabular}{lrrrrr}
        \toprule
        \textbf{dataset} & \textbf{nRows} & \textbf{nTest} & \textbf{nColumns} & \textbf{class 0} & \textbf{class 1} \\
        \midrule
        \covid    & \num{1077}   & \num{216}   & \num{39} & 0.482 & 0.518 \\
        \diabetes & \num{253680} & \num{10000} & \num{21} & 0.861 & 0.139 \\
        \liver    & \num{19075}  & \num{3775}  & \num{10} & 0.286 & 0.714 \\
        \pima     & \num{768}    & \num{154}   & \num{8} & 0.651 & 0.349 \\
        \stroke   & \num{5110}   & \num{1022}  & \num{10} & 0.951 & 0.049 \\
        \bottomrule
    \end{tabular}
    }
\end{table}
 
\subsection{Implementation and evaluation choices}
\label{sec:implementation_choices}

In this section, we summarize the main implementation choices adopted for the experimental evaluation of \method, including the black-box classifiers, the explanation methods, the enhancer configurations, the synthetic-neighborhood generation process, and the selector policy.

\subsubsection{Black-box model}
\label{sec:exp_blackbox}
\paragraph{Implementation.}
We evaluated four black-box classifiers: Random Forest (\rf), Explainable Boosting Machine (\ebm), CatBoost (\cb), and XGBoost (\xgb). These models were selected to cover different predictive architectures, ranging from ensemble tree methods to boosting-based approaches with native interpretability support.

\paragraph{Evaluation.}
The predictive performance of both the black-box classifiers and the enhancer, when used as classifier, is evaluated through standard classification metrics. In particular, we report precision, recall, and F1-score for each class, together with macro-averaged F1-score and accuracy. \rev{Among these metrics, special attention is devoted to the F1-score of class \(1\), since in all considered datasets class \(1\) corresponds to the presence of the disease. In the dataset considered class \(1\) represents the minority class in \pima, \diabetes, and \stroke, while it is the majority class in \liver and \covid.} 
We also emphasize the macro-averaged F1-score, rather than the weighted version, because it gives equal importance to both classes and is therefore more informative under strong class imbalance. For completeness, we additionally report accuracy, although this metric is less indicative in imbalanced scenarios, where good performance on the majority class may hide poor behavior on the minority one.

\subsubsection{Local explainer}
\label{sec:exp_explainer}
\paragraph{Implementation.} For the local explanation component \(\phi^B\) of \method, we restricted the analysis to feature importance explainers. In particular, \rf, \cb, and \xgb were paired with SHapley Additive exPlanations (\shap), Local Interpretable Model-agnostic Explanations (\lime), and DALEX (\dalex), while \ebm was paired with its native explanation method (\ebm). This choice ensured that each classifier was associated with explanation methods compatible with the underlying model family and suitable for feature-attribution analysis.

\paragraph{Evaluation.} 
To select the local explainer, we evaluate the quality of the explanations produced by the candidate explainers through a feature-faithfulness criterion~\cite{alvarezmelis2018robust}. Here, faithfulness is used exclusively as a model-selection criterion for the explainer and not as an input to the selector. The measure captures the extent to which the importance assigned to a feature reflects its actual impact on the black-box prediction under perturbation. In practice, perturbation is implemented by replacing the value of the target feature with the mean of the corresponding column for numerical variables and with the mode for categorical variables.

The faithfulness score is computed as a correlation-based measure between the feature importance values assigned by the explainer and the variation induced in the prediction after perturbing the corresponding features. The resulting score ranges between \([-1,1]\), where higher values indicate stronger alignment between the explanation and the actual behavior of the predictive model. Positive values therefore indicate that features considered important by the explainer tend to have a larger impact on the prediction when perturbed, while low or negative values indicate weaker correspondence between the explanation and the observed model behavior.

\subsubsection{Enhancer}
\label{sec:exp_enhancer}
\paragraph{Implementation.}
For the enhancer module \(R\) of \method, we considered three large language model: Mixtral (\mixtral)\footnote{\url{https://huggingface.co/mistralai/Mixtral-8x7B-Instruct-v0.1} {\scriptsize(accessed: 03/12/2026)}}, Llama2 (\llama)\footnote{\url{https://huggingface.co/meta-llama/Llama-2-70b-chat-hf} {\scriptsize(accessed: 03/12/2026)}}, and Meditron (\meditron)\footnote{\url{https://huggingface.co/epfl-llm/meditron-70b} {\scriptsize(accessed: 03/12/2026)}}, where \mixtral was used through its instruction-tuned variant, \llama through its conversational chat variant, and \meditron as a medically specialized instruction-following LLM. 

\mixtral and \llama were evaluated both in plain LLM configurations, namely \mixtralllm and \llamallm, and in retrieval-augmented generation configurations, namely \mixtralrag and \llamarag. \meditron was evaluated only in the plain LLM configuration, namely \meditronllm.

The RAG component in \method was implemented on top of the MedRAG framework\footnote{\url{https://github.com/Teddy-XiongGZ/MedRAG} {\scriptsize(accessed: 03/12/2026)}}, introduced by~\cite{xiong2024benchmarking}. In all RAG experiments, the enhancer retrieved information from the \texttt{StatPearls} corpus using the biomedical retriever \texttt{MedCPT}. The number of retrieved documents was fixed to 10 for all instances and datasets.

\rev{The decoding configurations adopted for the LLMs, including sampling strategies, temperature, top-$p$, and generation limits, are reported in Table~\ref{tab:llm_decoding} within Appendix~\ref{sec:enhancer_parameters}.}

The input prompt used by the enhancer and a representative structured output generated by \method are reported in Figure~\ref{fig:prompt_input} and Figure~\ref{fig:prompt_output}. The enhancer prompt instructs the model to jointly produce a prediction, a step-by-step clinical explanation, and a ranked list of the most relevant features supporting the decision.

\begin{figure}
    \centering

\includegraphics[width=0.87\columnwidth]{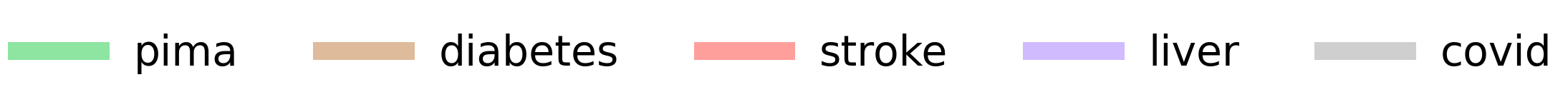}

\includegraphics[width=1\columnwidth]{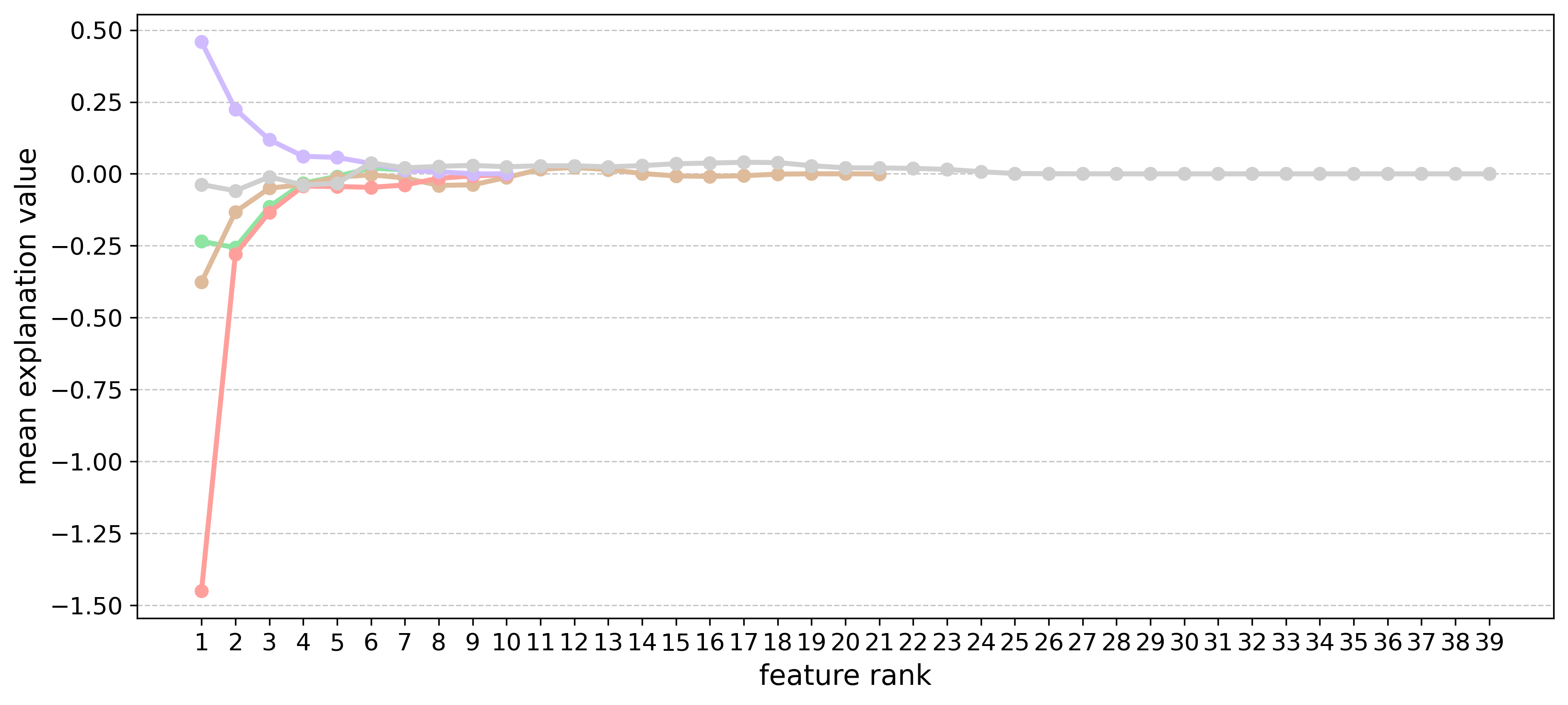}

    \caption{
    Average absolute feature importance value associated with each feature rank across datasets for the selected \cb + \shap configuration (see Section~\ref{sec:best_bb_explainer}). 
    For each dataset, the plot reports the average contribution of the features appearing at a given rank position in the local explanations. 
    The results show that the highest-ranked features concentrate most of the explanatory importance, while lower-ranked features contribute substantially less on average.
    }
    \label{fig:ranking_feature_linechart}
\end{figure} 
\definecolor{customBlue}{HTML}{377eb8}
\definecolor{customGreen}{HTML}{4daf4a}
\definecolor{customRed}{HTML}{e41a1c}
\definecolor{customCyan}{HTML}{6ef2ff}

\def\fontElement{\normalsize}
\def\fontText{\Large}
\def\fontTitle{\LARGE}

\def\legendY{-42.5}

\begin{figure*}[pos=H]
    \begin{center}
    \scalebox{0.42}{    
    \begin{tikzpicture}[inner sep=0pt, outer sep=0pt]
        
        \node[draw=black, fill=gray!10,text width=20cm, minimum height=10cm, align=left, inner sep=10pt] at (0,0)
        {\fontText
            \textbf{Input (classifier \& xai)} \\[1em]
            \textcolor{customRed}{You are a helpful and reliable medical expert. 
            Your task is to classify whether a patient has a medical condition based on their medical data and the provided supporting documents.} \\ [1em]
            
            \textcolor{customBlue}{Based on the following information: \{\textsc{description}\}, does the patient have diabetes?} \\[1em]

            \textcolor{customGreen}{Your response must be structured as a JSON object with the following fields: \\
            \quad - ``step\_by\_step\_thinking'': A clear, medically sound explanation of your reasoning process leading to the classification. \\
            \quad - ``classification'': An integer value, where 1 means the patient has diabetes and 0 means the patient does not have diabetes. \\
            \quad - ``feature\_importance\_ranking'': A list of the most relevant features (by name) that influenced your decision, ordered from most to least important. \\
            Only include features that were relevant to the decision. \\
            Your answer will be used for research purposes only, so please provide a well-justified and definite response. \\
            Output only the JSON object, without any additional commentary or text.
            }
        };

\node[draw=black, fill=gray!10,text width=20cm, minimum height=10cm, align=left, inner sep=10pt] at (0,-15.5)
        {\fontText
            \textbf{Input (LLM-as-a-judge for explanation quality)} \\ [1em]
            \textcolor{customRed}{You are evaluating a clinical explanation generated by an AI system. Evaluate the explanation according to these dimensions: \\
            \quad 1. feature\_faithfulness \\
            \quad To what extent does the explanation focus on the important features identified by the explainer? \\
            [0.3em]
            \quad 2. prediction\_consistency \\
            \quad To what extent does the explanation logically support the enhancer prediction? \\
            [0.3em]
            \quad 3. unsupported\_claims \\
            \quad To what extent does the explanation avoid unsupported, contradictory, or clinically implausible claims? \\
            [0.3em]
            \quad 4. clarity \\
            \quad How clear and understandable is the explanation for a clinician?} \\ [1em]
            
            \textcolor{customBlue}{Patient information: \{\textsc{patient\_description}\} \\ 
            Enhancer prediction: \{\textsc{enhancer\_prediction}\} \\
            Important explainer features: \{\textsc{explainer\_ranking}\} \\
            Generated explanation: \{\textsc{enhancer\_explanation}\}} \\ [1em]
            
            \textcolor{customGreen}{Assign an integer score from 1 (very poor) to 5 (excellent) for each evaluation dimension. \\
            Output ONLY valid JSON. \\
            Output format: \\
            \{ \\
            \quad ``feature\_faithfulness": Int, \\
            \quad ``prediction\_consistency": Int, \\
            \quad ``unsupported\_claims": Int, \\
            \quad ``clarity": Int, \\
            \quad ``short\_reason": Str \\
            \}.}
        };

        \node[draw=black, fill=gray!10,text width=20cm, minimum height=10cm, align=left, inner sep=10pt] at (0,-33.5)
        {\fontText
            \textbf{Input (LLM-as-a-judge for retrieval quality)} \\ [1em]
            \textcolor{customRed}{You are evaluating retrieved medical documents used by a RAG-based clinical explanation system. Evaluate the following dimensions:\\
            \quad 1. retrieval\_relevance \\
            \quad How relevant are the retrieved documents for supporting the enhancer prediction and generated explanation? \\
            \quad 2. grounding \\
            \quad To what extent is the generated explanation grounded in the retrieved documents? \\ 
            \quad 3. unsupported\_claims \\
            \quad To what extent does the generated explanation avoid unsupported claims with respect to the retrieved documents?} \\ [1em]
            
            \textcolor{customBlue}{Enhancer prediction: \{\textsc{enhancer\_prediction}\} \\
            Retrieved documents: \{\textsc{retrieved\_documents}\} \\
            Generated explanation: \{\textsc{enhancer\_explanation}\}} \\ [1em]
            
            \textcolor{customGreen}{Assign an integer score from 1 (very poor) to 5 (excellent) for each evaluation dimension. \\
            Output ONLY valid JSON. \\
            Output format: \\
            \{\\
            \quad``retrieval\_relevance": Int, \\
            \quad``grounding": Int, \\
            \quad ``unsupported\_claims": Int, \\
            \quad ``short\_reason": Str \\
            \}.}
        };

\fill[customRed] (-7,\legendY) rectangle +(1,0.2);
        \node[anchor=center, align=center, xshift=0.5cm] at (-7,\legendY-0.5) {\fontElement context/background};
        
\fill[customBlue] (0,\legendY) rectangle +(1,0.2);
        \node[anchor=center, align=center, xshift=0.5cm] at (0,\legendY-0.5) {\fontElement input information};
        
\fill[customGreen] (7,\legendY) rectangle +(1,0.2);
        \node[anchor=center, align=center, xshift=0.5cm] at (7,\legendY-0.5) {\fontElement output indicator};
        
    \end{tikzpicture}
    }
\caption{
        Input prompts used in \method. 
        The figure illustrates the three prompting stages adopted in the framework: 
        (i) the enhancer prompt used to generate the clinical prediction, reasoning process, and feature importance ranking; 
        (ii) the LLM-as-a-judge prompt used to evaluate the quality of the generated explanation in terms of feature faithfulness, prediction consistency, unsupported claims, and clarity; and 
        (iii) the retrieval-grounding evaluation prompt used to assess the relevance of the retrieved documents and the grounding of the generated explanation with respect to the retrieved evidence.
        }
    \label{fig:prompt_input}
\end{center}
\end{figure*} \definecolor{customBlue}{HTML}{377eb8}
\definecolor{customGreen}{HTML}{4daf4a}
\definecolor{customRed}{HTML}{e41a1c}
\definecolor{customViolet}{HTML}{7570b3}

\def\fontElement{\normalsize}
\def\fontText{\Large}
\def\fontTitle{\LARGE}

\def\legendY{-8}

\begin{figure*}[pos=H]
    \centering
    \scalebox{0.5}{    
    \begin{tikzpicture}[inner sep=0pt, outer sep=0pt]

        \node[draw=black, fill=gray!10,text width=20cm, minimum height=10cm, align=left, inner sep=10pt] at (0,1)
        {\fontText
            \textbf{Output (classifier \& xai)} \\[1em]

            \textcolor{customRed}{``step\_by\_step\_thinking": ``To classify whether a patient has diabetes or not, we need to compare the given patient's features with the diagnostic criteria for diabetes. The documents provided do not give specific criteria for diagnosing diabetes, but they do provide information about what to consider when diagnosing diabetes. \\
            The relevant documents for this task are Document [2] (Title: Prediabetes -- Introduction), Document [5] (Title: Diabetes Mellitus Screening -- Definition/Introduction), Document [6] (Title: Diabetes Mellitus Screening -- Definition/Introduction -- Type 2 Diabetes), and Document [8] (Title: Mean -- Definition/Introduction). Based on the given patient's features, we can compare them to the diagnostic criteria for diabetes and prediabetes. The patient's age, pregnancies, blood pressure, skin thickness, insulin, BMI, and diabetes pedigree function are all relevant features to consider. The normal blood glucose level is between 70 mg/dL to 99 mg/dL. In patients with prediabetes, blood glucose levels are elevated between 110 mg/dL to 125 mg/dL. The patient's glucose level is 187.0, which is higher than the diagnostic criteria for prediabetes. Therefore, based on this single feature, we can classify the patient as having diabetes."} \\ [1em]
            
            \textcolor{customBlue}{``classification": 1} \\[1em]
            
            \textcolor{customGreen}{``feature\_importance\_ranking": [``Glucose"]} \\[1em]

             };

\node[
                draw=black,
                fill=gray!10,
                text width=20cm,
                minimum height=6cm,
                align=left,
                inner sep=10pt
            ] at (0,-9.25)
            {
            \fontText
            \textbf{Output (LLM judge -- explanation evaluation)} \\[1em]
            
            \textcolor{customRed}{
            ``feature\_faithfulness'': 5
            } \\[0.5em]
            
            \textcolor{customBlue}{
            ``prediction\_consistency'': 5
            } \\[0.5em]
            
            \textcolor{customGreen}{
            ``unsupported\_claims'': 4
            } \\[0.5em]
            
            \textcolor{customViolet}{
            ``clarity'': 4
            } \\[0.5em]

            \textcolor{black}{
            ``short\_reason'': ``Explanation generally good but slightly unsupported claims and high clarity.''
            }
            };

\node[
                draw=black,
                fill=gray!10,
                text width=20cm,
                minimum height=6cm,
                align=left,
                inner sep=10pt
            ] at (0,-16)
            {
            \fontText
            \textbf{Output (LLM judge -- retrieval evaluation)} \\[1em]
            
            \textcolor{customRed}{
            ``retrieval\_relevance'': 3
            } \\[0.5em]
            
            \textcolor{customBlue}{
            ``grounding'': 2
            } \\[0.5em]
            
            \textcolor{customGreen}{
            ``unsupported\_claims'': 2
            } \\[0.5em]

            \textcolor{black}{
            ``short\_reason'': ``Relevance and grounding scores are low due to limited connections between retrieved documents and generated explanation. The unsupported claims score is low because there are many unsupported claims.''
            }
            };
    
    \end{tikzpicture}
    
    }
    \caption{
    Example outputs produced by \method. 
    The figure shows the structured JSON outputs generated by the enhancer and by the two LLM-as-a-judge evaluation stages. 
    The enhancer generates a clinical prediction together with a step-by-step explanation and a feature importance ranking. 
    The first LLM judge evaluates the quality of the generated explanation in terms of feature faithfulness, prediction consistency, unsupported claims, and clarity, while the second LLM judge evaluates retrieval relevance, grounding, and unsupported claims with respect to the retrieved evidence.
    }
\label{fig:prompt_output}
\end{figure*} 
\paragraph{Evaluation.}
Besides generating a textual explanation, the enhancer is also required, as described in Section~\ref{sec:explanation_agreement}, to produce a ranked list of the most relevant features supporting its decision. To compare this ranking with the one induced by the reference local explainer \(\phi\), we focused on the top-\(k\) features with the highest absolute feature importance values, with \(k=3\). This choice is motivated by the observation that, across datasets, the largest portion of the explanatory importance is typically concentrated in the first ranking positions, while lower-ranked features contribute substantially less on average, as illustrated in Figure~\ref{fig:ranking_feature_linechart}. We then computed an explanation-agreement score \(s_i^{\mathrm{exp}}\) using Rank-Biased Overlap (RBO), which emphasizes agreement at the top of the ranking and is therefore well suited for comparing short ranked lists~\cite{webber2010similarity}. Within \method, the RBO-based agreement score plays a dual role: it is used both as an evaluation signal and as an operational input to the selector, where it contributes directly to the selector policy governing whether the enhancer output should be shown or withheld.

\subsubsection{Synthetic neighborhood generation and enhancer neighborhood consistency score}
\label{sec:exp_synth}
\paragraph{Implementation.}
The choice of the synthetic data generator is not a fixed component of \method, but rather a configurable design choice that may depend on the characteristics of the dataset and on the target application. The enhancer neighborhood consistency score \(c_i^R\) in \method could be defined in different ways, and synthetic data generation may not be necessary when suitable real instances are available. In this work, we rely on CTGAN~\cite{xu2019modeling} because it represents an established approach for tabular data generation and allows us to maintain a consistent experimental setting across all datasets and enhancer configurations~\cite{jiang2025synthetic}. 
For each dataset, CTGAN was trained exclusively on the training partition obtained from the predefined train/test split, without using any information from the held-out test set. The synthesizer was trained for \num{2000} epochs and then used to generate a single synthetic reference pool \(X^s\). CTGAN training and synthetic-pool generation are performed offline, and the resulting synthetic reference pool is reused across test instances. Consequently, the main inference-time cost of this confidence-estimation strategy is associated with the additional enhancer queries required for the selected synthetic neighbors rather than with synthetic-data generation itself. The number of generated samples was defined as 
\rev{
\begin{equation}
n_{\mathrm{synth}} = \min\!\bigl(20000,\; \max(5000,\; 3 \cdot n_{\mathrm{test}})\bigr),
\end{equation}
}
where \(n_{\mathrm{test}}\) denotes the size of the test set of the corresponding dataset. This resulted in \num{5000} synthetic samples for \pima, \stroke, and \covid, \num{11325} for \liver, and \num{20000} for \diabetes.

For neighbor retrieval, the feature scaler was fitted only on the real training partition and then applied to both the held-out test instances and the synthetic samples. \rev{In particular, we used StandardScaler to standardize the features and reduce the influence of differences in their numerical scales.} Cosine similarity was then computed between each standardized test instance and all standardized synthetic samples, using the predictor features, and the (k=10) most similar synthetic samples were retained to form \(N_k(x_i)\). \rev{Cosine similarity measures the alignment between feature vectors, rather than their absolute distance. Therefore, values close to $1$ indicate that the vectors have similar directions, but do not necessarily imply that their feature values are identical. We adopted this measure as a common criterion across the considered datasets, although it does not explicitly account for the different characteristics of continuous, binary, and ordinal variables.} We constructed the neighborhoods independently for each test instance, hence the same synthetic sample could be selected as a neighbor for multiple test instances. The standardized representations were used only for similarity computation; after neighbor selection, the corresponding original, unscaled synthetic feature values were retained and provided to the enhancer.

\begin{table*}[!htbp]
    \centering
    \caption{Synthetic-data generation, quality assessment, and neighborhood analysis for the enhancer's neighborhood consistency estimation strategy adopted in \method. The first group of columns reports the CTGAN generation configuration, including the number of training epochs and the number of generated synthetic samples $n_{\mathrm{synth}}$. The synthesizer evaluation columns assess the structural validity, statistical realism, novelty, preservation of feature distributions, and preservation of feature relationships between the real and synthetic data. The neighborhood-evaluation columns characterize the synthetic neighborhoods used to compute the enhancer neighborhood consistency  score $c_i^{R}$, reporting both the diversity of the selected synthetic neighbors and the similarity statistics between the original test instances and their corresponding synthetic neighborhoods.}
    \label{tab:synth_quality}
    \setlength{\tabcolsep}{4pt}
    \scalebox{0.9}{
    \begin{tabular}{lrrrrrrrrrr}
        \toprule
        & \multicolumn{2}{c}{\textit{implementation}} & \multicolumn{5}{c}{\textit{synthesizer evaluation}} & \multicolumn{3}{c}{\textit{neighborhood evaluation}} \\
        \cmidrule(lr){2-3}
        \cmidrule(lr){4-8}
        \cmidrule(lr){9-11}
        \textbf{dataset} & \textbf{epochs} & \textbf{$n_{\mathrm{synth}}$} & \textbf{validity} & \textbf{realism} & \textbf{novelty} & \textbf{feature dist.} & \textbf{feature rel.} & \textbf{reuse ratio} & \textbf{sim. mean} & \textbf{sim. std} \\
        \midrule
        \pima & \num{2000} & \num{5000} & 0.995 & 0.852 & 1.000 & 0.819 & 0.886 & 0.544 & 0.997 & 0.021 \\
        \diabetes & \num{2000} & \num{20000} & 1.000 & 0.903 & 0.923 & 0.942 & 0.864 & 0.066 & 1.000 & 0.000 \\
        \stroke & \num{2000} & \num{5000} & 0.999 & 0.898 & 1.000 & 0.924 & 0.873 & 0.375 & 1.000 & 0.004 \\
        \liver & \num{2000} & \num{11325} & 1.000 & 0.946 & 1.000 & 0.932 & 0.959 & 0.282 & 0.962 & 0.034 \\
        \covid & \num{2000} & \num{5000} & 0.992 & 0.778 & 1.000 & 0.805 & 0.751 & 0.466 & 0.996 & 0.053 \\
        \bottomrule
    \end{tabular}
    }
\end{table*}
 
\paragraph{Evaluation.}
Table~\ref{tab:synth_quality} reports both the quality evaluation of the generated synthetic datasets and the analysis of the resulting synthetic neighborhoods used for \rev{enhancer-consistency} estimation in \method.

For the quality evaluation, the adopted metrics follow commonly used evaluation criteria for tabular synthetic data generation and are present in SDV library.\footnote{\url{https://docs.sdv.dev/sdmetrics} \scriptsize{(accessed: 03/12/2026)}} Overall, the synthetic data generation process produces high quality datasets across all considered domains. The \textit{validity} score, which measures structural consistency and schema correctness, remains consistently close to $1$, indicating that the generated samples respect the expected feature types and dataset constraints. Similarly, the \textit{realism} score shows strong statistical similarity between real and synthetic data, suggesting that the synthesizer is able to reproduce the main statistical properties of the original datasets. The \textit{novelty} metric evaluates the extent to which the generated samples differ from the original training data, helping identify potential memorization effects. The obtained values indicate that the synthesizer generates sufficiently diverse synthetic samples with limited evidence of direct memorization. In addition, both the \textit{feature distribution} and \textit{feature relations} scores remain consistently high, showing that the synthetic data preserves not only the marginal distributions of individual variables but also the dependencies and interactions between features. As expected, preserving multivariate feature relations is generally more challenging than reproducing univariate feature distributions.

\rev{In addition to standard synthetic data quality metrics, we also introduce neighborhood level statistics to evaluate the suitability of the generated samples for the enhancer-consistency mechanism adopted in \method.} The neighborhood analysis further confirms the suitability of the generated synthetic samples for the \rev{enhancer-consistency} mechanism adopted in \method. 
The \textit{reuse ratio} indicates that the selected synthetic neighbors are sufficiently diverse and not dominated by a very small subset of synthetic samples. 
The \textit{similarity mean} measures the average cosine similarity between each test instance and the synthetic neighbors selected for its local neighborhood. High values therefore indicate that the retrieved synthetic samples remain strongly aligned with the original test samples and preserve their local feature characteristics.  The \textit{similarity standard deviation} measures the variability of the cosine similarities within the selected neighborhoods. \rev{Low values indicate that the selected neighbors have similar cosine similarity values with respect to the original instance, but do not necessarily imply that the neighbors are identical or highly similar to one another. The complete distributions of cosine similarity values between the test instances and their selected synthetic neighbors are reported in Figure~\ref{fig:synthetic_neighbor_similarity_log_transformed} within Appendix~\ref{sec:app_neighborhood_similarity}.}

\subsubsection{Selector}
\label{sec:exp_selector}
\paragraph{Implementation.}
The central component of \method is the rule-based selector strategy introduced in Section~\ref{sec:selector_implementation}, which implements the \rev{\emph{abstension}} mechanism by regulating the final output exploiting prediction agreement, confidence and explanation agreement.
Therefore, the final output produced by \method depends on the agreement between \(\tilde{y}_i^{B}\) and \(\tilde{y}_i^{R}\), the black-box confidence \(c_i^{B}\), the enhancer neighborhood consistency score \(c_i^{R}\), and the explanation agreement score \(s_i^{\mathrm{exp}}\). In the experiments, the corresponding thresholds were uniformly set to $\tau_B=\tau_R=\tau_{\mathrm{exp}}=0.7$, providing a consistent reference configuration across the three criteria. These thresholds are not estimated or optimized from the experimental data, but represent configurable reliability requirements that can be specified by domain experts according to the desired level of confidence and trust in the AI system. For this reason, we also assess its robustness through the sensitivity analysis, described in Section~\ref{sec:exp_selector_sensitivity}.
When the available evidence is not sufficiently reliable, the selector abstains from returning both predictions and explanations.
The complete selector policy is reported in Table~\ref{tab:selector_policy}. 
In the following experiments, we evaluate the predictive performance, coverage, and abstention behavior of this mechanism to assess its impact on the reliability of the outputs produced by \method in the healthcare setting.

\paragraph{Evaluation.}
The selector in \method is evaluated by analyzing both its abstention behavior and the predictive quality of the final decision-support output. In particular, we report the coverage, i.e., the proportion of instances for which the selector returns an output, together with the abstention rate and the class-specific abstention rates. We then measure the performance of the resulting decision-support system through the same classification metrics used for the black-box and enhancer components, with special emphasis on class $1$ F1-score and macro-F1. This allows us to study the trade-off between abstention and predictive reliability induced by the selector strategy.

\rev{
To further investigate this trade-off, we adopt evaluation
measures from the selective-classification
literature~\cite{geifman2017selective,geifman2019selectivenet}.
In particular, we compute the \emph{selective risk}, defined
as the classification error over the retained instances
(i.e., one minus the accuracy on these instances).
All selective-classification analyses are conducted on the
same selector-evaluable population.

We first evaluate the selective-classification performance
of the black-box and enhancer independently. For each
component, we rank instances in decreasing order of its
respective reliability score ($c_i^B$ or $c_i^R$) and
progressively retain instances to construct the corresponding
\emph{risk--coverage curve}.
We additionally compute the \emph{area under the
risk--coverage curve} (AURC)~\cite{geifman2018bias},
defined empirically as
\begin{equation}
    \mathrm{AURC} = \frac{1}{N}\sum_{j=1}^{N} R(j),
    \label{eq:aurc}
\end{equation}
where $N$ is the number of evaluated instances and $R(j)$
is the selective risk obtained by retaining the first $j$
instances in the ranking. Lower AURC values indicate better
overall selective-classification performance.

Unlike the individual components, the \method selector
does not rely on a single scalar rejection score, but
combines multiple reliability criteria through a rule-based
policy. Moreover, varying its thresholds can affect both
the subset of retained instances and the prediction returned
for each instance. Consequently, the selector does not
naturally induce a unique ordering of instances from which
a conventional risk--coverage curve and its corresponding
AURC can be derived.

To evaluate the selective risk of \method across different
coverage levels, we fix $\tau_{\mathrm{exp}}=0.7$ and
independently vary $\tau_B$ and $\tau_R$ from $0$ to $1$
with a step of $0.1$.
For each configuration, we compute the coverage and
selective risk of \method and compare them with those
of the confidence-only black-box baseline at matched
coverage. The latter retains exactly the same number
of instances as \method, selecting those with the
highest black-box confidence scores.

To compare the selective risk of \method and the matched-coverage black-box baseline across different coverage levels, we consider
predefined target coverages ranging from $0.1$ to $1.0$.
Since the coverage of \method depends on the combination of
selector thresholds, it may not be possible to match each
target coverage exactly. Therefore, for each dataset and
target coverage, we select the threshold configuration
that yields the closest coverage, independently of predictive
performance. Both methods are then evaluated at the same
actual coverage. Comparisons are reported only when the
absolute difference between target and actual coverage
does not exceed $0.05$.

Finally, we further characterize the relationship between
the selector thresholds, coverage, and selective risk
by varying the two corresponding thresholds simultaneously
($\tau_B=\tau_R$), while keeping
$\tau_{\mathrm{exp}}=0.7$.
This complementary analysis investigates the selector
behavior along a predefined one-dimensional threshold
path.
}

\subsubsection{Selector sensitivity and ablation analysis}
\label{sec:exp_selector_sensitivity}
To evaluate the robustness of the selector to its configuration, we perform both sensitivity and ablation analyses. For the sensitivity analysis, the black-box confidence threshold $\tau_B$, enhancer neighborhood consistency threshold $\tau_R$, and explanation-agreement threshold $\tau_{\mathrm{exp}}$ are varied independently, with ranging values from $0.1$ to $0.9$, using a step of $0.1$, while the other two are fixed to the reference value of $0.7$. The objective is not to optimize the thresholds from the experimental data, but to characterize the behavior of \method under different reliability requirements.

We additionally perform an ablation analysis of the three corresponding selector criteria, represented by $h^B$, $h^R$, and $h^{\mathrm{exp}}$. Each criterion is disabled by setting its threshold to $0$, which makes the corresponding Boolean condition always satisfied and removes its filtering effect from the selector policy. We evaluate all possible combinations of active and disabled criteria.

Both analyses consider predictive behavior through macro-F1, class $1$ F1-score, and coverage, together with explanation usage, measured as the proportion of instances returning only the local explainer, only the enhancer explanation, both explanations, or abstaining.

\subsubsection{LLM-as-a-judge validation}
\label{sec:llm_judge}

While the RBO-based explanation agreement introduced above allows \method to evaluate the alignment between the enhancer feature ranking and the reference local explainer, it does not assess the quality of the generated free-text explanations themselves. For this reason, we complement the ranking-based analysis with an additional LLM-as-a-judge validation protocol focused on the textual outputs generated by the enhancer.

Since this evaluation is computationally expensive and intended as a final qualitative validation rather than as a selector component, it is performed only on the final enhancer configuration selected through the previous experimental analyses. The judge was implemented using \mixtral. This choice was motivated by the fact that the final evaluated enhancer configuration is based on \llama. Following prior observations in the LLM-as-a-judge literature regarding potential self-evaluation and model-family biases~\cite{zhu2025judgelm,liu2023g}, we deliberately used a different language model for evaluation.

The evaluation protocol is organized into two complementary tasks: \textit{generated explanation validation} and \textit{retrieval grounding validation}. The input prompts for both tasks are shown in Figure~\ref{fig:prompt_input}, while representative outputs are reported in Figure~\ref{fig:prompt_output}. Both tasks return structured JSON outputs containing rubric-based scores together with a short textual justification.

The first task evaluates the quality of the textual explanation generated by the enhancer. For each instance \(x_i\), the judge receives the patient description, the enhancer prediction \(\tilde{y}_i^R\), the feature ranking produced by the local explainer \(\pi_i^{B}\), and the generated explanation \(e_i^R\). The evaluation is based on four dimensions:
\begin{itemize}
    \item \textit{feature faithfulness}: to what extent the explanation focuses on the important features identified by the reference local explainer;
    \item \textit{prediction consistency}: to what extent the explanation logically supports the enhancer prediction \(\tilde{y}_i^R\);
    \item \textit{absence of} unsupported claims: to what extent the explanation avoid unsupported, contradictory, or clinically implausible claims;
    \item \textit{clarity}: to what extent the explanation is understandable and well structured from a clinician-oriented perspective.
\end{itemize}

The second task evaluates the quality of the retrieval-grounding process in the RAG configuration. In this case, the judge receives the enhancer prediction \(\tilde{y}_i^R\), the retrieved documents, and the generated explanation \(e_i^R\). Differently from the previous task, the full patient description is not provided, since the objective is not to reassess the clinical case but to evaluate the relationship between the retrieved evidence and the generated explanation. The evaluation is based on three dimensions:
\begin{itemize}
    \item \textit{retrieval relevance}: to what extent the retrieved documents are relevant to the generated explanation and the enhancer prediction;
    \item \textit{grounding}: to what extent the generated explanation is supported by the retrieved evidence;
    \item \textit{unsupported claims}: to what extent the generated explanation avoid unsupported claims with respect to the retrieved documents.
\end{itemize}

The two judge tasks are intentionally kept separate in order to reduce prompt length and avoid mixing heterogeneous evaluation objectives within a single query. In this way, \method distinguishes between explanation quality, which depends on consistency and faithfulness to the explainer outputs, and retrieval grounding, which depends on the ability of the RAG component to support the generated explanation through external medical evidence.

Finally, we remark that the ideal evaluation setting for generated clinical explanations would involve direct assessment by domain experts through a human-centered evaluation protocol. However, such evaluations are often difficult to scale and require substantial expert time and annotation effort. In the absence of large-scale expert validation, recent literature has increasingly adopted LLM-as-a-judge protocols as a practical alternative for evaluating explanation quality and grounding~\cite{liu2023g,zhu2025judgelm,kim2024prometheus}. At the same time, several works have highlighted important limitations of this paradigm, including self-preference bias, model-family bias, verbosity bias, and prompt sensitivity~\cite{huang2023can,zhu2025judgelm}. For this reason, in \method the LLM-as-a-judge protocol is used only as a final validation component applied to the selected enhancer configuration, and its outputs are never used as operational inputs to the selector or to the decision-making pipeline. Instead, the judge acts as an additional qualitative validation layer that complements the automatic metrics and robustness analyses already integrated within \method, providing a broader perspective on the quality and reliability of the generated enhancer outputs. \section{Results}
\label{sec:results}

In this section, we present the experimental results obtained with \method, analyzing: (i) the predictive performance of the black-box models; (ii) the quality of the local explanations through faithfulness; (iii) the classification performance and ranking agreement of the enhancer configurations; (iv) the selector behavior, focusing on abstention, branch distribution, and explanation usage; and (v) an additional LLM-as-a-judge validation of the generated explanations and retrieval grounding. Overall, these analyses aim to clarify how the different components of \method interact and to what extent their integration supports a more reliable and interpretable clinical decision-support pipeline.

\begin{table*}[pos=H]
    \caption{Predictive performance of the black-box classifiers across datasets, with 95\% bootstrap confidence intervals reported in brackets. For each dataset and model, the table reports precision (\(p\)), recall (\(r\)), and F1-score (\(f1\)) for both the negative class (\(0\)) and the positive class (\(1\)), together with the macro-F1 (\(f1_M\)) and accuracy (\(acc\)). Across all datasets, class \(1\) corresponds to the presence of the target disease or medical condition. The best point estimate for each metric within each dataset is highlighted in bold.}
    \label{tab:blackbox_metrics_bootstrap_ci}
    \centering
    \setlength{\tabcolsep}{6pt}
    \scalebox{0.6}{
    \begin{tabular}{ccrrrrrrrr}
        \toprule
        \textbf{dataset} & \textbf{model} & $p_0$ & $r_0$ & $f1_0$ & $p_1$ & $r_1$ & $f1_1$ & $f1_M$ & $acc$ \\
        \midrule
        \multirow{4}{*}{\pima} & \rf & 0.840 [0.781, 0.903] & 0.790 [0.710, 0.870] & 0.814 [0.758, 0.869] & 0.650 [0.562, 0.746] & 0.722 [0.593, 0.833] & 0.684 [0.593, 0.773] & 0.749 [0.675, 0.820] & 0.766 [0.701, 0.831] \\
         & \ebm & \textbf{0.845} [0.788, 0.902] & \textbf{0.820} [0.740, 0.890] & \textbf{0.832} [0.776, 0.881] & \textbf{0.684} [0.588, 0.788] & 0.722 [0.593, 0.833] & \textbf{0.703} [0.609, 0.789] & \textbf{0.768} [0.694, 0.833] & \textbf{0.786} [0.721, 0.844] \\
         & \cb & 0.843 [0.784, 0.902] & 0.750 [0.670, 0.830] & 0.794 [0.732, 0.851] & 0.615 [0.532, 0.710] & \textbf{0.741} [0.630, 0.852] & 0.672 [0.589, 0.754] & 0.733 [0.666, 0.802] & 0.747 [0.682, 0.812] \\
         & \xgb & 0.823 [0.762, 0.880] & 0.790 [0.710, 0.870] & 0.806 [0.747, 0.859] & 0.638 [0.547, 0.741] & 0.685 [0.556, 0.796] & 0.661 [0.561, 0.748] & 0.733 [0.658, 0.802] & 0.753 [0.682, 0.818] \\
        \midrule
        \multirow{4}{*}{\diabetes} & \rf & 0.954 [0.950, 0.959] & 0.707 [0.697, 0.716] & 0.812 [0.805, 0.819] & 0.304 [0.295, 0.313] & 0.791 [0.770, 0.812] & 0.439 [0.427, 0.451] & 0.626 [0.617, 0.634] & 0.718 [0.709, 0.727] \\
         & \ebm & 0.955 [0.951, 0.960] & \textbf{0.714} [0.704, 0.723] & \textbf{0.817} [0.810, 0.823] & \textbf{0.309} [0.300, 0.318] & 0.793 [0.772, 0.814] & \textbf{0.445} [0.433, 0.456] & \textbf{0.631} [0.622, 0.639] & \textbf{0.725} [0.716, 0.733] \\
         & \cb & 0.955 [0.951, 0.960] & 0.709 [0.699, 0.718] & 0.814 [0.807, 0.820] & 0.306 [0.297, 0.315] & 0.794 [0.773, 0.816] & 0.442 [0.430, 0.454] & 0.628 [0.619, 0.636] & 0.721 [0.712, 0.729] \\
         & \xgb & \textbf{0.956} [0.952, 0.960] & 0.711 [0.701, 0.720] & 0.815 [0.808, 0.822] & 0.308 [0.299, 0.317] & \textbf{0.798} [0.777, 0.818] & 0.445 [0.433, 0.456] & 0.630 [0.621, 0.638] & 0.723 [0.714, 0.731] \\
        \midrule
        \multirow{4}{*}{\stroke} & \rf & 0.966 [0.959, 0.973] & 0.906 [0.888, 0.924] & 0.935 [0.924, 0.945] & 0.173 [0.115, 0.231] & 0.380 [0.240, 0.500] & 0.237 [0.159, 0.317] & 0.586 [0.543, 0.629] & 0.881 [0.861, 0.898] \\
         & \ebm & 0.964 [0.958, 0.971] & \textbf{0.937} [0.922, 0.952] & \textbf{0.950} [0.942, 0.959] & 0.208 [0.138, 0.288] & 0.320 [0.200, 0.460] & 0.252 [0.165, 0.347] & 0.601 [0.556, 0.653] & \textbf{0.907} [0.891, 0.923] \\
         & \cb & \textbf{0.980} [0.972, 0.987] & 0.848 [0.823, 0.869] & 0.909 [0.894, 0.922] & 0.182 [0.145, 0.220] & \textbf{0.660} [0.520, 0.780] & \textbf{0.286} [0.229, 0.341] & 0.597 [0.564, 0.630] & 0.839 [0.815, 0.861] \\
         & \xgb & 0.966 [0.959, 0.973] & 0.931 [0.915, 0.947] & 0.948 [0.939, 0.957] & \textbf{0.212} [0.141, 0.286] & 0.360 [0.220, 0.500] & 0.267 [0.177, 0.356] & \textbf{0.607} [0.559, 0.655] & 0.903 [0.886, 0.919] \\
        \midrule
        \multirow{4}{*}{\liver} & \rf & \textbf{0.999} [0.997, 1.000] & \textbf{0.999} [0.997, 1.000] & \textbf{0.999} [0.998, 1.000] & \textbf{1.000} [0.999, 1.000] & \textbf{1.000} [0.999, 1.000] & \textbf{1.000} [0.999, 1.000] & \textbf{0.999} [0.998, 1.000] & \textbf{0.999} [0.999, 1.000] \\
         & \ebm & 0.998 [0.995, 1.000] & 0.998 [0.995, 1.000] & 0.998 [0.996, 1.000] & 0.999 [0.998, 1.000] & 0.999 [0.998, 1.000] & 0.999 [0.999, 1.000] & 0.999 [0.997, 1.000] & 0.999 [0.998, 1.000] \\
         & \cb & 0.907 [0.892, 0.922] & 0.998 [0.995, 1.000] & 0.950 [0.942, 0.959] & 0.999 [0.998, 1.000] & 0.958 [0.950, 0.966] & 0.978 [0.974, 0.982] & 0.964 [0.958, 0.971] & 0.970 [0.964, 0.975] \\
         & \xgb & 0.997 [0.994, 1.000] & 0.998 [0.995, 1.000] & 0.998 [0.995, 1.000] & 0.999 [0.998, 1.000] & 0.999 [0.997, 1.000] & 0.999 [0.998, 1.000] & 0.998 [0.997, 1.000] & 0.999 [0.997, 1.000] \\
        \midrule
        \multirow{4}{*}{\covid} & \rf & 0.912 [0.860, 0.954] & \textbf{1.000} [1.000, 1.000] & 0.954 [0.924, 0.977] & \textbf{1.000} [1.000, 1.000] & 0.911 [0.848, 0.955] & 0.953 [0.918, 0.977] & 0.954 [0.921, 0.977] & 0.954 [0.921, 0.977] \\
         & \ebm & 0.953 [0.911, 0.990] & 0.981 [0.952, 1.000] & 0.967 [0.939, 0.986] & 0.982 [0.955, 1.000] & 0.955 [0.911, 0.991] & 0.968 [0.941, 0.987] & 0.968 [0.940, 0.986] & 0.968 [0.940, 0.986] \\
         & \cb & \textbf{0.962} [0.920, 0.990] & 0.981 [0.952, 1.000] & \textbf{0.971} [0.946, 0.990] & 0.982 [0.955, 1.000] & \textbf{0.964} [0.920, 0.991] & \textbf{0.973} [0.949, 0.991] & \textbf{0.972} [0.949, 0.991] & \textbf{0.972} [0.949, 0.991] \\
         & \xgb & 0.926 [0.877, 0.971] & 0.962 [0.923, 0.990] & 0.943 [0.910, 0.972] & 0.963 [0.927, 0.991] & 0.929 [0.875, 0.973] & 0.945 [0.912, 0.973] & 0.944 [0.912, 0.972] & 0.944 [0.912, 0.972] \\
        \bottomrule
    \end{tabular}
    }
\end{table*}

\begin{table}[!t]
    \caption{Average predictive performance of the black-box classifiers across all datasets. The best average result for each metric is highlighted in bold.}
    \label{tab:blackbox_avg_transposed}
    \centering
    \setlength{\tabcolsep}{6pt}
    \scalebox{0.75}{
    \begin{tabular}{crrrrrrrr}
        \toprule
        \textbf{model} & $p_0$ & $r_0$ & $f1_0$ & $p_1$ & $r_1$ & $f1_1$ & $f1_M$ & $acc$ \\
        \midrule
        \rf & 0.934 & 0.880 & 0.903 & 0.625 & 0.761 & 0.663 & 0.783 & 0.864 \\
        \ebm & \textbf{0.943} & \textbf{0.890} & \textbf{0.913} & \textbf{0.636} & 0.758 & \textbf{0.673} & \textbf{0.793} & \textbf{0.877} \\
        \cb & 0.929 & 0.857 & 0.888 & 0.617 & \textbf{0.823} & 0.670 & 0.779 & 0.850 \\
        \xgb & 0.934 & 0.878 & 0.902 & 0.624 & 0.754 & 0.663 & 0.783 & 0.864 \\
        \bottomrule
    \end{tabular}
    }
\end{table}

\subsection{Black-box and local explainer results}
\label{sec:results_blackbox}
In this section, we first present the results obtained by the considered black-box models in the highly imbalanced healthcare setting. We then analyze the explanations generated for these models, focusing on post-hoc local feature importance explainers. Finally, based on the conducted experiments, we identify the best configuration for the following analyses. In particular, we select the black-box model and explainer combination that provides the best balance between predictive performance, robustness, and explanation quality among the evaluated alternatives.

\subsubsection{Black-box classifiers}
\label{sec:res_bb_classifiers}
The predictive performance of the considered black-box classifiers for each dataset is reported in Table~\ref{tab:blackbox_metrics_bootstrap_ci}, while Table~\ref{tab:blackbox_avg_transposed} summarizes the average performance of each model across datasets. \rev{Overall, the results show that all considered models achieve good predictive performance, with noticeable differences in robustness across datasets and between classes, particularly in identifying the disease class (class \(1\)).}

\rev{As discussed in Section~\ref{sec:exp_blackbox}, our primary selection criterion is the F1-score on class \(1\), corresponding to the presence of the disease. This choice reflects a conservative evaluation strategy, since the disease class represents the clinically relevant condition for which prediction errors may have more critical consequences. } Under this perspective, \ebm emerges as the most robust classifier overall. It achieves the best average class \(1\) precision (\(p_1 = 0.636\)), the best average class \(1\) F1-score (\(f1_1 = 0.673\)), and the best average macro-F1 (\(f1_M = 0.793\)), while also obtaining the highest average accuracy (\(0.877\)) in Table~\ref{tab:blackbox_avg_transposed}. Looking at the dataset-level analysis in Table~\ref{tab:blackbox_metrics_bootstrap_ci}, \ebm is strong across \pima, \diabetes, and \liver, and remains highly competitive on \stroke and \covid. These results indicate that \ebm is the most stable choice when considering only predictive performance, followed by \cb, then \rf and finally \xgb.

\subsubsection{Local explainers}
\label{sec:res_local_exp}
To evaluate explanation quality, we rely on the faithfulness metric~\cite{alvarezmelis2018robust}, using the implementation choices detailed in Section~\ref{sec:exp_explainer}. As a reminder, the faithfulness score is bounded in the interval \([-1,1]\), and feature perturbation is performed by replacing each feature with the mode or the mean of the corresponding column, depending on whether the attribute is categorical or numerical. 
The dataset wise results are reported in Table~\ref{tab:faithfulness_results_explainers_columns}, while Table~\ref{tab:faithfulness_avg} summarizes the average faithfulness across datasets. 

Overall, \shap  provides the highest faithfulness among the post-hoc explainers, outperforming \lime and \dalex across majority of the model–dataset combinations. The advantage is particularly clear on \pima, \diabetes and \liver, while the native \ebm explanations remain competitive on \stroke. Although absolute faithfulness varies substantially across datasets, \shap also exhibits the lowest variability among the considered post-hoc methods, indicating more stable behavior across heterogeneous clinical tasks.
The average results in Table~\ref{tab:faithfulness_avg} confirm this trend: \shap achieves faithfulness scores of $0.562$, $0.575$, and $0.519$ with \rf, \xgb, and \cb, respectively, compared with substantially lower values for \lime and \dalex. The native \ebm explainer reaches $0.517$, remaining competitive but below the best \shap configurations.

Apart from the analysis of the individual datasets, \shap also emerges as the most robust approach since it exhibits the lowest standard deviation among the considered explainers, indicating more stable behavior across datasets. Although the variability remains relatively high overall, this is expected in our setting due to the heterogeneity of the considered medical datasets and the intrinsic sensitivity of perturbation-based faithfulness metrics. Moreover, it is important to note that the faithfulness score is bounded within the interval \([-1,1]\), which naturally amplifies the impact of performance variations across explainers, as well as the standard deviation values.

\subsubsection{Selection of the black-box and explainer}
\label{sec:best_bb_explainer}
The analysis of the black-box models and local explainers allows us to select a configuration for the following experiments. Importantly, this selection is not intended to identify the configuration that maximizes predictive performance, but to identify a common configuration that provides a suitable balance between predictive performance and explanation quality across datasets.
\ebm achieves the best predictive performance on average, but model selection in \method cannot rely only on classification results, as our analysis also depends on the quality and robustness of the associated explanations.

For this reason, we jointly consider predictive performance and explanation quality using the faithfulness metric. According to the obtained results, \shap emerges as the most reliable explainer among the considered alternatives. In contrast, even if \ebm is intrinsically interpretable, its explanations achieve lower faithfulness scores under the perturbation-based evaluation adopted in this work, suggesting that interpretability-by-design does not imply stronger alignment with perturbation-based explanation metrics.
This aspect is particularly relevant in \method, where robustness and local consistency play a central role in the selector mechanism. For these reasons, we rely on \cb coupled with \shap for the following experiments, since this combination provides strong predictive performance together with explanations that are more consistent with perturbation-based changes in the model output, while also benefiting from the theoretical properties of \shap~\cite{lundberg2017unified}.

\begin{table*}[!htbp]
    \caption{Predictive performance of the enhancer configurations across datasets, with 95\% bootstrap confidence intervals reported in brackets. The table reports class-wise precision, recall, and F1-score, together with macro-F1, accuracy, and discard ratio (\(\epsilon\)). The best point estimate for each metric within each dataset is highlighted in bold.}
    \label{tab:enhancer_metrics_bootstrap_ci}
    \centering
    \setlength{\tabcolsep}{6pt}
    \scalebox{0.57}{
    \begin{tabular}{ccrrrrrrrrr}
        \toprule
        \textbf{dataset} & \textbf{enhancer} & \textbf{$\epsilon$} & \textbf{$p_0$} & \textbf{$r_0$} & \textbf{$f1_0$} & \textbf{$p_1$} & \textbf{$r_1$} & \textbf{$f1_1$} & \textbf{$f1_M$} & \textbf{$acc$} \\
        \midrule
        \multirow{5}{*}{\pima} & \mixtralrag & 0.013 & 0.894 [0.818, 0.956] & \textbf{0.602} [0.510, 0.694] & \textbf{0.720} [0.641, 0.793] & \textbf{0.547} [0.484, 0.618] & 0.870 [0.759, 0.944] & \textbf{0.671} [0.603, 0.738] & \textbf{0.695} [0.625, 0.766] & \textbf{0.697} [0.625, 0.770] \\
         & \mixtralllm & 0.019 & \textbf{0.897} [0.806, 0.976] & 0.361 [0.268, 0.464] & 0.515 [0.406, 0.612] & 0.446 [0.409, 0.491] & 0.926 [0.852, 0.981] & 0.602 [0.558, 0.650] & 0.559 [0.488, 0.629] & 0.563 [0.497, 0.629] \\
         & \llamarag & \textbf{0.000} & 0.875 [0.727, 1.000] & 0.210 [0.130, 0.290] & 0.339 [0.228, 0.439] & 0.392 [0.364, 0.423] & \textbf{0.944} [0.870, 1.000] & 0.554 [0.516, 0.590] & 0.447 [0.377, 0.513] & 0.468 [0.409, 0.526] \\
         & \llamallm & 0.195 & 0.786 [0.571, 1.000] & 0.143 [0.078, 0.221] & 0.242 [0.135, 0.354] & 0.400 [0.373, 0.430] & 0.936 [0.872, 1.000] & 0.561 [0.522, 0.597] & 0.401 [0.334, 0.473] & 0.444 [0.387, 0.500] \\
         & \meditronllm & 0.065 & 0.731 [0.632, 0.833] & 0.409 [0.312, 0.516] & 0.524 [0.423, 0.623] & 0.402 [0.345, 0.464] & 0.725 [0.588, 0.843] & 0.517 [0.441, 0.593] & 0.521 [0.444, 0.603] & 0.521 [0.444, 0.604] \\
        \midrule
        \multirow{5}{*}{\diabetes} & \mixtralrag & 0.071 & 0.866 [0.864, 0.869] & 0.936 [0.930, 0.941] & 0.900 [0.897, 0.903] & \textbf{0.239} [0.207, 0.270] & 0.123 [0.104, 0.142] & 0.162 [0.140, 0.185] & \textbf{0.531} [0.519, 0.543] & 0.821 [0.816, 0.826] \\
         & \mixtralllm & 0.046 & 0.864 [0.863, 0.865] & \textbf{0.978} [0.975, 0.981] & \textbf{0.917} [0.916, 0.919] & 0.228 [0.176, 0.281] & 0.041 [0.030, 0.052] & 0.069 [0.052, 0.087] & 0.493 [0.484, 0.503] & \textbf{0.848} [0.845, 0.851] \\
         & \llamarag & 0.029 & 0.897 [0.891, 0.902] & 0.628 [0.618, 0.639] & 0.739 [0.731, 0.747] & 0.192 [0.184, 0.201] & 0.550 [0.525, 0.576] & 0.285 [0.273, 0.297] & 0.512 [0.503, 0.521] & 0.617 [0.608, 0.627] \\
         & \llamallm & 0.045 & \textbf{0.932} [0.925, 0.939] & 0.467 [0.456, 0.477] & 0.622 [0.612, 0.632] & 0.191 [0.186, 0.196] & \textbf{0.788} [0.764, 0.810] & \textbf{0.308} [0.299, 0.316] & 0.465 [0.457, 0.473] & 0.511 [0.501, 0.521] \\
         & \meditronllm & \textbf{0.024} & 0.901 [0.894, 0.909] & 0.465 [0.455, 0.476] & 0.614 [0.603, 0.623] & 0.171 [0.165, 0.177] & 0.684 [0.659, 0.709] & 0.274 [0.264, 0.283] & 0.444 [0.435, 0.452] & 0.496 [0.486, 0.505] \\
        \midrule
        \multirow{5}{*}{\stroke} & \mixtralrag & 0.038 & 0.959 [0.954, 0.965] & \textbf{0.959} [0.947, 0.972] & \textbf{0.959} [0.952, 0.967] & \textbf{0.174} [0.077, 0.282] & 0.174 [0.065, 0.283] & 0.174 [0.071, 0.280] & \textbf{0.567} [0.515, 0.622] & \textbf{0.923} [0.909, 0.936] \\
         & \mixtralllm & \textbf{0.005} & 0.962 [0.956, 0.970] & 0.899 [0.879, 0.916] & 0.929 [0.918, 0.940] & 0.140 [0.088, 0.198] & 0.320 [0.200, 0.460] & 0.195 [0.122, 0.275] & 0.562 [0.522, 0.605] & 0.870 [0.850, 0.889] \\
         & \llamarag & 0.010 & 0.966 [0.958, 0.975] & 0.806 [0.781, 0.831] & 0.879 [0.863, 0.894] & 0.110 [0.079, 0.142] & 0.460 [0.340, 0.600] & 0.177 [0.128, 0.227] & 0.528 [0.497, 0.558] & 0.789 [0.764, 0.813] \\
         & \llamallm & 0.057 & 0.969 [0.959, 0.978] & 0.749 [0.722, 0.777] & 0.845 [0.826, 0.863] & 0.102 [0.075, 0.127] & \textbf{0.542} [0.396, 0.688] & 0.171 [0.125, 0.213] & 0.508 [0.480, 0.535] & 0.739 [0.711, 0.766] \\
         & \meditronllm & 0.140 & \textbf{0.971} [0.962, 0.980] & 0.806 [0.779, 0.833] & 0.881 [0.864, 0.898] & 0.124 [0.092, 0.160] & 0.535 [0.395, 0.674] & \textbf{0.202} [0.150, 0.257] & 0.541 [0.511, 0.575] & 0.793 [0.767, 0.819] \\
        \midrule
        \multirow{5}{*}{\liver} & \mixtralrag & 0.019 & 0.464 [0.403, 0.527] & 0.105 [0.086, 0.124] & 0.171 [0.143, 0.200] & 0.726 [0.721, 0.730] & 0.951 [0.943, 0.959] & \textbf{0.823} [0.818, 0.828] & 0.497 [0.481, 0.514] & \textbf{0.709} [0.701, 0.717] \\
         & \mixtralllm & 0.007 & \textbf{0.473} [0.443, 0.501] & 0.372 [0.342, 0.400] & 0.416 [0.389, 0.442] & 0.766 [0.757, 0.774] & 0.832 [0.818, 0.846] & 0.798 [0.788, 0.807] & 0.607 [0.590, 0.623] & 0.700 [0.686, 0.712] \\
         & \llamarag & 0.096 & 0.395 [0.255, 0.550] & 0.018 [0.010, 0.026] & 0.034 [0.020, 0.050] & 0.702 [0.700, 0.704] & \textbf{0.988} [0.984, 0.993] & 0.821 [0.819, 0.823] & 0.428 [0.420, 0.437] & 0.698 [0.694, 0.702] \\
         & \llamallm & \textbf{0.001} & 0.140 [0.084, 0.196] & 0.016 [0.009, 0.025] & 0.029 [0.017, 0.043] & 0.704 [0.702, 0.706] & 0.958 [0.950, 0.966] & 0.812 [0.807, 0.816] & 0.420 [0.414, 0.428] & 0.684 [0.678, 0.690] \\
         & \meditronllm & 0.033 & 0.458 [0.439, 0.475] & \textbf{0.627} [0.597, 0.657] & \textbf{0.529} [0.508, 0.549] & \textbf{0.817} [0.804, 0.829] & 0.691 [0.673, 0.709] & 0.748 [0.735, 0.761] & \textbf{0.639} [0.623, 0.654] & 0.672 [0.657, 0.687] \\
        \midrule
        \multirow{5}{*}{\covid} & \mixtralrag & 0.796 & \textbf{0.659} [0.659, 0.659] & \textbf{1.000} [1.000, 1.000] & \textbf{0.795} [0.795, 0.795] & 0.000 [0.000, 0.000] & 0.000 [0.000, 0.000] & 0.000 [0.000, 0.000] & 0.397 [0.397, 0.397] & \textbf{0.659} [0.659, 0.659] \\
         & \mixtralllm & 0.157 & 0.461 [0.439, 0.482] & 0.928 [0.867, 0.976] & 0.616 [0.585, 0.643] & \textbf{0.600} [0.333, 0.833] & 0.091 [0.040, 0.152] & 0.158 [0.072, 0.252] & 0.387 [0.332, 0.444] & 0.473 [0.434, 0.511] \\
         & \llamarag & \textbf{0.009} & 0.398 [0.330, 0.464] & 0.422 [0.324, 0.520] & 0.410 [0.330, 0.486] & 0.443 [0.377, 0.510] & 0.420 [0.330, 0.509] & 0.431 [0.358, 0.505] & 0.420 [0.355, 0.486] & 0.421 [0.355, 0.486] \\
         & \llamallm & 0.051 & 0.460 [0.389, 0.531] & 0.489 [0.383, 0.596] & 0.474 [0.392, 0.554] & 0.543 [0.476, 0.613] & \textbf{0.514} [0.423, 0.604] & \textbf{0.528} [0.451, 0.598] & \textbf{0.501} [0.433, 0.570] & 0.502 [0.434, 0.571] \\
         & \meditronllm & 0.102 & 0.233 [0.149, 0.318] & 0.173 [0.102, 0.255] & 0.199 [0.121, 0.279] & 0.331 [0.274, 0.386] & 0.417 [0.323, 0.521] & 0.369 [0.298, 0.439] & 0.284 [0.225, 0.346] & 0.294 [0.237, 0.356] \\
        \bottomrule
    \end{tabular}
    }
\end{table*}

\begin{table}[!t]
    \caption{Average predictive performance of the enhancer configurations across all datasets. The best average result for each metric is highlighted in bold.}
    \label{tab:enhancers_avg_transposed}
    \centering
    \setlength{\tabcolsep}{5pt}
    \scalebox{0.68}{
    \begin{tabular}{lrrrrrrrrr}
        \toprule
        \textbf{enhancer} & \textbf{$\epsilon$} & \textbf{$p_0$} & \textbf{$r_0$} & \textbf{$f1_0$} & \textbf{$p_1$} & \textbf{$r_1$} & \textbf{$f1_1$} & \textbf{$f1_M$} & \textbf{$acc$} \\
        \midrule
        \llamallm & 0.070 & 0.657 & 0.373 & 0.443 & 0.388 & \textbf{0.748} & \textbf{0.476} & 0.459 & 0.576 \\
        \llamarag & \textbf{0.029} & 0.706 & 0.417 & 0.480 & 0.368 & 0.673 & 0.454 & 0.467 & 0.598 \\
        \meditronllm & 0.073 & 0.659 & 0.496 & 0.549 & 0.369 & 0.610 & 0.422 & 0.486 & 0.555 \\
        \mixtralrag & 0.188 & \textbf{0.769} & \textbf{0.720} & \textbf{0.709} & 0.337 & 0.424 & 0.366 & \textbf{0.538} & \textbf{0.762} \\
        \mixtralllm & 0.047 & 0.732 & 0.707 & 0.679 & \textbf{0.436} & 0.442 & 0.364 & 0.522 & 0.691 \\
        \bottomrule
    \end{tabular}
    }
\end{table}
 
\subsection{Enhancer results}
\label{sec:results_enhancer}
In this section, we analyze the enhancer configurations from two perspectives. First, we evaluate their predictive performance on the classification tasks. Second, we analyze the quality of the generated explanations by comparing them with the explanations produced by the black-box and explainer pipeline.
As in Section~\ref{sec:results_blackbox}, we conclude the analysis by selecting the enhancer configuration that provides the best trade-off for the following experiments.

\subsubsection{Enhancer classification results}
\label{sec:res_classification_results}
The classification performance of all enhancer configurations across the considered datasets is reported in Table~\ref{tab:enhancer_metrics_bootstrap_ci}, while Table~\ref{tab:enhancers_avg_transposed} summarizes the average performance of each configuration across datasets. In addition to the standard classification metrics, we also report \(\epsilon\), which denotes the proportion of malformed outputs. Since the enhancer is required to return its answer in a JSON format, malformed outputs correspond to generations that are not parsable and therefore do not allow the extraction of the predicted label and the associated explanation. For this reason, \(\epsilon\) is an important operational metric, as it directly affects the usability of the enhancer within the pipeline of \method.

\rev{The classification results in Table~\ref{tab:enhancer_metrics_bootstrap_ci} show a great variability across datasets and enhancer configurations, with no single enhancer dominating across all tasks. Considering the average results in Table~\ref{tab:enhancers_avg_transposed}, \llamallm achieves the highest class $1$ F1-score ($0.476$), followed by \llamarag ($0.454$), while the \mixtral-based configurations achieve stronger macro-F1 or accuracy on some datasets, but exhibit less stable performance on the disease class.} Thus, if the enhancer were selected only on the basis of predictive performance on the disease class, \llamallm would represent the best candidate.

Two findings are particularly relevant. 
\rev{First, as expected in these imbalanced classification tasks, the disease class remains the most challenging to identify. However, this difficulty is more pronounced for the enhancer configurations than for the traditional black-box classifiers, particularly on \diabetes and \stroke, indicating that the considered LLMs struggle more to handle the minority class in these structured clinical prediction tasks. } This result is consistent with previous evidence showing that the strong generative and reasoning capabilities of general-purpose LLMs do not necessarily translate into uniformly stronger performance on discriminative tasks. As an example,~\citet{zhong2023chat} show that ChatGPT exhibits task-dependent behavior compared with fine-tuned BERT-style models, remaining competitive or superior on some natural language understanding tasks, while showing substantial performance gaps on others. Although their setting differs from the structured clinical prediction tasks considered here, their findings further support the distinction between the general reasoning capabilities of LLMs and the task-specific predictive behavior of models explicitly trained for a target classification problem.
Second, operational robustness also differs across configurations: although \mixtralrag performs strongly on several datasets, it exhibits the highest malformed-output rate, with particularly unstable behavior on \covid. Overall, these results show that classification performance alone does not identify a uniformly preferable enhancer configuration.

\begin{table}[!htbp]
    \caption{Faithfulness scores of the local explainers across datasets and black-box models. For each dataset and classifier, the table reports the mean faithfulness score and standard deviation obtained by each explainer. Faithfulness values are bounded in the range \([-1,1]\), where higher values indicate stronger alignment between the importance assigned by the explainer and the actual impact of the corresponding features on the black-box prediction under perturbation. The best faithfulness result within each dataset is highlighted in bold.}
    \label{tab:faithfulness_results_explainers_columns}
    \centering
    \setlength{\tabcolsep}{5pt}
    \scalebox{0.65}{
    \begin{tabular}{cccccc}
        \toprule
        \textbf{dataset} & \textbf{model} & \textbf{\lime} & \textbf{\shap} & \textbf{\dalex} & \textbf{\ebm} \\
        \midrule
        \multirow{4}{*}{\pima} & \rf & 0.534 $\pm$ 0.432 & 0.620 $\pm$ 0.391 & 0.187 $\pm$ 0.518 & -- \\
         & \xgb & 0.517 $\pm$ 0.465 & 0.628 $\pm$ 0.398 & 0.178 $\pm$ 0.510 & -- \\
         & \cb & 0.559 $\pm$ 0.454 & \textbf{0.676 $\pm$ 0.393} & 0.223 $\pm$ 0.479 & -- \\
         & \ebm & -- & -- & -- & 0.675 $\pm$ 0.336 \\
        \midrule
        \multirow{4}{*}{\diabetes} & \rf & 0.237 $\pm$ 0.436 & 0.305 $\pm$ 0.477 & 0.090 $\pm$ 0.661 & -- \\
         & \xgb & 0.192 $\pm$ 0.337 & 0.430 $\pm$ 0.463 & 0.228 $\pm$ 0.625 & -- \\
         & \cb & 0.312 $\pm$ 0.409 & 0.428 $\pm$ 0.486 & 0.242 $\pm$ 0.656 & -- \\
         & \ebm & -- & -- & -- & \textbf{0.465 $\pm$ 0.462} \\
        \midrule
        \multirow{4}{*}{\stroke} & \rf & 0.158 $\pm$ 0.675 & 0.378 $\pm$ 0.499 & 0.139 $\pm$ 0.719 & -- \\
         & \xgb & 0.475 $\pm$ 0.579 & \textbf{0.641 $\pm$ 0.455} & 0.444 $\pm$ 0.630 & -- \\
         & \cb & 0.319 $\pm$ 0.661 & 0.506 $\pm$ 0.533 & 0.348 $\pm$ 0.681 & -- \\
         & \ebm & -- & -- & -- & 0.580 $\pm$ 0.493 \\
        \midrule
        \multirow{4}{*}{\liver} & \rf & 0.540 $\pm$ 0.231 & \textbf{0.740 $\pm$ 0.209} & 0.453 $\pm$ 0.271 & -- \\
         & \xgb & 0.374 $\pm$ 0.346 & 0.649 $\pm$ 0.262 & 0.345 $\pm$ 0.381 & -- \\
         & \cb & 0.345 $\pm$ 0.329 & 0.583 $\pm$ 0.312 & 0.237 $\pm$ 0.372 & -- \\
         & \ebm & -- & -- & -- & 0.531 $\pm$ 0.355 \\
        \midrule
        \multirow{4}{*}{\covid} & \rf & 0.471 $\pm$ 0.276 & \textbf{0.769 $\pm$ 0.261} & 0.676 $\pm$ 0.298 & -- \\
         & \xgb & 0.318 $\pm$ 0.335 & 0.528 $\pm$ 0.436 & 0.378 $\pm$ 0.359 & -- \\
         & \cb & 0.292 $\pm$ 0.320 & 0.404 $\pm$ 0.444 & 0.293 $\pm$ 0.377 & -- \\
         & \ebm & -- & -- & -- & 0.335 $\pm$ 0.405 \\
        \bottomrule
    \end{tabular}
    }
\end{table}

\begin{table}[!htbp]
    \caption{Average faithfulness scores of the local explainers across all datasets and black-box models. Faithfulness values are bounded in the range \([-1,1]\), where higher values indicate explanations that better reflect the actual behavior of the underlying predictive model.}
    \label{tab:faithfulness_avg}
    \centering
    \setlength{\tabcolsep}{6pt}
    \scalebox{0.95}{
    \begin{tabular}{crrrr}
        \toprule
        \textbf{model} & \textbf{\lime} & \textbf{\shap} & \textbf{\dalex} & \textbf{\ebm} \\
        \midrule
        \rf & 0.388 & 0.562 & 0.309 & -- \\
        \xgb & 0.375 & 0.575 & 0.315 & -- \\
        \cb & 0.366 & 0.519 & 0.269 & -- \\
        \ebm & -- & -- & -- & 0.517 \\
        \bottomrule
    \end{tabular}
    }
\end{table}
 
\subsubsection{Evaluation of enhancer explanations through ranking agreement}
\label{sec:results_enhancer_explanations}

The quality of the enhancer's feature-based explanations within \method was evaluated by measuring their agreement with the reference local explainer through RBO@3 on the top-3 ranked features. Since, according to the faithfulness analysis, \shap was selected as the most reliable explainer, we used the pair \cb + \shap as the reference model--explainer configuration for this comparison. The dataset level RBO results are reported in Table~\ref{tab:rbo_top3_enhancers}, while the average values across datasets are summarized in Table~\ref{tab:rbo_top3_enhancers_avg}.

The analysis was performed over three subsets of instances. The \emph{agree} subset includes all cases in which the enhancer and the black-box produce the same prediction. The \emph{agree \& correct} subset further restricts the analysis to those agreeing cases that are also correct. Finally, the \emph{agree \& wrong} subset focuses on the more challenging situations where the enhancer and the black-box agree with each other, but their shared prediction is incorrect. These three views provide complementary evidence on how closely the enhancer's feature importance ranking matches the one induced by the trusted reference explainer.

\begin{table}[!htbp]
    \caption{RBO@3 agreement between the enhancer feature rankings and the reference model--explainer pair (\cb + \shap) across datasets, reported as mean $\pm$ standard deviation. The analysis is performed on agreement instances (\textit{agree}), correctly classified agreement cases (\textit{agree \& correct}), and agreement cases where both predictors are wrong (\textit{agree \& wrong}). The random baseline reports the expected RBO@3 between two independent random top-$3$ rankings drawn from the corresponding dataset feature space. Higher values indicate stronger agreement between the enhancer explanations and the reference explainer. The best observed mean result within each dataset is highlighted in bold.}
    \label{tab:rbo_top3_enhancers}
    \centering
    \setlength{\tabcolsep}{3pt}
    \scalebox{0.62}{
    \begin{tabular}{ccrrrr}
        \toprule
        \textbf{dataset} & \textbf{enhancer} & \textbf{random} & \textbf{agree} & \textbf{agree \& correct} & \textbf{agree \& wrong} \\
        \midrule
        \multirow{5}{*}{\pima} & \mixtralrag & \multirow{5}{*}{$0.250 \pm 0.221$} & $0.422 \pm 0.281$ & $0.411 \pm 0.273$ & $0.468 \pm 0.315$ \\
         & \mixtralllm &  & $0.395 \pm 0.293$ & $0.381 \pm 0.301$ & $0.433 \pm 0.272$ \\
         & \llamarag &  & $\mathbf{0.477} \pm 0.279$ & $0.464 \pm 0.271$ & $\mathbf{0.507} \pm 0.300$ \\
         & \llamallm &  & $0.438 \pm 0.262$ & $0.420 \pm 0.256$ & $0.484 \pm 0.280$ \\
         & \meditronllm &  & $0.475 \pm 0.256$ & $\mathbf{0.472} \pm 0.240$ & $0.482 \pm 0.300$ \\
        \midrule
        \multirow{5}{*}{\diabetes} & \mixtralrag & \multirow{5}{*}{$0.099 \pm 0.167$} & $0.285 \pm 0.255$ & $0.276 \pm 0.251$ & $\mathbf{0.379} \pm 0.280$ \\
         & \mixtralllm &  & $0.301 \pm 0.253$ & $0.296 \pm 0.250$ & $0.372 \pm 0.280$ \\
         & \llamarag &  & $0.265 \pm 0.240$ & $0.255 \pm 0.233$ & $0.296 \pm 0.262$ \\
         & \llamallm &  & $0.318 \pm 0.251$ & $0.295 \pm 0.238$ & $0.366 \pm 0.270$ \\
         & \meditronllm &  & $\mathbf{0.362} \pm 0.246$ & $\mathbf{0.356} \pm 0.236$ & $0.374 \pm 0.264$ \\
        \midrule
        \multirow{5}{*}{\stroke} & \mixtralrag & \multirow{5}{*}{$0.200 \pm 0.210$} & $0.465 \pm 0.265$ & $0.463 \pm 0.265$ & $0.507 \pm 0.272$ \\
         & \mixtralllm &  & $0.499 \pm 0.232$ & $0.492 \pm 0.232$ & $0.582 \pm 0.216$ \\
         & \llamarag &  & $0.504 \pm 0.235$ & $0.490 \pm 0.233$ & $\mathbf{0.619} \pm 0.220$ \\
         & \llamallm &  & $0.466 \pm 0.260$ & $0.448 \pm 0.257$ & $0.614 \pm 0.238$ \\
         & \meditronllm &  & $\mathbf{0.508} \pm 0.219$ & $\mathbf{0.502} \pm 0.216$ & $0.570 \pm 0.234$ \\
        \midrule
        \multirow{5}{*}{\liver} & \mixtralrag & \multirow{5}{*}{$0.200 \pm 0.210$} & $\mathbf{0.484} \pm 0.262$ & $\mathbf{0.484} \pm 0.261$ & $0.420 \pm 0.310$ \\
         & \mixtralllm &  & $0.465 \pm 0.269$ & $0.464 \pm 0.269$ & $\mathbf{0.514} \pm 0.262$ \\
         & \llamarag &  & $0.373 \pm 0.232$ & $0.373 \pm 0.232$ & $0.130 \pm 0.140$ \\
         & \llamallm &  & $0.408 \pm 0.254$ & $0.408 \pm 0.254$ & $0.278 \pm 0.000$ \\
         & \meditronllm &  & $0.294 \pm 0.195$ & $0.296 \pm 0.196$ & $0.256 \pm 0.133$ \\
        \midrule
        \multirow{5}{*}{\covid} & \mixtralrag & \multirow{5}{*}{$0.051 \pm 0.126$} & $\mathbf{0.077} \pm 0.182$ & $\mathbf{0.085} \pm 0.190$ & $0.000 \pm 0.000$ \\
         & \mixtralllm &  & $0.063 \pm 0.118$ & $0.062 \pm 0.118$ & $\mathbf{0.074} \pm 0.128$ \\
         & \llamarag &  & $0.004 \pm 0.031$ & $0.004 \pm 0.032$ & $0.000 \pm 0.000$ \\
         & \llamallm &  & $0.035 \pm 0.115$ & $0.036 \pm 0.116$ & $0.000 \pm 0.000$ \\
         & \meditronllm &  & $0.017 \pm 0.052$ & $0.019 \pm 0.053$ & $0.000 \pm 0.000$ \\
        \bottomrule
    \end{tabular}
    }
\end{table}

\begin{table}[!htbp]
    \caption{Average RBO@3 agreement between the enhancer feature rankings and the reference model--explainer pair (\cb + \shap) across all datasets. Higher values indicate stronger agreement between the enhancer explanations and the reference explainer. The best average result for each agreement subset is highlighted in bold.}
    \label{tab:rbo_top3_enhancers_avg}
    \centering
    \setlength{\tabcolsep}{6pt}
    \scalebox{0.92}{
    \begin{tabular}{crrr}
        \toprule
        \textbf{enhancer} & \textbf{agree} & \textbf{agree \& correct} & \textbf{agree \& wrong} \\
        \midrule
        \mixtralrag & \textbf{0.346} & \textbf{0.344} & 0.355 \\
        \mixtralllm & 0.344 & 0.339 & \textbf{0.395} \\
        \llamarag & 0.324 & 0.317 & 0.310 \\
        \llamallm & 0.333 & 0.322 & 0.348 \\
        \meditronllm & 0.331 & 0.329 & 0.337 \\
        \bottomrule
    \end{tabular}
    }
\end{table}
 Since the expected agreement between two top-$k$ rankings depends on the size of the underlying feature space, we additionally estimate a dataset-specific random RBO@3 baseline. For each dataset, two independent random top-$3$ rankings are repeatedly sampled from its feature space and compared using the same RBO configuration adopted for the enhancer evaluation. The resulting mean random agreement varies from $0.250$ on \pima to $0.051$ on \covid, confirming that raw RBO values should be interpreted relative to the dimensionality of each dataset. The observed RBO values are generally above the corresponding random baseline on \pima, \diabetes, \stroke, and \liver. In contrast, on \covid the random baseline is $0.051$, while the observed RBO values range from $0.004$ to $0.077$. Thus, several enhancer configurations achieve agreement at or below the level expected from random rankings. This indicates that the particularly weak explanation agreement on \covid cannot be attributed only to its larger feature space.

At the dataset level, explanation agreement varies greatly across both datasets and enhancer configurations, with no single configuration consistently dominating. The \mixtral-based configurations generally achieve stronger agreement, although their advantage depends on the considered subset. Interestingly, non negligible agreement is also observed in some \emph{agree \& wrong} cases, indicating that enhancer and black-box can identify similar relevant features even when their shared prediction is incorrect.  This result shows that explanation agreement should not be interpreted as a proxy for predictive correctness: the black-box and enhancer may identify similar relevant features while still converging on the same incorrect prediction. Accordingly, within \method, $s_i^{\mathrm{exp}}$ should be interpreted as a cross-explanation consistency signal and not as a reliability signal on the predictions. In practice, its role is to regulate whether the enhancer explanation is sufficiently aligned with the reference local explanation to be jointly exposed. This interpretation is supported by the sensitivity and ablation analyses in Section~\ref{sec:res_selector_sensitivity}. The main exception in terms of overall agreement magnitude is \covid, where RBO remains weak and close to the dataset-specific random baseline across configurations.

\begin{figure}
    \centering

\includegraphics[width=0.87\columnwidth]{./figure_2_explanation_legend.png}

\includegraphics[width=1\columnwidth]{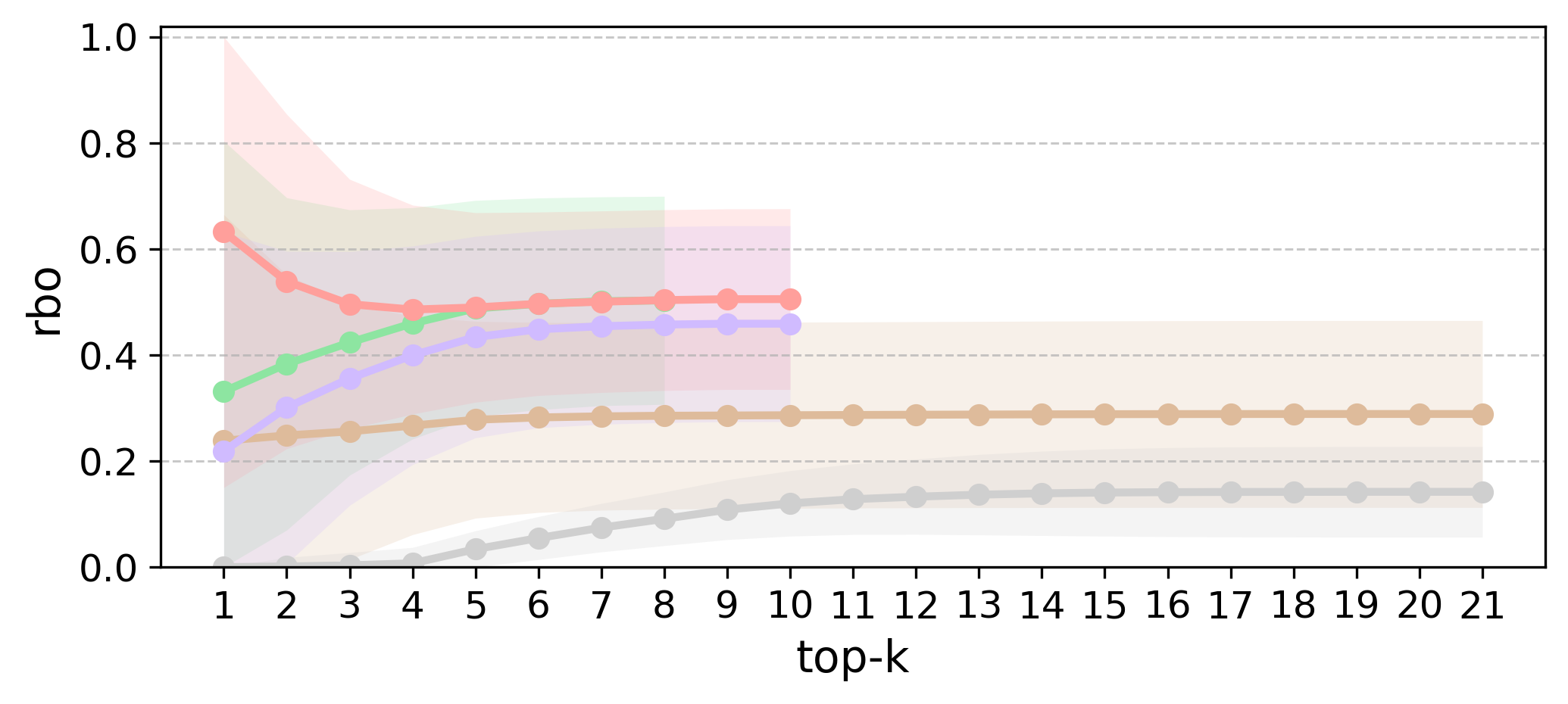}
    \caption{
    Robustness analysis of the explanation-ranking agreement with respect to the ranking depth $k$ for the final \method configuration.
    The plot reports the mean RBO obtained across datasets by varying the number of top-ranked features from $k=1$ to $k=21$.
    The upper bound corresponds to the maximum feature-space dimensionality among the considered datasets excluding \covid, allowing the latter to be evaluated over a ranking depth comparable with the dimensionality of the other datasets.
    }
    \label{fig:rbo_topk_sensitivity}
\end{figure}

As an additional robustness check, we examine whether the observed explanation-agreement patterns depend on the ranking depth $k$. For the final \method configuration,\footnote{Black-box model: \cb, explainer: \shap, enhancer: \llamarag. See Section~\ref{sec:best_bb_explainer} and Section~\ref{sec:selection_best_enhancer} for more details.} Figure~\ref{fig:rbo_topk_sensitivity} reports the mean RBO obtained by progressively increasing $k$ up to $21$, corresponding to the maximum feature-space dimensionality among the considered datasets excluding \covid.

The results show that the absolute RBO values vary with the ranking depth, although the main dataset level patterns remain stable. \diabetes exhibits only a limited increase and rapidly stabilizes around $0.29$, while \stroke remains approximately stable around $0.50$ after the first few values of $k$. \pima and \liver show a more progressive increase before reaching a plateau. Most importantly, \covid remains clearly separated from the other datasets throughout the explored range: its mean RBO increases from approximately $0$ at low values of $k$ to only about $0.14$ at larger ranking depths. Thus, the particularly weak explanation agreement observed on \covid is not specific to the choice of RBO@3, but persists when substantially larger portions of the feature ranking are considered.

Averaging across datasets in Table~\ref{tab:rbo_top3_enhancers_avg}, \mixtralrag achieves the highest RBO in both the \emph{agree} (\(0.346\)) and \emph{agree \& correct} (\(0.344\)) subsets, while \mixtralllm yields the best average score in the \emph{agree \& wrong} subset (\(0.395\)). The remaining configurations achieve lower average
agreement, with \llamarag RAG obtaining the lowest
average RBO across the three subsets.

These results suggest that, from the perspective of explanation ranking agreement, the \mixtral-based configurations are the most coherent with the trusted reference explainer. In particular, \mixtralrag appears to be the most robust choice in the subsets that are most relevant for the selector, namely the cases where enhancer and black-box agree. 
\begin{table*}[!htbp]
    \caption{Selector abstention statistics with 95\% bootstrap confidence intervals reported in brackets. The table reports coverage, overall abstention rate, and class-specific abstention rates for each dataset.}
    \label{tab:selector_abstention_ci}
    \centering
    \setlength{\tabcolsep}{6pt}
    \scalebox{0.9}{
    \begin{tabular}{lrrrr}
        \toprule
        \textbf{dataset} & \textbf{cov.} & \textbf{abs.} & \textbf{abs.\(_0\)} & \textbf{abs.\(_1\)} \\
        \midrule
        \pima & 0.578 [0.500, 0.649] & 0.422 [0.351, 0.500] & 0.480 [0.380, 0.580] & 0.315 [0.204, 0.444] \\
        \diabetes & 0.667 [0.658, 0.676] & 0.333 [0.324, 0.342] & 0.315 [0.305, 0.325] & 0.443 [0.417, 0.471] \\
        \stroke & 0.802 [0.778, 0.826] & 0.198 [0.174, 0.222] & 0.190 [0.166, 0.215] & 0.340 [0.220, 0.480] \\
        \liver & 0.632 [0.622, 0.643] & 0.368 [0.357, 0.378] & 0.946 [0.932, 0.960] & 0.121 [0.107, 0.134] \\
        \covid & 0.780 [0.729, 0.832] & 0.220 [0.168, 0.271] & 0.382 [0.294, 0.471] & 0.071 [0.027, 0.116] \\
        \bottomrule
    \end{tabular}
    }
\end{table*}

\begin{table*}[!htbp]
    \caption{\method predictive performance with 95\% bootstrap confidence intervals reported in brackets. The table reports accuracy, macro-F1, and class-wise precision, recall, and F1-score for each dataset.}
    \label{tab:selector_performance_ci}
    \centering
    \setlength{\tabcolsep}{3pt}
    \scalebox{0.68}{
    \begin{tabular}{lrrrrrrrr}
        \toprule
        \textbf{dataset} & \textbf{acc.} & \textbf{F1\(_M\)} & \textbf{P\(_0\)} & \textbf{R\(_0\)} & \textbf{F1\(_0\)} & \textbf{P\(_1\)} & \textbf{R\(_1\)} & \textbf{F1\(_1\)} \\
        \midrule
        \pima & 0.753 [0.670, 0.835] & 0.752 [0.665, 0.835] & 0.969 [0.900, 1.000] & 0.596 [0.463, 0.727] & 0.738 [0.625, 0.835] & 0.632 [0.537, 0.736] & 0.973 [0.909, 1.000] & 0.766 [0.690, 0.841] \\
        \diabetes & 0.857 [0.848, 0.865] & 0.721 [0.705, 0.735] & 0.955 [0.950, 0.960] & 0.879 [0.871, 0.888] & 0.916 [0.910, 0.921] & 0.426 [0.401, 0.451] & 0.685 [0.650, 0.718] & 0.525 [0.498, 0.549] \\
        \stroke & 0.913 [0.894, 0.931] & 0.639 [0.583, 0.693] & 0.978 [0.970, 0.987] & 0.929 [0.911, 0.947] & 0.953 [0.943, 0.964] & 0.236 [0.157, 0.324] & 0.515 [0.343, 0.692] & 0.324 [0.220, 0.428] \\
        \liver & 0.982 [0.976, 0.987] & 0.723 [0.641, 0.796] & 1.000 [1.000, 1.000] & 0.294 [0.172, 0.429] & 0.455 [0.294, 0.600] & 0.982 [0.976, 0.987] & 1.000 [1.000, 1.000] & 0.991 [0.988, 0.994] \\
        \covid & 0.970 [0.942, 0.994] & 0.968 [0.938, 0.993] & 0.953 [0.896, 1.000] & 0.968 [0.918, 1.000] & 0.961 [0.924, 0.992] & 0.981 [0.952, 1.000] & 0.971 [0.933, 1.000] & 0.976 [0.952, 0.995] \\
        \bottomrule
    \end{tabular}
    }
\end{table*}
 \subsubsection{Selection of the enhancer}
\label{sec:selection_best_enhancer}
The previous analyses highlighted different strengths and weaknesses across the considered enhancer configurations. \rev{In terms of predictive performance, \llamallm achieves
the highest average class $1$ F1-score, which represents
our primary classification metric. On the other hand,
\mixtralrag achieves the highest average explanation
agreement in the agree and agree \& correct subsets.}

Given that no single enhancer dominates across the considered evaluation dimensions, the objective is not to select the configuration that maximizes predictive performance, but to identify a common reference configuration providing a suitable balance among predictive performance, explanation quality, operational robustness, and grounding capabilities.
In particular, RAG-based configurations are especially relevant in our setting, since both predictions and explanations can be supported by retrieved medical documents, therefore \mixtralrag represents an attractive candidate.

However, \mixtralrag also exhibits the highest average
malformed output rate among all considered enhancer
configurations, as reported in
Table~\ref{tab:enhancers_avg_transposed}. This aspect represents a major limitation in the context of \method, because malformed outputs cannot be parsed and therefore prevent the extraction of both predictions and explanations, directly affecting the stability of the overall pipeline.

Considering these aspects, \llamarag provides a suitable
compromise among the considered evaluation dimensions.
Although its average class $1$ F1-score (0.454) is slightly
lower than that of \llamallm (0.476), it achieves the
second-highest value among the considered configurations.
Its average explanation agreement is lower than that of
the other configurations, although the differences remain
relatively limited. Moreover, it benefits from retrieval
grounding and exhibits the lowest average malformed output
rate (2.9\%).

\subsection{Selector results}
\label{sec:results_selector}

In this section, we provide a detailed analysis of the selector, which represents the core component of \method, being our final decision stage. The role of the selector is to determine whether the system should return a prediction together with the available explanations, or abstain when the available evidence is considered insufficient or conflicting.

We first evaluate the predictive performance of the selector. We then analyze its behavior from a statistical perspective by studying the different selector branches and their contribution to the final output. Finally, we investigate the usage and distribution of the explanations produced.

\subsubsection{Selector performance}
\label{sec:results_selector_performance}

\begin{table*}[!htbp]
    \revtab
    \caption{\rev{Percentage change in \method predictive performance with paired bootstrap 95\% confidence intervals with respect to two black-box baselines. The \textit{instance-matched} baseline evaluates the black-box on exactly the same test instances retained by \method. The \textit{matched-coverage} baseline retains the highest-confidence black-box instances until reaching the same coverage as \method. Positive values indicate higher performance for \method.  The win rate reports, for each metric and baseline, the percentage of datasets for which \method achieves a positive percentage change.}}
    \label{tab:selector_baseline_comparison}
    \centering
    \setlength{\tabcolsep}{3pt}
    \scalebox{0.58}{
    \begin{tabular}{llrrrrrrrr}
        \toprule
        \textbf{dataset} & \textbf{baseline} & \textbf{acc.} & \textbf{F1\(_M\)} & \textbf{P\(_0\)} & \textbf{R\(_0\)} & \textbf{F1\(_0\)} & \textbf{P\(_1\)} & \textbf{R\(_1\)} & \textbf{F1\(_1\)} \\
        \midrule
        \multirow{2}{*}{\pima} & \textit{instance-matched} & 1.52 [-8.22, 12.70] & 1.70 [-8.33, 13.30] & 17.82 [5.43, 34.23] & -16.22 [-28.57, -5.41] & -3.25 [-13.57, 6.86] & -4.17 [-14.09, 7.14] & 24.14 [7.69, 50.00] & 6.97 [-3.82, 22.52] \\
         & \textit{matched-coverage} & -15.19 [-21.25, -6.33] & -13.27 [-19.94, -0.83] & 1.97 [-6.06, 10.71] & -33.06 [-44.62, -20.30] & -19.72 [-29.15, -10.47] & -16.75 [-27.01, 9.16] & 10.57 [-1.94, 38.46] & -6.00 [-13.17, 15.97] \\
        \midrule
        \multirow{2}{*}{\diabetes} & \textit{instance-matched} & 10.01 [8.82, 11.09] & 7.83 [6.12, 9.48] & -2.37 [-2.78, -1.95] & 14.65 [13.41, 15.86] & 6.50 [5.78, 7.16] & 29.85 [24.95, 34.68] & -21.32 [-24.58, -18.29] & 10.23 [6.37, 13.97] \\
         & \textit{matched-coverage} & 5.33 [4.54, 6.06] & 0.18 [-1.34, 1.48] & -2.10 [-2.56, -1.70] & 9.30 [8.47, 10.18] & 3.83 [3.34, 4.28] & 4.22 [-0.22, 8.39] & -21.39 [-24.58, -18.61] & -5.60 [-8.97, -2.74] \\
        \midrule
        \multirow{2}{*}{\stroke} & \textit{instance-matched} & 3.78 [1.52, 6.09] & 2.68 [-4.09, 8.90] & -0.61 [-1.21, -0.08] & 4.62 [2.33, 6.92] & 2.08 [0.86, 3.31] & 16.98 [-11.94, 47.97] & -22.73 [-42.11, -5.55] & 4.50 [-20.23, 28.00] \\
         & \textit{matched-coverage} & 0.41 [-1.21, 2.40] & -3.53 [-10.48, 4.15] & -0.52 [-1.22, 0.14] & 0.99 [-0.60, 3.01] & 0.25 [-0.61, 1.31] & -9.85 [-35.84, 25.76] & -20.39 [-40.03, -2.12] & -13.16 [-35.66, 14.59] \\
        \midrule
        \multirow{2}{*}{\liver} & \textit{instance-matched} & 2.70 [1.59, 3.87] & -4.21 [-15.24, 7.25] & 174.00 [123.73, 245.96] & -70.00 [-82.61, -56.36] & -14.55 [-44.45, 18.09] & -1.75 [-2.33, -1.24] & 4.64 [3.63, 5.70] & 1.42 [0.84, 2.01] \\
         & \textit{matched-coverage} & -1.74 [-2.32, -1.23] & -27.69 [-35.82, -20.39] & 0.00 [0.00, 0.00] & -70.54 [-82.76, -57.07] & -54.51 [-70.59, -39.95] & -1.73 [-2.31, -1.21] & 0.00 [0.00, 0.00] & -0.87 [-1.17, -0.61] \\
        \midrule
        \multirow{2}{*}{\covid} & \textit{instance-matched} & -1.22 [-3.09, 0.00] & -1.31 [-3.39, 0.00] & -0.15 [-0.51, 0.00] & -3.17 [-8.20, 0.00] & -1.65 [-4.42, 0.00] & -1.94 [-4.81, 0.00] & 0.00 [0.00, 0.00] & -0.97 [-2.40, 0.00] \\
         & \textit{matched-coverage} & -1.82 [-4.37, 0.58] & -1.96 [-4.73, 0.56] & -1.84 [-7.23, 2.94] & -3.17 [-8.20, 0.00] & -2.50 [-6.09, 0.48] & -1.94 [-4.81, 0.00] & -0.90 [-4.03, 2.07] & -1.42 [-3.47, 0.48] \\
        \midrule
        \multirow{2}{*}{\textbf{win rate}} & \textit{instance-matched} & 80\% & 60\% & 40\% & 40\% & 40\% & 40\% & 40\% & 80\% \\
         & \textit{matched-coverage} & 40\% & 20\% & 20\% & 40\% & 40\% & 20\% & 20\% & 0\% \\
        \bottomrule
    \end{tabular}
    }
\end{table*}

\rev{As a preliminary analysis of the signals used by the selector,} Figure~\ref{fig:confidence_distribution_correct_incorrect} within Appendix~\ref{sec:app_confidence_distributions} reports the distributions of the black-box confidence and enhancer neighborhood consistency scores for correctly and incorrectly classified instances. Table~\ref{tab:selector_abstention_ci} and Table~\ref{tab:selector_performance_ci} summarize the abstention behavior and predictive performance of the final \method selector, respectively, together with their 95\% bootstrap confidence intervals.

The selector exhibits a clear trade-off between coverage and the predictive behavior of the retained outputs. Coverage ranges from \(0.578\) on \pima to \(0.802\) on \stroke, corresponding to abstention rates between approximately \(0.20\) and \(0.42\). The class-specific abstention rates further show that rejection is not distributed uniformly across classes. The most pronounced case is \liver, where the selector abstains on approximately \(95\%\) of class \(0\) instances but only \(12\%\) of class \(1\) instances. Conversely, on \diabetes, abstention is more frequent for the disease class. These differences reflect the interaction among black-box confidence, enhancer neighborhood consistency score, prediction agreement, and explanation agreement in the selector policy.

In terms of absolute predictive performance, the behavior is also dataset-dependent. \method achieves comparatively high overall performance on \diabetes, \stroke, \liver, and \covid, whereas \pima presents a more balanced but lower-performing setting. More importantly for the clinical setting considered in this work, the selector often preserves high sensitivity to the disease class. This is particularly evident on \pima and \liver, where class \(1\) recall reaches \(0.973\) and \(1.000\), respectively. At the same time, the class-wise results reveal that this behavior can be accompanied by substantial trade-offs for the negative class, as observed on \liver, where class \(0\) recall decreases to \(0.294\). Thus, the selector should not be interpreted as uniformly improving all predictive dimensions, but rather as producing different precision--recall and coverage trade-offs depending on the underlying task.

\begin{figure}
    \centering

    \begin{subfigure}[b]{\columnwidth}
        \centering
        \includegraphics[width=0.9\columnwidth]{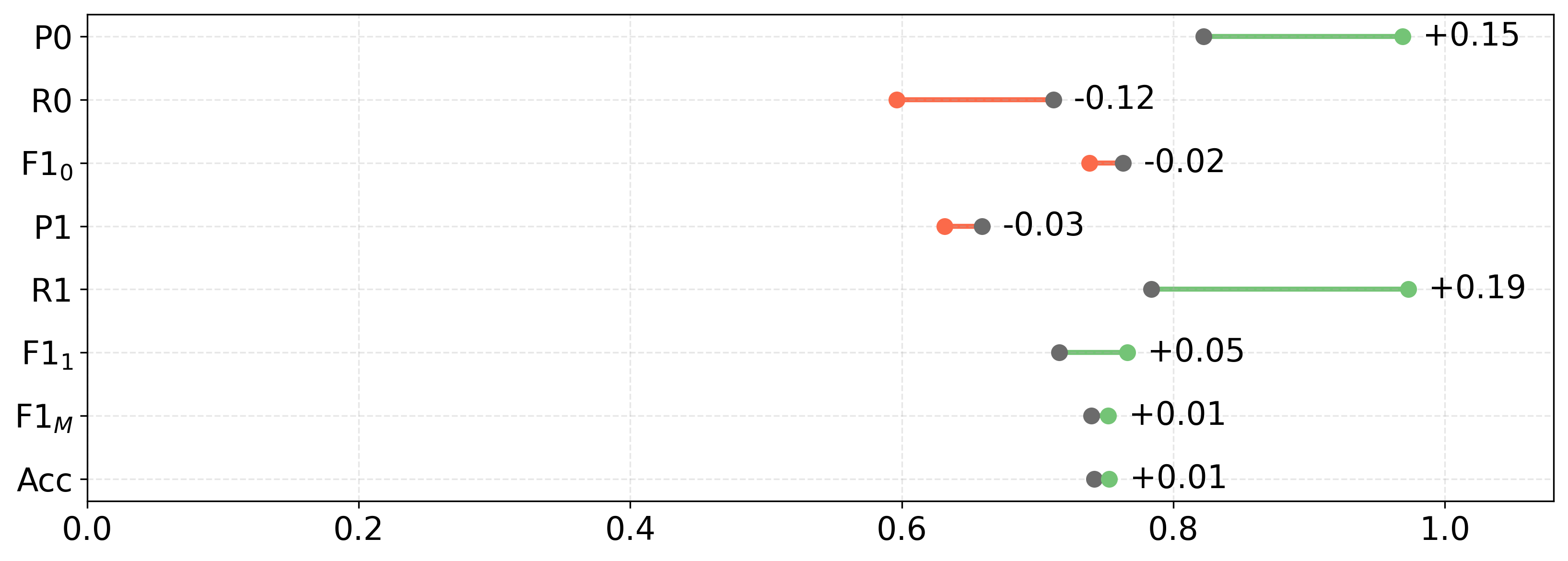}
        \caption{\pima}
    \end{subfigure}

    \begin{subfigure}[b]{\columnwidth}
        \centering
        \includegraphics[width=0.9\columnwidth]{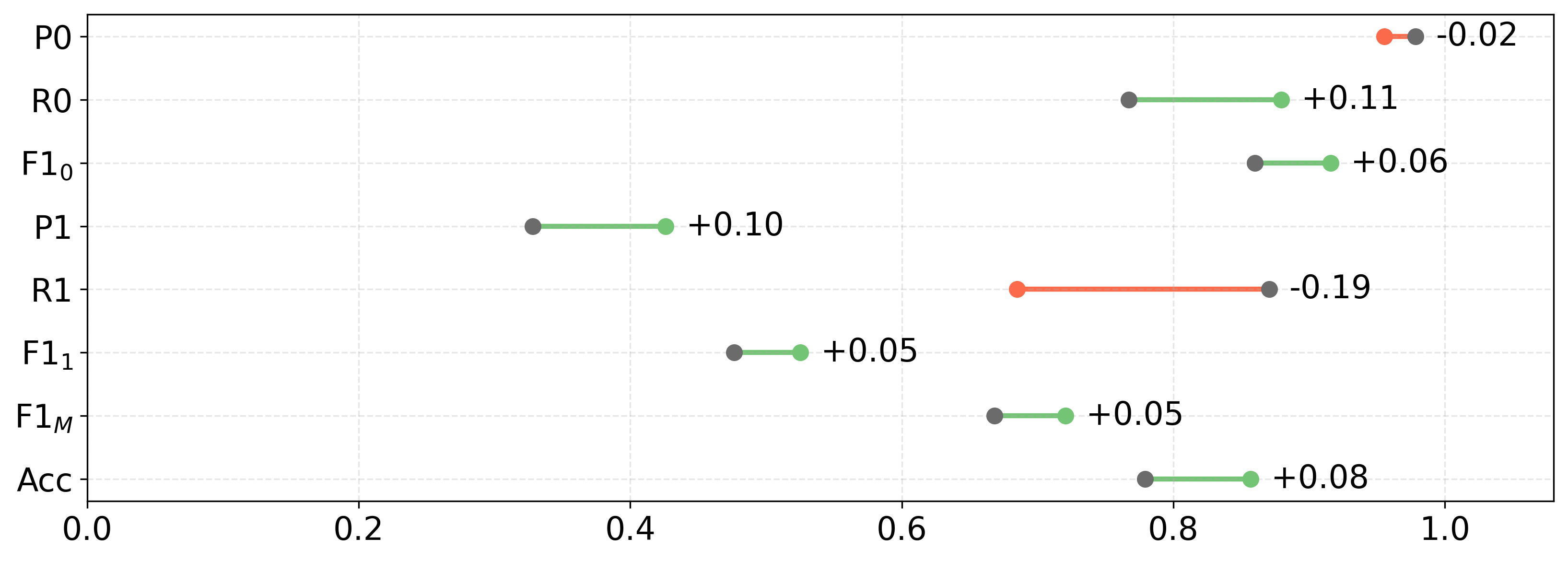}
        \caption{\diabetes}
    \end{subfigure}

    \begin{subfigure}[b]{\columnwidth}
        \centering
        \includegraphics[width=0.9\columnwidth]{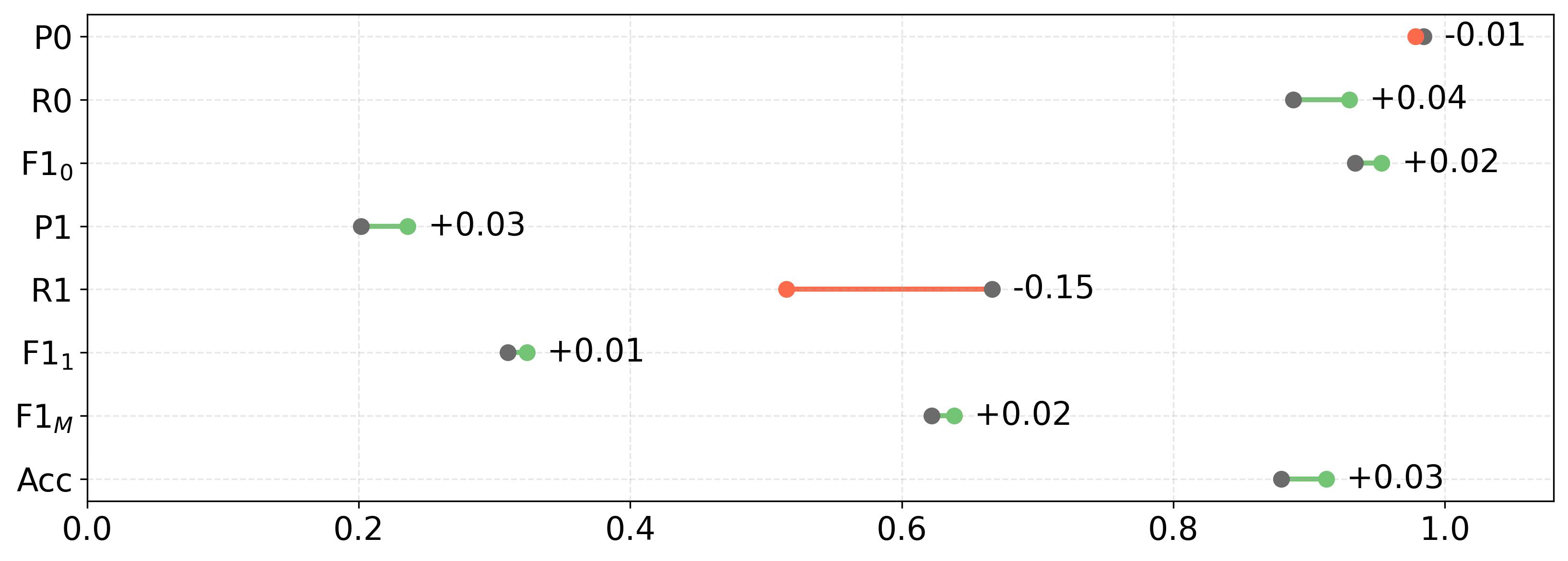}
        \caption{\stroke}
    \end{subfigure}

    \begin{subfigure}[b]{\columnwidth}
        \centering
        \includegraphics[width=0.9\columnwidth]{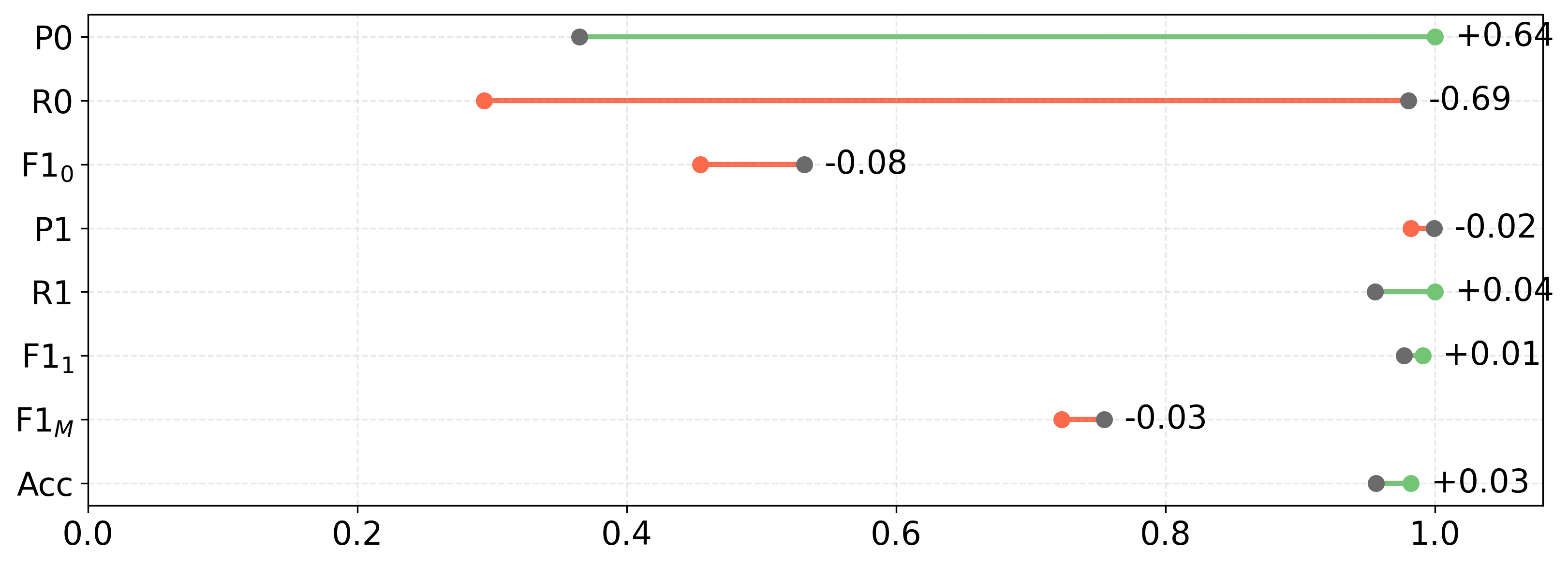}
        \caption{\liver}
    \end{subfigure}

    \begin{subfigure}[b]{\columnwidth}
        \centering
        \includegraphics[width=0.9\columnwidth]{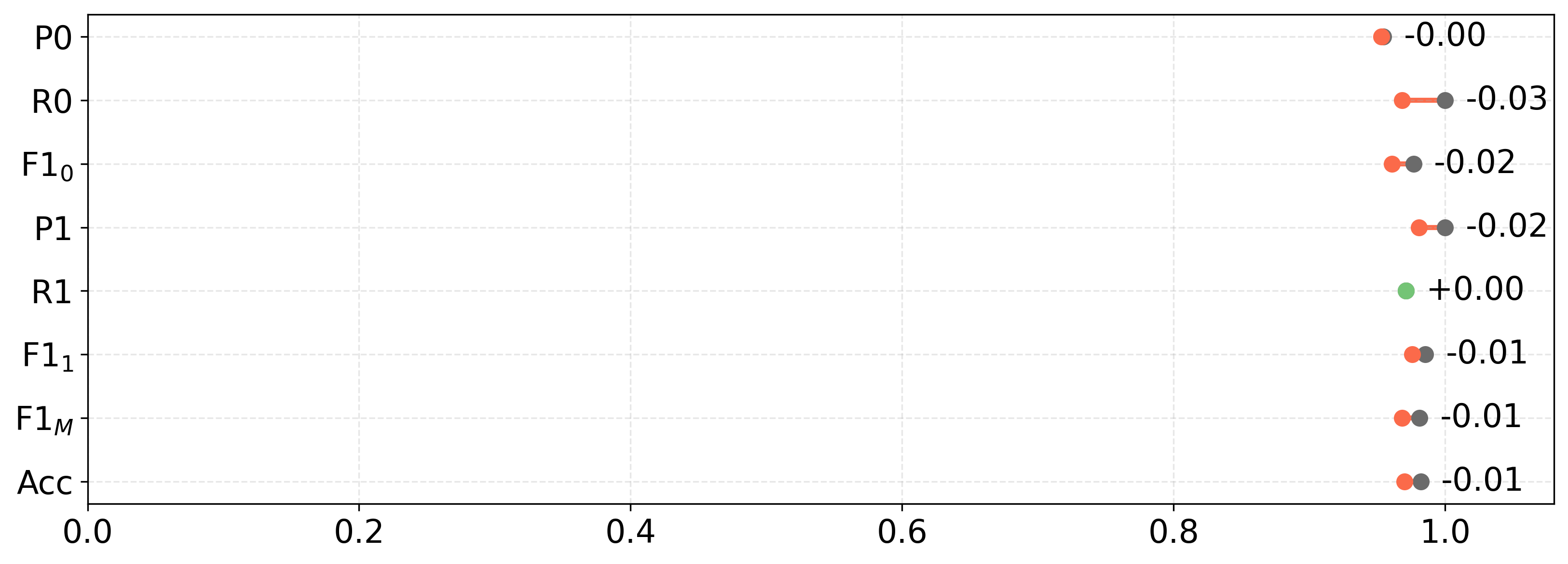}
        \caption{\covid}
    \end{subfigure}

    \caption{
    Dumbbell plots comparing the predictive performance of \method and the instance-matched black-box baseline across datasets.
    For each dataset, the black-box baseline is evaluated on exactly the same test instances for which \method does not abstain.
    Each subplot reports the absolute variation of the considered metrics between the two approaches.
    Green connections indicate higher performance for \method, while red connections indicate higher performance for the instance-matched black-box baseline.
    }
    \label{fig:selector_vs_bb_vertical}
\end{figure}

To distinguish the effect of the complete selector policy from the effect of abstention itself, Table~\ref{tab:selector_baseline_comparison} compares \method against two complementary black-box baselines. The \textit{instance-matched} baseline evaluates the black-box on exactly the same instances retained by \method and therefore isolates the effect of replacing or retaining predictions within the selector output. Figure~\ref{fig:selector_vs_bb_vertical} complements this comparison by visualizing the absolute changes in predictive performance between \method and the instance-matched black-box baseline. The \textit{matched-coverage} baseline instead implements confidence-only abstention: test instances are ranked according to the black-box confidence \(c_i^B\), and only the most confident instances are retained until reaching the same coverage as \method. The absolute performance and corresponding 95\% bootstrap confidence intervals of the instance-matched and matched-coverage baselines are reported in Table~\ref{tab:selector_instance_matched_bb_ci} and Table~\ref{tab:selector_matched_coverage_bb_ci}, respectively, within Appendix~\ref{sec:app_selector_bb_ci}. The matched-coverage comparison is further complemented by the dumbbell plots in Figure~\ref{fig:selector_vs_bb_matched_coverage} within Appendix~\ref{sec:app_matched_dumbell}, which visualize the absolute performance differences between \method and the confidence-only baseline across datasets.

The instance-matched comparison shows that the selector can modify the predictive behavior of the black-box in favorable ways on several datasets, but the effects are class-dependent. On \pima, \diabetes, and \stroke, for example, \method improves macro-F1 and class \(1\) F1-score relative to the black-box evaluated on the same retained instances. These improvements are nevertheless accompanied by shifts in precision and recall, indicating that the selector changes the balance between false positives and false negatives rather than uniformly improving every metric. On \liver and \covid, the benefits are more limited or mixed. The win-rate summary in Table~\ref{tab:selector_baseline_comparison} provides an aggregate view of these patterns across datasets. Relative to the instance-matched baseline, \method achieves a positive change in accuracy and class $1$ F1-score on 80\% of the datasets and in macro-F1 on 60\%, while the remaining class-specific metrics show positive changes on 40\% of the datasets. The absolute changes shown in Figure~\ref{fig:selector_vs_bb_vertical} further highlight these trade-offs, making the magnitude and direction of the differences across metrics directly visible.

The matched-coverage comparison provides a stricter assessment. When the black-box is allowed to abstain only according to \(c_i^B\) while retaining exactly the same number of instances as \method, confidence-only selection is often competitive and in several cases predictively stronger. This pattern is clearest on \pima and \liver, where the matched-coverage baseline achieves higher aggregate performance, and is also visible on \stroke for the disease class. The two approaches are more balanced on \diabetes, with \method improving some metrics while reducing others, whereas on \covid the differences remain comparatively small. This pattern is also reflected in the win-rate summary: \method achieves higher accuracy than the matched-coverage baseline on 40\% of the datasets, while the win rates for macro-F1 and class $1$ F1-score decrease to 20\% and 0\%, respectively.

These results show that the additional selector criteria do not systematically improve predictive performance over confidence-only abstention when both approaches operate at the same coverage. This finding is important for interpreting the role of enhancer neighborhood consistency score \(c_i^R\) and explanation agreement \(s_i^{\mathrm{exp}}\). Within \method, these signals are not introduced only to maximize classification performance. Instead, they extend the governance policy beyond black-box confidence by accounting for the consistency of the enhancer predictions and the agreement between the two explanation sources. In this way, \method regulates which predictions and explanations are returned and when the system abstains. For this reason, the complete selector should be assessed not only in terms of predictive performance, but also in terms of abstention behavior and explanation management.

The sensitivity and ablation analyses in Section~\ref{sec:res_selector_sensitivity} further investigate this distinction by characterizing how the individual reliability criteria affect predictive performance, coverage, abstention, and explanation usage.

\rev{
\subsubsection{Selective risk and coverage analysis}
\label{sec:selector_risk_coverage}
\begin{figure}
    \centering
\includegraphics[width=\columnwidth]{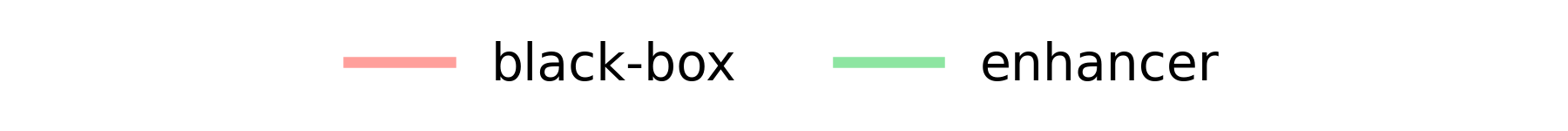}

    \begin{subfigure}[b]{\columnwidth}
        \centering
        \includegraphics[width=0.84\columnwidth]{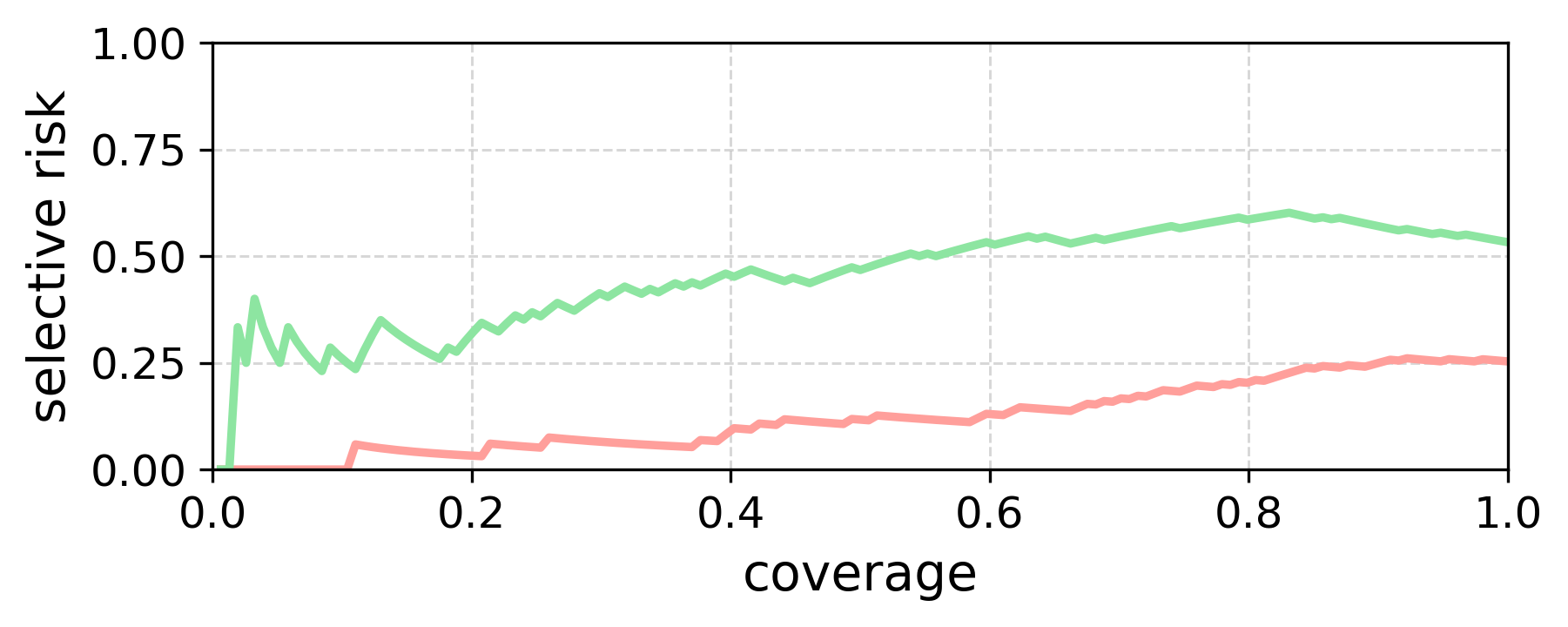}
        \caption{\pima.}
        \label{fig:selector_component_risk_coverage_pima}
    \end{subfigure}

    \begin{subfigure}[b]{\columnwidth}
        \centering
        \includegraphics[width=0.84\columnwidth]{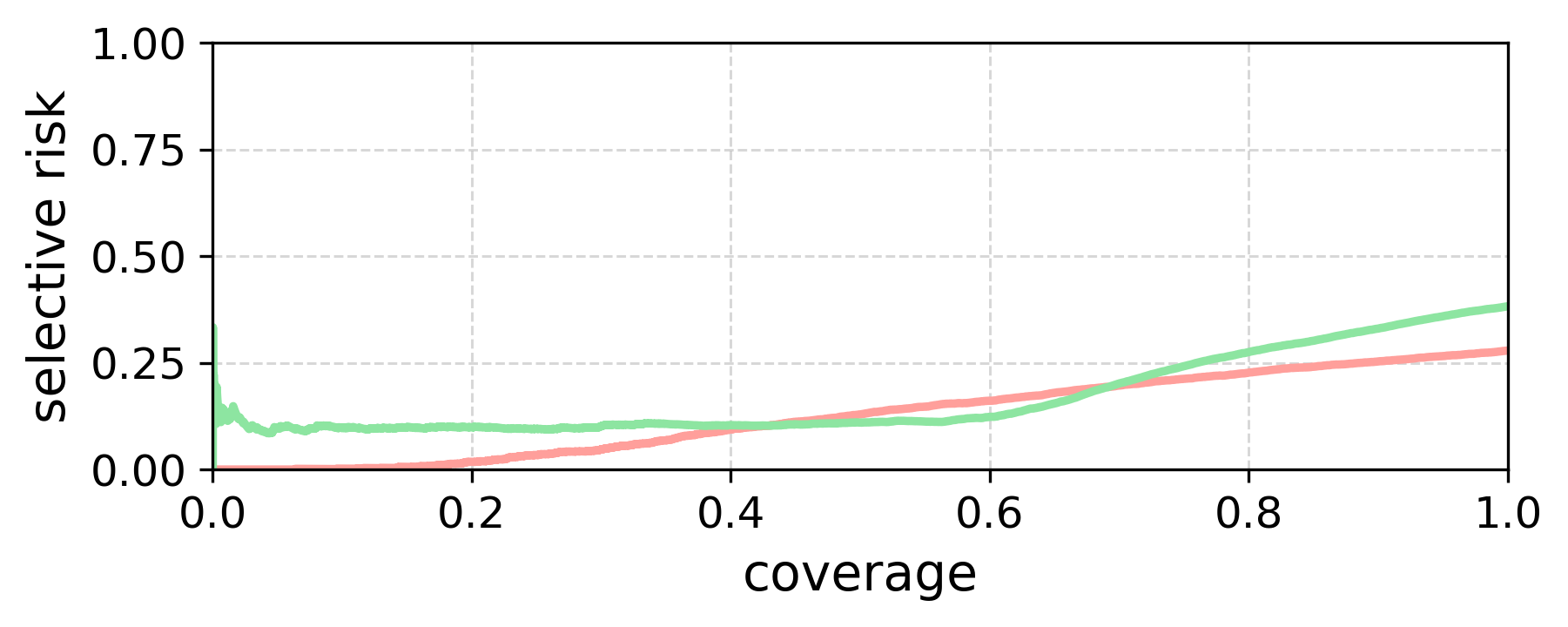}
        \caption{\diabetes.}
        \label{fig:selector_component_risk_coverage_diabetes}
    \end{subfigure}

    \begin{subfigure}[b]{\columnwidth}
        \centering
        \includegraphics[width=0.84\columnwidth]{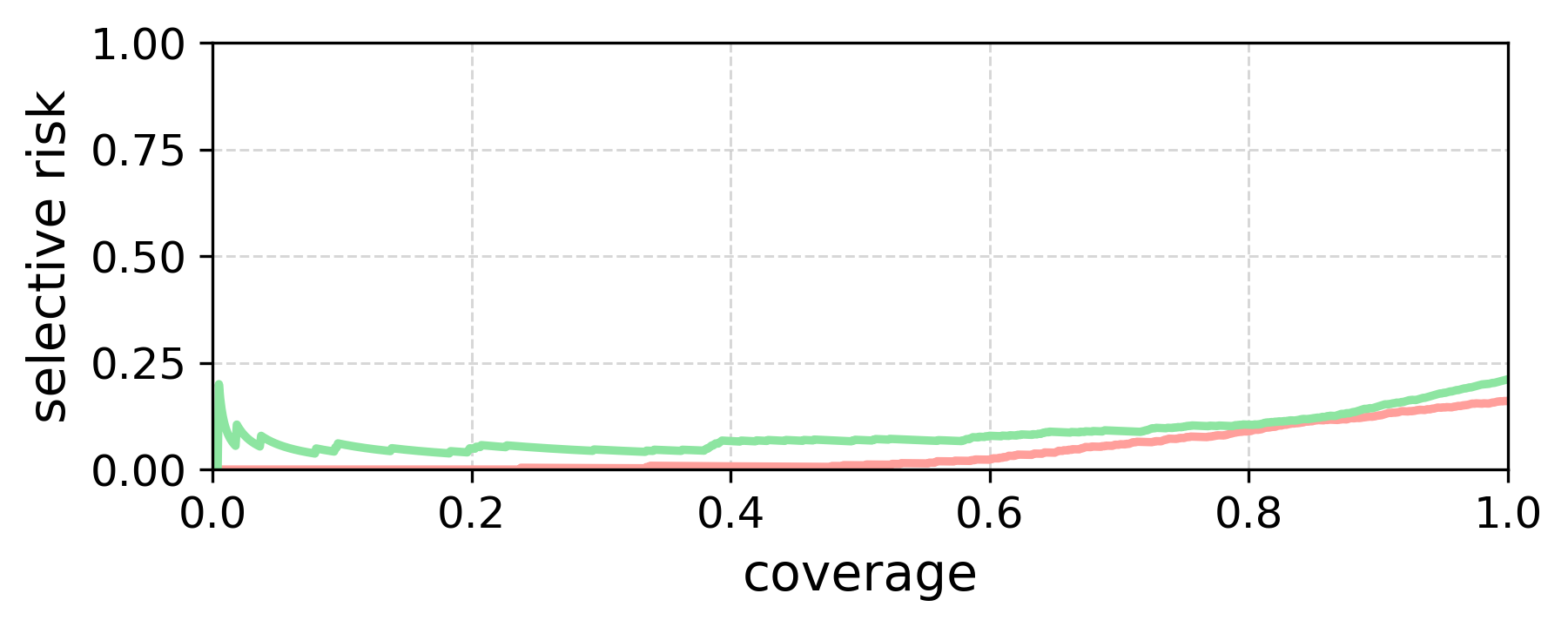}
        \caption{\stroke.}
        \label{fig:selector_component_risk_coverage_stroke}
    \end{subfigure}

    \begin{subfigure}[b]{\columnwidth}
        \centering
        \includegraphics[width=0.84\columnwidth]{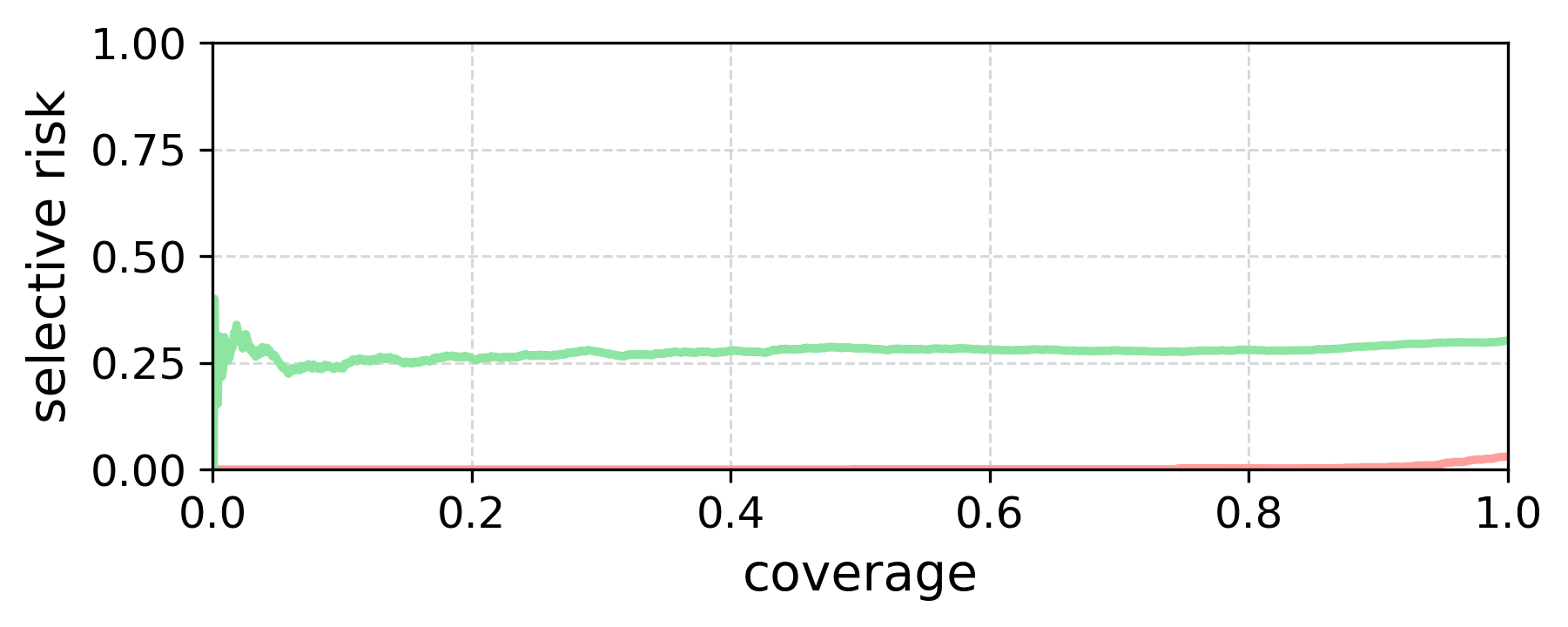}
        \caption{\liver.}
        \label{fig:selector_component_risk_coverage_liver}
    \end{subfigure}

    \begin{subfigure}[b]{\columnwidth}
        \centering
        \includegraphics[width=0.84\columnwidth]{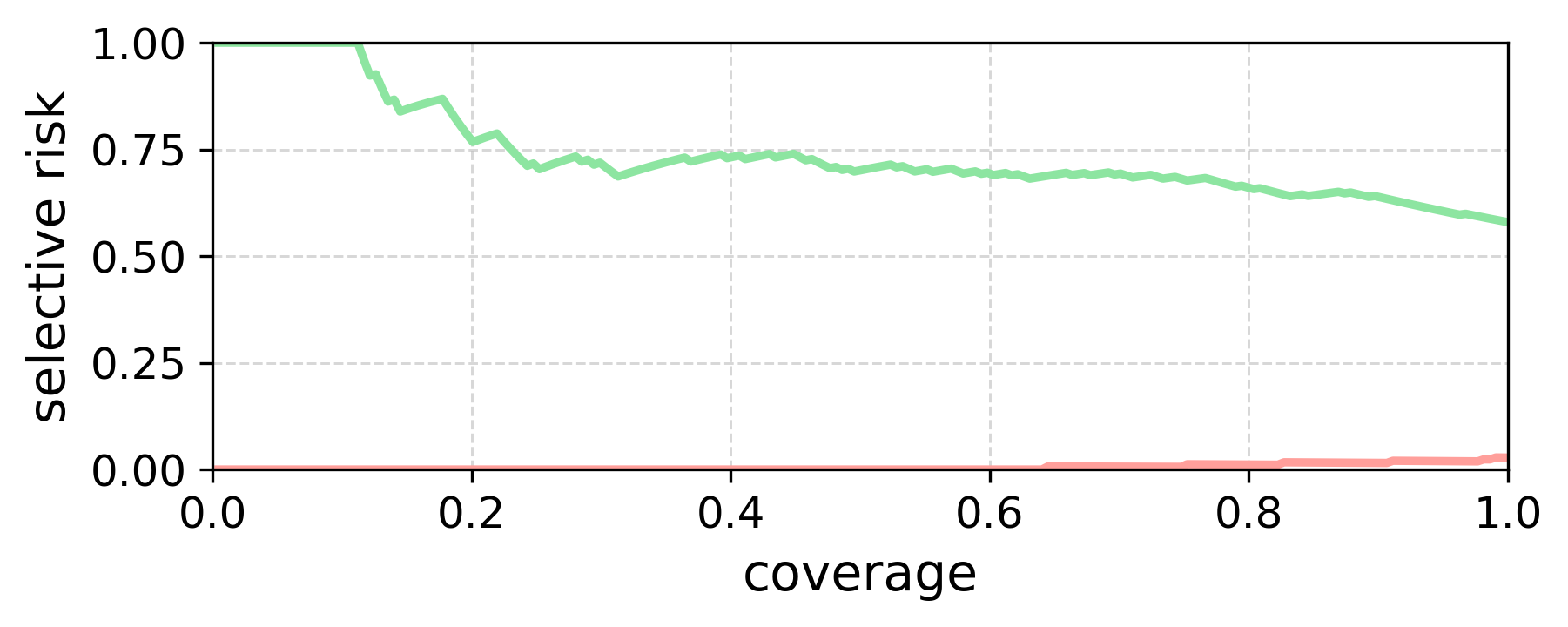}
        \caption{\covid.}
        \label{fig:selector_component_risk_coverage_covid}
    \end{subfigure}

    \caption{
    \rev{Risk--coverage curves of the black-box and enhancer across
    the five datasets. Test instances are progressively retained
    in decreasing order of black-box confidence ($c_i^B$) and
    enhancer neighborhood consistency score ($c_i^R$), respectively.
    Both components are evaluated on the same selector-evaluable
    population.}
    }
    \label{fig:selector_component_risk_coverage}
\end{figure} 
The previous analysis compared the predictive performance
of \method with that of the matched-coverage black-box
baseline at the reference selector configuration.
We now extend this comparison across different coverage
levels to investigate whether the observed predictive
trade-offs persist across different selector thresholds.
To better understand the behavior of the selector, we first
examine the selective-classification performance of its
two predictive components independently.

\paragraph{Selective-classification performance of individual components.}
Figure~\ref{fig:selector_component_risk_coverage} reports
the risk--coverage curves of the black-box and enhancer,
obtained by progressively retaining instances in decreasing
order of black-box confidence ($c_i^B$) and enhancer
neighborhood consistency ($c_i^R$), respectively.
Overall, the black-box exhibits the expected behavior
of a selective classifier, with selective risk generally
increasing as coverage increases. This indicates that
black-box confidence is effective in identifying instances
for which predictions are more likely to be correct.

The enhancer exhibits more heterogeneous behavior across
datasets. On \pima, \diabetes, and \stroke, selective risk
generally increases with coverage, although with different
trends and magnitudes. On \liver, selective risk remains
relatively stable across most coverage levels, suggesting
a limited ability of neighborhood consistency to distinguish
correct from incorrect predictions. An opposite trend is
observed on \covid, where selective risk generally decreases
as coverage increases, indicating that high neighborhood
consistency does not necessarily correspond to correct
predictions.

The black-box achieves lower selective risk across most
coverage levels, with particularly pronounced differences
on \pima, \liver, and \covid. In contrast, the two components
exhibit more comparable behavior on \diabetes and \stroke,
with the enhancer achieving lower selective risk over
some intermediate coverage levels on \diabetes.
These results highlight that the effectiveness of enhancer
neighborhood consistency as a reliability signal varies
substantially across datasets. In particular, consistency
among neighboring predictions does not necessarily imply
their correctness.

These observations are further supported by the AURC
values reported in Figure~\ref{fig:selector_component_aurc}
within Appendix~\ref{sec:app_selector_risk_coverage}.
The black-box achieves a lower AURC across all five
datasets, with particularly pronounced differences on
\pima, \liver, and \covid, while the two components
exhibit more comparable values on \diabetes and \stroke.
However, AURC accounts for both the overall predictive
performance of each component and the effectiveness of
the corresponding score in ranking correct predictions
ahead of incorrect ones. Therefore, the lower AURC
values achieved by the black-box may also reflect its
higher predictive accuracy, rather than solely the
greater informativeness of black-box confidence compared
with enhancer neighborhood consistency score.

Unlike the individual components, the \method selector
does not induce a unique ranking of instances, since
varying its thresholds can affect both the retained
instances and the corresponding predictions.
As discussed in the experimental setting, we therefore
do not compute a conventional risk--coverage curve or
AURC for \method. Instead, we compare its selective risk
with that of the matched-coverage black-box baseline
across different coverage levels.}

\begin{figure}
    \centering
\includegraphics[width=\columnwidth]{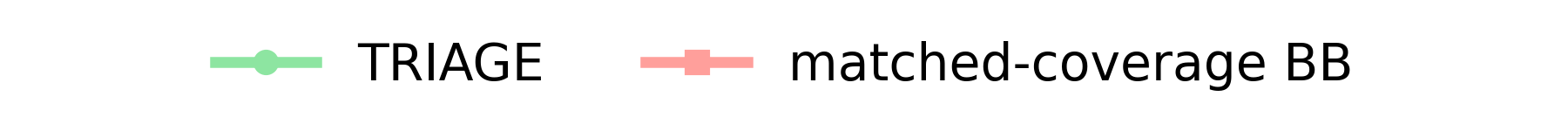}

    \begin{subfigure}[b]{\columnwidth}
        \centering
        \includegraphics[width=0.8\columnwidth]{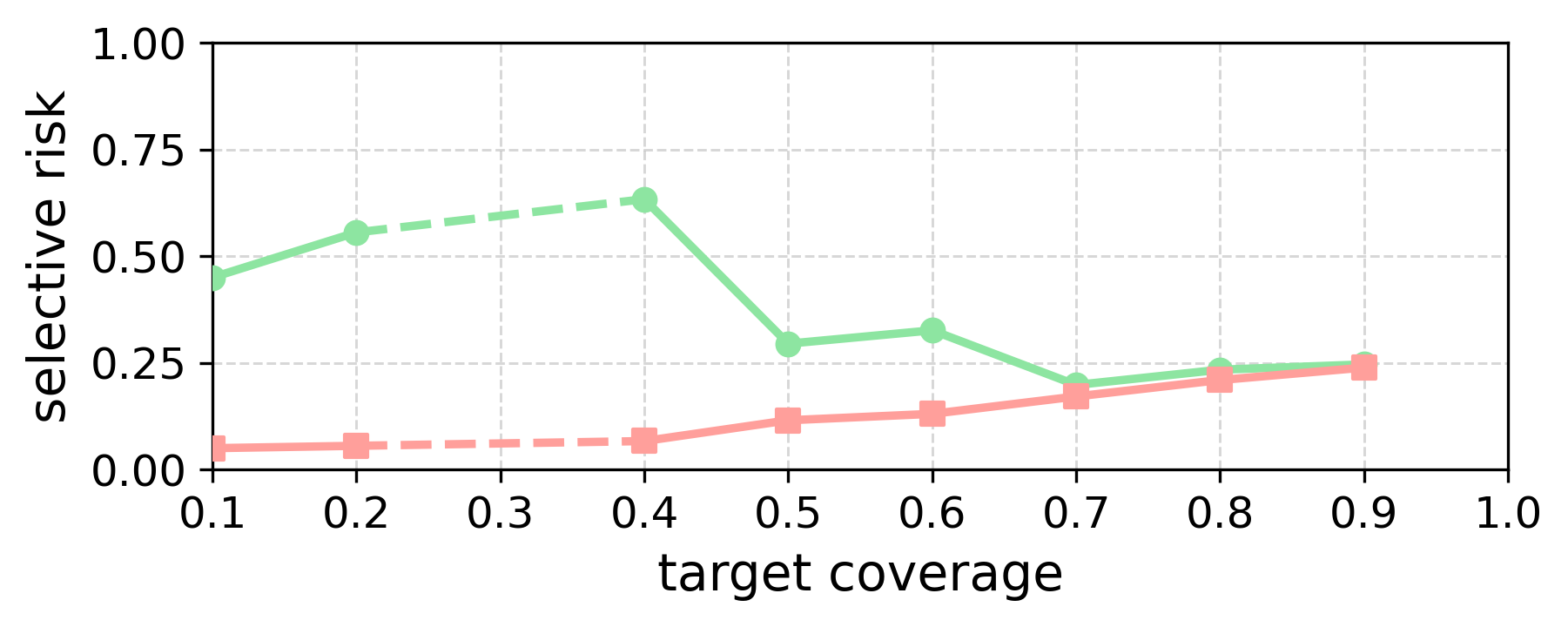}
        \caption{\pima.}
        \label{fig:selector_target_coverage_risk_pima}
    \end{subfigure}

    \begin{subfigure}[b]{\columnwidth}
        \centering
        \includegraphics[width=0.8\columnwidth]{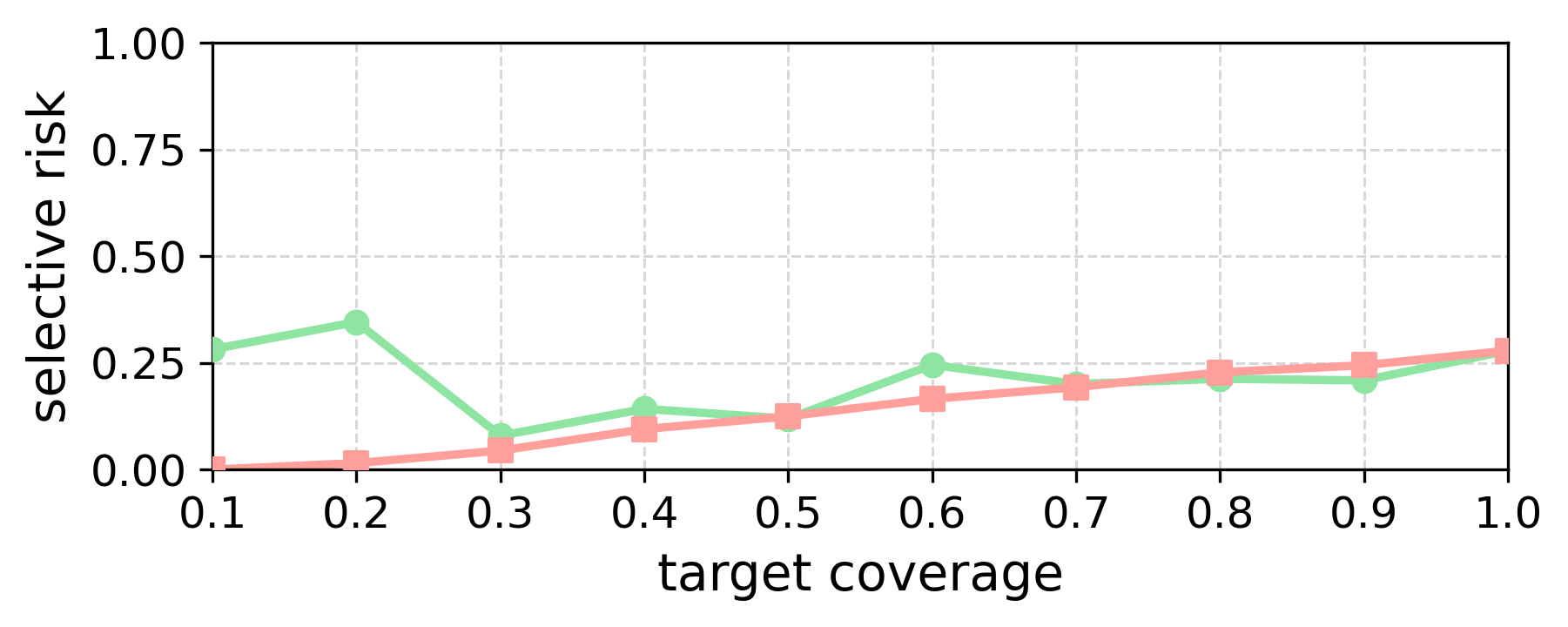}
        \caption{\diabetes.}
        \label{fig:selector_target_coverage_risk_diabetes}
    \end{subfigure}

    \begin{subfigure}[b]{\columnwidth}
        \centering
        \includegraphics[width=0.8\columnwidth]{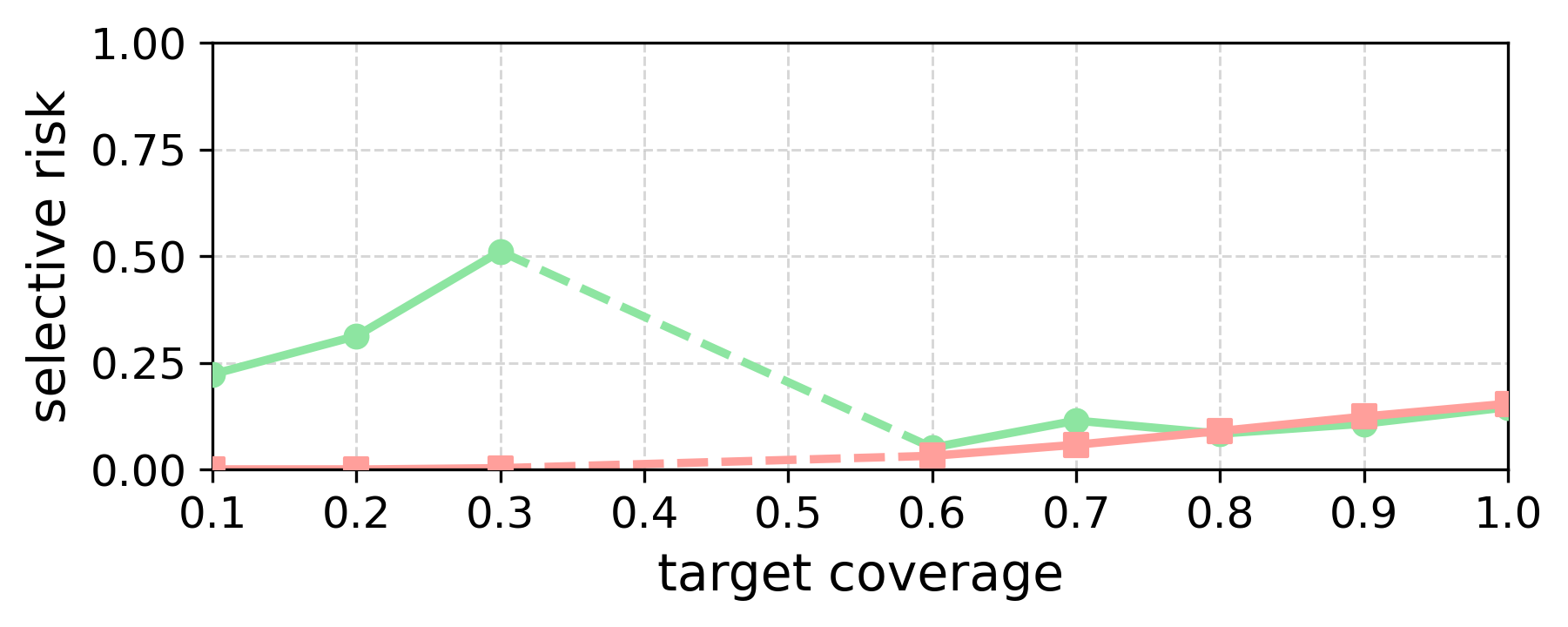}
        \caption{\stroke.}
        \label{fig:selector_target_coverage_risk_stroke}
    \end{subfigure}

    \begin{subfigure}[b]{\columnwidth}
        \centering
        \includegraphics[width=0.8\columnwidth]{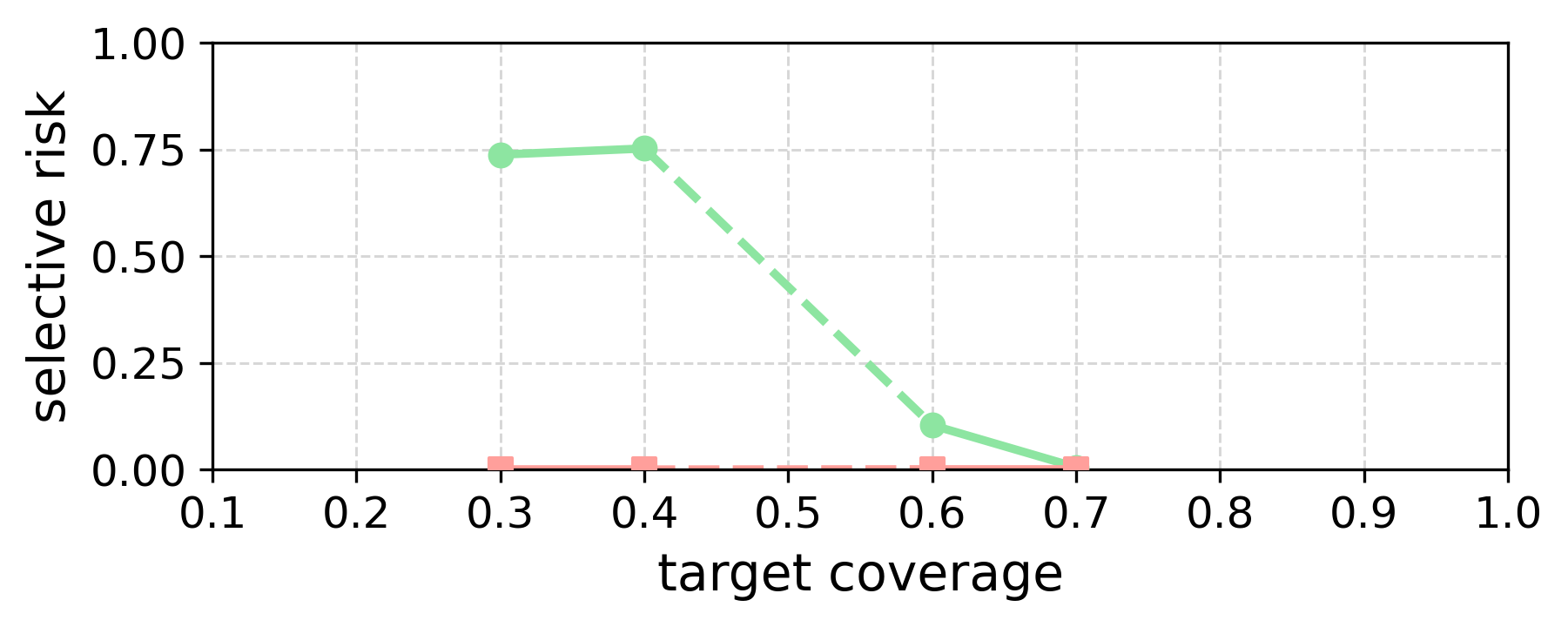}
        \caption{\liver.}
        \label{fig:selector_target_coverage_risk_liver}
    \end{subfigure}

    \begin{subfigure}[b]{\columnwidth}
        \centering
        \includegraphics[width=0.8\columnwidth]{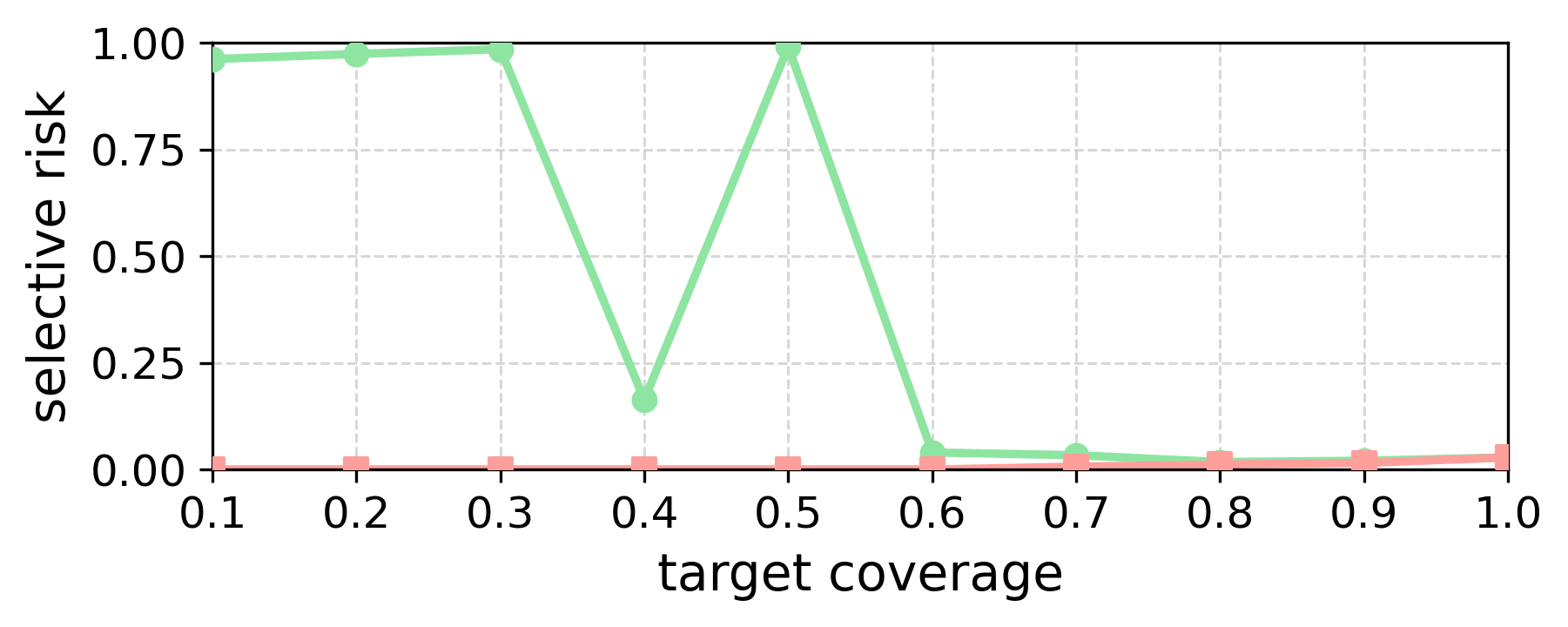}
        \caption{\covid.}
        \label{fig:selector_target_coverage_risk_covid}
    \end{subfigure}

    \caption{
    \rev{Selective risk of \method and the \textit{matched-coverage}
        black-box baseline at predefined target coverage levels.
        Both methods are evaluated at the same actual coverage,
        which may differ from the target by at most $0.05$.
        Solid lines connect consecutive available coverage levels,
        while dashed lines connect points separated by unavailable
        coverage levels.}
    }
    \label{fig:selector_target_coverage_risk}
\end{figure} 
\rev{
\paragraph{Selective risk at matched coverage.}
Figure~\ref{fig:selector_target_coverage_risk}
reports the selective risk of \method and the
matched-coverage black-box baseline at predefined
target coverage levels.

Overall, the matched-coverage black-box baseline achieves
lower selective risk across most of the considered
coverage levels. However, \diabetes and \stroke exhibit
more comparable results, with \method achieving slightly
lower selective risk at some intermediate and high
coverage levels. These findings extend the observations
made at the reference selector configuration, showing
that the predictive contribution of \method depends on
both the dataset and the coverage level.

An important difference between the two approaches
emerges at lower coverage levels. While the selective
risk of the black-box generally decreases as coverage
decreases, the same behavior is not consistently observed
for \method. In particular, on \pima, \liver, and \covid,
some configurations associated with lower coverage
exhibit substantially higher selective risk than
configurations retaining a larger proportion of instances.
This behavior reflects the fact that varying the selector
thresholds affects not only the number of retained
instances but also the contribution of the two predictive
components to the final output.

These results should also be interpreted in light of
the component-level analysis reported in
Figure~\ref{fig:selector_component_risk_coverage}.
In particular, the comparatively high selective risk
of the enhancer on \pima, \liver, and \covid may help
explain the predictive deterioration observed under
some selector configurations.
Consequently, more restrictive selection does not
necessarily translate into lower predictive risk
for the complete selector.}

\paragraph{Effect of selector thresholds on coverage and selective risk.}
\rev{
To further investigate the relationship between the selector
thresholds, abstention, and predictive performance,
Figure~\ref{fig:selector_diagonal_threshold}
within Appendix~\ref{sec:app_selector_risk_coverage}
reports the coverage and selective risk obtained when
$\tau_B$ and $\tau_R$ are increased simultaneously,
while keeping $\tau_{\mathrm{exp}}=0.7$.

Coverage does not decrease monotonically as the thresholds
increase. This behavior is particularly evident on
\diabetes, \stroke, and \covid, where coverage initially
increases before decreasing at higher threshold values.
On \covid, for instance, coverage increases from
approximately $0.44$ to $0.81$ before dropping sharply
when both thresholds reach $1.0$.
On \liver, coverage remains relatively stable across
most threshold values.

The corresponding selective-risk results show that
a reduction in coverage does not necessarily lead to
a reduction in selective risk for \method.
This behavior is particularly evident on \liver and
\covid, where selective risk increases sharply at high
threshold values, despite the reduction in coverage.
Conversely, on \diabetes and \stroke, \method achieves
slightly lower selective risk than the matched-coverage
black-box baseline for several intermediate threshold
values. On \pima, the black-box baseline consistently
achieves lower selective risk.

These observations reflect the nature of the rule-based
selector policy, in which increasing a threshold may
resolve conflicting evidence by favoring one predictive
component over the other, rather than necessarily
inducing abstention. Consequently, varying the thresholds
affects not only the proportion of retained instances,
but also the subset of instances retained and the
predictions returned by the selector.
This further illustrates why varying the selector
thresholds does not produce a conventional risk--coverage
curve for \method.
}

\subsubsection{Selector branch analysis}
\label{sec:res_branch_analysis}
\begin{figure*}
    \centering

    \begin{subfigure}{\textwidth}
        \centering
        \includegraphics[width=0.67\textwidth]{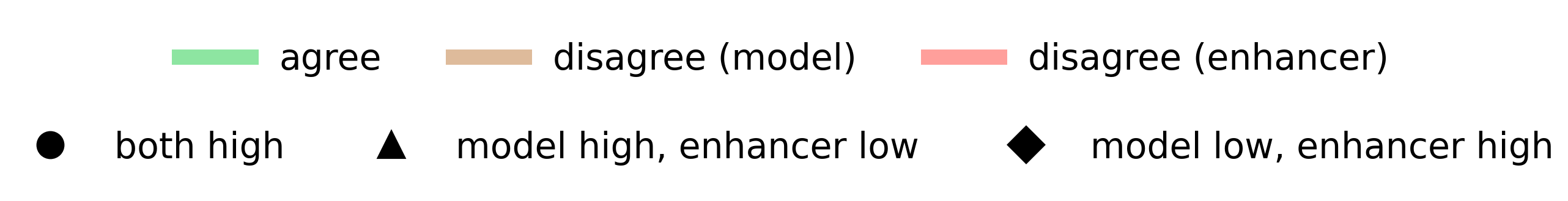}
    \end{subfigure}

    \begin{subfigure}{\textwidth}
        \centering
        \includegraphics[width=0.67\textwidth]{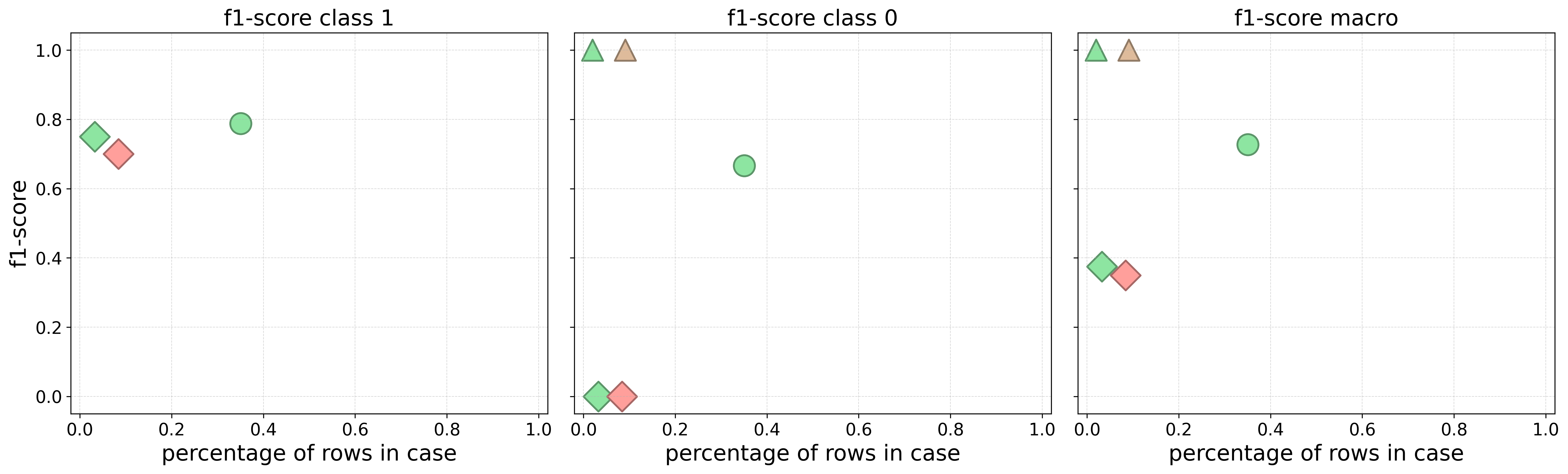}
        \caption{\pima}
    \end{subfigure}

    \begin{subfigure}{\textwidth}
        \centering
        \includegraphics[width=0.67\textwidth]{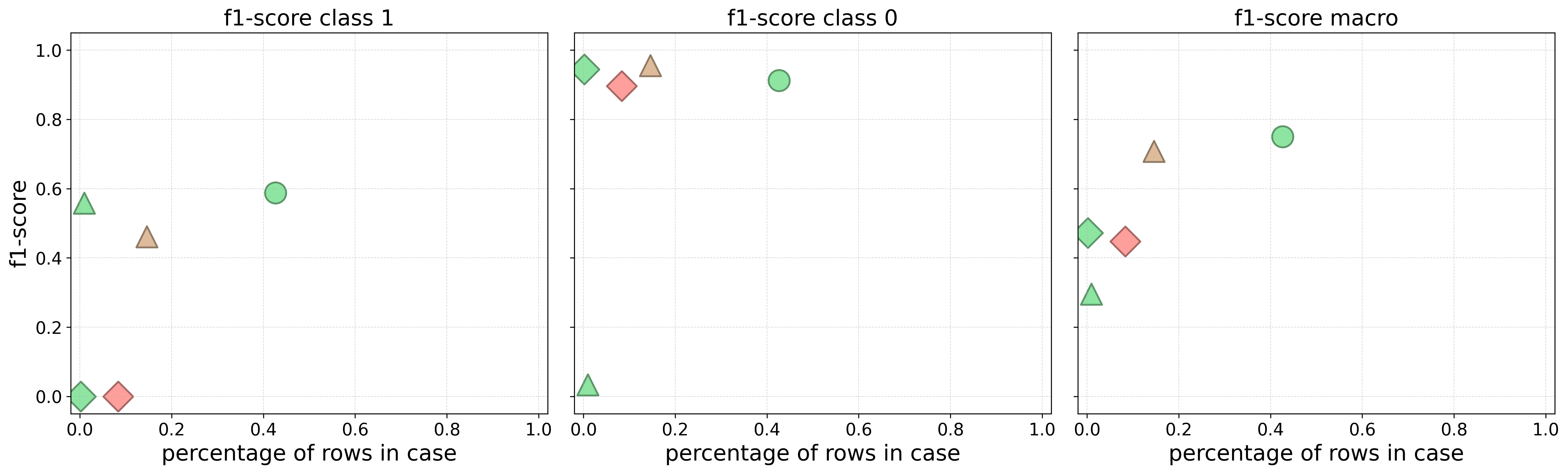}
        \caption{\diabetes}
    \end{subfigure}

    \begin{subfigure}{\textwidth}
        \centering
        \includegraphics[width=0.67\textwidth]{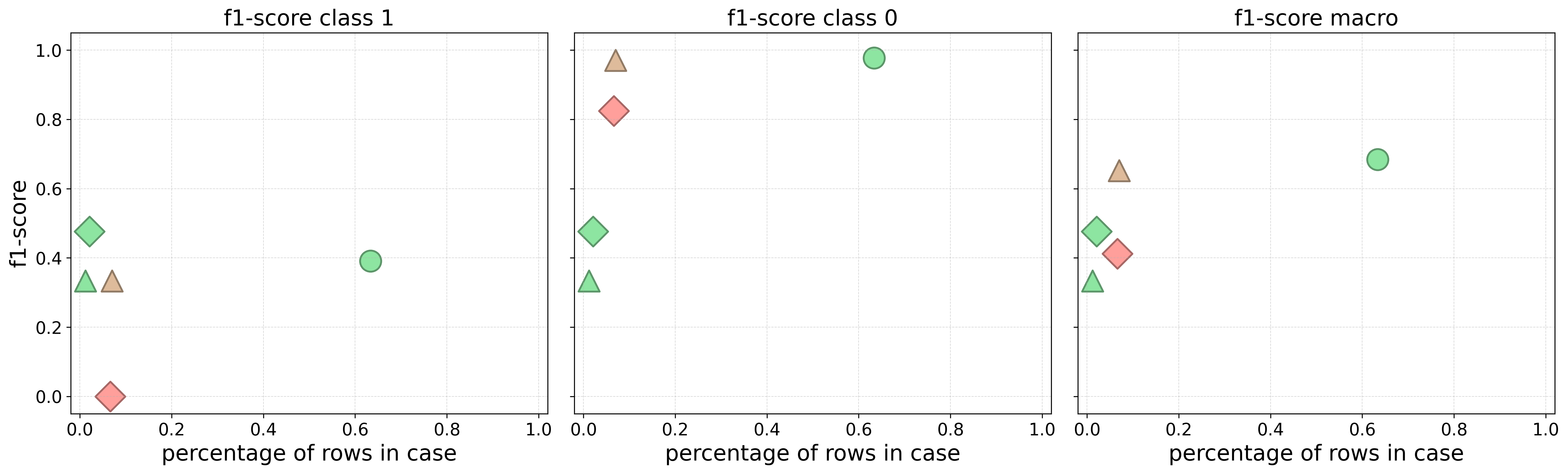}
        \caption{\stroke}
    \end{subfigure}

    \begin{subfigure}{\textwidth}
        \centering
        \includegraphics[width=0.67\textwidth]{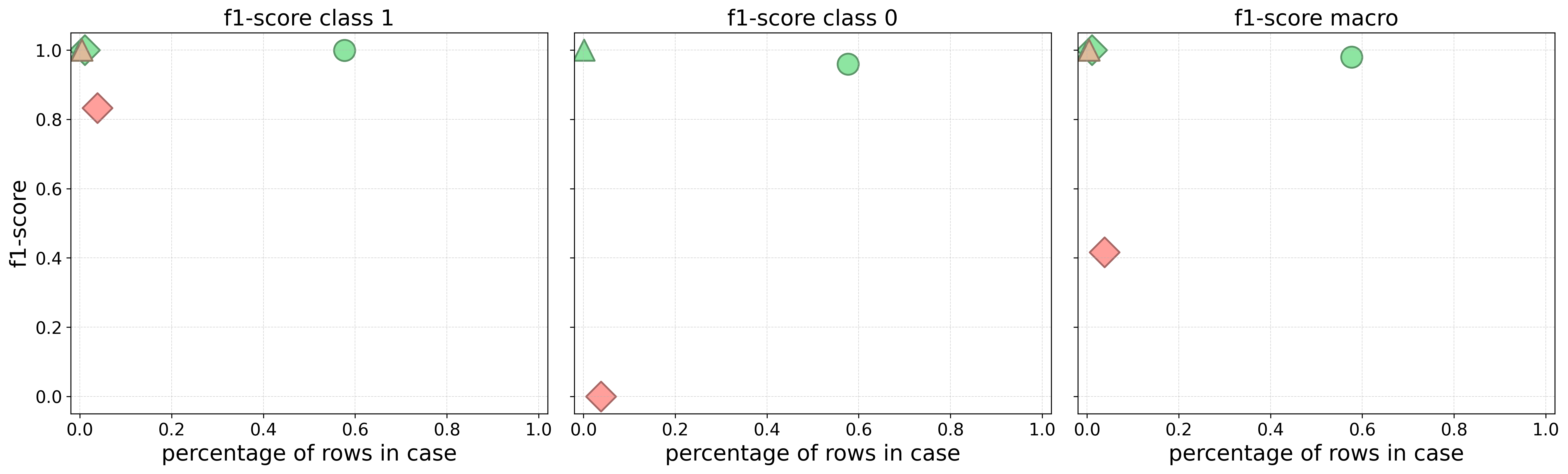}
        \caption{\liver}
    \end{subfigure}

    \begin{subfigure}{\textwidth}
        \centering
        \includegraphics[width=0.67\textwidth]{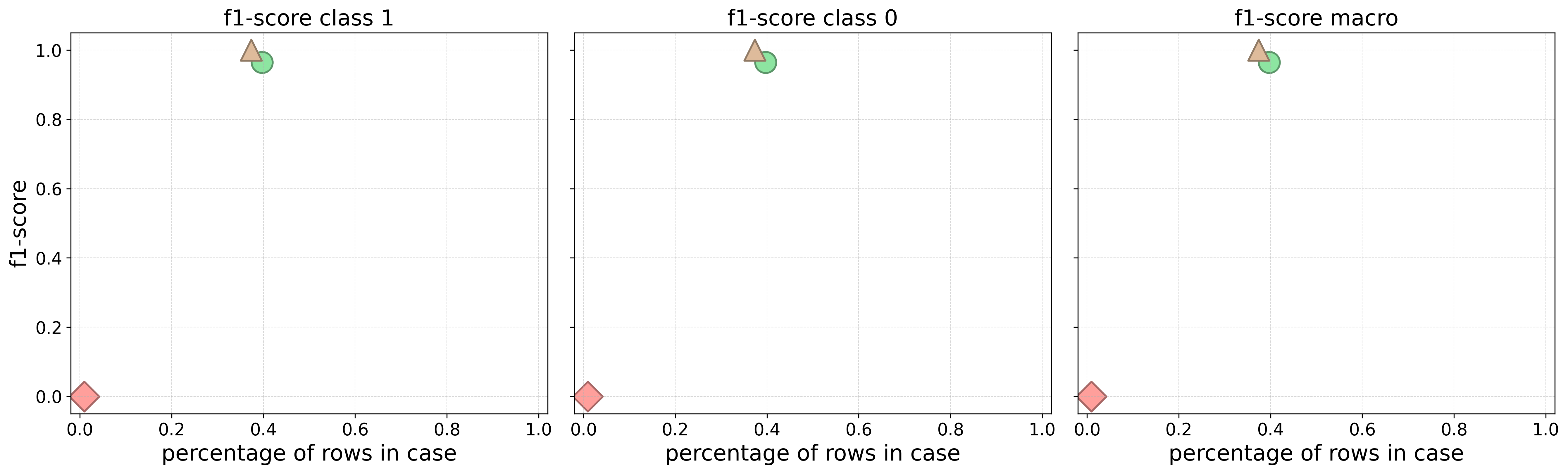}
        \caption{\covid}
    \end{subfigure}

    \caption{
        Breakdown of the selector branches across datasets and evaluation metrics (\(f1_0\), \(f1_1\), and \(f1_M\)). 
        Each point represents one selector case, where the x-axis reports the percentage of instances assigned to that branch and the y-axis reports the corresponding metric value. 
        Point colors identify the final decision type, while point shapes encode the confidence configuration of the black-box and enhancer components.
        }
    \label{fig:selector_case_scatter_all}
\end{figure*}

A complementary perspective on the selector behavior in \method is provided by Figure~\ref{fig:selector_case_scatter_all}, which reports, for each dataset and for \(f1_0\), \(f1_1\), and \(f1_M\), a breakdown of the selector branches. In these plots, each point corresponds to one specific selector case. The x-axis represents the percentage of instances falling into that case, while the y-axis reports the corresponding metric value. The point color identifies the type of final decision, namely \emph{agreement} between black-box and enhancer, \emph{disagreement with black-box} output, or \emph{disagreement with enhancer} output. 


 The point shape encodes the confidence configuration of the two components, distinguishing whether both are confident, both are uncertain, or only one of them is confident. This representation makes it possible to visually assess the contribution of each selector branch to the final performance. 

In particular, the cases located on the right side of the plots correspond to selector branches associated with a larger portion of the data and therefore having a stronger impact on the final metrics. Ideally, if the selector operated under perfect conditions, the behavior of \method would be dominated by the branch corresponding to agreement between the black-box and the enhancer, with both confidence values above threshold (green circles). In this scenario, these points would appear in the upper-right region of the plots, indicating both high predictive performance and a large fraction of covered instances. Clearly, these cases represent the most reliable operating condition of \method, since both predictive components independently support the same decision with high confidence.

However, this ideal scenario is not observed across the considered datasets. \rev{ This behavior is expected and coherent with the existing literature on highly imbalanced medical datasets, where obtaining high predictive performance on the disease class is particularly challenging, especially when the disease class is also the minority class, such as in \pima, \diabetes and \stroke. } Therefore, the figure provides an intuitive view of how the final behavior of the \method emerges from the interaction between agreement, disagreement, abstention, and confidence patterns across the different selector branches. As the ideal operating condition does not dominate the considered healthcare datasets, this analysis becomes particularly relevant, since it allows us to study how \method behaves under realistic and challenging conditions.
Analyzing the plots, it is clear that for most datasets, the selector branches are distributed over relatively small percentages of instances, suggesting that the final performance is shaped by a uniform combination of multiple cases rather than by the dominance of a single branch. 
An exception is observed for \covid, where, in addition to the agreement and both-high branch, the disagreement branch, in which the selector outputs the black-box prediction under high black-box confidence and low enhancer neighborhood consistency score (bronze triangle), also accounts for a substantial portion of the data and is associated with high metric values. Therefore, the selector benefits from strong agreement cases and confident disagreement cases in which the black-box output remains reliable.

The behavior associated with the bronze triangles, already discussed for \covid, is also visible, although with lower percentages, in \pima and \diabetes. In these datasets, a small fraction of instances falls into disagreement conditions where the black-box model remains confident while the enhancer is uncertain, and these cases are associated with high F-1 values. This result suggests that the selector benefits from relying on the black-box prediction when enhancer neighborhood consistency score is low, allowing the system to preserve strong predictive performance even under disagreement conditions.

\begin{figure}
    \centering

\includegraphics[width=0.85\columnwidth]{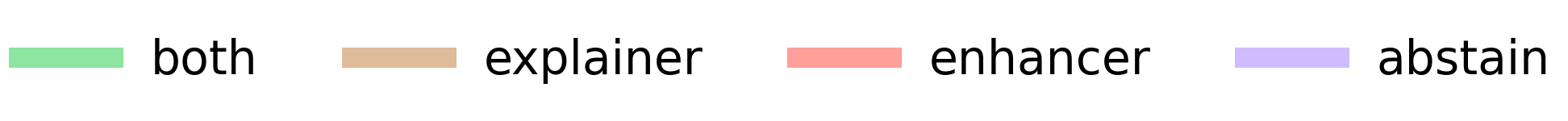}

\includegraphics[width=0.85\columnwidth]{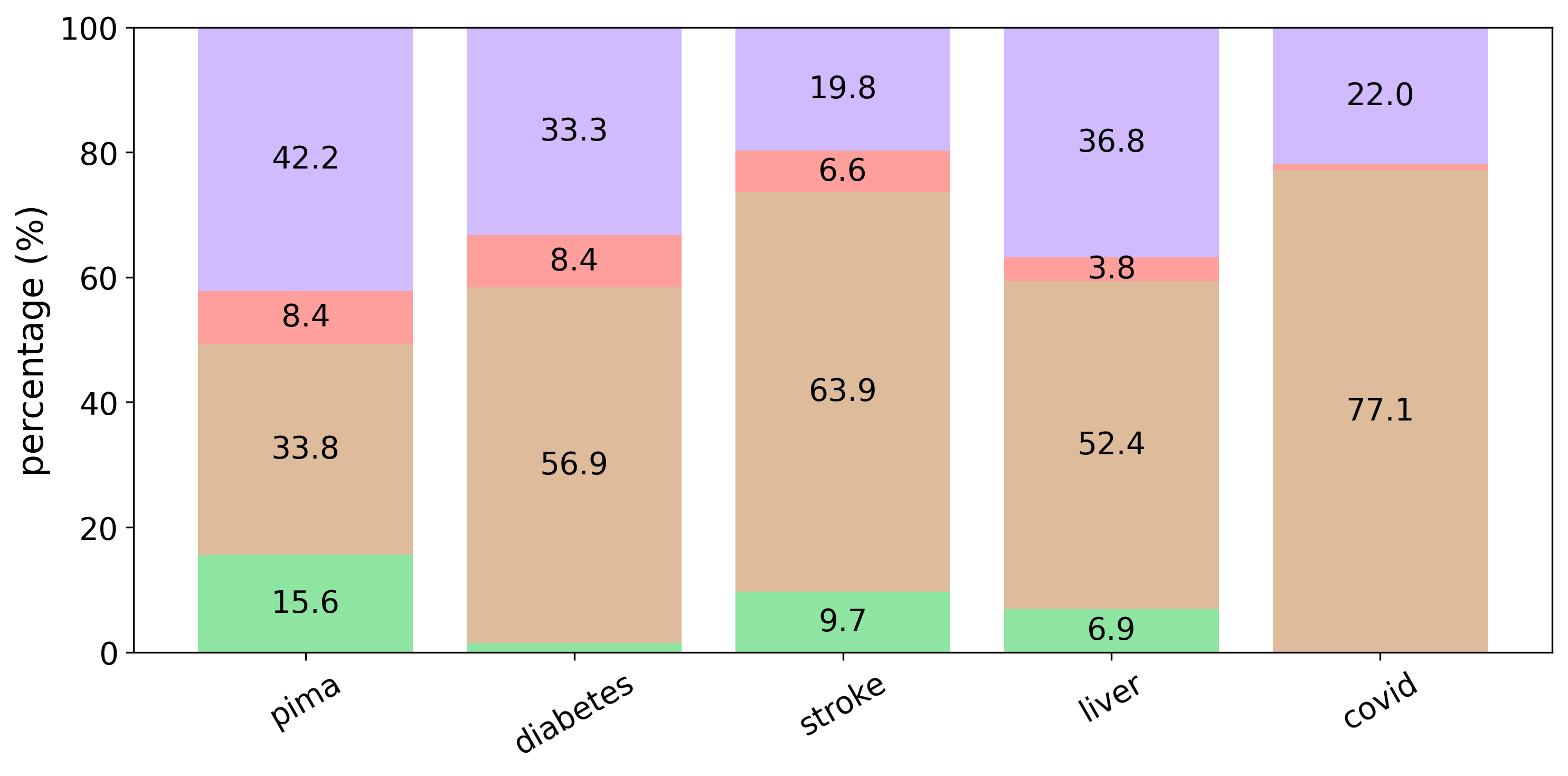}

    \caption{Distribution of explanation usage across datasets. The stacked bars show the percentage of cases in which both explanations, only the explainer, only the enhancer, or no explanation are used.}
    \label{fig:selector_explanation_usage}
\end{figure} 
\subsubsection{Explanation usage across selector outcomes}

After the analysis on the predictive performance of the selector, we evaluated the explanations. Figure~\ref{fig:selector_explanation_usage} reports, for each dataset, how the selector distributes the final explanation outputs across four possible cases: \emph{both}, when both the local explainer and the enhancer explanation are shown; \emph{explainer}, when only the local explainer is returned; \emph{enhancer}, when only the enhancer explanation is provided; and \emph{abstain}, when no explanation is returned because the selector abstains. This figure is useful to understand not only how often the selector returns a prediction, but also how rich the associated explanations feedback is. In particular, it highlights whether \method tends to privilege conservative outputs based on the trusted local explainer, richer outputs combining both explanation sources, or full suppression of the explanation in uncertain cases.

The figure clearly shows that, across all datasets, the most common outcome corresponds to the use of the post-hoc, feature importance explainer alone. This is particularly evident for \covid, where the selector relies almost exclusively on the explainer-only case (\(77.1\%\)), with no instances in which both explanations are simultaneously shown. A similar pattern is observed for \stroke (\(63.9\%\)), \diabetes (\(56.9\%\)), and \liver (\(52.4\%\)). Even on \pima, where the distribution is more balanced, the explainer-only case remains the largest non-abstention category (\(33.8\%\)). This behavior is coherent with the design of the selector in \method, which adopts a conservative strategy for the explanations, favoring the local black-box explainer whenever the enhancer is not sufficiently supported by confidence or agreement signals. This pattern is particularly strong in \covid, where the enhancer is rarely considered reliable enough to be selected as the final explanation source. 

Following this line of reasoning, the plot shows that the simultaneous use of both explanations, although less frequent, remains non-negligible for some datasets. In particular, this behavior is most evident on \pima (\(15.6\%\)) and \stroke (\(9.7\%\)), followed by \liver (\(6.9\%\)) and \diabetes (\(1.5\%\)). By contrast, on \covid the selector never returns both explanations together. This behavior is coherent with the conservative design of \method, which prioritizes reliable operating conditions before exposing the enhancer explanations. At the same time, these results show that \method is still able to benefit from the enhancer explanations on a non-negligible fraction of instances when the confidence and agreement conditions are sufficiently strong.

As expected, the enhancer-only case is rare across datasets, ranging from \(0.9\%\) on \covid to \(8.4\%\) on both \pima and \diabetes. This suggests that situations in which the selector trusts the enhancer while suppressing the local explainer are uncommon. The selector rarely privileges the enhancer as the sole explanation source, reinforcing the role of the local explainer as the main explanation strategy of \method.

Finally, the abstention rates is substantial in several datasets, especially on \pima (\(42.2\%\)), \liver (\(36.8\%\)), and \diabetes (\(33.3\%\)). Lower abstention values are observed on \covid (\(22.0\%\)) and on \stroke (\(19.8\%\)). Also in this case, these values are coherent with the selector design of \method: when the available evidence is insufficient or conflicting, explanatory content is suppressed.

As a reminder, Table~\ref{tab:selector_policy} reports the rule-based policy adopted by the selector. From the policy alone, one could expect the black-box-only and full-output branches to have comparable opportunities to occur, since both correspond to three possible cases. However, the experimental results show a different behavior: the selector most often relies on the local explainer alone, exposes both explanations only in a smaller subset of highly reliable cases, and only rarely returns the enhancer explanation alone. This suggests that, in practice, the enhancer is often not sufficiently confident or sufficiently aligned to be selected by the policy and is frequently filtered out by the selector. Further discussion is provided in Section~\ref{sec:discussion}.

\subsection{Selector sensitivity and ablation analysis}
\label{sec:res_selector_sensitivity}
\begin{figure*}[pos=t]
    \centering

\begin{minipage}{\textwidth}
        \centering
        \includegraphics[width=0.55\linewidth]{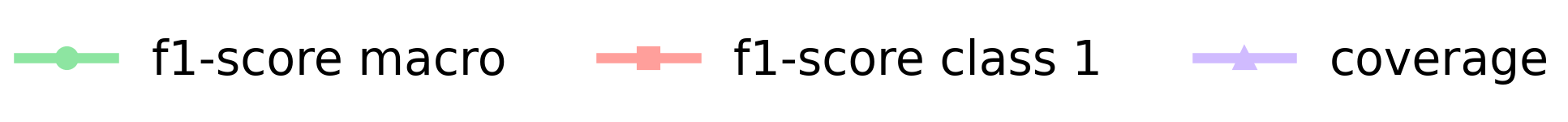}
    \end{minipage}

\begin{minipage}{0.48\textwidth}
        \centering
        \includegraphics[width=0.96\linewidth]{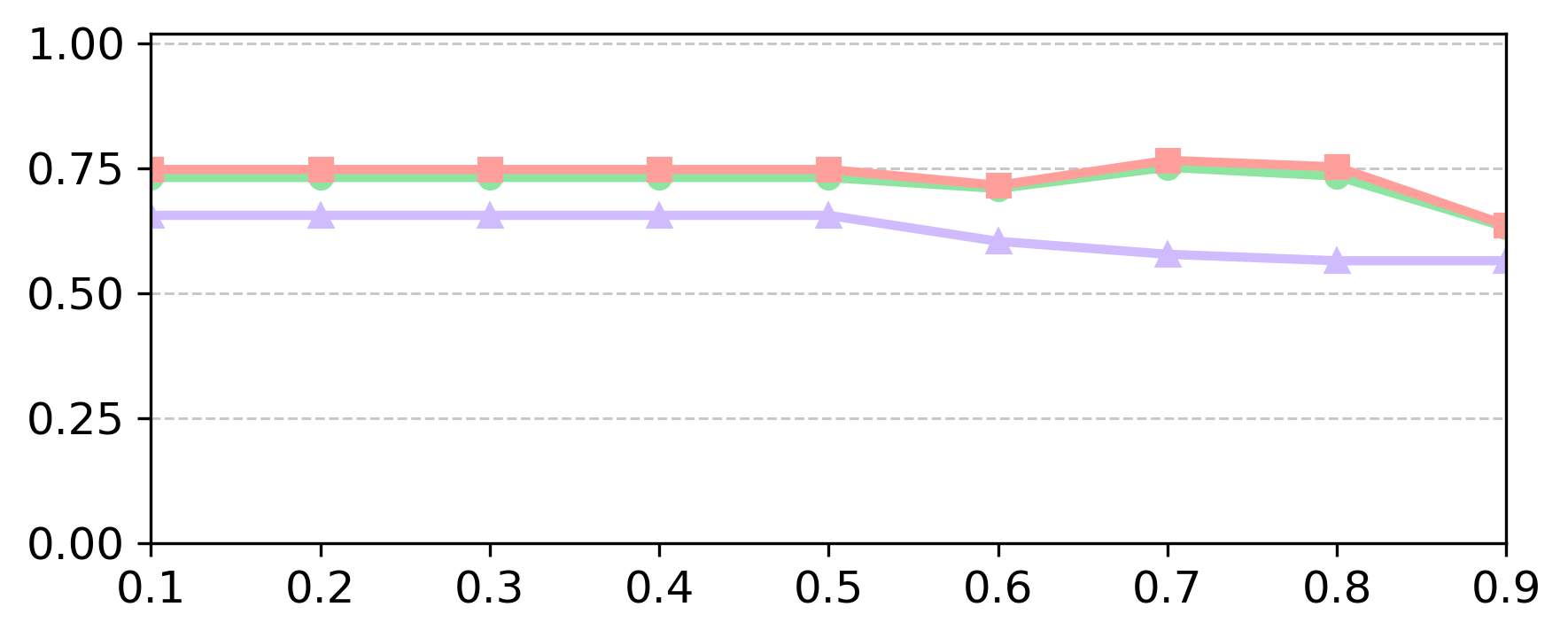}
        \subcaption{\pima: varying \(\tau_{B}\).}
        \label{fig:sens_pima_model}
    \end{minipage}
\begin{minipage}{0.48\textwidth}
        \centering
        \includegraphics[width=0.96\linewidth]{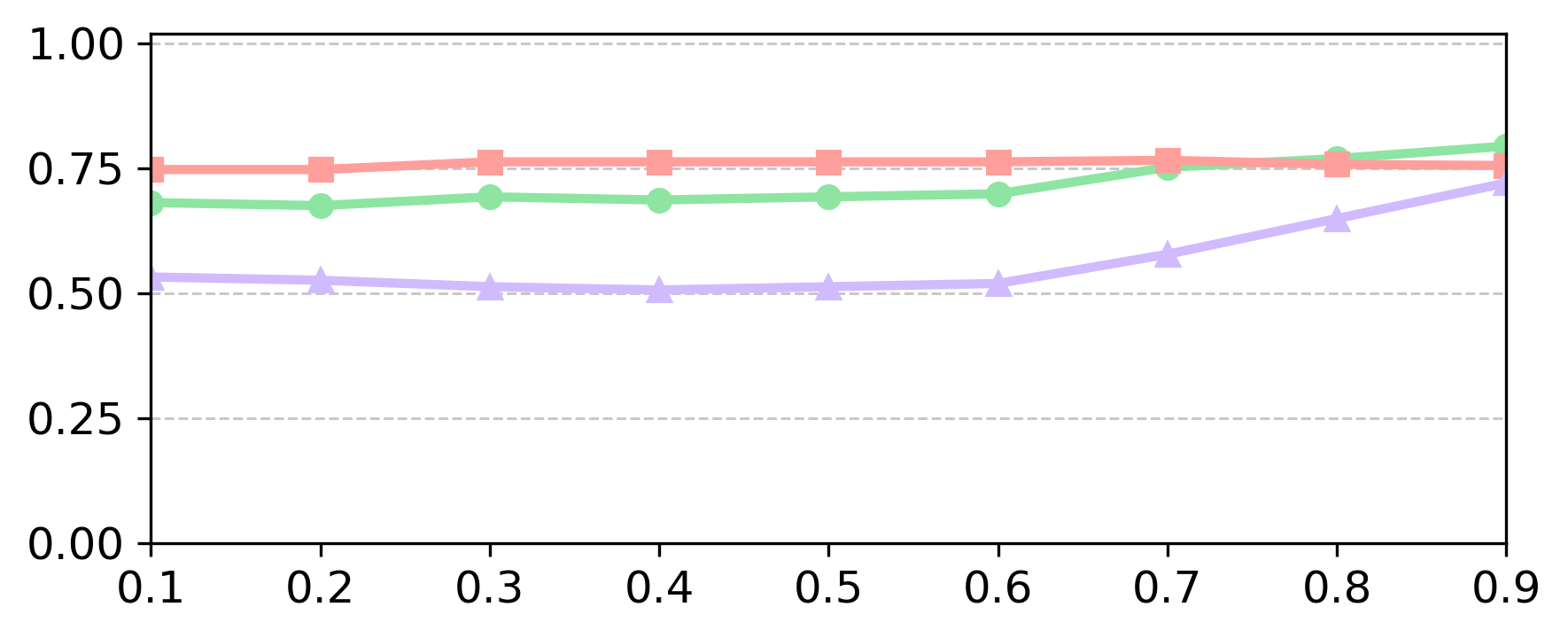}
        \subcaption{\pima: varying \(\tau_{R}\).}
        \label{fig:sens_pima_enhancer}
    \end{minipage}

\begin{minipage}{0.48\textwidth}
        \centering
        \includegraphics[width=0.96\linewidth]{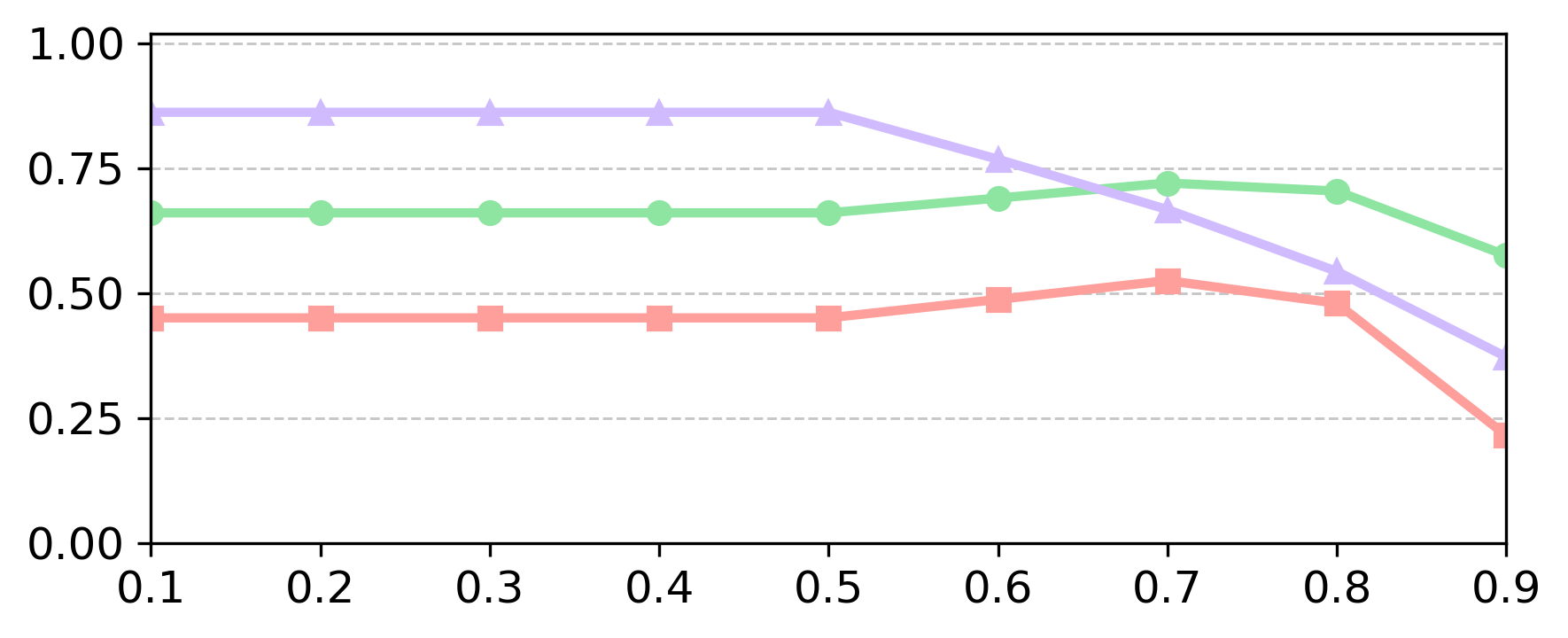}
        \subcaption{\diabetes: varying \(\tau_{B}\).}
        \label{fig:sens_diabetes_model}
    \end{minipage}
\begin{minipage}{0.48\textwidth}
        \centering
        \includegraphics[width=0.96\linewidth]{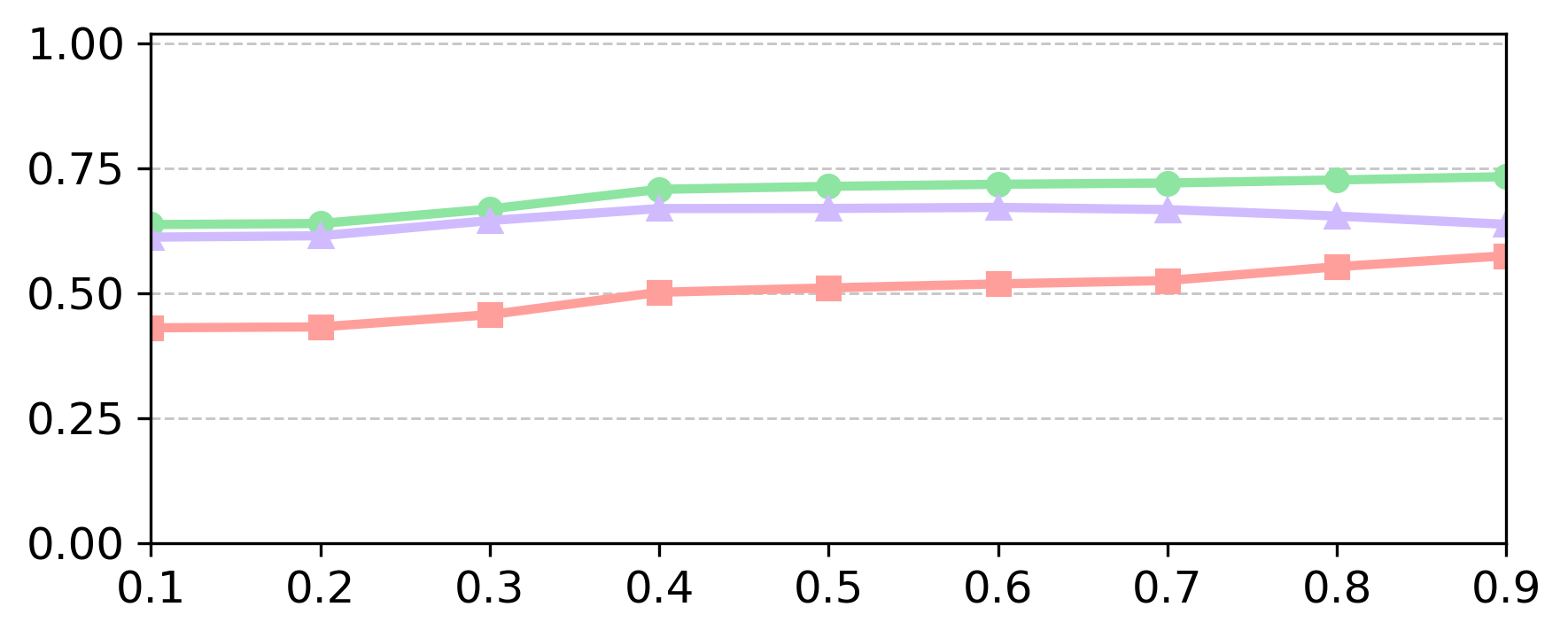}
        \subcaption{\diabetes: varying \(\tau_{R}\).}
        \label{fig:sens_diabetes_enhancer}
    \end{minipage}

\begin{minipage}{0.48\textwidth}
        \centering
        \includegraphics[width=0.96\linewidth]{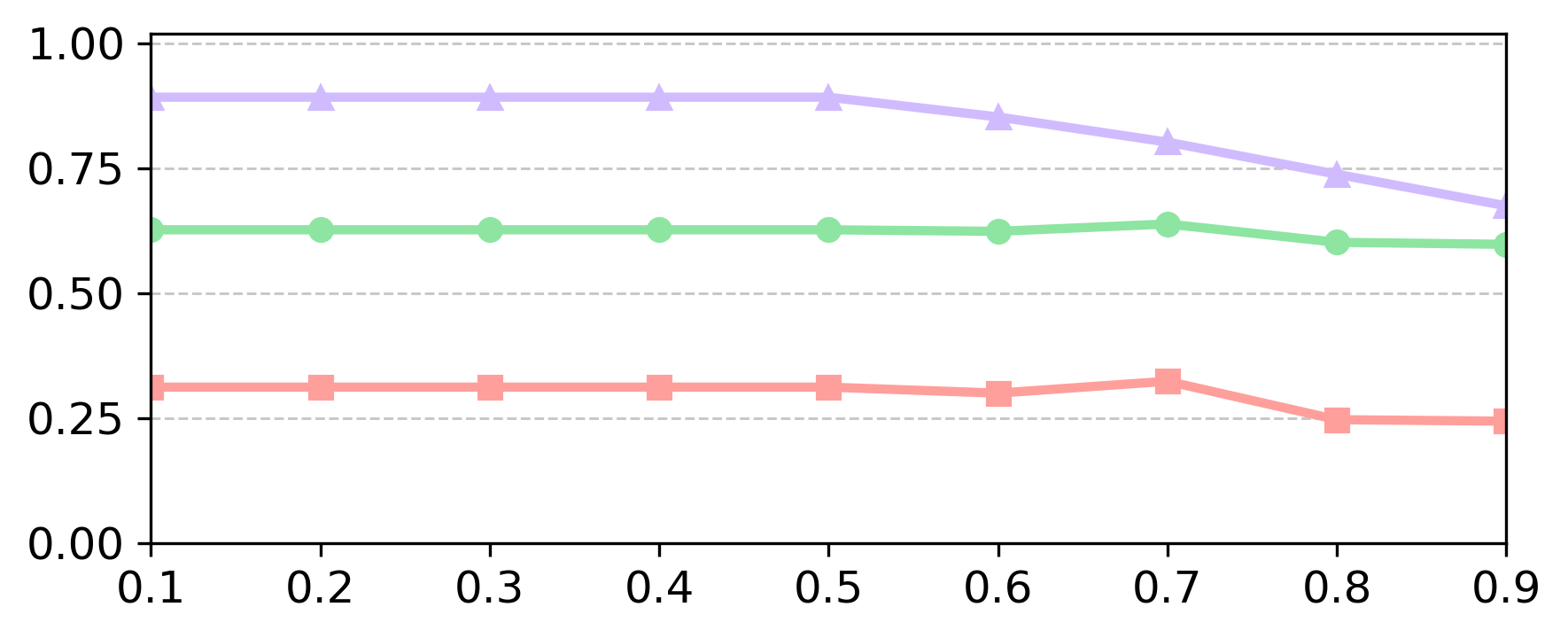}
        \subcaption{\stroke: varying \(\tau_{B}\).}
        \label{fig:sens_stroke_model}
    \end{minipage}
\begin{minipage}{0.48\textwidth}
        \centering
        \includegraphics[width=0.96\linewidth]{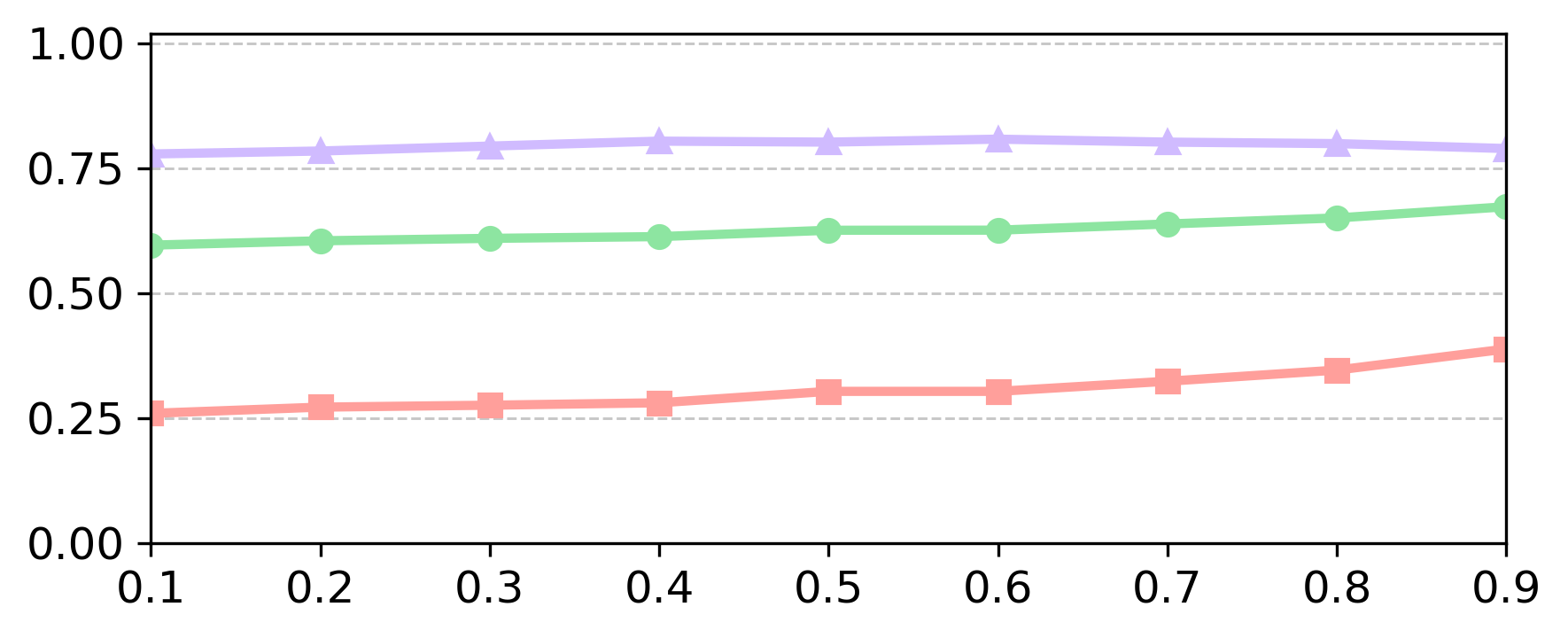}
        \subcaption{\stroke: varying \(\tau_{R}\).}
        \label{fig:sens_stroke_enhancer}
    \end{minipage}

\begin{minipage}{0.48\textwidth}
        \centering
        \includegraphics[width=0.96\linewidth]{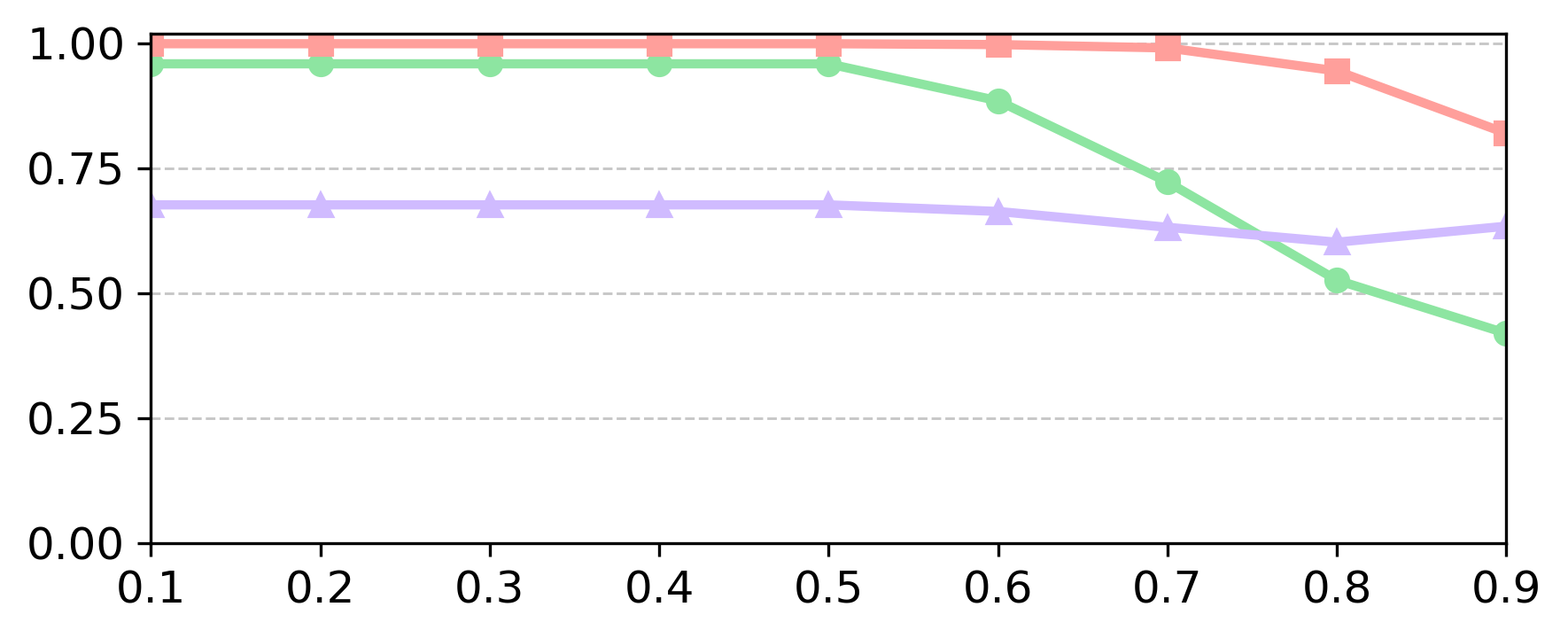}
        \subcaption{\liver: varying \(\tau_{B}\).}
        \label{fig:sens_liver_model}
    \end{minipage}
\begin{minipage}{0.48\textwidth}
        \centering
        \includegraphics[width=0.96\linewidth]{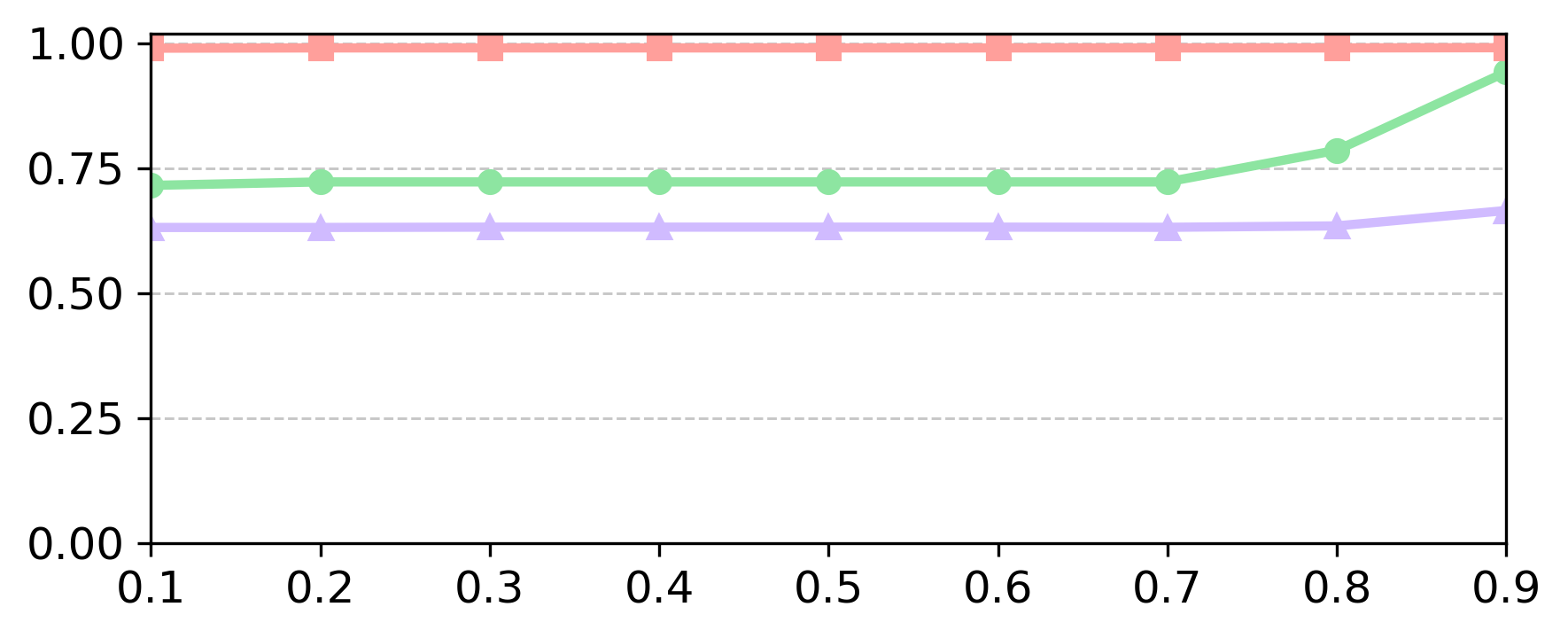}
        \subcaption{\liver: varying \(\tau_{R}\).}
        \label{fig:sens_liver_enhancer}
    \end{minipage}

\begin{minipage}{0.48\textwidth}
        \centering
        \includegraphics[width=0.96\linewidth]{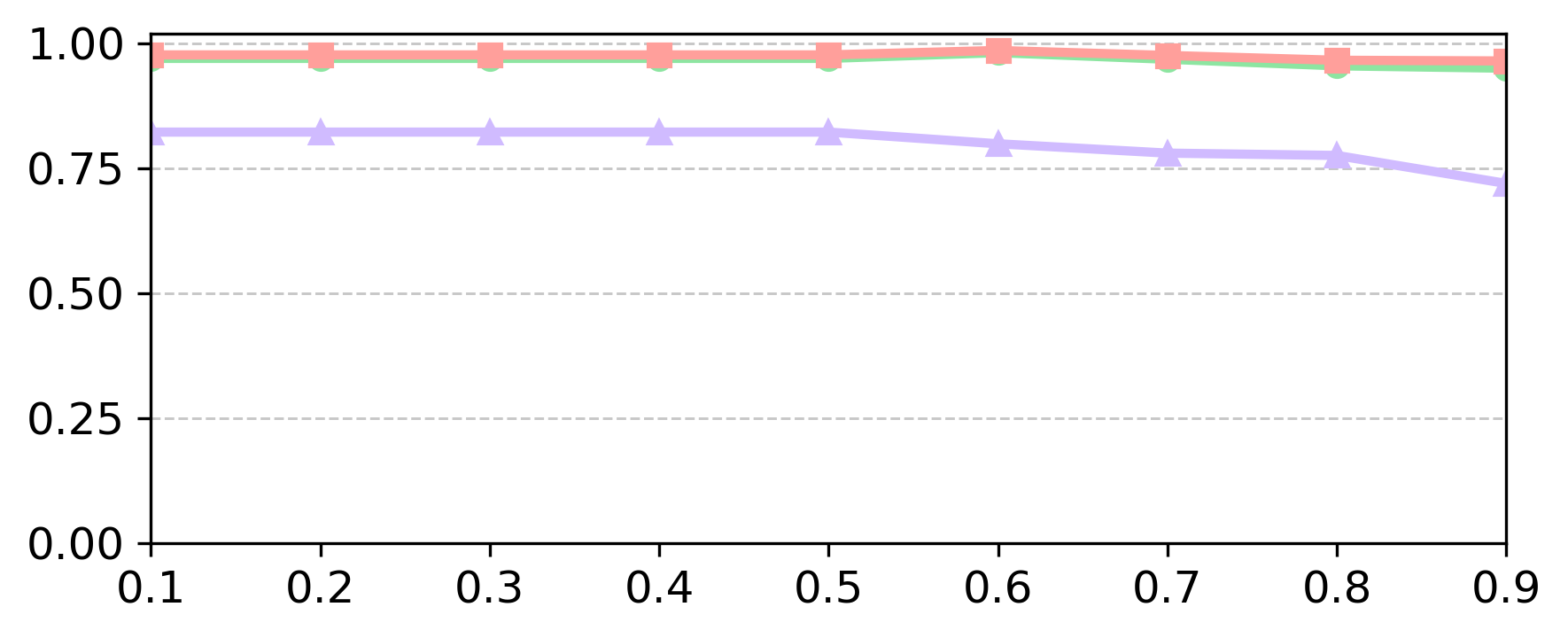}
        \subcaption{\covid: varying \(\tau_{B}\).}
        \label{fig:sens_covid_model}
    \end{minipage}
\begin{minipage}{0.48\textwidth}
        \centering
        \includegraphics[width=0.96\linewidth]{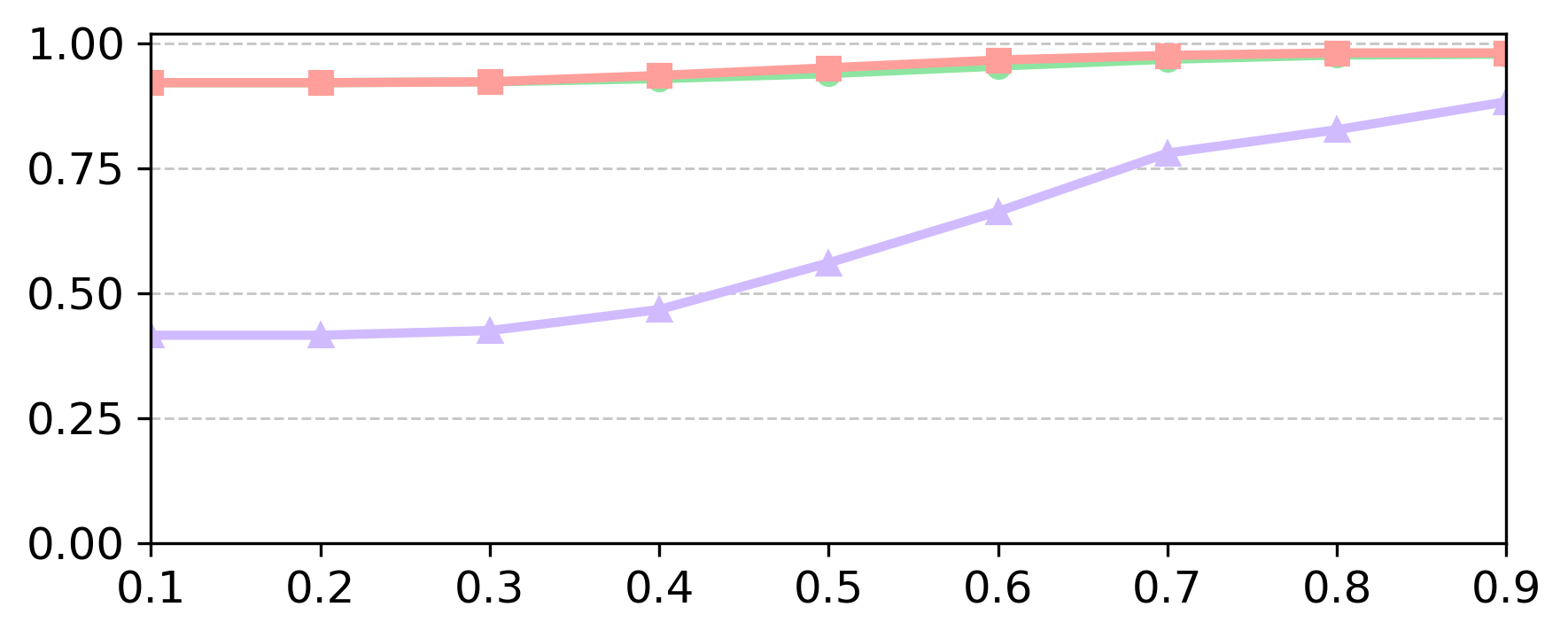}
        \subcaption{\covid: varying \(\tau_{R}\).}
        \label{fig:sens_covid_enhancer}
    \end{minipage}

    \caption{
        Selector sensitivity analysis with respect to the black-box confidence threshold \(\tau_{B}\) and enhancer neighborhood consistency threshold \(\tau_{R}\).
        For each dataset, one threshold is varied while the remaining selector thresholds are fixed to the baseline value \(0.7\).
        Sensitivity to the explanation-agreement threshold \(\tau_{\mathrm{exp}}\) is reported in the Appendix.
    }
    \label{fig:selector_sensitivity_conf}
\end{figure*} 
\begin{figure}
    \centering
\includegraphics[width=0.85\columnwidth]{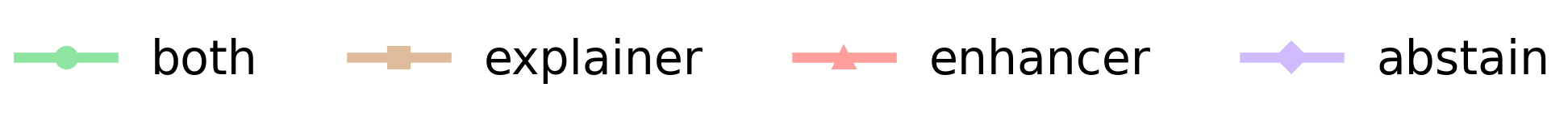}
    
    \begin{subfigure}[b]{\columnwidth}
        \centering
        \includegraphics[width=0.85\columnwidth]{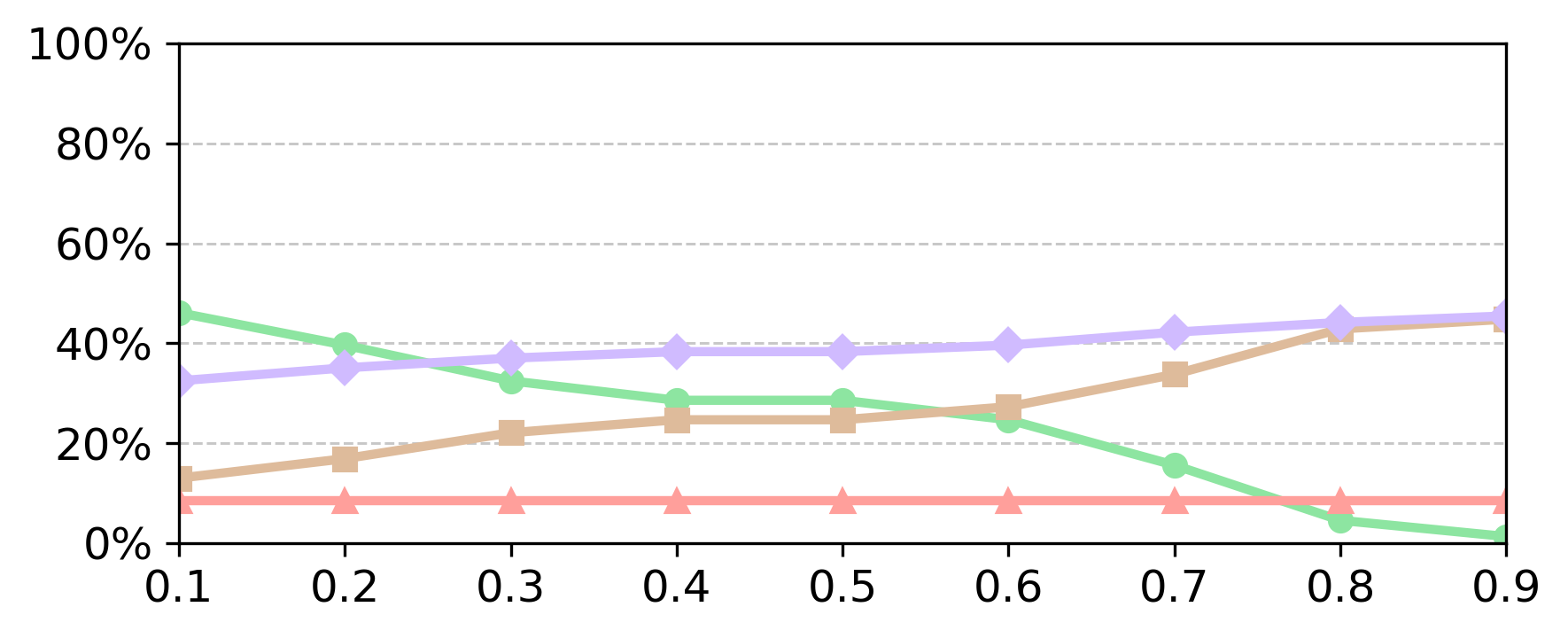}
        \caption{\pima: varying $\tau_{\mathrm{exp}}$.}
        \label{fig:sens_exp_usage_pima}
    \end{subfigure}

    \begin{subfigure}[b]{\columnwidth}
        \centering
        \includegraphics[width=0.85\columnwidth]{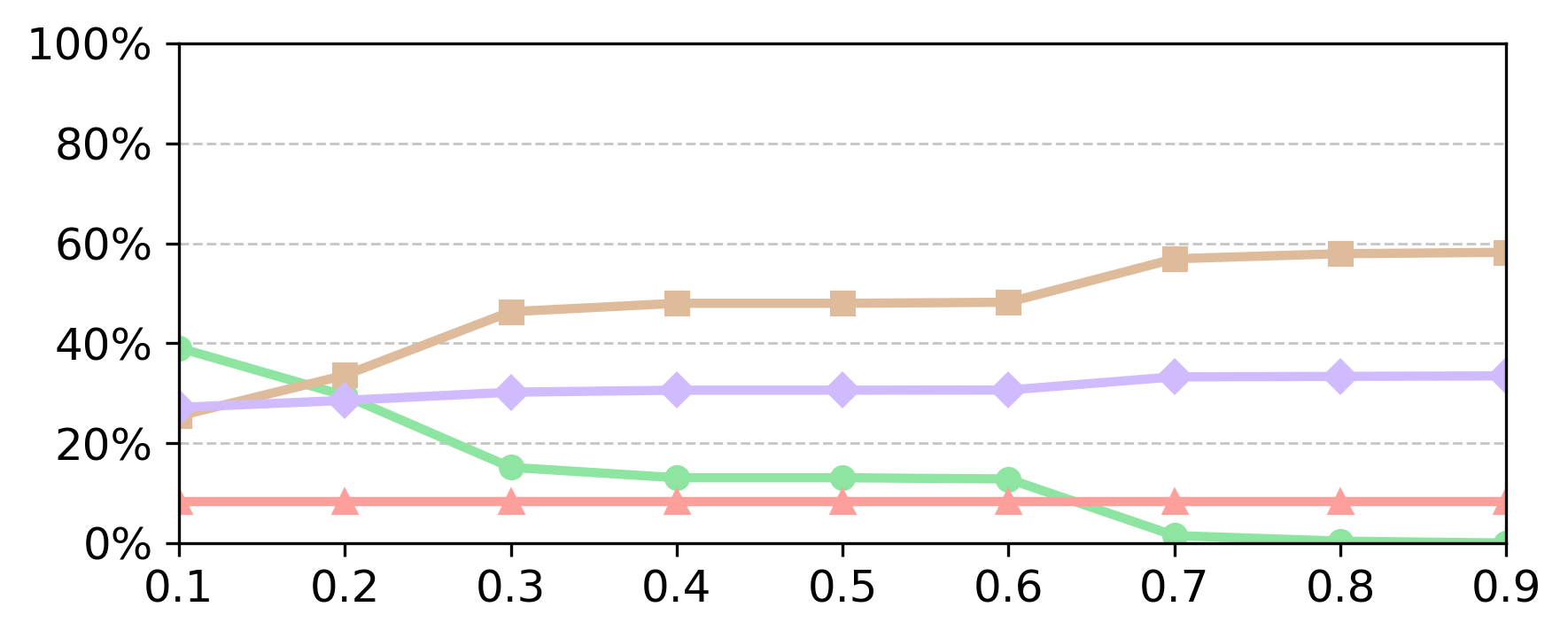}
        \caption{\diabetes: varying $\tau_{\mathrm{exp}}$.}
        \label{fig:sens_exp_usage_diabetes}
    \end{subfigure}

    \begin{subfigure}[b]{\columnwidth}
        \centering
        \includegraphics[width=0.85\columnwidth]{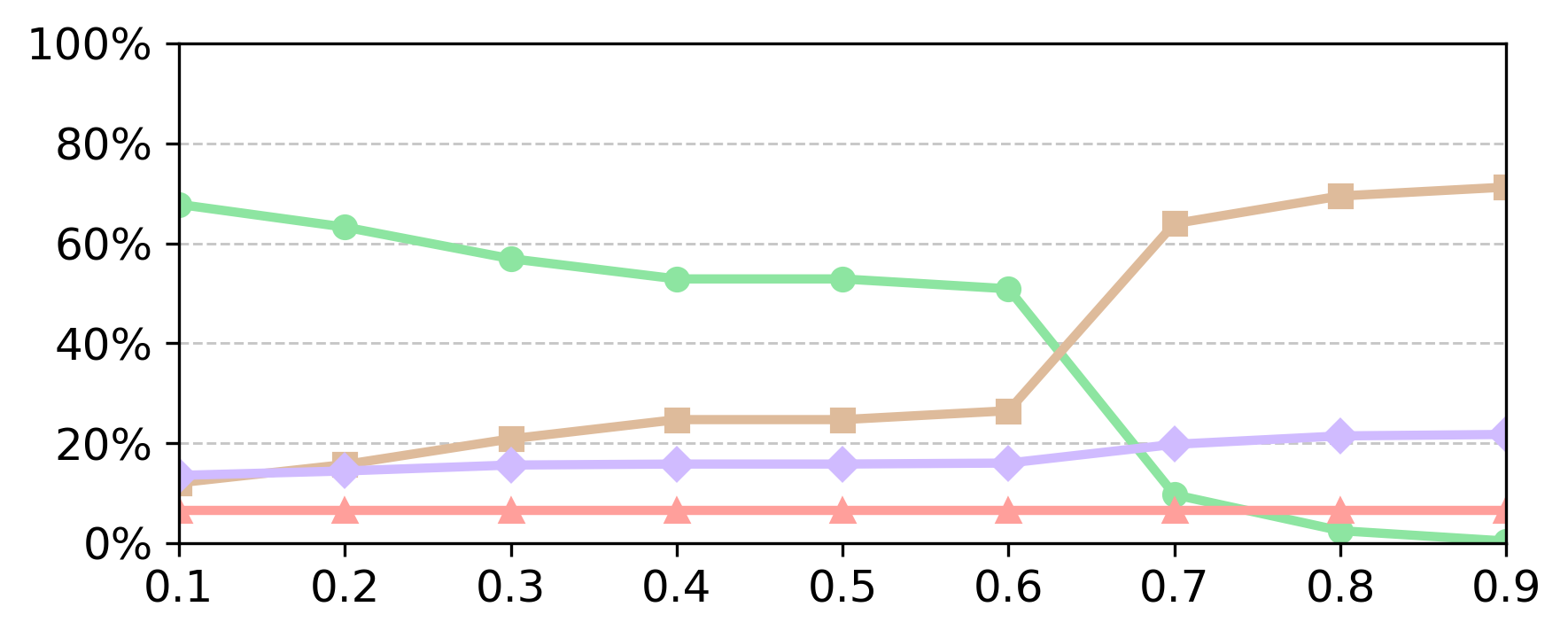}
        \caption{\stroke: varying $\tau_{\mathrm{exp}}$.}
        \label{fig:sens_exp_usage_stroke}
    \end{subfigure}

    \begin{subfigure}[b]{\columnwidth}
        \centering
        \includegraphics[width=0.85\columnwidth]{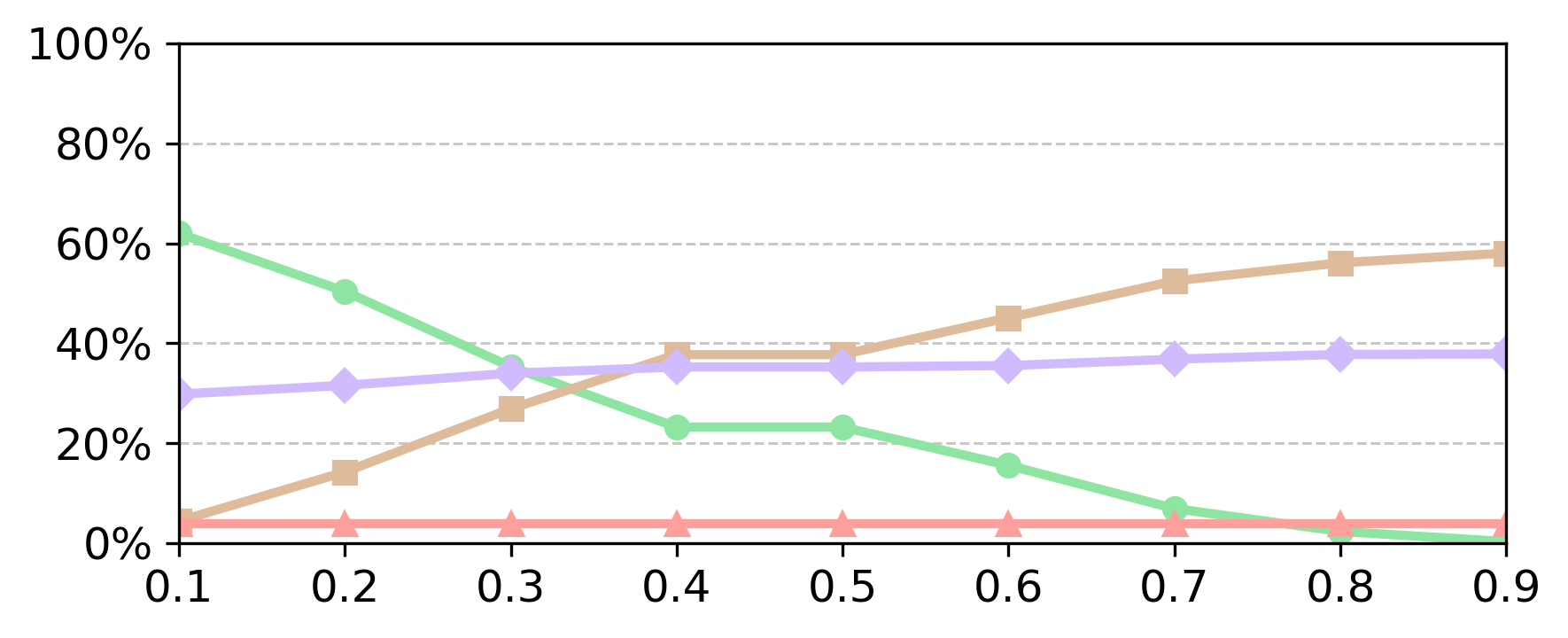}
        \caption{\liver: varying $\tau_{\mathrm{exp}}$.}
        \label{fig:sens_exp_usage_liver}
    \end{subfigure}

    \begin{subfigure}[b]{\columnwidth}
        \centering
        \includegraphics[width=0.85\columnwidth]{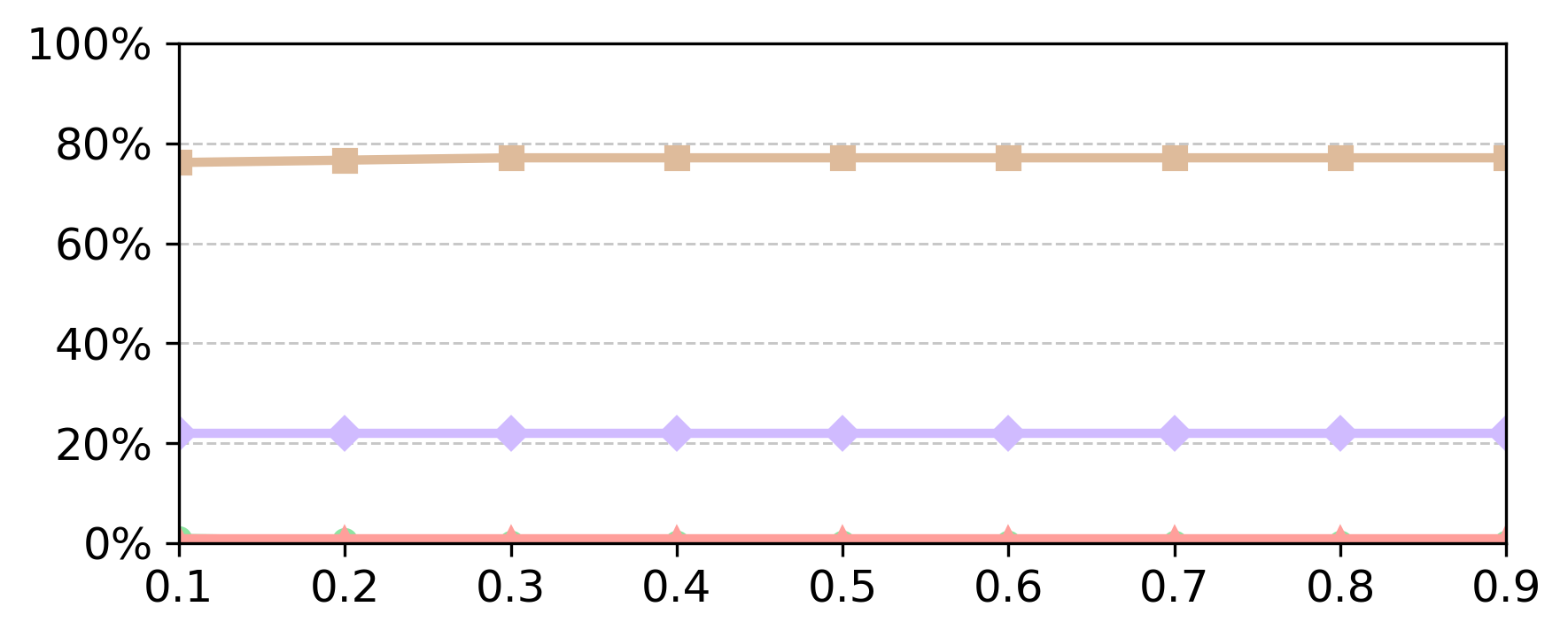}
        \caption{\covid: varying $\tau_{\mathrm{exp}}$.}
        \label{fig:sens_exp_usage_covid}
    \end{subfigure}

    \caption{
        Sensitivity of explanation usage to the explanation-agreement threshold $\tau_{\mathrm{exp}}$ across datasets.
        Each subplot reports the distribution of selector outcomes in terms of the explanation returned: local explainer only, enhancer only, both explanations, or abstention, as $\tau_{\mathrm{exp}}$ varies.
        The remaining selector thresholds are fixed to the reference value of $0.7$.
    }
    \label{fig:selector_sensitivity_exp_usage}
\end{figure} 
As detailed in Section~\ref{sec:exp_selector_sensitivity}, we evaluate the robustness of the selector through complementary sensitivity and ablation analyses. The sensitivity analysis examines how changes in the three threshold requirements affect predictive performance and explanation usage, while the ablation analysis evaluates the contribution of the corresponding selector criteria by disabling them individually and in combination. Together, these analyses characterize the behavior of \method under different selector configurations.

\label{sec:selector_sensitivity}
\subsubsection{Sensitivity analysis of predictive performance}
\label{sec:res_sensitivity_prediction}

Figure~\ref{fig:selector_sensitivity_conf} reports the predictive sensitivity to the black-box confidence threshold $\tau_B$ and enhancer neighborhood consistency threshold $\tau_R$, while the corresponding results for $\tau_{\mathrm{exp}}$ are reported in Figure~\ref{fig:selector_sensitivity_rbo_prediction} in Appendix~\ref{sec:app_sensitivity_rbo_prediction}.

Considering $\tau_B$, a common pattern emerges across datasets. At low and moderate values, the results are generally stable, while larger variations appear as the threshold becomes more restrictive. On \diabetes, \stroke, and \pima, predictive performance remains relatively stable or initially improves before decreasing at the highest thresholds, together with a general reduction in coverage. \covid is comparatively robust, maintaining high macro-F1 and class $1$ F1-score across the entire range. In contrast, \liver exhibits the strongest sensitivity, with macro-F1 decreasing substantially at higher values of $\tau_B$. Overall, these results indicate that the selector is relatively robust across broad ranges of $\tau_B$, while highly restrictive black-box confidence requirements can affect both performance and coverage.

A different pattern emerges for $\tau_R$. Across most datasets, increasing the enhancer neighborhood consistency threshold preserves or improves predictive performance. On \diabetes and \stroke, macro-F1 and class $1$ F1-score progressively increase, with comparatively limited changes in coverage, while similar trends are observed on \pima and \liver. The strongest effect occurs on \covid, where macro-F1 increases from $0.92$ to $0.98$ and coverage from $0.42$ to $0.88$. This increase in coverage follows from the selector policy: when the enhancer is no longer considered confident, some disagreement cases move from abstention to branches in which the confident black-box output is retained. Thus, the effect of the thresholds depends on their interaction with the complete selector policy rather than on confidence filtering alone.

The predictive sensitivity to $\tau_{\mathrm{exp}}$ is substantially smaller. Macro-F1 and class $1$ F1-score remain largely stable across the explored range, with only limited dataset-specific variations. This is expected by design, since the explanation-agreement indicator affects the returned prediction only in a restricted part of the selector policy and primarily regulates the explanatory content exposed. Its effect on explanation usage is therefore analyzed separately in Section~\ref{sec:selector_sensitivity_explanations}.

Overall, the results reveal distinct but interpretable responses to the three thresholds. Highly restrictive values of $\tau_B$ can reduce performance and coverage, whereas increasing $\tau_R$ often preserves or improves predictive performance through the interaction among selector branches. In contrast, $\tau_{\mathrm{exp}}$ has limited predictive impact by design. More generally, the stable regions observed across the explored ranges indicate that \method is not tied to a single precise threshold configuration.

\subsubsection{Explanation-usage sensitivity analysis}
\label{sec:selector_sensitivity_explanations}

Figure~\ref{fig:selector_sensitivity_exp_usage} reports the effect of $\tau_{\mathrm{exp}}$ on explanation usage, while the complementary results for $\tau_B$ and $\tau_R$ are reported in Figure~\ref{fig:selector_sensitivity_exp_usage_conf} in Appendix~\ref{sec:app_sensitivity_explanation_usage}.

As $\tau_{\mathrm{exp}}$ increases, the proportion of cases returning both explanations decreases sharply, while explainer-only outputs become more frequent. This pattern is consistent across \pima, \diabetes, \stroke, and \liver. For example, on \stroke the use of both explanations decreases from 67.79\% at $\tau_{\mathrm{exp}}=0.1$ to 0.40\% at $\tau_{\mathrm{exp}}=0.9$, while explainer-only outputs increase from 12.06\% to 71.25\%. The enhancer-only share, instead, remains unchanged across the entire threshold range for all datasets. This follows directly from the selector policy: $\tau_{\mathrm{exp}}$ regulates whether the enhancer explanation is sufficiently aligned with the local explainer to be exposed in agreement cases, but does not affect disagreement branches in which the enhancer can be returned alone. Abstention increases only moderately, indicating that cases excluded from the full-output branch are mostly redirected toward the local explainer.

\covid represents an exception to this trend. Both explanations are already rarely returned at low values of $\tau_{\mathrm{exp}}$ and disappear entirely from $\tau_{\mathrm{exp}}=0.3$ onward. Consequently, explanation usage remains almost unchanged across most of the range, with the local explainer accounting for approximately 77\% of the instances. This is consistent with the weaker explanation agreement previously observed on \covid.

The confidence thresholds $\tau_B$ and $\tau_R$ affect explanation usage through different mechanisms. Increasing $\tau_B$ progressively reduces explainer-only outputs and increases enhancer-only outputs or abstention. Conversely, increasing $\tau_R$ generally reduces enhancer-only outputs and shifts the selector toward the local explainer. The latter effect is particularly evident on \covid, where explainer-only outputs increase from 39.72\% to 88.32\% as $\tau_R$ varies from $0.1$ to $0.9$, while abstention decreases substantially.

Overall, the analysis confirms the distinct roles of the three thresholds. The confidence thresholds $\tau_B$ and $\tau_R$ regulate which predictive component is considered sufficiently reliable and consequently affect the associated explanation source. In contrast, $\tau_{\mathrm{exp}}$ primarily controls whether the enhancer explanation can complement the local explanation in agreement cases, producing a clear transition from \emph{both} toward \emph{explainer-only} outputs as the agreement requirement becomes stricter. These patterns are consistent with the intended selector policy.

\subsubsection{Selector criteria ablation analysis}
\label{sec:selector_ablation}
\begin{table}
    \centering
    \caption{Ablation analysis of the selector criteria across datasets. The columns $h^B$, $h^R$, and $h^{\mathrm{exp}}$ indicate whether the corresponding black-box confidence, enhancer neighborhood consistency score, and explanation-agreement criteria are active in the selector. A checkmark denotes the reference threshold $0.7$, whereas ``--'' indicates that the criterion is disabled by setting its threshold to $0$. Predictive performance is evaluated through macro-F1 ($f1_M$), class-$1$ F1-score ($f1_1$), and coverage, while explanation usage reports the percentage of instances returning only the local explainer, only the enhancer, both explanations, or abstaining.}
    \label{tab:selector_ablation}
    \setlength{\tabcolsep}{3.5pt}
    \scalebox{0.66}{
    \begin{tabular}{lcccrrrrrrr}
        \toprule
        & \multicolumn{3}{c}{\textit{selector criteria}} & \multicolumn{3}{c}{\textit{predictive performance}} & \multicolumn{4}{c}{\textit{explanation usage (\%)}} \\
        \cmidrule(lr){2-4}
        \cmidrule(lr){5-7}
        \cmidrule(lr){8-11}
        \textbf{dataset} & $h^B$ & $h^R$ & $h^{\mathrm{exp}}$ & $f1_M$ & $f1_1$ & \textbf{coverage} & \textbf{explainer} & \textbf{enhancer} & \textbf{both} & \textbf{abstain} \\
        \midrule
        \multirow{8}{*}{\pima} & \checkmark & \checkmark & \checkmark & 0.752 & 0.766 & 0.578 & 33.77 & 8.44 & 15.58 & 42.21 \\
         & \checkmark & \checkmark & -- & 0.710 & 0.746 & 0.682 & 9.09 & 8.44 & 50.65 & 31.82 \\
         & \checkmark & -- & \checkmark & 0.681 & 0.747 & 0.532 & 24.68 & 12.34 & 16.23 & 46.75 \\
         & -- & \checkmark & \checkmark & 0.732 & 0.748 & 0.656 & 49.35 & 0.00 & 16.23 & 34.42 \\
         & \checkmark & -- & -- & 0.648 & 0.736 & 0.649 & 0.00 & 12.34 & 52.60 & 35.06 \\
         & -- & \checkmark & -- & 0.732 & 0.748 & 0.656 & 12.99 & 0.00 & 52.60 & 34.42 \\
         & -- & -- & \checkmark & 0.686 & 0.760 & 0.526 & 36.36 & 0.00 & 16.23 & 47.40 \\
         & -- & -- & -- & 0.686 & 0.760 & 0.526 & 0.00 & 0.00 & 52.60 & 47.40 \\
        \midrule
        \multirow{8}{*}{\diabetes} & \checkmark & \checkmark & \checkmark & 0.721 & 0.525 & 0.667 & 56.89 & 8.35 & 1.49 & 33.26 \\
         & \checkmark & \checkmark & -- & 0.712 & 0.503 & 0.759 & 14.61 & 8.35 & 52.98 & 24.06 \\
         & \checkmark & -- & \checkmark & 0.637 & 0.430 & 0.612 & 42.28 & 17.01 & 1.87 & 38.83 \\
         & -- & \checkmark & \checkmark & 0.661 & 0.451 & 0.862 & 84.33 & 0.00 & 1.87 & 13.79 \\
         & \checkmark & -- & -- & 0.605 & 0.394 & 0.800 & 0.00 & 17.01 & 62.95 & 20.05 \\
         & -- & \checkmark & -- & 0.661 & 0.451 & 0.862 & 23.26 & 0.00 & 62.95 & 13.79 \\
         & -- & -- & \checkmark & 0.662 & 0.472 & 0.629 & 61.07 & 0.00 & 1.87 & 37.05 \\
         & -- & -- & -- & 0.662 & 0.472 & 0.629 & 0.00 & 0.00 & 62.95 & 37.05 \\
        \midrule
        \multirow{8}{*}{\stroke} & \checkmark & \checkmark & \checkmark & 0.639 & 0.324 & 0.802 & 63.93 & 6.62 & 9.68 & 19.76 \\
         & \checkmark & \checkmark & -- & 0.641 & 0.331 & 0.881 & 7.02 & 6.62 & 74.51 & 11.86 \\
         & \checkmark & -- & \checkmark & 0.596 & 0.263 & 0.779 & 56.92 & 9.88 & 11.07 & 22.13 \\
         & -- & \checkmark & \checkmark & 0.627 & 0.312 & 0.892 & 78.16 & 0.00 & 11.07 & 10.77 \\
         & \checkmark & -- & -- & 0.589 & 0.253 & 0.888 & 0.00 & 9.88 & 78.95 & 11.17 \\
         & -- & \checkmark & -- & 0.627 & 0.312 & 0.892 & 10.28 & 0.00 & 78.95 & 10.77 \\
         & -- & -- & \checkmark & 0.636 & 0.328 & 0.790 & 67.89 & 0.00 & 11.07 & 21.05 \\
         & -- & -- & -- & 0.636 & 0.328 & 0.790 & 0.00 & 0.00 & 78.95 & 21.05 \\
        \midrule
        \multirow{8}{*}{\liver} & \checkmark & \checkmark & \checkmark & 0.723 & 0.991 & 0.632 & 52.45 & 3.83 & 6.91 & 36.81 \\
         & \checkmark & \checkmark & -- & 0.720 & 0.992 & 0.711 & 0.47 & 3.83 & 66.77 & 28.93 \\
         & \checkmark & -- & \checkmark & 0.692 & 0.988 & 0.631 & 51.98 & 4.15 & 6.94 & 36.93 \\
         & -- & \checkmark & \checkmark & 0.959 & 0.999 & 0.677 & 60.74 & 0.00 & 6.94 & 32.32 \\
         & \checkmark & -- & -- & 0.702 & 0.989 & 0.710 & 0.00 & 4.15 & 66.90 & 28.96 \\
         & -- & \checkmark & -- & 0.959 & 0.999 & 0.677 & 0.79 & 0.00 & 66.90 & 32.32 \\
         & -- & -- & \checkmark & 0.959 & 0.999 & 0.669 & 59.96 & 0.00 & 6.94 & 33.10 \\
         & -- & -- & -- & 0.959 & 0.999 & 0.669 & 0.00 & 0.00 & 66.90 & 33.10 \\
        \midrule
        \multirow{8}{*}{\covid} & \checkmark & \checkmark & \checkmark & 0.968 & 0.976 & 0.780 & 77.10 & 0.93 & 0.00 & 21.96 \\
         & \checkmark & \checkmark & -- & 0.969 & 0.977 & 0.794 & 37.38 & 0.93 & 41.12 & 20.56 \\
         & \checkmark & -- & \checkmark & 0.921 & 0.921 & 0.416 & 39.72 & 1.87 & 0.00 & 58.41 \\
         & -- & \checkmark & \checkmark & 0.970 & 0.977 & 0.822 & 82.24 & 0.00 & 0.00 & 17.76 \\
         & \checkmark & -- & -- & 0.908 & 0.911 & 0.458 & 0.00 & 1.87 & 43.93 & 54.21 \\
         & -- & \checkmark & -- & 0.970 & 0.977 & 0.822 & 38.32 & 0.00 & 43.93 & 17.76 \\
         & -- & -- & \checkmark & 0.947 & 0.948 & 0.439 & 43.93 & 0.00 & 0.00 & 56.07 \\
         & -- & -- & -- & 0.947 & 0.948 & 0.439 & 0.00 & 0.00 & 43.93 & 56.07 \\
        \bottomrule
    \end{tabular}
    }
\end{table}
 
To complement the sensitivity analysis, we perform an ablation study of the three criteria governing the selector, represented by the Boolean indicators $h^B$, $h^R$, and $h^{\mathrm{exp}}$ defined in Section~\ref{sec:selector_implementation}. Each criterion is disabled by setting its corresponding threshold to $0$, making the associated Boolean indicator always true and therefore removing its filtering effect from the selector policy. Table~\ref{tab:selector_ablation} evaluates all possible combinations of the three criteria in terms of predictive performance, coverage, and explanation usage.

The predictive results show that the contribution of the confidence criteria is dataset-dependent. \rev{Removing the enhancer-consistency criterion while retaining black-box confidence generally reduces predictive performance, with particularly clear effects on \pima, \diabetes, \stroke, and \covid.} On the other hand, configurations retaining enhancer neighborhood consistency score while disabling black-box confidence often increase coverage and can preserve or improve predictive performance, as observed especially on \liver and \covid. The full configuration remains the strongest on \pima and \diabetes, while on the other datasets some ablations provide comparable or higher performance, highlighting that the effect of each criterion depends on the characteristics of the underlying task.

The explanation-agreement criterion has a particularly clear effect on explanation usage. When it is disabled while both confidence criteria remain active, the proportion of instances returning both explanations increases substantially across \pima, \diabetes, \stroke, and \liver. For example, on \stroke this proportion increases from 9.68\% to 74.51\%. This redistribution is consistent with the role of $s^{\mathrm{exp}}$ in restricting the joint exposure of the two explanations. On \covid, where both explanations are never returned under the full configuration, disabling this criterion similarly increases the corresponding share to 41.12\%.

\rev{Overall, the ablation analysis shows that the three selector criteria affect predictions, explanations, and abstention in different ways. When black-box confidence is disabled, the selector returns more explanations from the local explainer and no enhancer-only explanations. Removing enhancer neighborhood consistency has the opposite effect, increasing the use of enhancer-only explanations in some datasets. The two confidence criteria also affect predictive performance and coverage. Explanation agreement, instead, controls whether both explanations can be returned together. Finally, the results show that the three criteria influence each other, as also observed in the threshold sensitivity analysis.}

\subsection{LLM-as-a-judge validation}
In this section, we perform an additional analysis of the quality of the explanations generated by the enhancer. As already discussed in Section~\ref{sec:llm_judge}, evaluating free-text explanations is more challenging than evaluating structured feature importance explanations, since standard metrics, such as faithfulness, cannot be directly applied in this setting.

To address this limitation, recent literature has increasingly adopted LLM-as-a-judge protocols for the evaluation of generated explanations. We are aware that this approach does not replace human subject evaluations, but it still provides a useful additional perspective for analyzing the quality, reliability, and grounding of the generated explanations.

In particular, we focus on two aspects: explanation validation and retrieval-grounding evaluation.

\subsubsection{Generated explanations validation}
\label{sec:res_exp_validation}

\begin{figure*}
    \centering

\includegraphics[width=0.85\columnwidth]{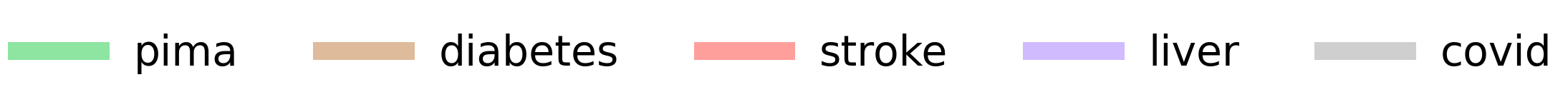}

    \vspace{0.3em}

\begin{subfigure}[t]{0.48\textwidth}
        \centering
        \includegraphics[width=\linewidth]{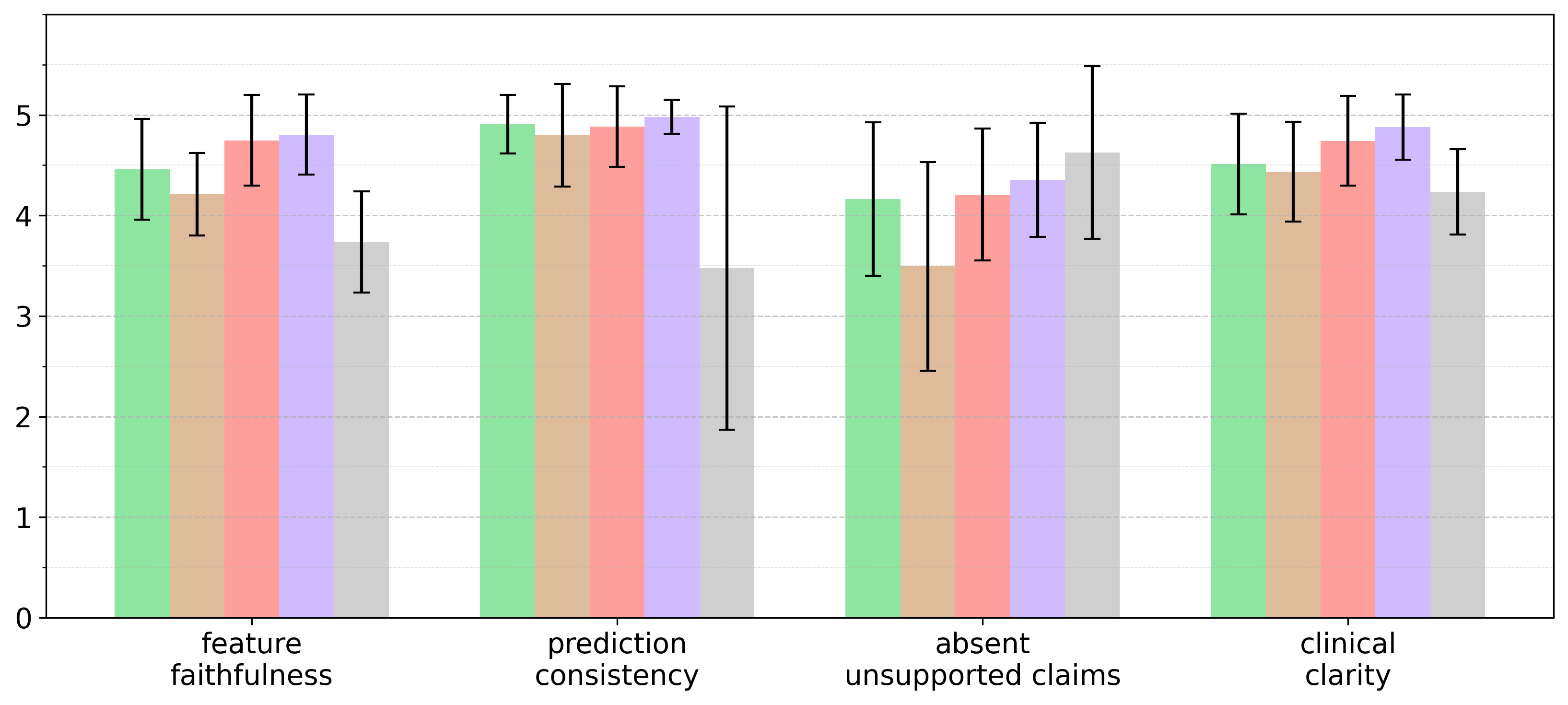}
        \caption{Generated explanations validation.}
        \label{fig:llm_judge_explanations}
    \end{subfigure}
    \hfill
\begin{subfigure}[t]{0.48\textwidth}
        \centering
        \includegraphics[width=\linewidth]{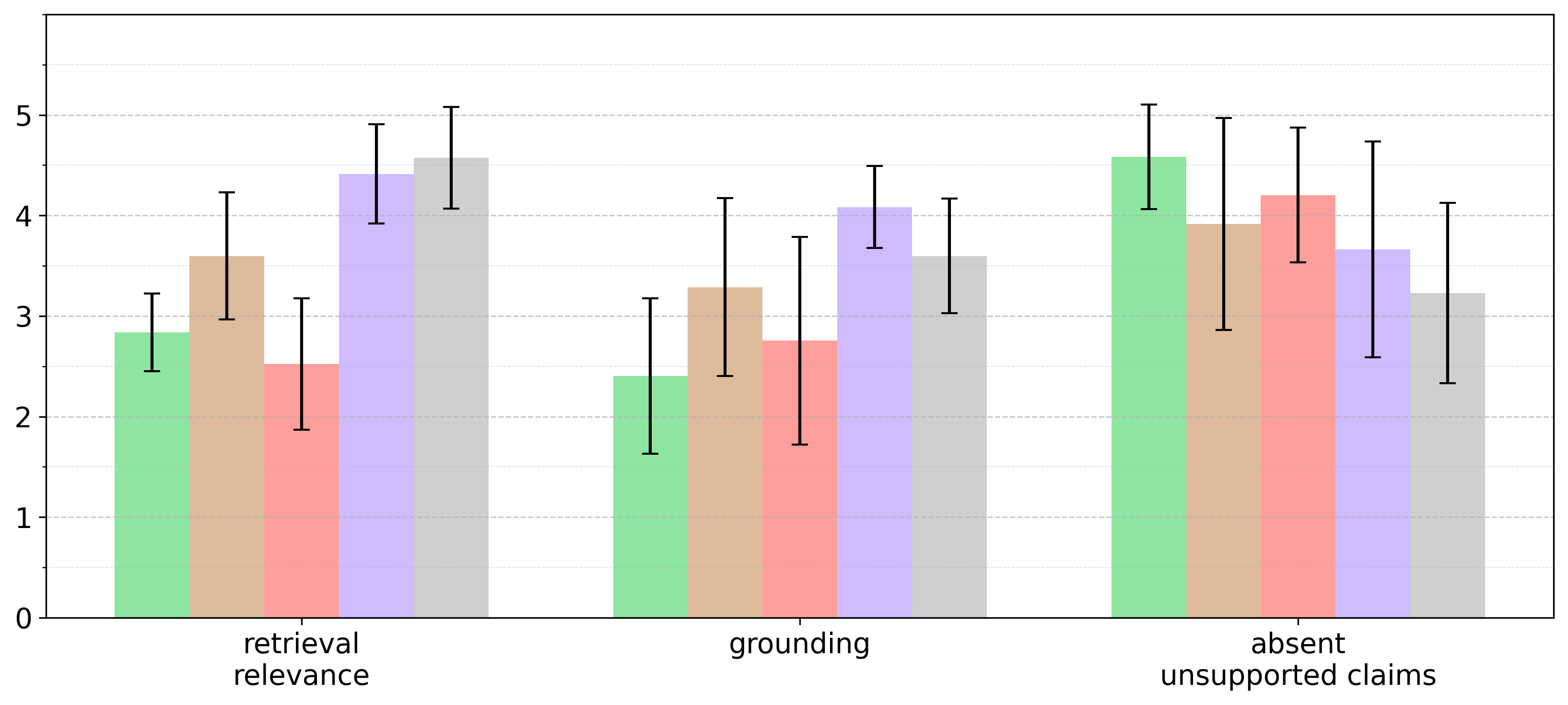}
        \caption{Retrieval grounding validation.}
        \label{fig:llm_judge_rag}
    \end{subfigure}

    \caption{
        LLM-as-a-judge validation across datasets. 
        Figure~\subref{fig:llm_judge_explanations} reports the results of the \textit{generated explanation validation} task, assessing feature faithfulness, prediction consistency, absence of unsupported claims, and clarity of the generated clinical explanations. 
        Figure~\subref{fig:llm_judge_rag} reports the results of the \textit{retrieval grounding validation} task, assessing retrieval relevance, grounding, and absence of unsupported claims with respect to the retrieved evidence in the RAG setting. 
        Scores are computed on a 1--5 scale, where higher values indicate better performance. Error bars represent the standard deviation across evaluated samples.
        }
    \label{fig:llm_judge}
\end{figure*} To evaluate the quality of the generated clinical explanations, we adopt an LLM-as-a-judge framework based on four dimensions: \textit{feature faithfulness}, \textit{prediction consistency}, \textit{absence of unsupported claims}, and \textit{clarity}. Scores are assigned on a 1-5 scale, where higher values indicate better explanation quality.

\rev{Overall, the generated explanations receive relatively high scores across several evaluation dimensions, although their behavior varies across datasets. These results provide an additional automated assessment of the generated explanations, but should not be interpreted as evidence of their clinical correctness or faithfulness, since the adopted LLM judge has not been validated against human evaluations.}
In particular, \textit{feature faithfulness} achieves high averages across datasets, ranging from $3.74$ on \covid to $4.80$ on \liver, indicating that the explanations generally preserve the important features identified by the underlying explainer. Similarly, \textit{prediction consistency} reaches high scores on most datasets, demonstrating that the generated explanations strongly support the enhancer prediction. The only notable exception is \covid, where the average consistency score decreases to $3.48$ and exhibits a larger standard deviation ($1.61$), suggesting a higher variability in explanation coherence for this task.

The \textit{absence of unsupported claims} dimension shows satisfactory scores, ranging from between $3.49$ and $4.63$. This indicates that the generated explanations generally avoid unsupported or contradictory statements, although this behavior varies across datasets. Interestingly, despite its lower feature-faithfulness and prediction-consistency scores, \covid achieves the highest score for absence of unsupported claims. This suggests that the different evaluation dimensions capture complementary aspects of explanation quality and that weaker alignment with the explainer or prediction does not necessarily imply a greater presence of unsupported claims.

Finally, \textit{clarity} scores remain high across all datasets, with averages above $4.20$ and reaching $4.88$ on \liver, suggesting that the explanations are generally understandable and well-structured from a clinician-oriented perspective.

\subsubsection{Retrieval grounding validation}
\label{sec:res_grounding_validation}
We additionally evaluate the quality of the retrieved documents and their contribution to the generated explanations using another LLM-as-a-judge evaluation, focused on \textit{retrieval relevance}, \textit{grounding}, and \textit{absence of unsupported claims} with respect to the retrieved evidence.

The results reveal substantial variability in retrieval quality across datasets. In particular, \covid and \liver achieve the highest \textit{retrieval relevance} scores ($4.57$ and $4.41$, respectively), indicating that the retrieved documents are highly aligned with the generated explanations and predictions. On the other hand, \stroke obtains the lowest relevance score ($2.52$), followed by \pima ($2.84$), suggesting that the retrieval process is less effective for these datasets.

A similar pattern emerges for \textit{grounding}, with scores ranging from $2.40$ on \pima to $4.08$ on \liver. The strongest grounding behavior is observed on \liver and \covid, where both retrieval relevance and grounding remain comparatively high. Conversely, the lower scores observed on \pima and \stroke suggest that relevant external evidence is more difficult to retrieve and integrate effectively for these datasets.

The \textit{absence of unsupported claims} scores are generally high, ranging from $3.23$ on \covid to $4.58$ on \pima. This indicates that the generated explanations generally avoid claims unsupported by the retrieved documents, although some variability remains across datasets. Interestingly, \pima achieves the lowest grounding score but the highest absence-of-unsupported-claims score, whereas \covid shows the opposite tendency, with strong retrieval relevance but the lowest score for absence of unsupported claims. This further highlights that retrieval relevance, grounding, and support of individual claims capture complementary aspects of the RAG process.

\rev{An important observation is that the different evaluation metrics do not always provide consistent indications of explanation quality. For example, on \pima, the low grounding score ($2.40$) is accompanied by a high score for absence of unsupported claims ($4.58$). Similarly, on \covid, the faithfulness score assigned by the LLM judge ($3.74$) contrasts with the low RBO agreement observed between the enhancer and \shap feature rankings. These differences highlight the need to consider multiple evaluation dimensions when assessing generated explanations. We further discuss their possible interpretations in Section~\ref{sec:discussion}.}

 \section{Discussion and future work}
\label{sec:discussion_future_work}
After presenting the results obtained from the conducted experiments, in this section we discuss the implications of our findings and possible future research directions.

\subsection{Discussion}
\label{sec:discussion}
The results of this study highlight both the promise and the current limitations of \method as a framework that combines traditional ML, feature-based explainability, LLMs, and RAG within a single clinical decision-support architecture. More broadly, they suggest that trustworthy explainability in healthcare cannot be reduced to the production of natural language justifications alone, but instead requires a structured interplay between predictive performance, explanation faithfulness, grounding, and selective abstention.
In the following, we discuss the main findings of this work from different perspectives. We first analyze the role of traditional ML and XAI methods within \method, followed by a discussion of the strengths and limitations of RAG and plain LLM configurations. We then examine the case of \meditron in more detail, since it is the only model tailored for healthcare applications. Finally, we analyze the behavior of the selector, with particular emphasis on its abstention mechanism.

\subsubsection{Traditional ML and XAI in \method}
\label{sec:dis_traditionalML}
A first important observation concerns the continuing centrality of traditional black-box models and local explainers within \method. Although LLMs offer a compelling framework for generating more natural and human readable explanations, our results show that conventional ML models remain stronger and more stable on these challenging predictive tasks, characterized by highly imbalanced classes. 
Likewise, local feature-based explainers provide more reliable explanations than the enhancer alone. This indicates that, in high-stakes domains, such as healthcare, the generative component of \method should not be interpreted as a replacement for standard ML and XAI methods, but rather as an additional layer built on top of them.

From this perspective, the enhancer in \method must not replace the black-box classifier, but to enrich the framework with more contextualized and potentially more accessible explanations.
This is especially relevant in healthcare, where end users are often clinicians rather than machine learning experts, and where raw feature importance scores may be difficult to interpret in isolation. At the same time, the experiments also show the limitations of this component: the enhancer does not match the classification performance of the black-box models, and its explanations are only partially aligned with the trusted reference explainer. This gap motivates the role of the selector in \method, whose purpose is to regulate when the generative component should contribute to the final output, according to the different signals.

\subsubsection{Role of retrieval and grounded generation}
\label{sec:role_retrieval_grounded_generation}
In the experiments presented in Section~\ref{sec:results_enhancer}, we considered both RAG-based models and plain LLM configurations.
From a predictive perspective, the best average enhancer was \llamallm, while \mixtral-based variants often showed stronger alignment with the reference feature importance explanations. However, the preference for a RAG in \method remains motivated by a broader notion of trustworthiness. Unlike a plain LLM, a RAG can ground its outputs in retrieved external documents, reducing the dependence on parametric knowledge and mitigating, at least partially, the risk of hallucinations~\cite{gao2023retrieval,ji2023survey}. In this sense, even when retrieval does not improve predictive performance, it still improves the epistemic quality of the generated explanation by making it more anchored to external medical knowledge.

However, predictive performance alone is not sufficient to evaluate the reliability of the enhancer in \method. Another important aspect concerns the percentage of malformed outputs, which directly affects the operational stability of the framework. In several cases, plain LLM configurations exhibit higher malformed output rates, showing that strong predictive performance does not necessarily translate into robust integration. An interesting exception is represented by \mixtralrag, which, despite being retrieval-based and achieving strong explanation agreement results, exhibits the highest malformed output rate among all considered configurations, with a particularly unstable behavior.

Following this line of reasoning, \covid represents a particularly interesting case, as it emerges as the most challenging dataset for both the enhancer and the explanation-agreement analysis. A plausible explanation is that \covid contains by far the largest number of input variables among the considered datasets, which results in substantially longer and more complex prompts. In \method, the enhancer must process a structured patient profile, produce a prediction, and generate a ranked explanation. This additional complexity likely contributes to the lower robustness observed on \covid and helps explain why the advantages of retrieval are not always directly reflected in stronger predictive performance or explanation agreement.

The results reported in Section~\ref{sec:results_enhancer} also suggest that retrieval alone is not sufficient to guarantee better overall behavior.  In \method, the model must jointly process structured tabular inputs, integrate retrieved medical documents, generate importance-based explanations, and produce outputs in a constrained JSON format. This additional complexity may partially explain why the conceptual advantages of retrieval are not always reflected in stronger predictive performance or operational robustness.

\rev{
The LLM-as-a-judge evaluation represents an important component of our experimental analysis, as it allows us to investigate aspects of the generated explanations that cannot be directly captured by traditional feature-based metrics. However, interpreting its results is not always straightforward.}
\rev{In fact, as presented in Section~\ref{sec:res_grounding_validation}, on \pima, the low grounding score ($2.40$) is accompanied by a high score for absence of unsupported claims ($4.58$). Although these values may appear to be in contrast, they are not necessarily inconsistent. In particular, limited grounding in the retrieved documents does not necessarily imply the presence of unsupported statements. For example, an explanation may provide general information without explicitly introducing claims that contradict or go beyond the retrieved evidence. This illustrates how the two evaluation criteria can capture different properties of the generated explanations.}

\rev{A second case concerns \covid, where the faithfulness score assigned by the LLM judge ($3.74$) contrasts with the low RBO agreement observed between the enhancer and \shap feature rankings. RBO measures the structural agreement between ranked features, considering their identities and relative positions, while the LLM judge evaluates whether the generated textual explanation reflects the important features identified by the reference explainer. Therefore, an explanation may mention relevant features without reproducing their exact ranking, leading to different assessments. Moreover, our ranking-depth sensitivity analysis (Figure~\ref{fig:rbo_topk_sensitivity}) shows that the low agreement on \covid persists beyond RBO@3, indicating that this behavior is not simply due to the choice of ranking depth.}

\rev{Taken together, these observations highlight the importance of considering multiple evaluation perspectives when assessing LLM-generated explanations. Structural agreement, textual evaluation, and retrieval grounding provide complementary information. Nevertheless, the LLM-as-a-judge results should be interpreted as an additional assessment rather than an exhaustive validation of the generated explanations, which would require further evaluation involving healthcare professionals.
}

\subsubsection{Medically specialized models: the case of \meditron}
Among the different analyses conducted, \meditron represents an interesting case for \method. Since it is a medically specialized model, one might expect it to outperform more general-purpose LLMs. The results are instead more nuanced: in some datasets and subsets, \meditronllm is competitive or among the strongest configurations, especially in terms of explanation agreement or the behavior for a specific class, but this advantage is not uniform. This suggests that domain specialization is indeed helpful, but does not by itself solve the full problem addressed by \method. As already mentioned, the task considered in this work requires not only medical knowledge, but also robust handling of structured tabular inputs, consistent JSON generation, and stable feature importance ranking. Therefore, domain specialization should be seen as an advantage, but not as a sufficient condition for reliable explanatory performance.

\subsubsection{Abstention analysis}
\label{sec:dis_absetnsion_analysis}
The selector results further reinforce the idea that a trustworthy framework should not expose all available outputs indiscriminately. In \method, the abstention mechanism proved essential for transforming the framework from a simple aggregation of components into a governed decision-support architecture. Rather than always forcing a prediction and an explanation, the selector filters outputs according to agreement, confidence, and explanation consistency. \rev{ In several datasets this improves the final behavior, especially on the disease class, at the price of reduced coverage. In a clinical setting, this trade-off is meaningful: the cost of abstaining may be preferable to the risk of presenting an unreliable or weakly supported explanation. }

The analysis on the usage of explanations adds a final layer to this interpretation. Across datasets, the selector in \method most often exposes only the traditional explainer, whereas the enhancer alone is selected much more rarely, and both explanations are shown together only in a restricted subset of cases. This behavior is consistent with the conservative design of \method, in which the enhancer is intended to complement, rather than replace, the traditional XAI pipeline. Indeed, the availability of an enhancer explanation does not imply that it should always be presented: its use is regulated by the selector and depends on the corresponding selector criteria. Therefore, the predominance of the traditional explainer reflects the role assigned to the generative component within \method and it is not only an implementation outcome. 
At the same time, the relatively limited contribution of the enhancer suggests that there is still room to improve the generative component. In fact, when the enhancer is not selected, its output does not satisfy the conditions required by the selector to contribute to the final output, indicating that its predictive behavior, consistency, or agreement with the traditional explanation pipeline can still be improved. As generative models become more robust and consistent, future work could investigate whether their contribution within \method increases and under which conditions they can more effectively complement traditional XAI.

Taken together, these findings support a view of \method as a layered architecture for trustworthy explanation rather than as a monolithic predictive system. The black-box provides strong tabular classification performance; the local explainer provides a faithful and structured rationale; the enhancer acts as an additional explanatory layer when the selector criteria are satisfied; and the selector governs whether and how these components should contribute to the final output. We remark that the fact that the traditional pipeline remains the predominant source of predictions and explanations is consistent with our design: \method does not assume that the generative component should always contribute, but selectively includes it only when the corresponding criteria are satisfied. This behavior reflects the conservative design of \method, motivated by the requirements of clinical-support settings, in which generative enhancement complements rather than replaces traditional ML and XAI.

\subsubsection{Key strengths of \method}
\label{sec:key_strengths}

The empirical results obtained by applying \method to different publicly available datasets highlight several strengths of the proposed framework. First, the design of \method allows traditional predictive models, local XAI methods, and generative components to work together within the same decision-support pipeline. Importantly, the framework does not rely unconditionally on any single component. Instead, the selector regulates their contribution according to the available signals, allowing \method to combine their different capabilities while maintaining explicit control over the final output.

A key characteristic of this design is that the selector regulates both predictions and explanations. It determines not only which predictive component should contribute to the final decision, but also whether the local explanation, the enhancer explanation, or both should be presented. In this way, the governance provided by the selector extends beyond selective prediction and explicitly includes explanation management. 
The sensitivity and ablation analyses further show that the different selector criteria play distinct roles in this process, affecting predictive selection, coverage, explanation source, and the joint exposure of the two explanations.
\rev{For example, the ablation analysis shows that, on \stroke,
disabling the explanation-agreement criterion increases the
proportion of instances returning both explanations from
$9.68\%$ to $74.51\%$ (Table~\ref{tab:selector_ablation}).}

Another important characteristic is the explicit possibility of abstaining. Rather than forcing a prediction and an explanation for every instance, \method can return no output when the conditions defined by the selector are not satisfied. This is consistent with the conservative design of the framework, where reduced coverage is accepted rather than automatically exposing outputs that do not satisfy the predefined requirements. Moreover, the rule-based nature of the selector makes the conditions leading to prediction, explanation selection, or abstention explicit and configurable.

Another strength of \method is its modularity. The black-box classifier, local explainer, generative enhancer, neighborhood-consistency mechanism, and selector represent separate components that can be independently replaced or extended. This is particularly relevant given the current limitations of the generative component observed in our experiments, since improvements in LLMs, retrieval strategies, or consistency estimation can be incorporated without redesigning the complete framework.

A further advantage of this modular design concerns the retrieval component. Rather than relying only on the parametric knowledge of the LLM, the enhancer can exploit external information retrieved from a dedicated corpus. In particular, this corpus represents a configurable component of the framework: it can be replaced, extended, or specialized according to the target domain and the available knowledge sources, without requiring changes to the underlying generative model. This makes it possible to adapt the knowledge provided to the enhancer to different application settings while preserving the overall structure of \method.
\rev{At the same time, the experimental results show that
the effectiveness of retrieval varies across datasets.
In particular, retrieval relevance is low on
\stroke ($2.52$) and \pima ($2.84$), but higher on \liver ($4.41$) and \covid ($4.57$).
These findings suggests that the main advantage of the retrieval
component is its ability to incorporate configurable external
knowledge sources, while the quality of the retrieved
information depends on the specific dataset and task.}

All these characteristics distinguish \method from the \emph{XAI and LLM} approaches in which the generative component is primarily used to produce or reformulate explanations. In \method, the generative component is instead integrated as an optional component whose contribution is explicitly regulated by the selector. The availability of a generated prediction or explanation therefore does not imply that it will be included in the final output: the traditional ML and XAI pipeline can be retained, the generative component can contribute when the selector criteria are satisfied, or the system can abstain.
This conservative design is motivated by the requirements of clinical decision-support settings, where relying unconditionally on a single predictive or explanatory component is usually undesirable~\cite{tun2025trust}. For this reason, \method accepts reduced coverage through abstention and keeps the conditions governing prediction and explanation selection explicit, although the practical value of this design in clinical workflows still requires prospective validation with healthcare professionals.

Finally, a key strength of this work is the extensive experimental evaluation of \method, which analyzes the framework from multiple complementary perspectives and provides empirical evidence on the role of its individual components. In fact, we analyzed the predictive performance and explanation quality, but we also investigate the selector behavior, in particular regarding the abstention mechanism, the threshold sensitivity, as well as the contribution of the individual selector criteria through an ablation study. 

Across the different experiments, an interesting finding emerges: the results do not support the unconditional use of the generative component. Instead, the enhancer exhibits dataset-dependent predictive and explanatory behavior and is frequently filtered out when the required reliability conditions are not satisfied. The sensitivity and ablation analyses reinforce this finding: stricter enhancer neighborhood consistency score requirements generally shift the selector toward the traditional pipeline, while removing this criterion increases the exposure of enhancer-only outputs and often reduces predictive performance. Overall, these results empirically support one of the central design principles of \method, i.e., the contribution of a generative component should be explicitly assessed and selectively regulated rather than accepted by default.
\rev{Furthermore, the matched-coverage comparison shows that \method does not achieve a higher class $1$ F1-score than the confidence-only abstention baseline on any of the five datasets (Table~\ref{tab:selector_baseline_comparison}). This result further clarifies the role of the selector, whose contribution lies not only in predictive performance, but also in regulating predictions, explanations, and abstention.}

\subsection{Limitations}
\label{sec:limitations}

Despite the extensive experimental evaluation, several limitations define the scope of the current study and we analyze them in the following.

First, in this work, the evaluation of the natural language explanations relies on an LLM-as-a-judge protocol. Even if this analysis provides an additional assessment of explanation quality, \rev{the adopted judge has not been validated against human evaluations. Therefore, its scores should not be interpreted as a definitive assessment of the clinical correctness of the generated explanations. For this reason, this automated evaluation does not replace assessment by healthcare professionals. In particular, while the LLM-as-a-judge protocol provides useful insights into the quality and grounding of the generated explanations, it cannot establish whether these explanations are clinically appropriate or useful in practice. In the current study, we do not evaluate whether clinicians find the generated explanations understandable, useful, or appropriate for supporting their decisions. An evaluation involving healthcare professionals would therefore be an important next step to assess these aspects and better understand the potential role of \method in real clinical decision-support settings.}

\rev{Always regarding the LLM-as-a-judge protocol, the evaluation of explanation agreement relies on \shap as the reference explainer, selected following the comparative faithfulness analysis of the considered XAI methods. This choice also reflects the computational cost of the overall experimental pipeline, which includes generating predictions and explanations, evaluating enhancer neighborhood consistency score, and assessing explanation agreement. Repeating these analyses for all the considered explainers would substantially increase the computational requirements. Therefore, we selected a common reference explainer to maintain a consistent and computationally feasible evaluation across datasets. For this reason, the observed explanation agreement remains dependent on the selected explainer, although \shap achieved the highest faithfulness scores among the evaluated explanation methods.}

\rev{A second limitation concerns the experimental evaluation setting. In particular, it includes five healthcare datasets with different characteristics and sizes, allowing us to analyze the behavior of \method across heterogeneous settings. Among these, \pima and \covid have small test sets, containing 154 and 216 instances, respectively. Since the selector abstains on a fraction of the instances, the number of predictions used to compute the final performance metrics is further reduced. This aspect should be considered when interpreting the dataset-level results, particularly for class-specific metrics, which may be more sensitive to individual predictions in smaller samples. To provide additional information on the variability of the results, we report $95\%$ bootstrap confidence intervals. Future evaluations on larger datasets could further strengthen the empirical assessment of \method.}

Another aspect that deserves attention concerns the interpretation of the enhancer neighborhood consistency score. This score measures the stability of the enhancer predictions across similar synthetic instances, providing a measure of behavioral consistency. However, it should not be interpreted as a calibrated estimate of predictive uncertainty.

\rev{The information provided by this score also depends on the characteristics of the selected synthetic neighborhoods. As shown by the similarity distributions reported in Figure~\ref{fig:synthetic_neighbor_similarity_log_transformed} within Appendix~\ref{sec:app_neighborhood_similarity}, cosine similarity values are highly concentrated near $1$, particularly on \diabetes and \stroke. Although high cosine similarity does not necessarily imply identical feature values, it can make it difficult to distinguish how much the selected instances actually differ from the original input. This is particularly relevant for datasets with many features, since differences in individual features may not be well reflected by the overall cosine similarity. As a result, the neighborhood consistency score may capture stable predictions across highly aligned instances without fully reflecting how the enhancer responds to meaningful changes in the input features. Future work could investigate alternative similarity measures and neighborhood construction strategies, including the selection of similarity measures based on the characteristics of each dataset and the types of features it contains.}

A separate observation concerns the matched-coverage comparison, which shows that combining the additional selector criteria does not systematically improve predictive performance over abstention based only on black-box confidence. Therefore, the contribution of the complete selector should not be interpreted only in terms of predictive gains, but also in terms of its broader role in regulating predictions, explanations, and abstention.

Another limitation, always related to the selector, concerns its rule-based nature. The current policy combines the available signals through predefined rules and thresholds, and at the moment our method is not learning the policy from the model and data behavior. This choice makes the decision process explicit and configurable, but also assumes that the same policy structure is appropriate across the considered datasets. Although the sensitivity analysis shows that \method is not tied to a single precise threshold configuration, the observed dataset-dependent behavior indicates that the same selector requirements may lead to different trade-offs across different data distributions. Therefore, the current policy should not be interpreted as the optimal strategy. At the same time, its explicit and configurable nature allows domain experts to contribute to the definition of the selector requirements when appropriate expertise is available. In a clinical setting, for example, healthcare professionals could inform the choice of acceptable operating conditions and trade-offs according to the specific application context.

A further limitation concerns the generative and retrieval components. As already discussed, \method follows a conservative design in which the traditional ML and XAI pipeline is favored when the enhancer does not satisfy the selector criteria. However, our experiments show that the enhancer contributes to the final output only for a relatively limited subset of instances. In other words, this result indicates that, with the models considered in this study, the enhancer often does not achieve the predictive behavior, neighborhood consistency, or explanation agreement required by the selector. At the same time, our experiments show that retrieval relevance and grounding vary across datasets, indicating that RAG does not always produce explanations that are well supported by the retrieved evidence.

These findings raise an important question about the current role of the enhancer in \method. On the one hand, filtering out generative outputs that do not satisfy the selector criteria is consistent with the conservative design of the framework and allows \method to achieve good performance. On the other hand, if the traditional pipeline remains the predominant source of predictions and explanations, the practical contribution of the enhancer in its current implementation is necessarily limited. Nevertheless, the modular design of \method allows the generative component to be replaced or improved as more capable models and retrieval strategies become available. This aspect is particularly relevant because the enhancer provides a functionality that is not offered by the traditional feature importance explainer alone, namely the generation of natural language explanations. Future work should therefore investigate whether stronger generative and retrieval components can increase the contribution of the enhancer while still satisfying the conservative requirements imposed by the selector.

A further set of limitations concerns the evaluation of the enhancer and its outputs. In the current implementation, this evaluation involves two aspects: (i) the assessment of the generated natural language explanations, and (ii) the estimation of the enhancer neighborhood consistency score. Both introduce limitations that should be considered when interpreting the current results and the practical use of the enhancer.
First, in this work, the evaluation of the natural language explanations relies on an LLM-as-a-judge protocol. Although this analysis provides an additional assessment of explanation quality and is generally accepted as a reliable analysis, it remains an automated evaluation and does not replace assessment by healthcare professionals. In particular, we do not evaluate whether clinicians find the generated explanations understandable, useful, or appropriate for supporting their decisions.

Second, the enhancer neighborhood consistency mechanism introduces an additional computational cost, since estimating the score requires querying the enhancer on multiple synthetic neighbors for each input instance. This overhead depends directly on the number of neighbors considered and therefore introduces a trade-off between the amount of local evidence used to estimate consistency and inference-time cost. Although synthetic-data generation itself is performed offline, reducing the number of additional enhancer queries or investigating lighter consistency measures represents an important direction for improving the computational efficiency of \method.

\subsection{Future work}
\label{sec:future_work}

\method is designed as a modular architecture integrating multiple components, including predictive models, explainers, LLM-based enhancement, retrieval grounding, and selector-based governance. Consequently, several aspects of the framework can be further improved and extended. Future work should therefore investigate alternative designs and improvements for each module of the pipeline.

A first direction for future work concerns the extension of \method to other families of local explanation methods beyond feature importance approaches. In this work, the selector and the explanation-agreement mechanism were evaluated only in the context of feature importance explanations. However, the modular design of \method naturally allows the integration of alternative explanation paradigms, including rule-based explanations, counterfactual explanations, exemplar-based explanations, or concept-based approaches~\cite{guidotti2018survey,bodria2023benchmarking}. \rev{Extending the framework to these settings would require the definition of new explanation agreement and selector criteria, adapted to the structure of the corresponding explanations, but it could substantially broaden the applicability and expressiveness of the framework.}

A second promising direction for future work concerns the confidence estimation mechanisms adopted within \method. In the current framework, the black-box confidence \(c_i^{B}\) is derived from the predicted class probabilities returned by the classifier. While effective, this formulation could be extended through more advanced calibration and uncertainty-estimation strategies available in the literature, potentially improving the reliability of the selector decisions in uncertain clinical settings~\cite{hasan2025survey}.

Similarly, the enhancer neighborhood consistency score \(c_i^R\) currently captures the local consistency of the enhancer predictions over neighborhoods of synthetic instances and provides a useful reliability signal for the selector. The computational overhead of this strategy mainly derives from the additional enhancer queries required for the neighboring instances, rather than from synthetic-data generation itself, since the generative model is trained offline and the synthetic reference pool can be generated and reused in advance. However, synthetic-neighborhood consistency represents only one possible implementation of enhancer neighborhood consistency score within \method~\cite{shorinwa2025survey}. Future work could investigate lighter uncertainty-estimation strategies for LLMs, as well as richer confidence formulations integrating calibration-aware signals, retrieval-support evidence from the RAG module, or explicit uncertainty-estimation techniques~\cite{salemi2024evaluating,guo2017calibration,gal2016dropout,lewis2020retrieval,gao2023retrieval}. Such alternatives could reduce the inference-time overhead associated with repeated enhancer queries while preserving or improving the reliability of the selector decisions.

A related direction concerns the selector policy itself. In the current implementation, \method adopts an explicit rule-based rejection mechanism governed by the thresholds $\tau_B$, $\tau_R$, and $\tau_{\mathrm{exp}}$. This design was deliberately preferred to a learned rejection mechanism to preserve the interpretability of the selector and allow domain experts to directly specify the reliability requirements governing prediction, explanation, and abstention~\cite{bonsignori2026know}. This is particularly relevant in clinical decision support, where making the conditions that lead to an output or an abstention explicit can facilitate system inspection and governance. Nevertheless, learned or adaptive rejection mechanisms represent a promising extension of \method. Such approaches could learn how to combine the available reliability information from data and potentially adapt the rejection policy to different clinical distributions, at the cost of introducing an additional learned component and reducing the direct control of domain experts over the decision logic. Future work should therefore investigate this trade-off between adaptivity and explicit, interpretable governance.

Future work should also investigate alternative ways of exploiting the enhancer capabilities within \method. While this work focused experimentally on the classification and explanation setting, recent advances in conversational XAI suggest that LLM-based explanation systems could support more interactive and adaptive human-centered workflows~\cite{slack2023explaining,vanbrabant2025echo}. At the same time, transforming technical model outputs into natural language explanations remains a non-trivial problem, as fluent explanations may introduce over-interpretation, loss of objectivity, or unsupported reasoning~\cite{huang2023can,zytek2024llms,havaldar2025tfix}. Exploring interactive and clinician-centered explanation settings therefore represents an important direction for extending \method beyond the current static decision support pipeline.

Another important extension concerns the retrieved documents themselves. While retrieval is a core component of \method and is motivated by the need to ground the enhancer outputs in external knowledge, in this work we did not directly validate the relevance, quality, or usefulness of the retrieved documents. Future work should therefore analyze the retrieval stage more explicitly, either through user studies with clinicians or through LLM-based simulation and ranking strategies~\cite{saad2024ares,es2024ragas}. This would make it possible to assess whether the retrieved evidence is actually aligned with the explanation needs of the end user, rather than simply being topically related to the input case.

Finally, an interesting direction is the simulation of an interactive clinical decision-support environment in which the final user, e.g., the physician, provides feedback to \method over time. Such feedback could take the form of labeled instances, corrections, or confirmations, which would gradually form a case-based memory available to the enhancer. This naturally raises the question of whether in-context learning over such a database could improve enhancer performance and explanation quality~\cite{brown2020language}. Different simulated scenarios could be explored, including idealized cases in which the clinician feedback is always correct, as well as more realistic conditions in which the feedback is itself noisy and may introduce wrongly labeled examples. Studying these settings would be valuable not only from a performance perspective, but also from the standpoint of robustness, since a trustworthy system should remain stable even when the human feedback it receives is imperfect.

Overall, these considerations suggest that \method should be viewed as a modular and extensible framework rather than as a final solution. Future work should therefore focus on improving the individual components of the pipeline, including confidence estimation, explanation evaluation, retrieval validation, and interactive feedback mechanisms, with the broader objective of moving toward more reliable, adaptive, and clinically grounded decision-support systems. \section{Conclusion}
\label{sec:conclusion}

In this work, we proposed \method, a modular framework for trustworthy retrieval-based interpretability with abstention in clinical decision support. The main motivation behind \method is that, while conventional XAI methods provide structured and faithful explanations, they often remain difficult to interpret for domain experts outside of computer science. LLMs can help bridge this gap by translating explanations into more human-like and contextualized forms, but they also introduce new risks related to hallucinations, lack of grounding, and unreliable outputs. 
To address these challenges, \method integrates a traditional black-box classifier and a local explainer with a retrieval-based generative enhancer. These components are coordinated by a rule-based selector that uses prediction agreement, black-box confidence, enhancer neighborhood consistency, and explanation agreement to determine which predictions and explanations are returned and when the system should abstain.

The experimental results show that this layered approach is promising. On the one hand, traditional machine learning models and local explainers remain essential: the black-box classifiers provide the strongest predictive performance, and the local explanation component offers the most reliable explanatory backbone. 
\rev{On the other hand, the enhancer provides a complementary explanatory layer, enriching the framework with natural language explanations that can incorporate external medical knowledge. The experimental results highlight the potential of this integration, but also show that its contribution depends on the specific dataset as well as on the quality of the generated explanations and retrieved evidence. Although the enhancer does not always match the predictive performance of the black-box models, in \method its role is primarily to complement the traditional ML and XAI pipeline rather than replace it.}
This makes the selector a key component of \method, since it regulates the final output according to the available selector signals and allows the system to abstain in uncertain or conflicting cases, reflecting the inherently conservative design of our framework.

\rev{In addition, among the experiments conducted, the matched-coverage comparison shows that \method does not outperform the confidence-only abstention baseline in terms of class-1 F1-score on any of the five datasets. This finding confirms that the contribution of the selector should not be interpreted as a systematic improvement in predictive performance, but rather in terms of its broader role in regulating predictions, explanation usage, and abstention.}

More broadly, our study suggests that trustworthy explainability in healthcare requires not a single model or a single explanation technique, but rather an architecture in which different components play complementary roles. 
In this sense, the contribution of this work is not only empirical, but also methodological: it proposes a way of structuring the interaction between traditional XAI and generative AI in a risk-aware and clinically oriented manner.

At the same time, the integration of LLMs and retrieval-based generation in healthcare raises important practical and ethical issues. Privacy remains a major concern, particularly when integrating LLMs and retrieval-based mechanisms in healthcare~\cite{naretto2020predicting,naretto2022evaluating}. Explanations often require access to sensitive clinical data, and the use of closed-source LLMs may risk violating patient confidentiality and regulations such as GDPR~\cite{yao2024survey,chadwick2024assessments}. Addressing these challenges will require privacy-preserving solutions such as local inference, federated learning~\cite{haffar2024glor,fontana2021new}, and machine unlearning strategies~\cite{blanco2025digital}, particularly when considering the potential future use of systems such as \method in real clinical environments.

In summary, the results suggest that combining predictive models, grounded generation, and abstention mechanisms may represent a promising direction for more reliable clinical decision-support systems.

However, it is important to emphasize that this work is based on an experimental evaluation using publicly available healthcare datasets and does not constitute a prospective clinical validation of \method. Future studies involving healthcare professionals are therefore necessary to assess how its predictions, explanations, and abstention decisions are interpreted and used in real clinical settings.

\section*{Acknowledgements}
This research was partially supported by: The European Union Horizon 2020 program under grant agreement No. 101120763 \emph{TANGO}; The Italian Project Fondo Italiano per la Scienza FIS00001966 ``MIMOSA'';  The ``NP Research, innovation and competitiveness for green and digital transition 2021-2027" co-financed by the EU, the Italian MIMIT and  the Italian MUR, Project AI-PHOQUS ``Artificial Intelligence and Advanced Networks Embedded in Photonics and Quantum Sciences and Technology"; The European Union under the scheme HORIZON-INFRA-2025-01-DEV-02 -- Early phase implementation of ESFRI Projects that entered the ESFRI Roadmap in 2021, Grant Agreement No. 101292277, ``SoBigData IP: SoBigData Implementation Phase''.

\printcredits

\bibliographystyle{cas-model2-names}

\bibliography{mybib}

\clearpage
\bio{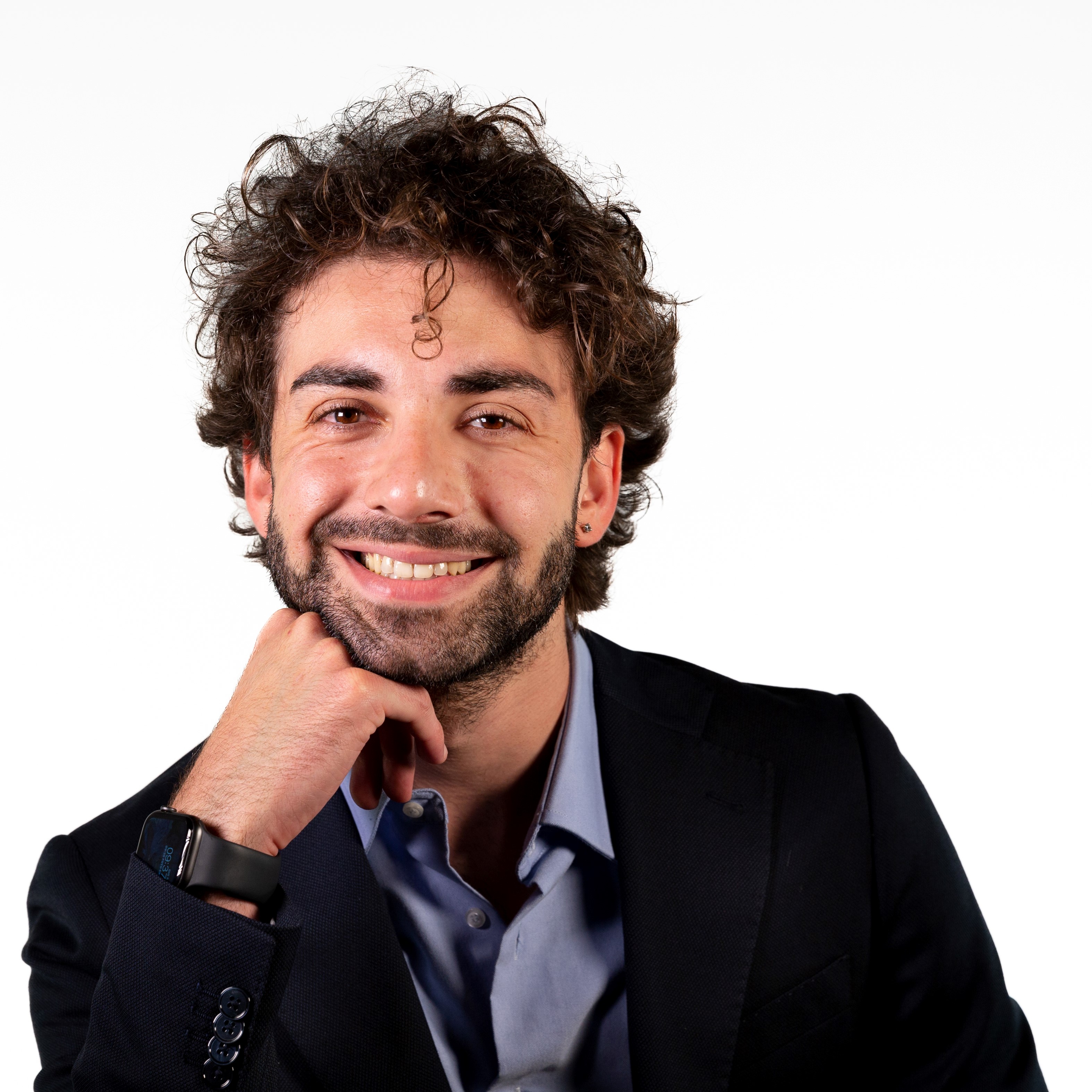}
\textbf{Lorenzo Mannocci}
  received the Phd.D. degree in the Italian National PhD in Artificial Intelligence at the University of Pisa and IIT-CNR.Currently, he is a Research Fellow on the european TANGO project on Hybrid Artificial Intelligence models for detection of (in)authentic behaviour and content. He is interested in the study of bot detection and coordinated online behavior. He also conducts research in Explainable AI and Human-Computer Interaction, with a focus on using RAG-based systems.
\endbio

\bio{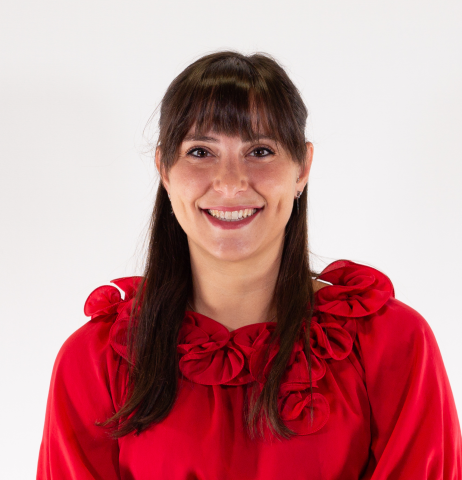}
\textbf{Francesca Naretto} is an Assistant Professor at the University of Pisa, Italy. 
She has a Ph.D. in Data Science from Scuola Normale Superiore, Italy, with a thesis on the synergies and tensions between Data Privacy and Explainability, awarded as Best Ph.D. thesis at the ITADATA 2024 conference. Her research interests are in explainable artificial intelligence, data privacy, fairness, and federated learning. 
\endbio

\bio{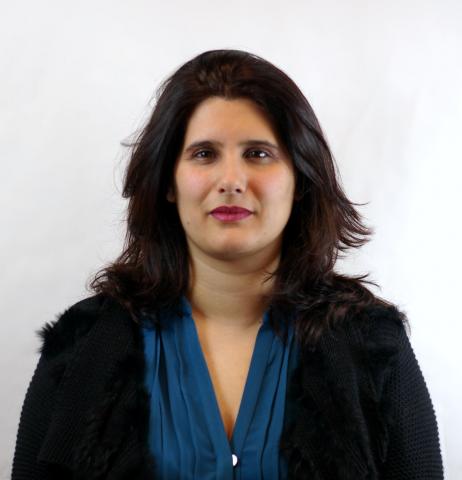}
  \textbf{Anna Monreale}
  is an Assistant Professor at the Computer Science Department of the University of Pisa and a member of the KDD LAB. She has been a visiting student at the Stevens Institute of Technology, USA (2010). Her research interests include big data, social networks analysis, legal and ethical issues rising in mining social and human data. She earned her Ph.D. in Computer Science from the University of Pisa in June 2011 with a dissertation on privacy-by-design in data mining. She is a Privacy-by-Design Ambassador and was a member of the EU Panel of Experts on the Open Science Cloud.
\endbio
\clearpage
\onecolumn
\appendix
\clearpage
\section{LIVER dataset integrity and validation}
\label{sec:app_liver_validation}
\rev{The \liver dataset was obtained from the Kaggle
\textit{Liver Disease Patient Dataset 30K train data}
repository. The original dataset contains 30,691 observations,
with ten predictors and one target variable. Its feature
structure, target encoding, and class distribution closely
resemble those of the Indian Liver Patient Dataset (ILPD),
with approximately 71.4\% of observations belonging to the
positive class. However, the provenance of the additional
observations could not be independently established.
Consequently, the dataset cannot be assumed to represent
\num{30691} independent patient records.

To investigate potential data leakage, we first performed
an exact-duplicate analysis on the original dataset.
We identified 11,323 duplicate observations sharing
identical features and labels, together with two groups
of identical feature vectors associated with conflicting
labels. Moreover, in the original train/test partition,
\num{3,341} of the \num{6,137} test instances had at least one exact
feature-vector match in the training set. We therefore
revised the preprocessing procedure by removing records
with conflicting labels and retaining only one representative
for each duplicated feature vector before splitting the data.
An additional de-duplication step was performed after
imputation. The resulting dataset contains \num{19075} unique
observations, divided into \num{15300} training instances and
\num{3775} test instances. An exact feature-vector comparison
between the two partitions confirmed that no exact
train--test duplicates remain.

We additionally investigated the presence of near-duplicate
observations across the training and test partitions.
Two observations were considered near-duplicates when
they shared the same gender and the absolute difference
in each of the nine numerical predictors did not exceed
a predefined tolerance, expressed as a percentage of the
corresponding feature's observed range. For example,
under a 2\% tolerance, two observations must have the
same gender, while the difference in every numerical
feature must be at most 2\% of its observed range.
For each test instance, we checked whether at least one
training instance satisfied these conditions.

Using tolerances of 1\%, 2\%, and 5\%, respectively,
147 (3.89\%), 1,632 (43.23\%), and 3,439 (91.10\%)
of the 3,775 test instances had at least one near-duplicate
in the training partition. Among the 1,632 test instances
satisfying the 2\% criterion, 1,562 (95.71\%) shared
the same true class label as their nearest training neighbor.
These results indicate substantial similarity between
training and test observations, although the proportion
of near-duplicates depends strongly on the adopted tolerance.
Importantly, similar clinical feature vectors do not
necessarily correspond to repeated patient records.
Therefore, no additional observations were removed
based solely on feature similarity.

To further investigate the unusually high predictive
performance, we trained an additional decision tree
using the entropy criterion, without restricting its
maximum depth, and examined its feature importance. The most influential predictors were
alkaline phosphatase (0.227), direct bilirubin (0.155),
alanine aminotransferase (0.138), aspartate aminotransferase
(0.129), and total proteins (0.127).
These results indicate that the tree relies on multiple
biochemical features rather than being dominated by
a single predictor. However, feature importance alone
cannot establish whether these relationships reflect
genuine clinical patterns or artifacts of dataset construction.

Following de-duplication, the black-box classifiers were
retrained and all experiments involving \liver were repeated.
Random Forest and EBM continued to achieve near-perfect
predictive performance, with class $1$ F1-scores of
0.999627 and 0.999253, respectively. These results indicate
that exact train--test duplication alone does not explain
the unusually high predictive performance observed on
this dataset. Nevertheless, the strong predictive
relationships involving several biochemical features,
the substantial similarity between training and test
observations, and the uncertain provenance of the expanded
dataset prevent us from establishing whether the observed
separability reflects genuine clinical patterns or artifacts
of dataset construction. Consequently, these results should
not be interpreted as evidence of clinical generalization.}

\section{Cosine similarity distributions of synthetic neighborhoods}
\label{sec:app_neighborhood_similarity}
\begin{figure}[pos=H]
    \centering
\includegraphics[width=0.55\columnwidth]{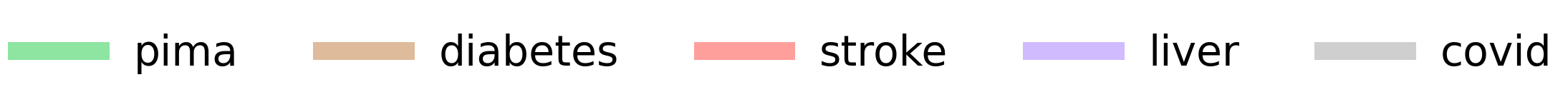}

    \begin{subfigure}[b]{\columnwidth}
        \centering
        \includegraphics[width=0.5\columnwidth]{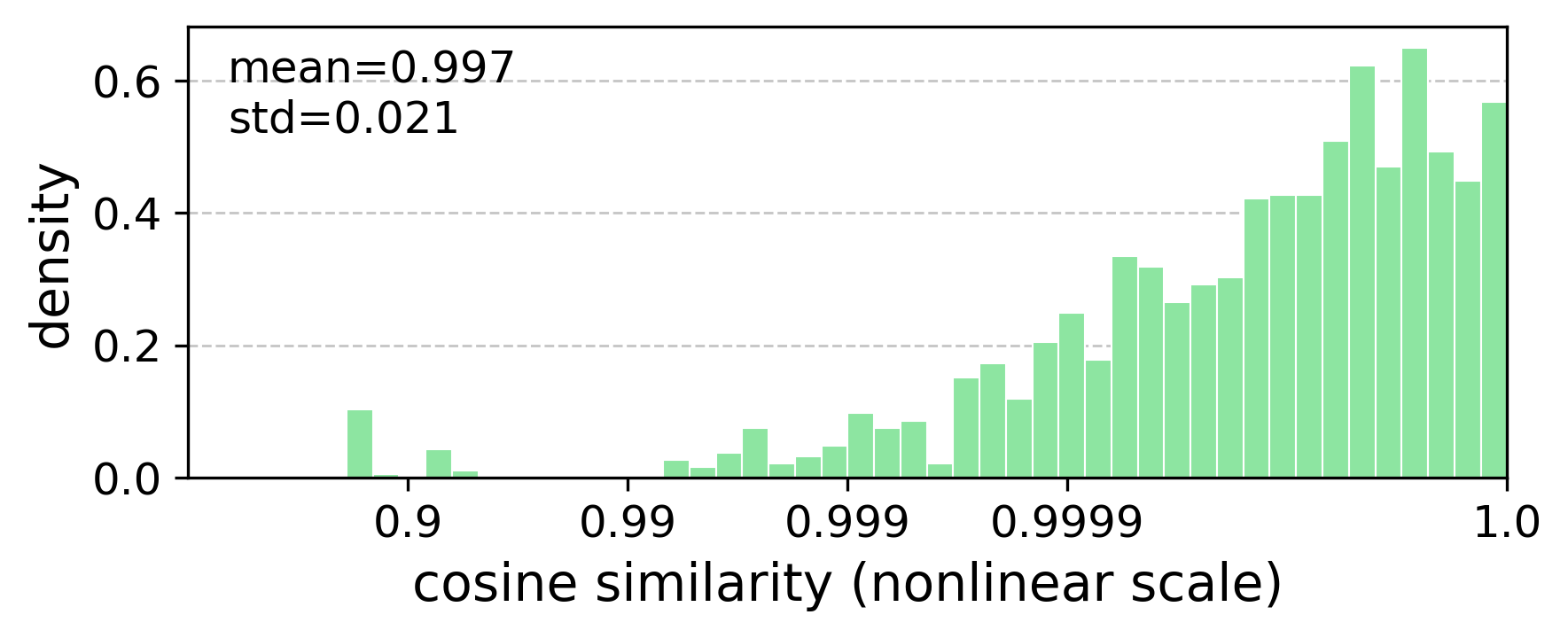}
        \caption{\pima.}
        \label{fig:synthetic_neighbor_similarity_log_pima}
    \end{subfigure}

    \begin{subfigure}[b]{\columnwidth}
        \centering
        \includegraphics[width=0.5\columnwidth]{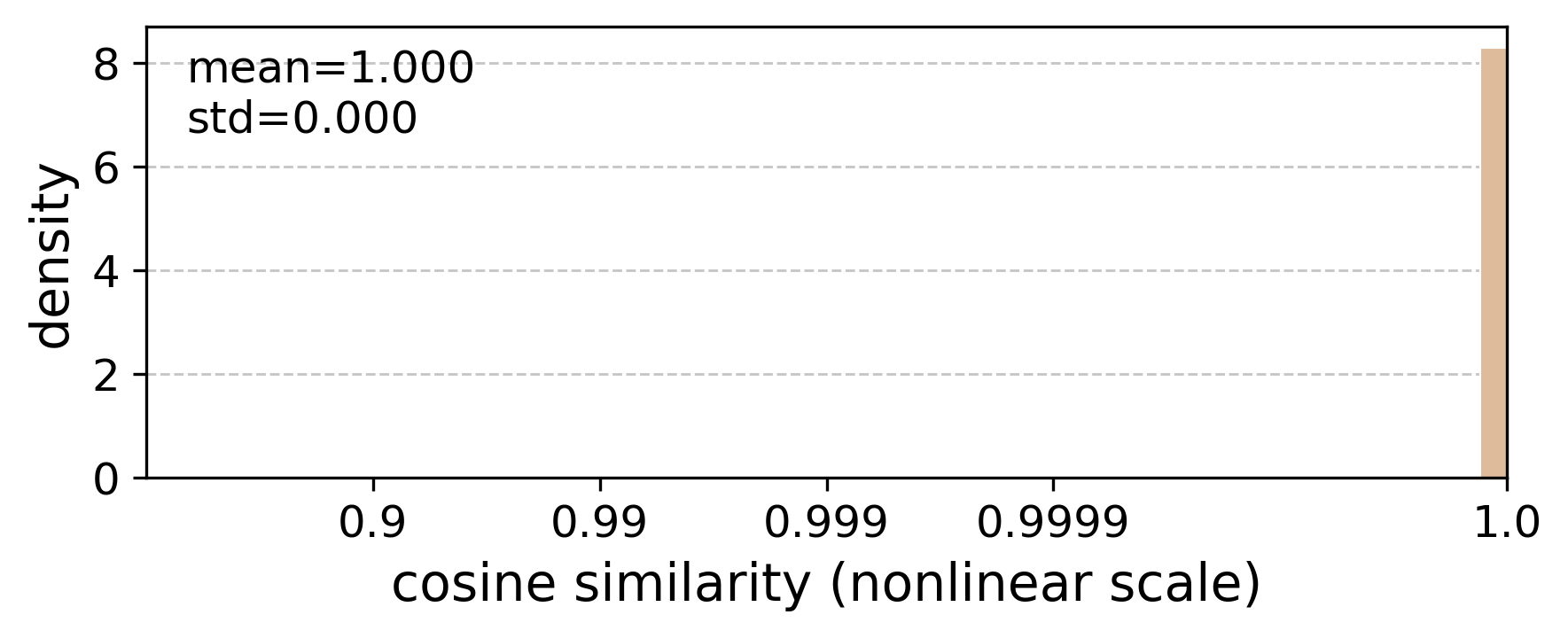}
        \caption{\diabetes.}
        \label{fig:synthetic_neighbor_similarity_log_diabetes}
    \end{subfigure}

    \begin{subfigure}[b]{\columnwidth}
        \centering
        \includegraphics[width=0.5\columnwidth]{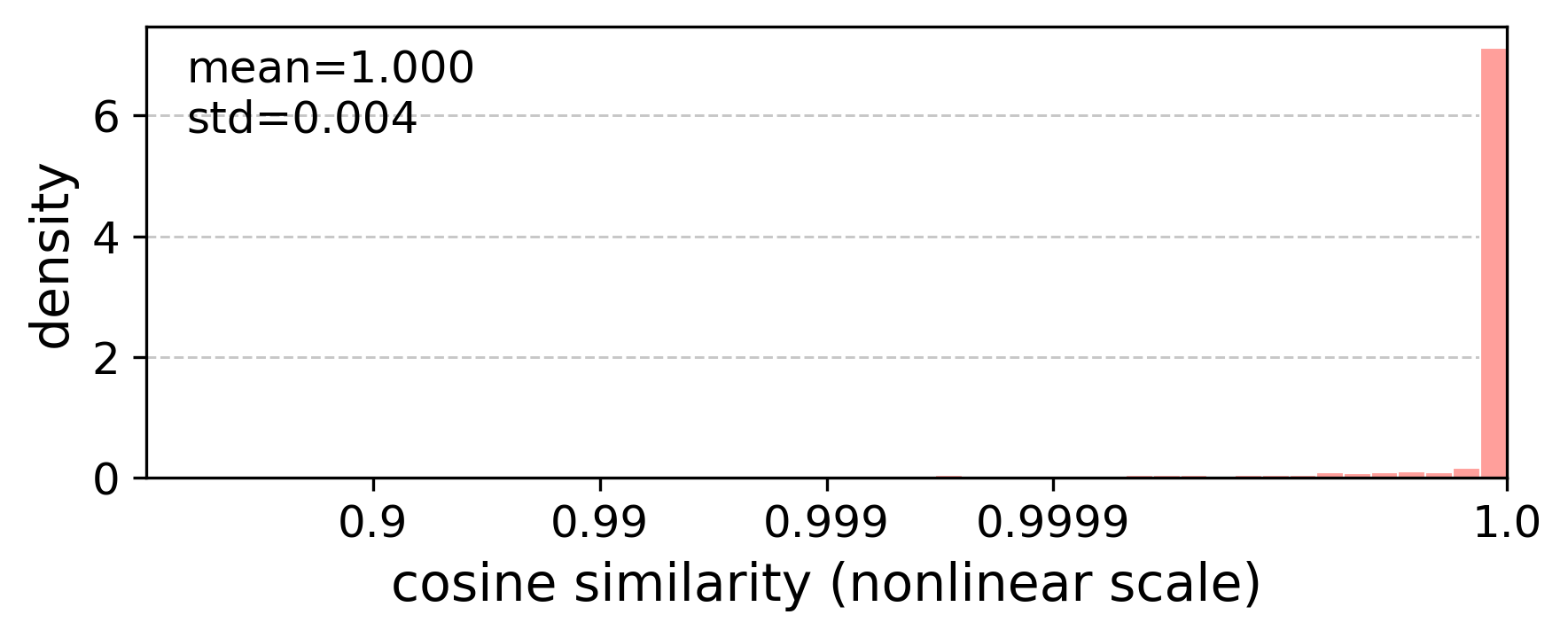}
        \caption{\stroke.}
        \label{fig:synthetic_neighbor_similarity_log_stroke}
    \end{subfigure}

    \begin{subfigure}[b]{\columnwidth}
        \centering
        \includegraphics[width=0.5\columnwidth]{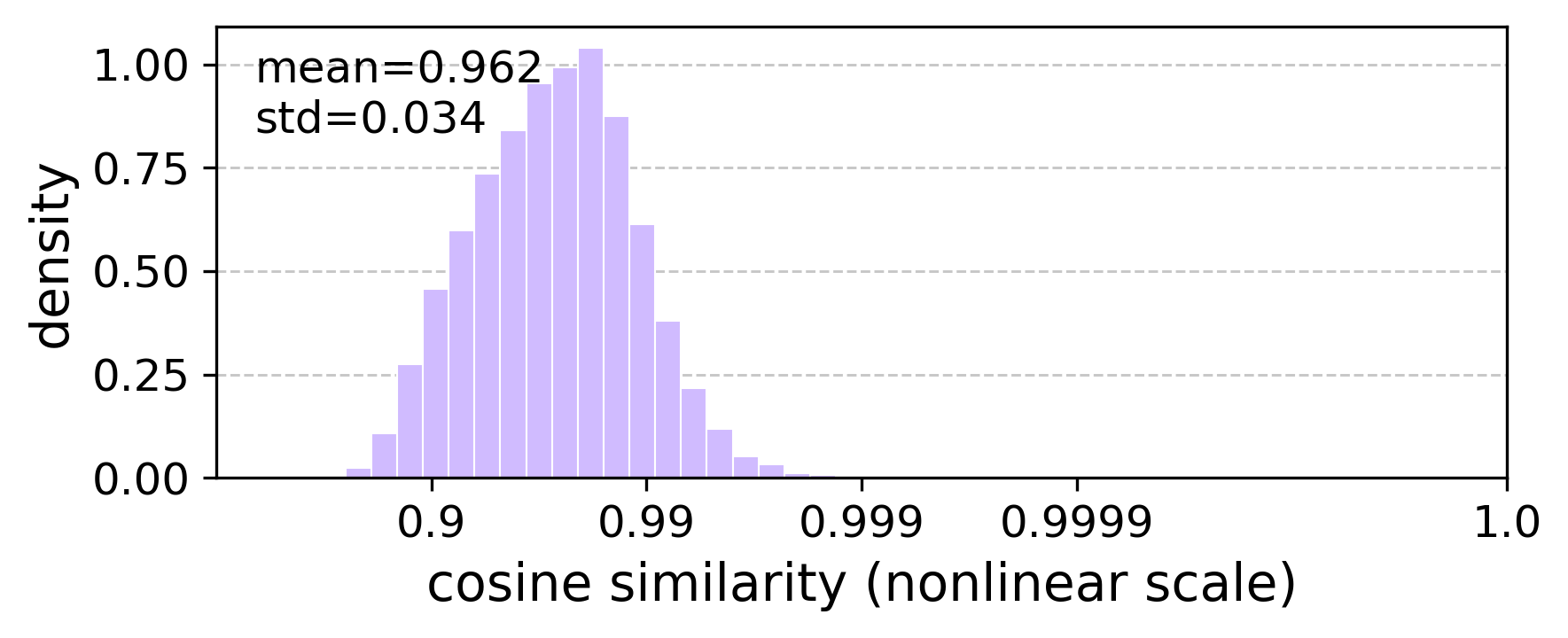}
        \caption{\liver.}
        \label{fig:synthetic_neighbor_similarity_log_liver}
    \end{subfigure}

    \begin{subfigure}[b]{\columnwidth}
        \centering
        \includegraphics[width=0.5\columnwidth]{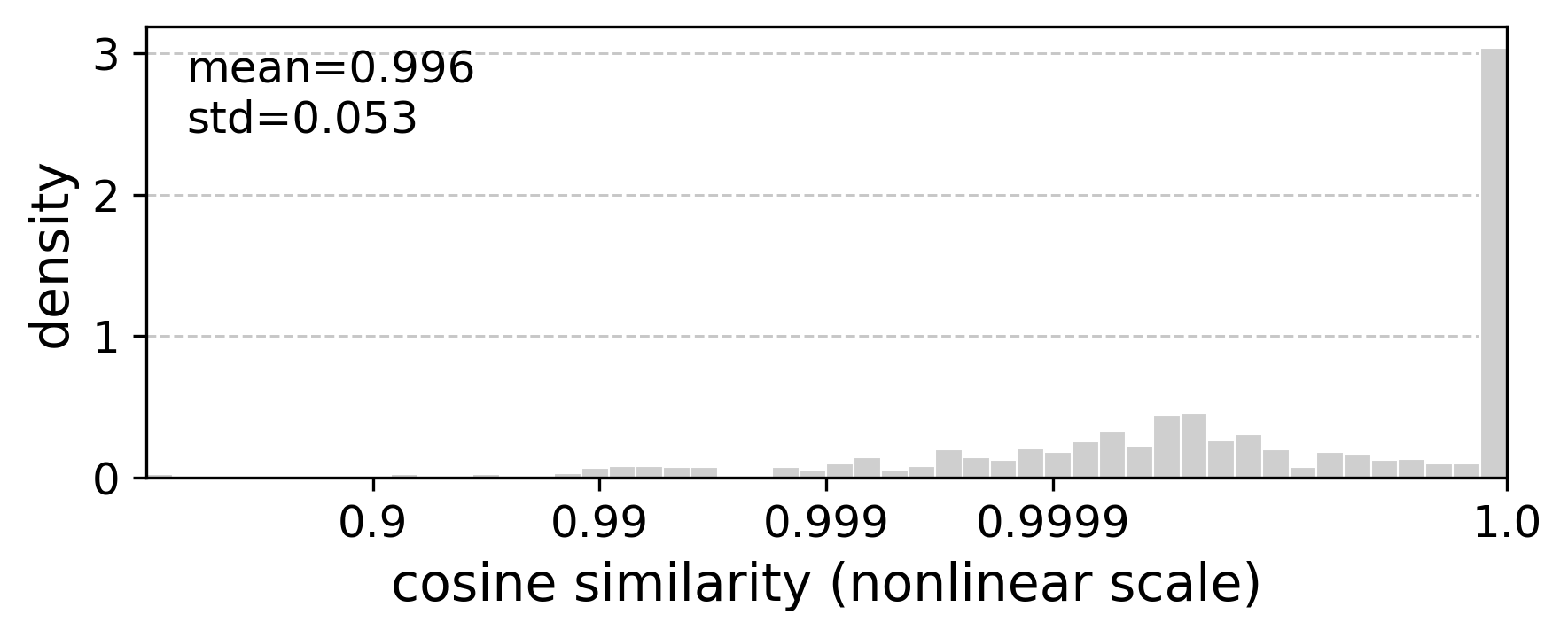}
        \caption{\covid.}
        \label{fig:synthetic_neighbor_similarity_log_covid}
    \end{subfigure}

    \caption{
        \rev{
        Distributions of cosine similarity between test instances
        and their selected synthetic neighbors across the five
        datasets. The horizontal axis is transformed using
        $-\log_{10}(1-s)$, where $s$ denotes cosine similarity,
        to better visualize differences between values close
        to $1$. Tick labels report the original cosine similarity
        values.}
    }
    \label{fig:synthetic_neighbor_similarity_log_transformed}
\end{figure} 
\clearpage
\section{Black-box validation}
\label{sec:app_blackbox_validation}

\subsection{Black-box cross-validation analysis}
\label{sec:app_blackbox_cross_validation}
\begin{table}[pos=H]
    \caption{Stratified cross-validation performance of the black-box classifiers across datasets. Results are reported as mean $\pm$ standard deviation across validation folds. For each dataset and model, the table reports precision ($p$), recall ($r$), and F1-score ($f1$) for both classes, macro-averaged precision ($p_M$), recall ($r_M$), and F1-score ($f1_M$), together with accuracy ($acc$). Across all datasets, class $1$ corresponds to the presence of the target disease or medical condition.}
    \label{tab:blackbox_cross_validation}
    \centering
    \setlength{\tabcolsep}{3pt}
    \scalebox{0.76}{
    \begin{tabular}{ccllllllllll}
        \toprule
        \textbf{dataset} & \textbf{model} & $p_0$ & $r_0$ & $f1_0$ & $p_1$ & $r_1$ & $f1_1$ & $p_M$ & $r_M$ & $f1_M$ & $acc$ \\
        \midrule
        \multirow{4}{*}{\pima} & \rf & $0.889 \pm 0.055$ & $0.795 \pm 0.062$ & $0.839 \pm 0.053$ & $0.816 \pm 0.050$ & $0.900 \pm 0.049$ & $0.855 \pm 0.044$ & $0.852 \pm 0.049$ & $0.847 \pm 0.048$ & $0.847 \pm 0.049$ & $0.847 \pm 0.048$ \\
         & \ebm & $0.869 \pm 0.065$ & $0.792 \pm 0.050$ & $0.828 \pm 0.048$ & $0.809 \pm 0.045$ & $0.878 \pm 0.064$ & $0.841 \pm 0.047$ & $0.839 \pm 0.050$ & $0.835 \pm 0.047$ & $0.835 \pm 0.047$ & $0.835 \pm 0.047$ \\
         & \cb & $0.836 \pm 0.041$ & $0.782 \pm 0.061$ & $0.807 \pm 0.043$ & $0.798 \pm 0.047$ & $0.845 \pm 0.044$ & $0.820 \pm 0.036$ & $0.817 \pm 0.038$ & $0.814 \pm 0.038$ & $0.813 \pm 0.039$ & $0.814 \pm 0.038$ \\
         & \xgb & $0.888 \pm 0.055$ & $0.762 \pm 0.054$ & $0.820 \pm 0.048$ & $0.793 \pm 0.044$ & $0.902 \pm 0.049$ & $0.843 \pm 0.041$ & $0.840 \pm 0.046$ & $0.832 \pm 0.044$ & $0.832 \pm 0.045$ & $0.832 \pm 0.044$ \\
        \midrule
        \multirow{4}{*}{\diabetes} & \rf & $0.771 \pm 0.008$ & $0.710 \pm 0.002$ & $0.739 \pm 0.004$ & $0.731 \pm 0.003$ & $0.789 \pm 0.010$ & $0.759 \pm 0.006$ & $0.751 \pm 0.006$ & $0.749 \pm 0.005$ & $0.749 \pm 0.005$ & $0.749 \pm 0.005$ \\
         & \ebm & $0.773 \pm 0.010$ & $0.710 \pm 0.002$ & $0.740 \pm 0.004$ & $0.732 \pm 0.003$ & $0.792 \pm 0.012$ & $0.761 \pm 0.007$ & $0.753 \pm 0.006$ & $0.751 \pm 0.006$ & $0.750 \pm 0.006$ & $0.751 \pm 0.006$ \\
         & \cb & $0.776 \pm 0.011$ & $0.709 \pm 0.004$ & $0.741 \pm 0.005$ & $0.732 \pm 0.004$ & $0.795 \pm 0.012$ & $0.762 \pm 0.007$ & $0.754 \pm 0.007$ & $0.752 \pm 0.006$ & $0.752 \pm 0.006$ & $0.752 \pm 0.006$ \\
         & \xgb & $0.774 \pm 0.010$ & $0.710 \pm 0.003$ & $0.741 \pm 0.005$ & $0.732 \pm 0.004$ & $0.793 \pm 0.011$ & $0.762 \pm 0.007$ & $0.753 \pm 0.007$ & $0.752 \pm 0.006$ & $0.751 \pm 0.006$ & $0.752 \pm 0.006$ \\
        \midrule
        \multirow{4}{*}{\stroke} & \rf & $1.000 \pm 0.000$ & $0.889 \pm 0.011$ & $0.941 \pm 0.006$ & $0.900 \pm 0.009$ & $1.000 \pm 0.000$ & $0.948 \pm 0.005$ & $0.950 \pm 0.004$ & $0.945 \pm 0.005$ & $0.944 \pm 0.006$ & $0.945 \pm 0.005$ \\
         & \ebm & $0.999 \pm 0.003$ & $0.915 \pm 0.010$ & $0.955 \pm 0.005$ & $0.922 \pm 0.008$ & $0.999 \pm 0.003$ & $0.959 \pm 0.004$ & $0.960 \pm 0.004$ & $0.957 \pm 0.005$ & $0.957 \pm 0.005$ & $0.957 \pm 0.005$ \\
         & \cb & $0.971 \pm 0.004$ & $0.815 \pm 0.021$ & $0.886 \pm 0.012$ & $0.841 \pm 0.015$ & $0.976 \pm 0.004$ & $0.903 \pm 0.008$ & $0.906 \pm 0.007$ & $0.895 \pm 0.010$ & $0.894 \pm 0.010$ & $0.895 \pm 0.010$ \\
         & \xgb & $1.000 \pm 0.000$ & $0.912 \pm 0.017$ & $0.954 \pm 0.009$ & $0.919 \pm 0.014$ & $1.000 \pm 0.000$ & $0.958 \pm 0.008$ & $0.960 \pm 0.007$ & $0.956 \pm 0.009$ & $0.956 \pm 0.009$ & $0.956 \pm 0.009$ \\
        \midrule
        \multirow{4}{*}{\liver} & \rf & $1.000 \pm 0.000$ & $0.999 \pm 0.001$ & $1.000 \pm 0.000$ & $0.999 \pm 0.001$ & $1.000 \pm 0.000$ & $1.000 \pm 0.000$ & $1.000 \pm 0.000$ & $1.000 \pm 0.000$ & $1.000 \pm 0.000$ & $1.000 \pm 0.000$ \\
         & \ebm & $0.999 \pm 0.001$ & $1.000 \pm 0.001$ & $0.999 \pm 0.000$ & $1.000 \pm 0.001$ & $0.999 \pm 0.001$ & $0.999 \pm 0.000$ & $0.999 \pm 0.000$ & $0.999 \pm 0.000$ & $0.999 \pm 0.000$ & $0.999 \pm 0.000$ \\
         & \cb & $0.955 \pm 0.006$ & $0.996 \pm 0.003$ & $0.975 \pm 0.004$ & $0.996 \pm 0.003$ & $0.953 \pm 0.006$ & $0.974 \pm 0.004$ & $0.975 \pm 0.004$ & $0.974 \pm 0.004$ & $0.974 \pm 0.004$ & $0.974 \pm 0.004$ \\
         & \xgb & $0.997 \pm 0.001$ & $0.999 \pm 0.001$ & $0.998 \pm 0.001$ & $0.999 \pm 0.001$ & $0.997 \pm 0.001$ & $0.998 \pm 0.001$ & $0.998 \pm 0.001$ & $0.998 \pm 0.001$ & $0.998 \pm 0.001$ & $0.998 \pm 0.001$ \\
        \midrule
        \multirow{4}{*}{\covid} & \rf & $0.900 \pm 0.054$ & $0.996 \pm 0.005$ & $0.945 \pm 0.031$ & $0.995 \pm 0.006$ & $0.886 \pm 0.068$ & $0.936 \pm 0.040$ & $0.948 \pm 0.028$ & $0.941 \pm 0.035$ & $0.940 \pm 0.035$ & $0.941 \pm 0.035$ \\
         & \ebm & $0.936 \pm 0.039$ & $0.991 \pm 0.008$ & $0.962 \pm 0.018$ & $0.991 \pm 0.009$ & $0.930 \pm 0.045$ & $0.959 \pm 0.021$ & $0.964 \pm 0.016$ & $0.961 \pm 0.020$ & $0.961 \pm 0.020$ & $0.961 \pm 0.020$ \\
         & \cb & $0.934 \pm 0.031$ & $0.973 \pm 0.009$ & $0.953 \pm 0.016$ & $0.972 \pm 0.009$ & $0.930 \pm 0.036$ & $0.950 \pm 0.019$ & $0.953 \pm 0.016$ & $0.952 \pm 0.018$ & $0.952 \pm 0.018$ & $0.952 \pm 0.018$ \\
         & \xgb & $0.934 \pm 0.032$ & $0.966 \pm 0.016$ & $0.950 \pm 0.017$ & $0.965 \pm 0.015$ & $0.930 \pm 0.037$ & $0.947 \pm 0.020$ & $0.950 \pm 0.017$ & $0.948 \pm 0.019$ & $0.948 \pm 0.019$ & $0.948 \pm 0.019$ \\
        \bottomrule
    \end{tabular}
    }
\end{table}
 
\subsection{Selected black-box hyperparameters}
\label{sec:app_blackbox_hyperparameters}

\begin{table}[pos=H]
    \caption{
        Selected hyperparameters for the Random Forest classifier across datasets.
    }
    \label{tab:rf_hyperparameters}
    \centering
    \setlength{\tabcolsep}{4pt}
    \scalebox{0.82}{
    \begin{tabular}{lcccccccc}
        \toprule
        \textbf{dataset}
        & \textbf{bootstrap}
        & \textbf{class weight}
        & \textbf{criterion}
        & \textbf{max depth}
        & \textbf{max features}
        & \textbf{min leaf}
        & \textbf{min split}
        & \textbf{estimators} \\
        \midrule

        \pima
        & True
        & None
        & gini
        & 20
        & sqrt
        & 2
        & 5
        & 200 \\

        \diabetes
        & True
        & None
        & gini
        & 10
        & sqrt
        & 4
        & 2
        & 200 \\

        \stroke
        & False
        & None
        & gini
        & 10
        & sqrt
        & 1
        & 2
        & 200 \\

        \liver
        & True
        & None
        & entropy
        & None
        & sqrt
        & 1
        & 5
        & 500 \\

        \covid
        & True
        & None
        & entropy
        & None
        & sqrt
        & 1
        & 5
        & 500 \\

        \bottomrule
    \end{tabular}
    }
\end{table}

\begin{table}[pos=H]
    \caption{
        Selected hyperparameters for the Explainable Boosting Machine classifier across datasets.
    }
    \label{tab:ebm_hyperparameters}
    \centering
    \setlength{\tabcolsep}{6pt}
    \begin{tabular}{lccccc}
        \toprule
        \textbf{dataset}
        & \textbf{interactions}
        & \textbf{learning rate}
        & \textbf{max bins}
        & \textbf{max leaves}
        & \textbf{max rounds} \\
        \midrule

        \pima
        & 15
        & 0.05
        & 128
        & 6
        & 300 \\

        \diabetes
        & 15
        & 0.01
        & 64
        & 3
        & 200 \\

        \stroke
        & 15
        & 0.03
        & 256
        & 6
        & 300 \\

        \liver
        & 15
        & 0.05
        & 256
        & 6
        & 300 \\

        \covid
        & 15
        & 0.05
        & 256
        & 6
        & 300 \\

        \bottomrule
    \end{tabular}
\end{table}

\begin{table}[pos=H]
    \caption{
        Selected hyperparameters for the CatBoost classifier across datasets.
    }
    \label{tab:cb_hyperparameters}
    \centering
    \setlength{\tabcolsep}{8pt}
    \begin{tabular}{lcccc}
        \toprule
        \textbf{dataset}
        & \textbf{depth}
        & \textbf{iterations}
        & \textbf{L2 leaf reg.}
        & \textbf{learning rate} \\
        \midrule

        \pima
        & 5
        & 200
        & 10
        & 0.05 \\

        \diabetes
        & 5
        & 200
        & 5
        & 0.05 \\

        \stroke
        & 5
        & 200
        & 5
        & 0.05 \\

        \liver
        & 5
        & 200
        & 5
        & 0.05 \\

        \covid
        & 5
        & 200
        & 5
        & 0.05 \\

        \bottomrule
    \end{tabular}
\end{table}

\begin{table}[pos=H]
    \caption{
      Selected hyperparameters for the XGBoost classifier across datasets.
    }
    \label{tab:xgb_hyperparameters}
    \centering
    \setlength{\tabcolsep}{3.5pt}
    \scalebox{1}{
    \begin{tabular}{lcccccccc}
        \toprule
        \textbf{dataset}
        & \textbf{colsample}
        & \textbf{gamma}
        & \textbf{learning rate}
        & \textbf{max depth}
        & \textbf{estimators}
        & \textbf{reg. $\alpha$}
        & \textbf{reg. $\lambda$}
        & \textbf{subsample} \\
        \midrule

        \pima
        & 0.8
        & 0
        & 0.03
        & 7
        & 300
        & 0.1
        & 2
        & 0.8 \\

        \diabetes
        & 0.8
        & 0
        & 0.03
        & 7
        & 300
        & 0.1
        & 2
        & 0.8 \\

        \stroke
        & 1
        & 0
        & 0.3
        & 7
        & 30
        & 0
        & 1
        & 1 \\

        \liver
        & 1
        & 0
        & 0.3
        & 7
        & 30
        & 0
        & 1
        & 1 \\

        \covid
        & 1
        & 0
        & 0.3
        & 7
        & 30
        & 0
        & 1
        & 1 \\

        \bottomrule
    \end{tabular}
    }
\end{table} 
\section{Selected enhancer parameters}
\label{sec:enhancer_parameters}
\begin{table}[pos=H]
    \revtab
    \caption{
        \rev{LLM decoding configurations adopted for the enhancer.
        N/A indicates parameters that do not affect generation when
        sampling is disabled. The generation limit is expressed as
        the total sequence length (\texttt{max\_length}) or the
        maximum number of newly generated tokens
        (\texttt{max\_new\_tokens}), depending on the backend.
        No explicit random seed was configured for LLM inference; the seed is marked as N/A when sampling is disabled.}
    }
    \label{tab:llm_decoding}
    \centering
    \setlength{\tabcolsep}{5pt}
    \scalebox{1}{
    \begin{tabular}{lcccccl}
        \toprule
        \textbf{LLM}
        & \textbf{sampling}
        & \textbf{temperature}
        & \textbf{top-p}
        & \textbf{top-k}
        & \textbf{seed}
        & \textbf{generation limit} \\
        \midrule

        \mixtral
        & False & N/A & N/A & N/A
        & N/A & \texttt{max\_length=32768} \\

        \llama
        & False & N/A & N/A & N/A
        & N/A& \texttt{max\_length=4096} \\

        \meditron
        & True & 0.1 & 1.0 & 50
        & Not set & \texttt{max\_new\_tokens=2048} \\

        \bottomrule
    \end{tabular}
    }
\end{table} 
\section{Confidence and consistency score distributions for correct and incorrect predictions}
\label{sec:app_confidence_distributions}
\begin{figure}[pos=H]
    \centering

\begin{minipage}{0.55\linewidth}
        \centering
        \includegraphics[width=0.90\linewidth]{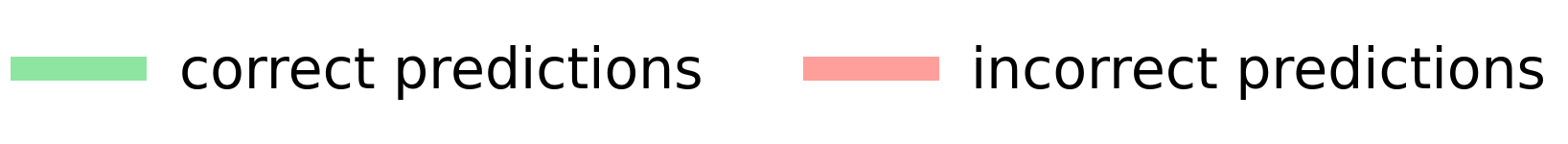}
    \end{minipage}

\begin{minipage}{0.48\linewidth}
        \centering
        \includegraphics[width=0.90\linewidth]{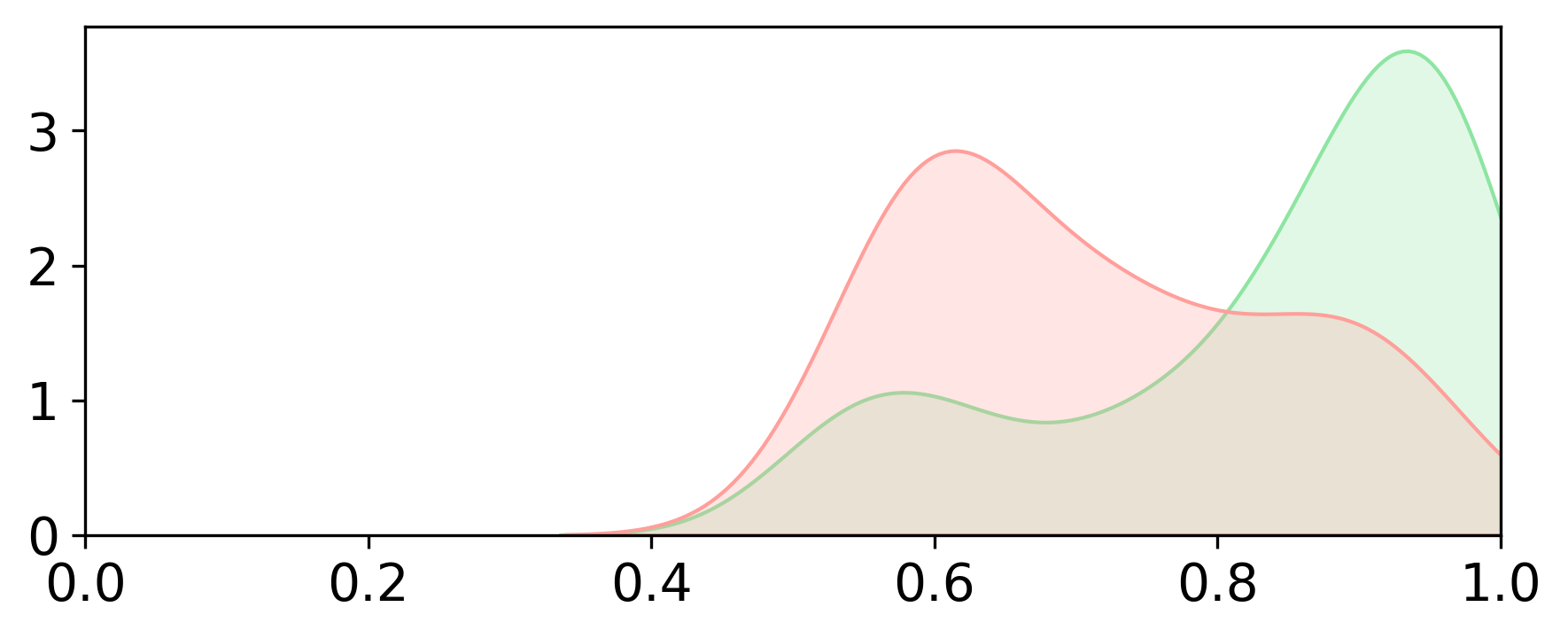}
        \subcaption{\pima: \cb.}
        \label{fig:conf_dist_pima_bb}
    \end{minipage}
    \begin{minipage}{0.48\linewidth}
        \centering
        \includegraphics[width=0.90\linewidth]{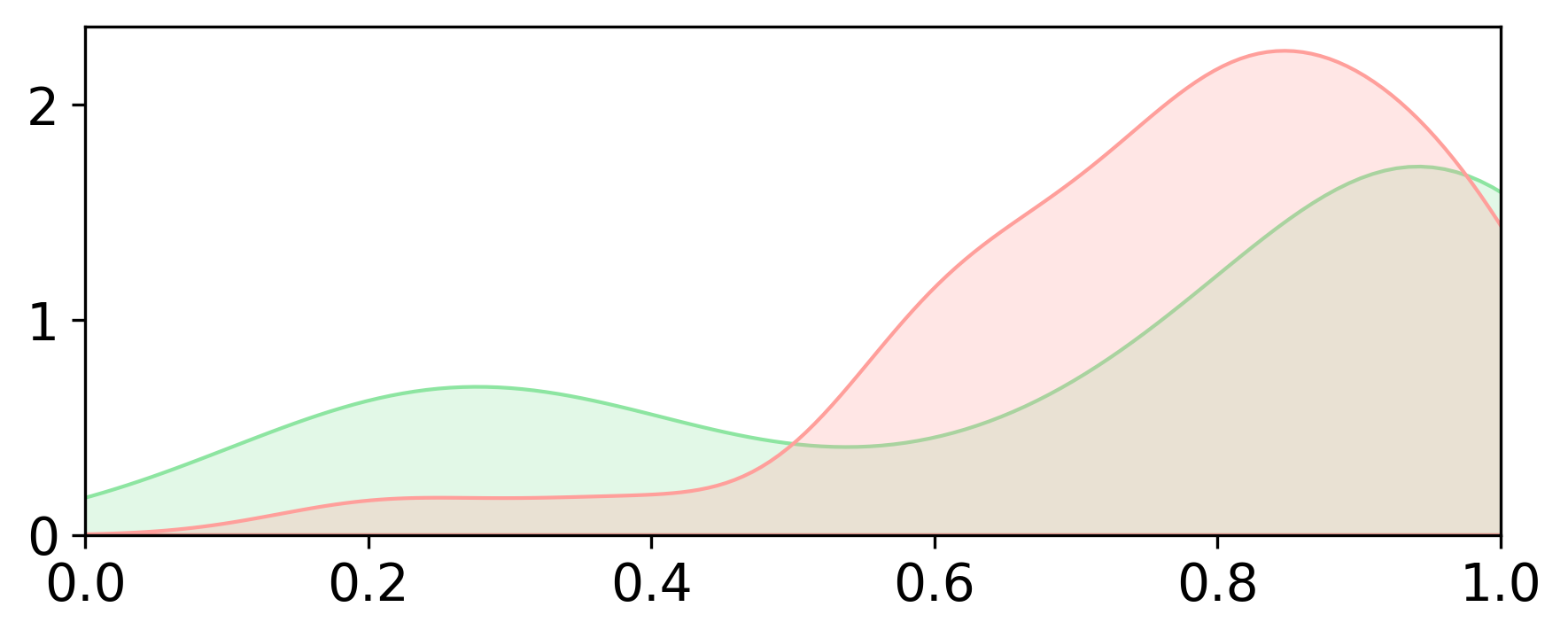}
        \subcaption{\pima: \llamarag.}
        \label{fig:conf_dist_pima_enhancer}
    \end{minipage}

\begin{minipage}{0.48\linewidth}
        \centering
        \includegraphics[width=0.90\linewidth]{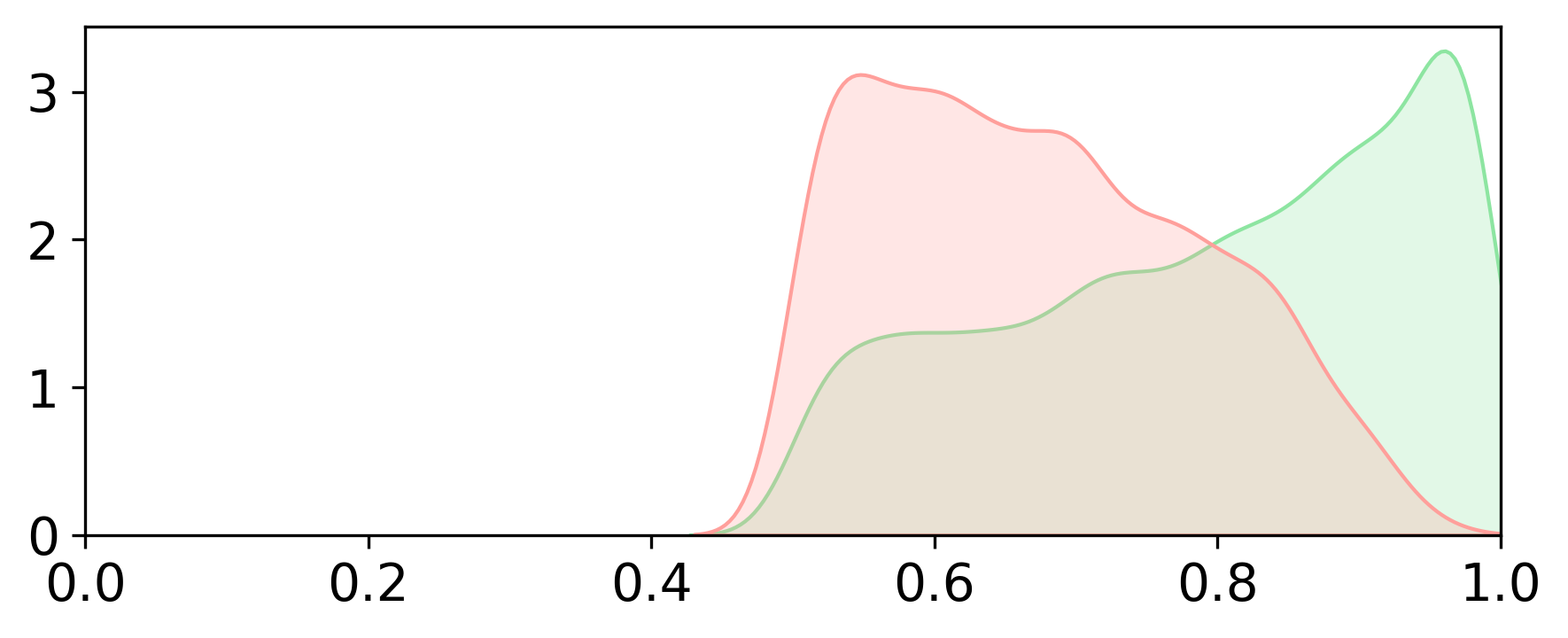}
        \subcaption{\diabetes: \cb.}
        \label{fig:conf_dist_diabetes_bb}
    \end{minipage}
    \begin{minipage}{0.48\linewidth}
        \centering
        \includegraphics[width=0.90\linewidth]{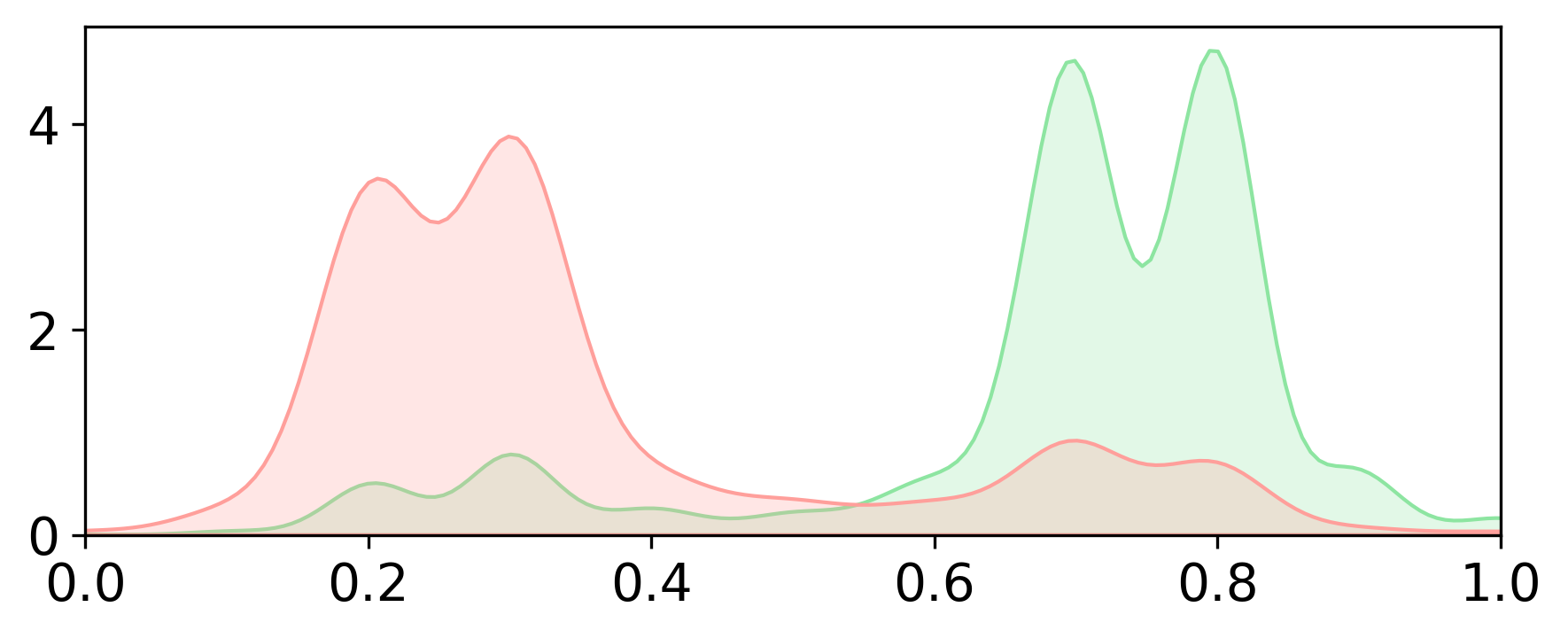}
        \subcaption{\diabetes: \llamarag.}
        \label{fig:conf_dist_diabetes_enhancer}
    \end{minipage}

\begin{minipage}{0.48\linewidth}
        \centering
        \includegraphics[width=0.90\linewidth]{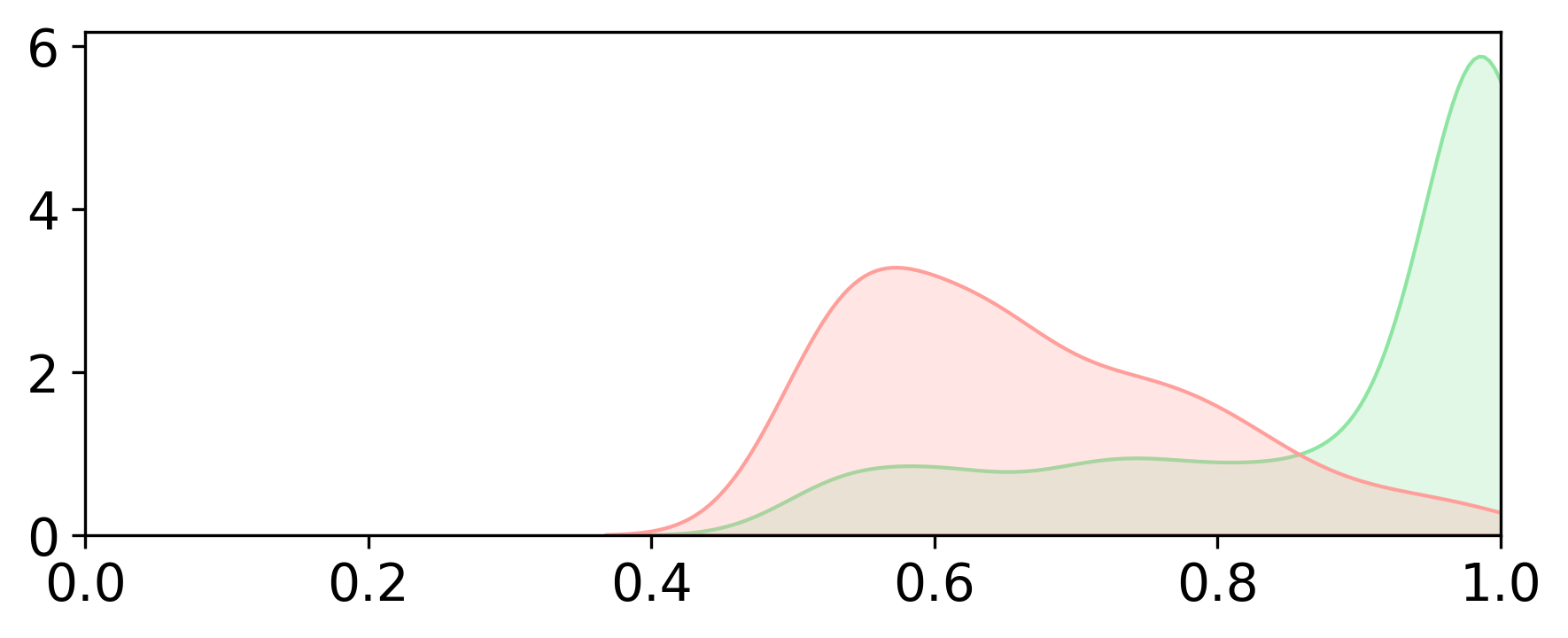}
        \subcaption{\stroke: \cb.}
        \label{fig:conf_dist_stroke_bb}
    \end{minipage}
    \begin{minipage}{0.48\linewidth}
        \centering
        \includegraphics[width=0.90\linewidth]{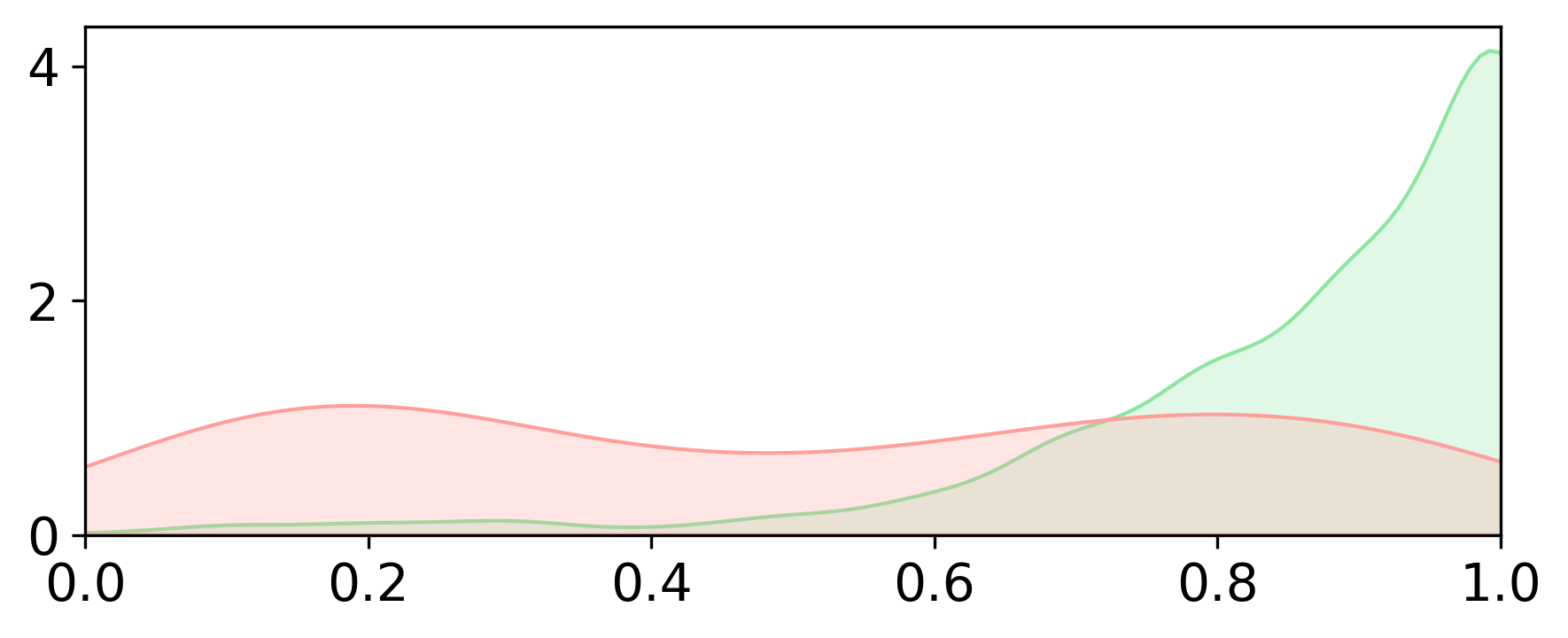}
        \subcaption{\stroke: \llamarag.}
        \label{fig:conf_dist_stroke_enhancer}
    \end{minipage}

\begin{minipage}{0.48\linewidth}
        \centering
        \includegraphics[width=0.90\linewidth]{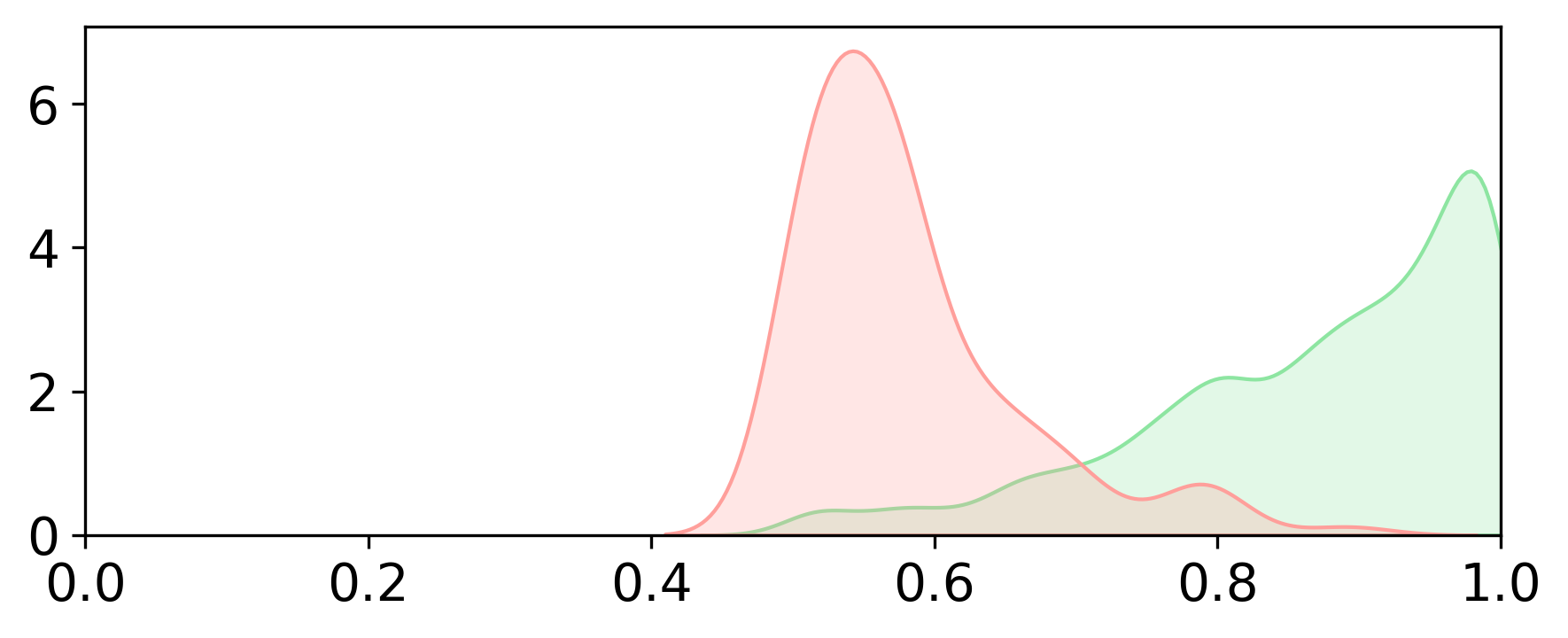}
        \subcaption{\liver: \cb.}
        \label{fig:conf_dist_liver_bb}
    \end{minipage}
    \begin{minipage}{0.48\linewidth}
        \centering
        \includegraphics[width=0.90\linewidth]{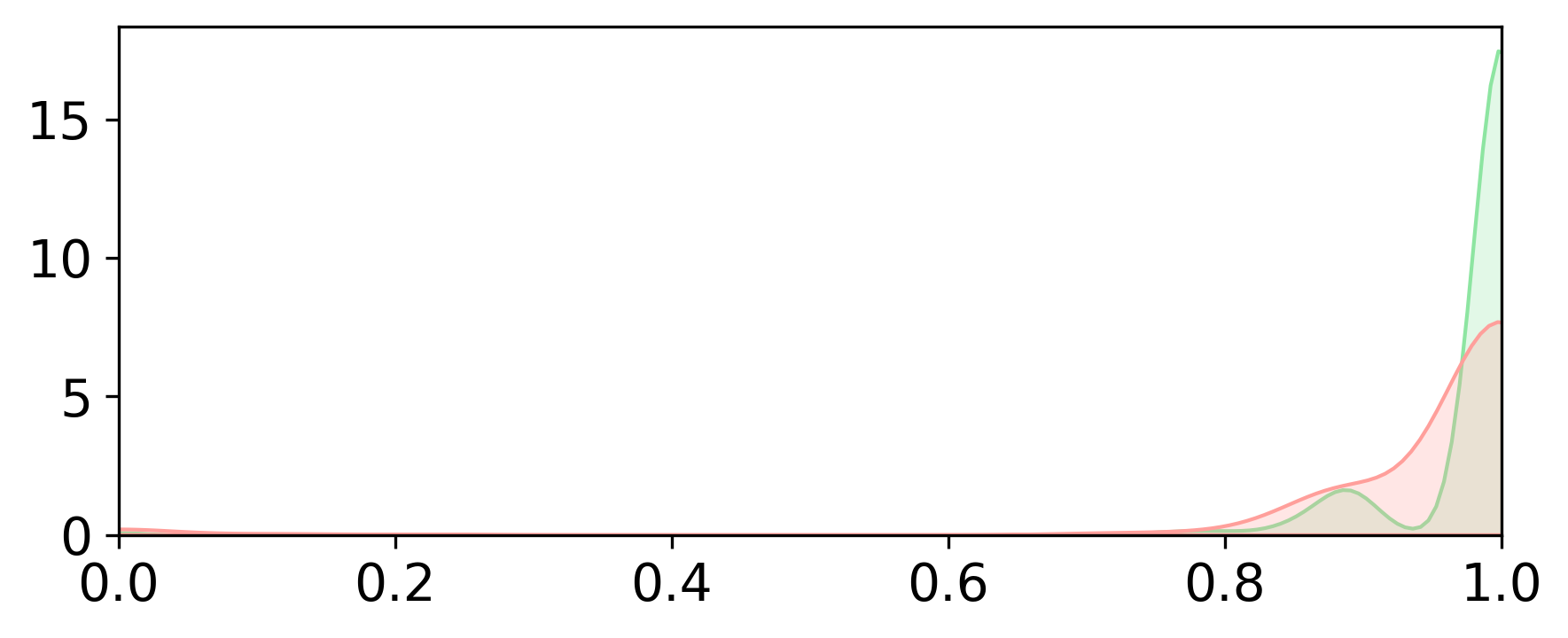}
        \subcaption{\liver: \llamarag.}
        \label{fig:conf_dist_liver_enhancer}
    \end{minipage}

\begin{minipage}{0.48\linewidth}
        \centering
        \includegraphics[width=0.90\linewidth]{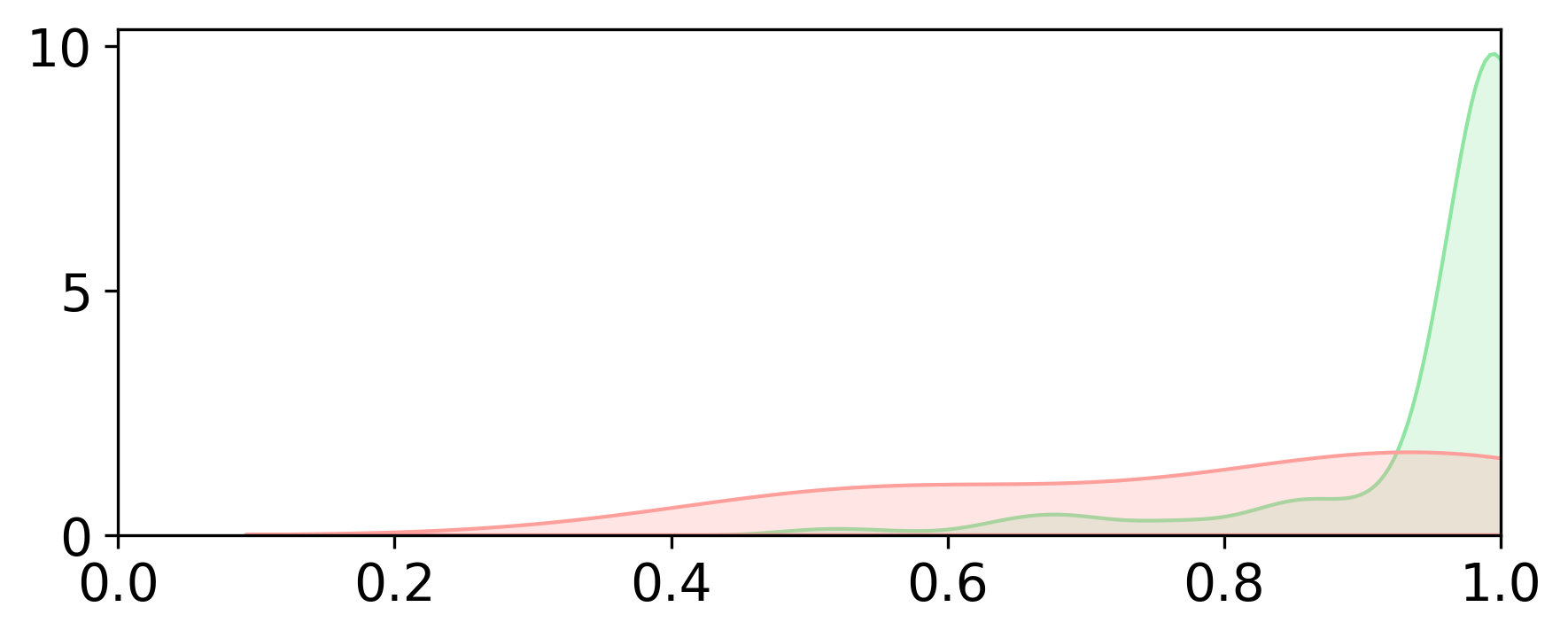}
        \subcaption{\covid: \cb.}
        \label{fig:conf_dist_covid_bb}
    \end{minipage}
    \begin{minipage}{0.48\linewidth}
        \centering
        \includegraphics[width=0.90\linewidth]{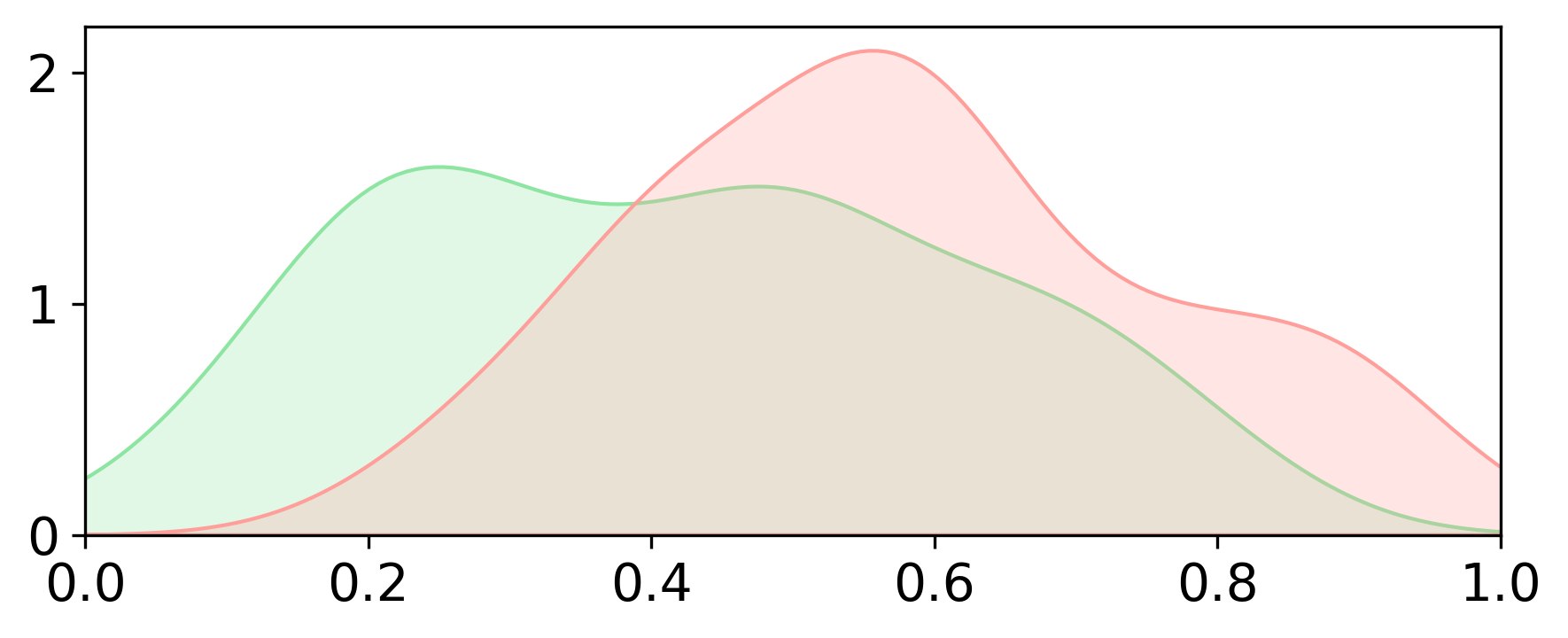}
        \subcaption{\covid: \llamarag.}
        \label{fig:conf_dist_covid_enhancer}
    \end{minipage}

    \caption{
        Confidence and consistency score distributions for correctly and incorrectly classified instances across datasets.
        The left column reports the black-box confidence $c_i^B$ for \cb, while the right column reports the enhancer consistency score $c_i^R$ for \llamarag.
        Correctness is determined by comparing the prediction of each component with the corresponding ground-truth label.
    }
    \label{fig:confidence_distribution_correct_incorrect}
\end{figure} Figure~\ref{fig:confidence_distribution_correct_incorrect} shows the distributions of the black-box confidence and enhancer consistency scores for correctly and incorrectly classified instances. Overall, the confidence signals provide useful information about prediction reliability, although the degree of separation varies across datasets and components. For \cb, correct predictions are generally concentrated toward higher confidence values, with a particularly clear separation on \stroke, \liver, and \covid, while incorrect predictions tend to occur at lower or intermediate confidence levels. For \llamarag, the distinction is more dataset-dependent: a clear separation is visible on \diabetes, whereas substantial overlap between correct and incorrect predictions remains on other datasets. These results indicate that confidence is informative but not sufficient on its own to discriminate reliable from unreliable predictions, supporting the design of the selector, which combines confidence with prediction and explanation agreement rather than relying on a single reliability signal.

\section{Additional \method comparison with black-box baseline}
\label{sec:app_selector_ci}

\subsection{Black-box baseline performance}
\label{sec:app_selector_bb_ci}
\begin{table}[pos=H]
    \caption{Predictive performance of the \textit{instance-matched} black-box baseline with 95\% bootstrap confidence intervals reported in brackets. For each dataset, the black-box is evaluated on exactly the same subset of test instances for which \method does not abstain.}
    \label{tab:selector_instance_matched_bb_ci}
    \centering
    \setlength{\tabcolsep}{4pt}
    \scalebox{0.68}{
    \begin{tabular}{lrrrrrrrr}
        \toprule
        \textbf{dataset} & \textbf{acc.} & \textbf{F1\(_M\)} & \textbf{P\(_0\)} & \textbf{R\(_0\)} & \textbf{F1\(_0\)} & \textbf{P\(_1\)} & \textbf{R\(_1\)} & \textbf{F1\(_1\)} \\
        \midrule
        \pima & 0.742 [0.652, 0.831] & 0.739 [0.649, 0.827] & 0.822 [0.729, 0.921] & 0.712 [0.596, 0.827] & 0.763 [0.667, 0.845] & 0.659 [0.565, 0.763] & 0.784 [0.649, 0.919] & 0.716 [0.615, 0.805] \\
        \diabetes & 0.779 [0.769, 0.789] & 0.668 [0.658, 0.679] & 0.978 [0.975, 0.982] & 0.767 [0.756, 0.778] & 0.860 [0.853, 0.867] & 0.328 [0.316, 0.340] & 0.870 [0.846, 0.895] & 0.477 [0.462, 0.491] \\
        \stroke & 0.879 [0.856, 0.901] & 0.622 [0.580, 0.666] & 0.984 [0.977, 0.991] & 0.888 [0.865, 0.910] & 0.934 [0.920, 0.947] & 0.202 [0.153, 0.257] & 0.667 [0.515, 0.818] & 0.310 [0.235, 0.385] \\
        \liver & 0.956 [0.947, 0.965] & 0.754 [0.726, 0.783] & 0.365 [0.318, 0.415] & 0.980 [0.941, 1.000] & 0.532 [0.480, 0.585] & 0.999 [0.998, 1.000] & 0.956 [0.946, 0.964] & 0.977 [0.972, 0.982] \\
        \covid & 0.982 [0.958, 1.000] & 0.981 [0.956, 1.000] & 0.955 [0.900, 1.000] & 1.000 [1.000, 1.000] & 0.977 [0.947, 1.000] & 1.000 [1.000, 1.000] & 0.971 [0.933, 1.000] & 0.985 [0.965, 1.000] \\
        \bottomrule
    \end{tabular}
    }
\end{table}

\begin{table}[pos=H]
    \caption{Predictive performance of the \textit{matched-coverage} black-box baseline with 95\% bootstrap confidence intervals reported in brackets. For each dataset, the baseline retains the test instances with the highest black-box confidence $c_B$ until reaching the same coverage as \method.}
    \label{tab:selector_matched_coverage_bb_ci}
    \centering
    \setlength{\tabcolsep}{4pt}
    \scalebox{0.68}{
    \begin{tabular}{lrrrrrrrr}
        \toprule
        \textbf{dataset} & \textbf{acc.} & \textbf{F1\(_M\)} & \textbf{P\(_0\)} & \textbf{R\(_0\)} & \textbf{F1\(_0\)} & \textbf{P\(_1\)} & \textbf{R\(_1\)} & \textbf{F1\(_1\)} \\
        \midrule
        \pima & 0.888 [0.809, 0.944] & 0.867 [0.788, 0.934] & 0.950 [0.900, 1.000] & 0.891 [0.797, 0.969] & 0.919 [0.862, 0.962] & 0.759 [0.629, 0.913] & 0.880 [0.760, 1.000] & 0.815 [0.712, 0.909] \\
        \diabetes & 0.814 [0.804, 0.823] & 0.719 [0.708, 0.730] & 0.976 [0.972, 0.980] & 0.805 [0.794, 0.815] & 0.882 [0.875, 0.889] & 0.409 [0.395, 0.423] & 0.871 [0.849, 0.893] & 0.557 [0.541, 0.573] \\
        \stroke & 0.909 [0.888, 0.929] & 0.662 [0.613, 0.712] & 0.984 [0.976, 0.990] & 0.920 [0.900, 0.940] & 0.951 [0.939, 0.962] & 0.262 [0.196, 0.337] & 0.647 [0.471, 0.794] & 0.373 [0.283, 0.463] \\
        \liver & 1.000 [0.999, 1.000] & 0.999 [0.998, 1.000] & 1.000 [1.000, 1.000] & 0.998 [0.995, 1.000] & 0.999 [0.998, 1.000] & 0.999 [0.998, 1.000] & 1.000 [1.000, 1.000] & 1.000 [0.999, 1.000] \\
        \covid & 0.988 [0.970, 1.000] & 0.988 [0.969, 1.000] & 0.971 [0.931, 1.000] & 1.000 [1.000, 1.000] & 0.985 [0.964, 1.000] & 1.000 [1.000, 1.000] & 0.980 [0.950, 1.000] & 0.990 [0.974, 1.000] \\
        \bottomrule
    \end{tabular}
    }
\end{table}
 
\begin{table}[pos=H]
    \revtab
    \caption{\rev{Absolute change in \method predictive performance (\method minus the corresponding black-box baseline), with paired bootstrap 95\% confidence intervals. Positive values indicate higher performance for \method.}}
    \label{tab:selector_baseline_absolute_change}
    \centering
    \setlength{\tabcolsep}{3pt}
    \scalebox{0.65}{
    \begin{tabular}{llrrrrrrrr}
        \toprule
        \textbf{dataset} & \textbf{baseline} & \textbf{acc.} & \textbf{F1\(_M\)} & \textbf{P\(_0\)} & \textbf{R\(_0\)} & \textbf{F1\(_0\)} & \textbf{P\(_1\)} & \textbf{R\(_1\)} & \textbf{F1\(_1\)} \\
        \midrule
        \multirow{2}{*}{\pima} & \textit{instance-matched} & 0.01 [-0.06, 0.09] & 0.01 [-0.06, 0.09] & 0.15 [0.05, 0.25] & -0.12 [-0.21, -0.04] & -0.02 [-0.11, 0.05] & -0.03 [-0.10, 0.04] & 0.19 [0.07, 0.32] & 0.05 [-0.03, 0.14] \\
         & \textit{matched-coverage} & -0.13 [-0.19, -0.05] & -0.12 [-0.17, -0.01] & 0.02 [-0.06, 0.10] & -0.29 [-0.39, -0.18] & -0.18 [-0.26, -0.10] & -0.13 [-0.22, 0.05] & 0.09 [-0.02, 0.27] & -0.05 [-0.11, 0.11] \\
        \midrule
        \multirow{2}{*}{\diabetes} & \textit{instance-matched} & 0.08 [0.07, 0.09] & 0.05 [0.04, 0.06] & -0.02 [-0.03, -0.02] & 0.11 [0.10, 0.12] & 0.06 [0.05, 0.06] & 0.10 [0.08, 0.11] & -0.19 [-0.21, -0.16] & 0.05 [0.03, 0.07] \\
         & \textit{matched-coverage} & 0.04 [0.04, 0.05] & 0.00 [-0.01, 0.01] & -0.02 [-0.03, -0.02] & 0.07 [0.07, 0.08] & 0.03 [0.03, 0.04] & 0.02 [-0.00, 0.03] & -0.19 [-0.21, -0.16] & -0.03 [-0.05, -0.02] \\
        \midrule
        \multirow{2}{*}{\stroke} & \textit{instance-matched} & 0.03 [0.01, 0.05] & 0.02 [-0.03, 0.05] & -0.01 [-0.01, -0.00] & 0.04 [0.02, 0.06] & 0.02 [0.01, 0.03] & 0.03 [-0.02, 0.09] & -0.15 [-0.29, -0.03] & 0.01 [-0.06, 0.08] \\
         & \textit{matched-coverage} & 0.00 [-0.01, 0.02] & -0.02 [-0.07, 0.03] & -0.01 [-0.01, 0.00] & 0.01 [-0.01, 0.03] & 0.00 [-0.01, 0.01] & -0.03 [-0.10, 0.05] & -0.13 [-0.27, -0.01] & -0.05 [-0.14, 0.04] \\
        \midrule
        \multirow{2}{*}{\liver} & \textit{instance-matched} & 0.03 [0.02, 0.04] & -0.03 [-0.12, 0.05] & 0.64 [0.55, 0.71] & -0.69 [-0.81, -0.55] & -0.08 [-0.25, 0.09] & -0.02 [-0.02, -0.01] & 0.04 [0.04, 0.05] & 0.01 [0.01, 0.02] \\
         & \textit{matched-coverage} & -0.02 [-0.02, -0.01] & -0.28 [-0.36, -0.20] & 0.00 [0.00, 0.00] & -0.70 [-0.83, -0.57] & -0.54 [-0.71, -0.40] & -0.02 [-0.02, -0.01] & 0.00 [0.00, 0.00] & -0.01 [-0.01, -0.01] \\
        \midrule
        \multirow{2}{*}{\covid} & \textit{instance-matched} & -0.01 [-0.03, 0.00] & -0.01 [-0.03, 0.00] & -0.00 [-0.00, 0.00] & -0.03 [-0.08, 0.00] & -0.02 [-0.04, 0.00] & -0.02 [-0.05, 0.00] & 0.00 [0.00, 0.00] & -0.01 [-0.02, 0.00] \\
         & \textit{matched-coverage} & -0.02 [-0.04, 0.01] & -0.02 [-0.05, 0.01] & -0.02 [-0.07, 0.03] & -0.03 [-0.08, 0.00] & -0.02 [-0.06, 0.00] & -0.02 [-0.05, 0.00] & -0.01 [-0.04, 0.02] & -0.01 [-0.03, 0.00] \\
        \midrule
        \multirow{2}{*}{\textbf{win rate}} & \textit{instance-matched} & 80\% & 60\% & 40\% & 40\% & 40\% & 40\% & 40\% & 80\% \\
         & \textit{matched-coverage} & 40\% & 20\% & 20\% & 40\% & 40\% & 20\% & 20\% & 0\% \\
        \bottomrule
    \end{tabular}
    }
\end{table}

\begin{table}[pos=H]
    \revtab
    \caption{
    \rev{Test set size, number of instances retained by
    \method, corresponding coverage, and class distribution
    of the instances evaluated by the \textit{instance-matched}
    and \textit{matched-coverage} black-box baselines.
    Class-specific counts are based on true labels.
    Coverage is computed relative to the selector-evaluable
    population.}
    \rev{Test set size, number of retained instances,
        corresponding coverage, and true-label class
        distribution of the retained instances.
        \method and the \textit{instance-matched} black-box
        baseline share the same class distribution, since
        they are evaluated on exactly the same instances.
        The \textit{matched-coverage} black-box baseline
        retains the same number of instances but may exhibit
        a different class distribution.
        Coverage is computed relative to the
        selector-evaluable population.}
    }
    \label{tab:selector_retained_instance_counts}
    \centering
    \setlength{\tabcolsep}{4pt}
    \begin{tabular}{lrrrrrrr}
        \toprule
        \multirow{2}{*}{\textbf{dataset}}
        & \multirow{2}{*}{\textbf{test}}
        & \multirow{2}{*}{\textbf{retained}}
        & \multirow{2}{*}{\textbf{coverage}}
        & \multicolumn{2}{c}{\method /\textit{instance-matched BB}}
        & \multicolumn{2}{c}{\textit{matched-coverage BB}} \\
        \cmidrule(lr){5-6}
        \cmidrule(lr){7-8}
        & & & 
        & \textbf{class 0} & \textbf{class 1}
        & \textbf{class 0} & \textbf{class 1} \\
        \midrule

        \pima
        & 154 & 89 & 57.8\%
        & 52 & 37
        & 64 & 25 \\

        \diabetes
        & 10000 & 6479 & 66.7\%
        & 5730 & 749
        & 5609 & 870 \\

        \stroke
        & 1022 & 812 & 80.2\%
        & 779 & 33
        & 778 & 34 \\

        \liver
        & 3775 & 2012 & 63.2\%
        & 51 & 1961
        & 614 & 1398 \\

        \covid
        & 216 & 167 & 78.0\%
        & 63 & 104
        & 67 & 100 \\

        \bottomrule
    \end{tabular}
\end{table} 
\subsection{Matched-coverage performance comparison}
\label{sec:app_matched_dumbell}
\begin{figure}[pos=H]
    \centering

    \begin{subfigure}[b]{\columnwidth}
        \centering
        \includegraphics[width=0.5\columnwidth]{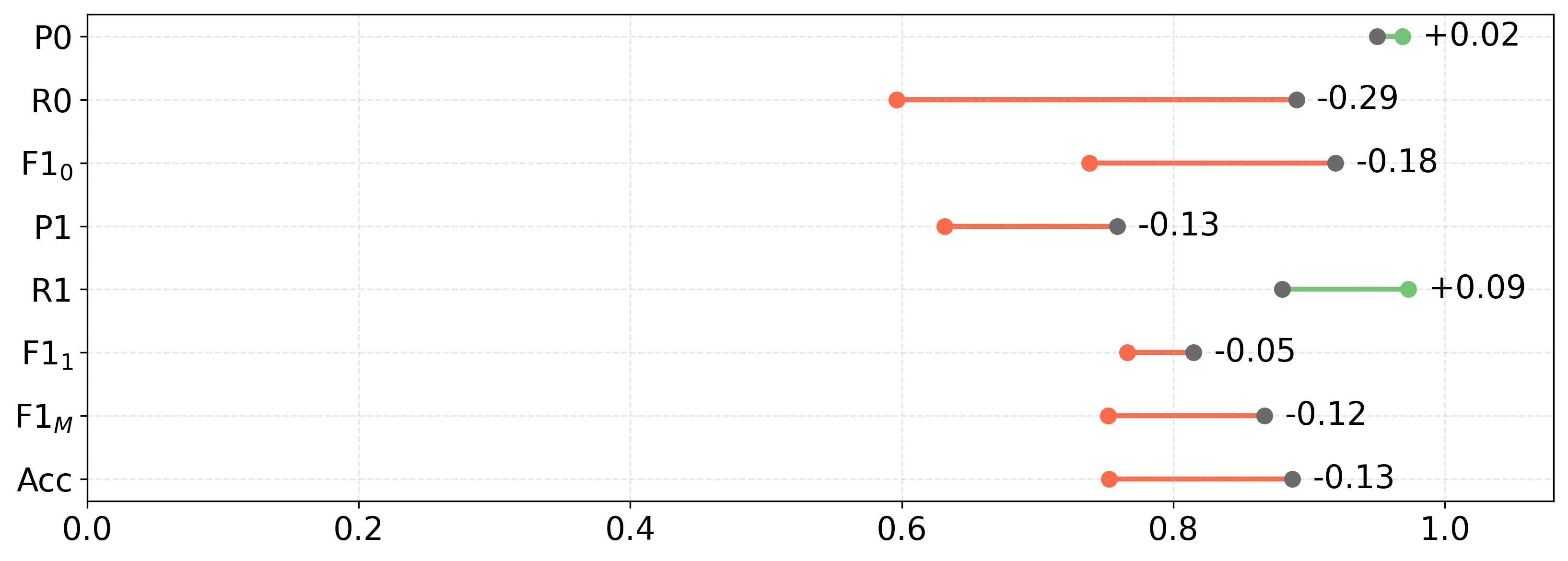}
        \caption{\pima}
    \end{subfigure}

    \begin{subfigure}[b]{\columnwidth}
        \centering
        \includegraphics[width=0.5\columnwidth]{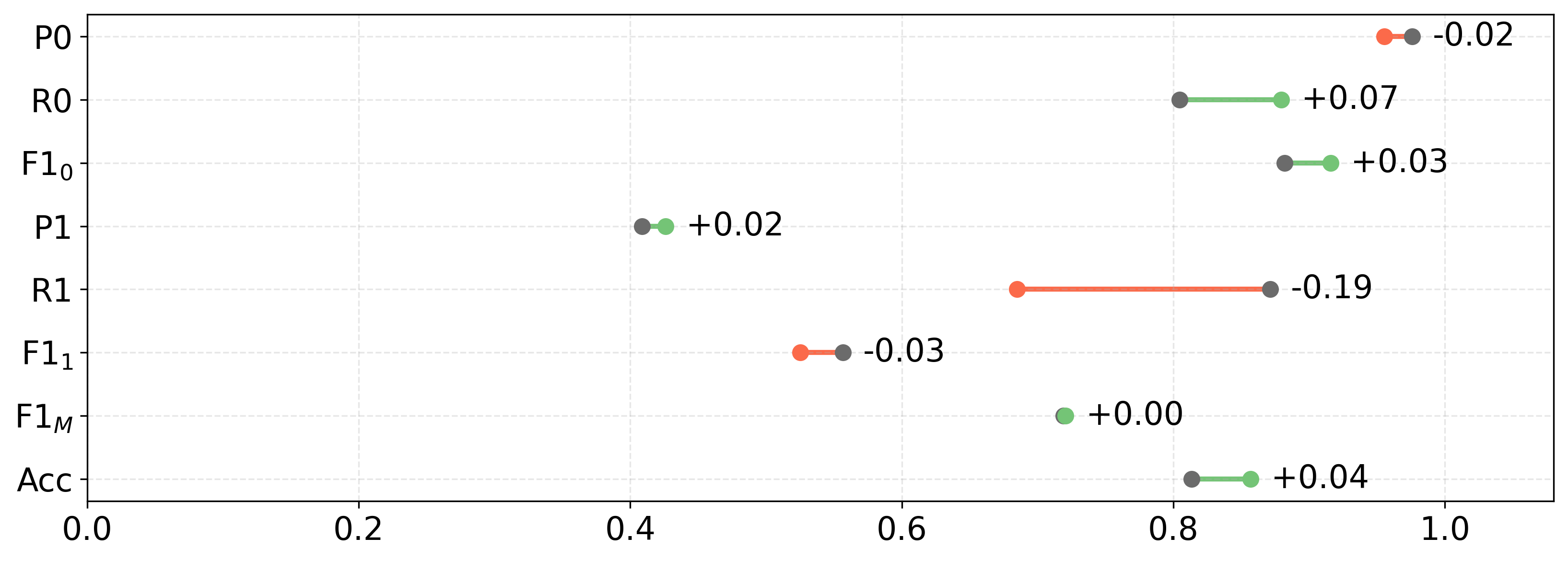}
        \caption{\diabetes}
    \end{subfigure}

    \begin{subfigure}[b]{\columnwidth}
        \centering
        \includegraphics[width=0.5\columnwidth]{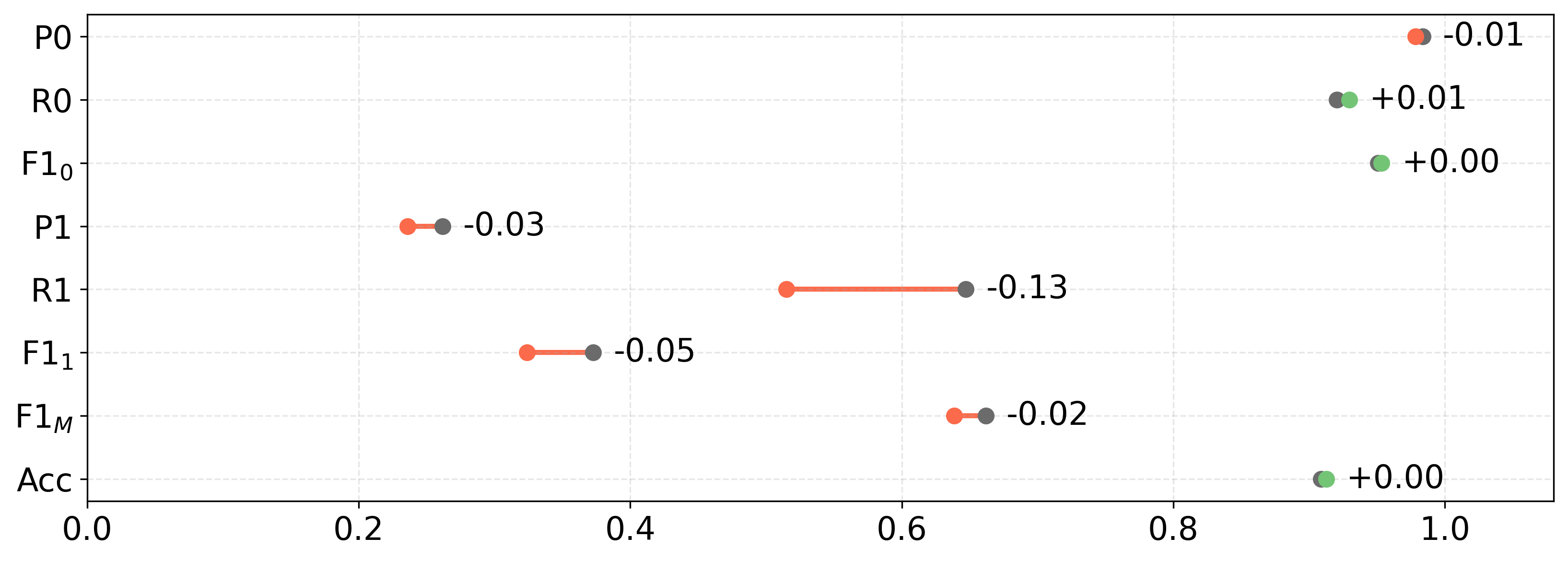}
        \caption{\stroke}
    \end{subfigure}

    \begin{subfigure}[b]{\columnwidth}
        \centering
        \includegraphics[width=0.5\columnwidth]{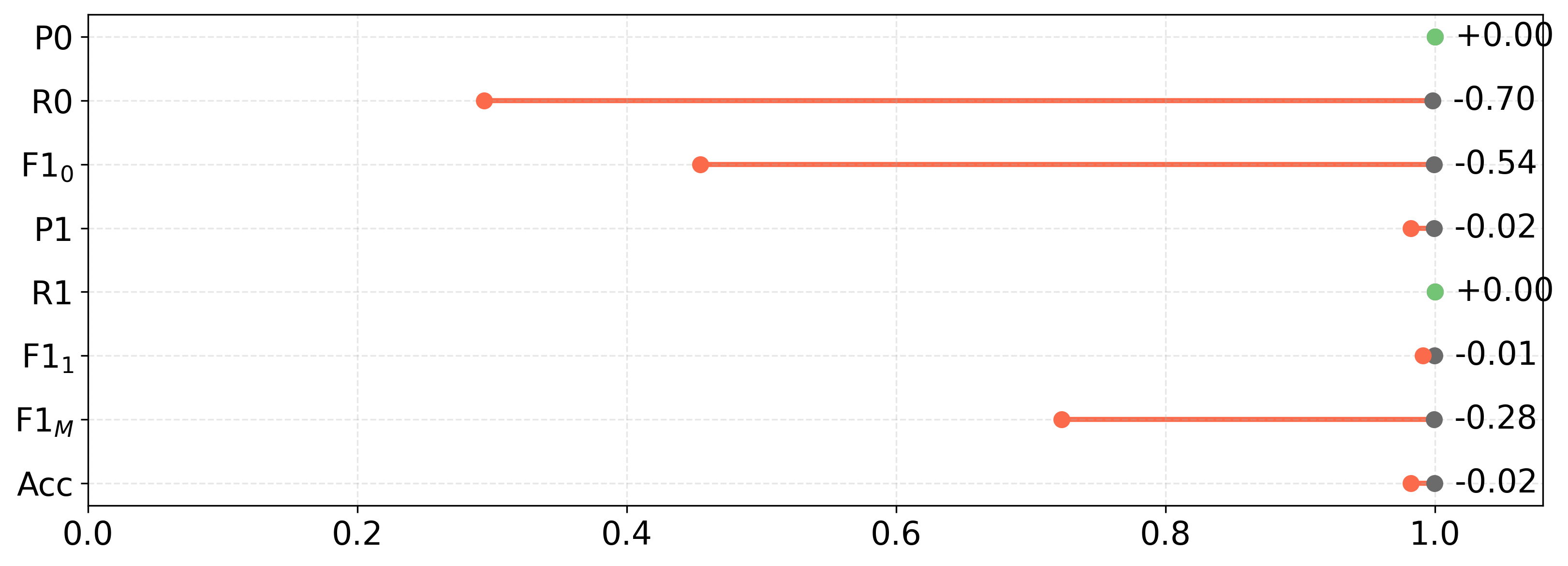}
        \caption{\liver}
    \end{subfigure}

    \begin{subfigure}[b]{\columnwidth}
        \centering
        \includegraphics[width=0.5\columnwidth]{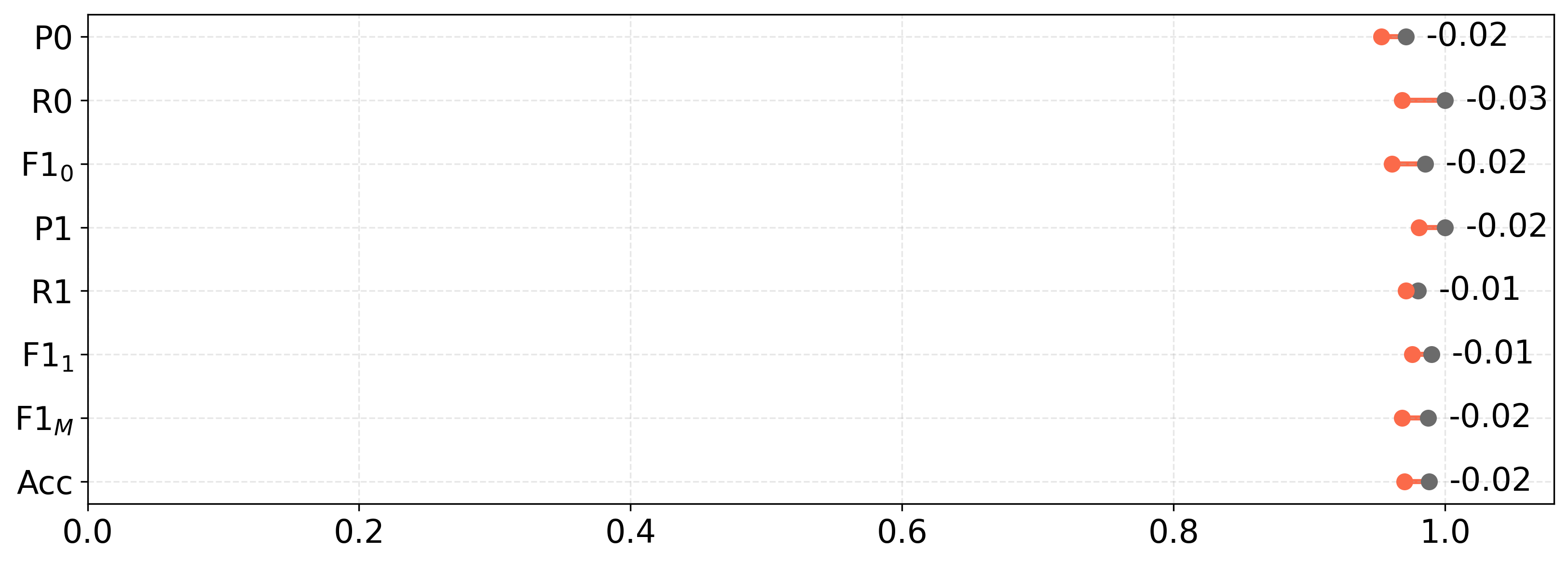}
        \caption{\covid}
    \end{subfigure}

    \caption{
    Dumbbell plots comparing the predictive performance of \method and the matched-coverage confidence-only black-box baseline across datasets.
    For each dataset, the baseline retains the test instances with the highest black-box confidence \(c_B\) until reaching the same coverage as \method.
    Each subplot reports the absolute variation of the considered metrics between the two approaches.
    Green connections indicate higher performance for \method, while red connections indicate higher performance for the matched-coverage confidence-only baseline.
    }
    \label{fig:selector_vs_bb_matched_coverage}
\end{figure}

\clearpage

\section{Additional selective risk and coverage analyses}
\label{sec:app_selector_risk_coverage}
\begin{figure}[pos=H]
    \centering
\includegraphics[width=0.55\columnwidth]{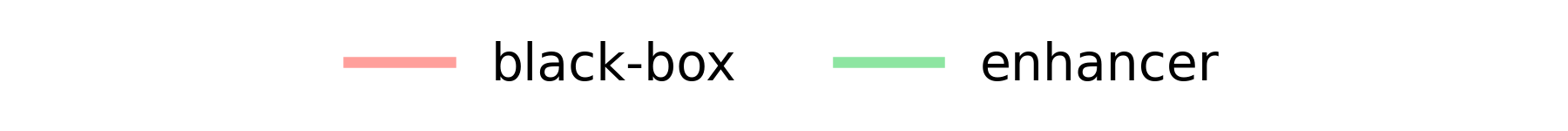}
    \\[0.1cm]
    \includegraphics[width=0.65\columnwidth]{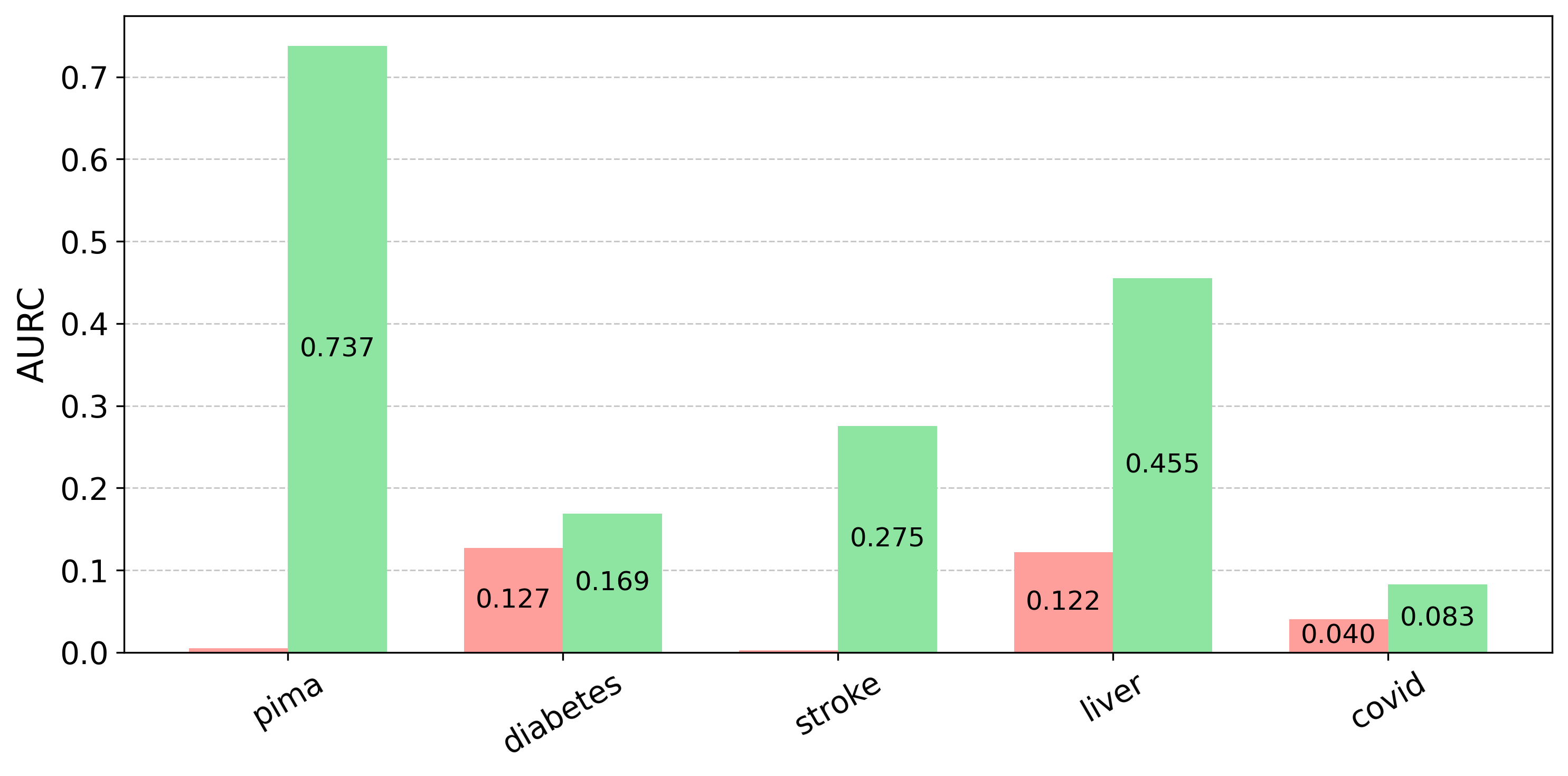}
    \caption{
        \rev{Area under the risk--coverage curve (AURC) for the
        black-box and enhancer across the five datasets.
        Lower values indicate better overall selective-classification
        performance.}
    }
    \label{fig:selector_component_aurc}
\end{figure} \begin{figure}[pos=H]
    \centering
\includegraphics[width=0.55\columnwidth]{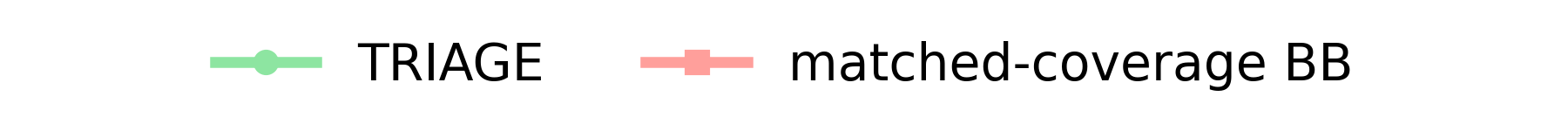}
    
    \begin{minipage}{0.48\textwidth}
        \centering
        \includegraphics[width=0.96\linewidth]{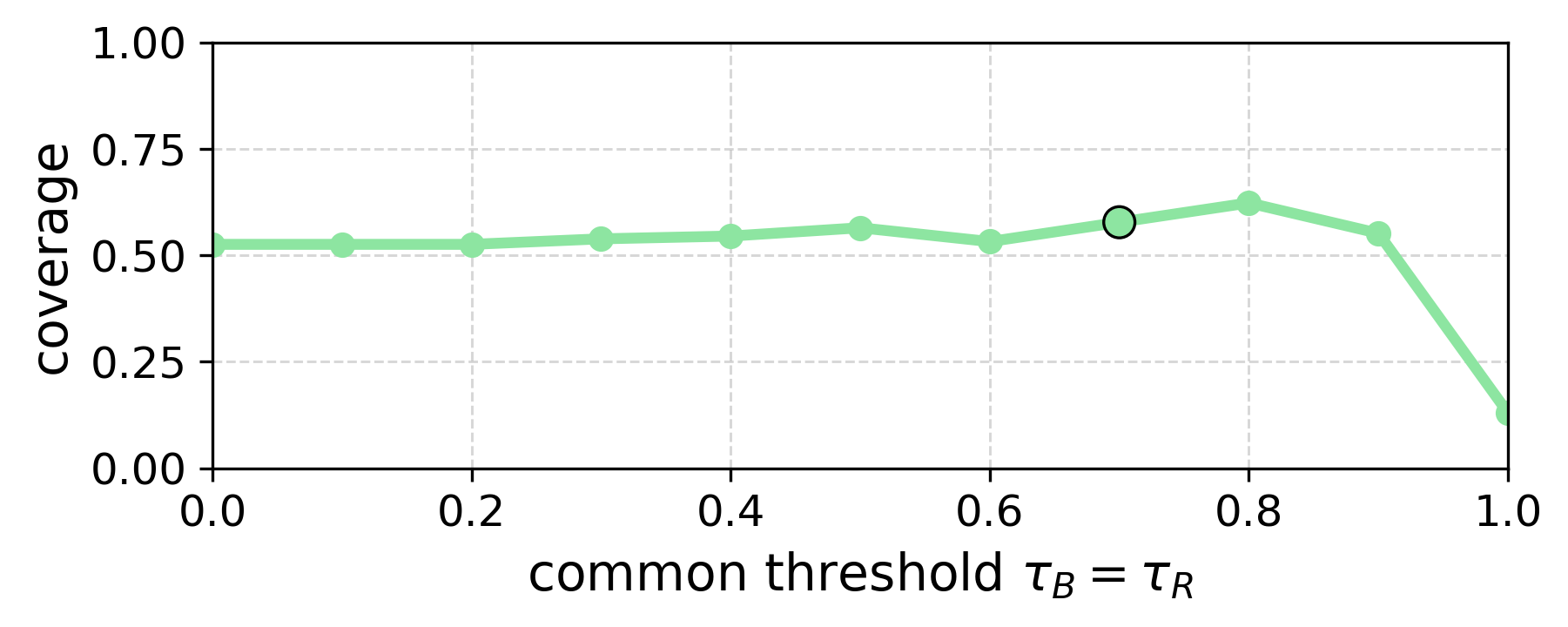}
        \subcaption{\pima: coverage.}
        \label{fig:selector_diagonal_coverage_pima}
    \end{minipage}
    \begin{minipage}{0.48\textwidth}
        \centering
        \includegraphics[width=0.96\linewidth]{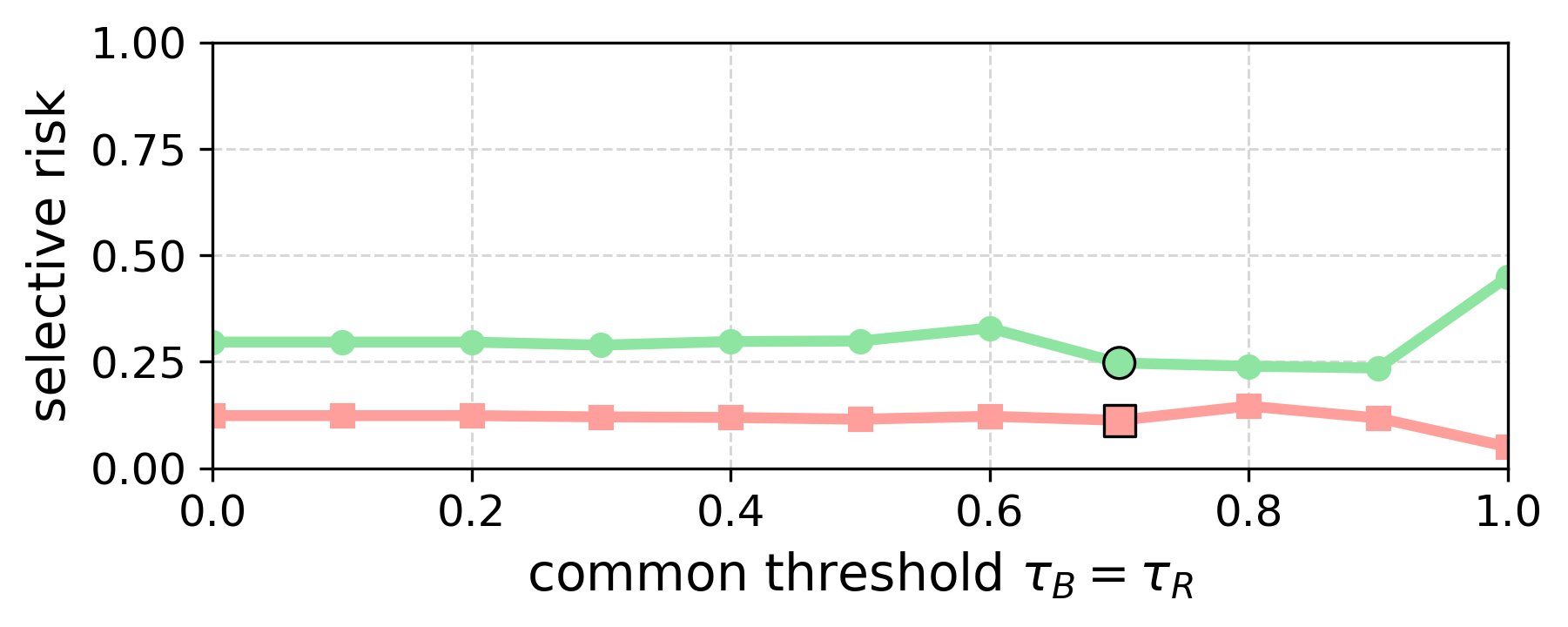}
        \subcaption{\pima: selective risk.}
        \label{fig:selector_diagonal_selective_risk_pima}
    \end{minipage}
    \\[0.1cm]

    \begin{minipage}{0.48\textwidth}
        \centering
        \includegraphics[width=0.96\linewidth]{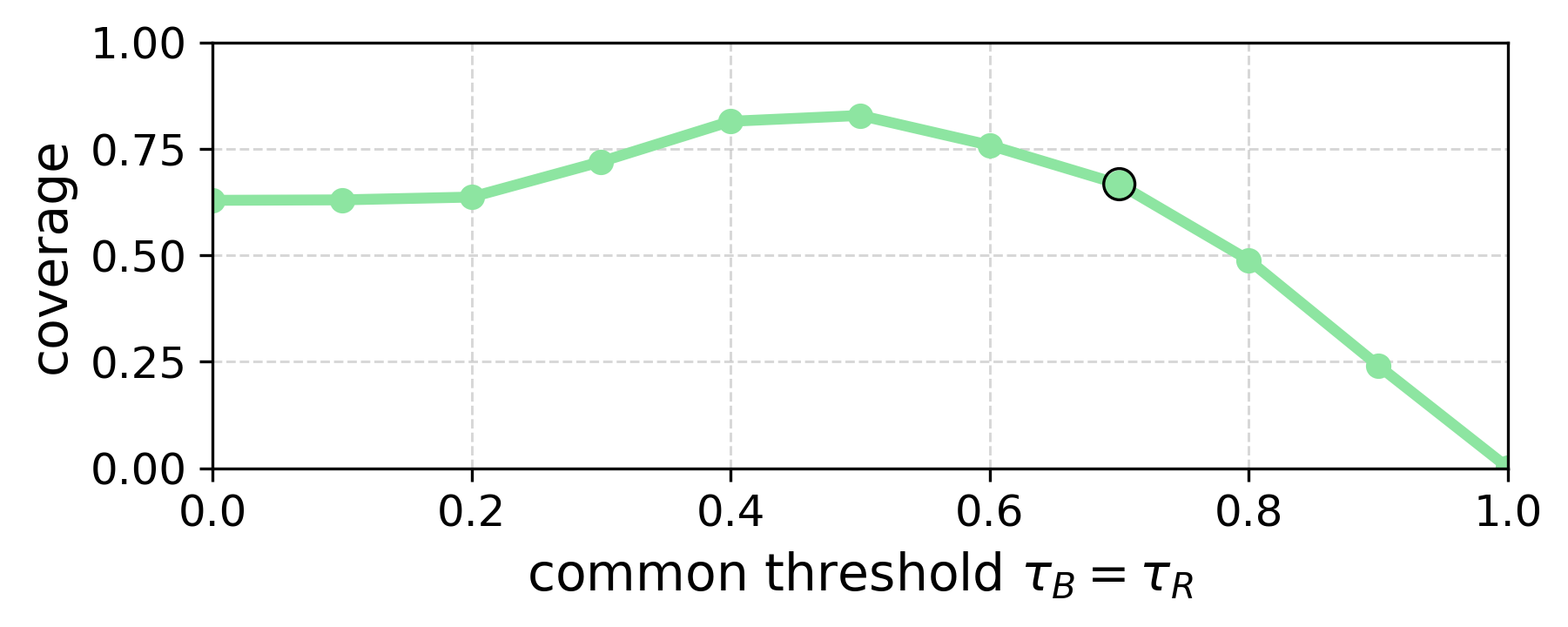}
        \subcaption{\diabetes: coverage.}
        \label{fig:selector_diagonal_coverage_diabetes}
    \end{minipage}
    \begin{minipage}{0.48\textwidth}
        \centering
        \includegraphics[width=0.96\linewidth]{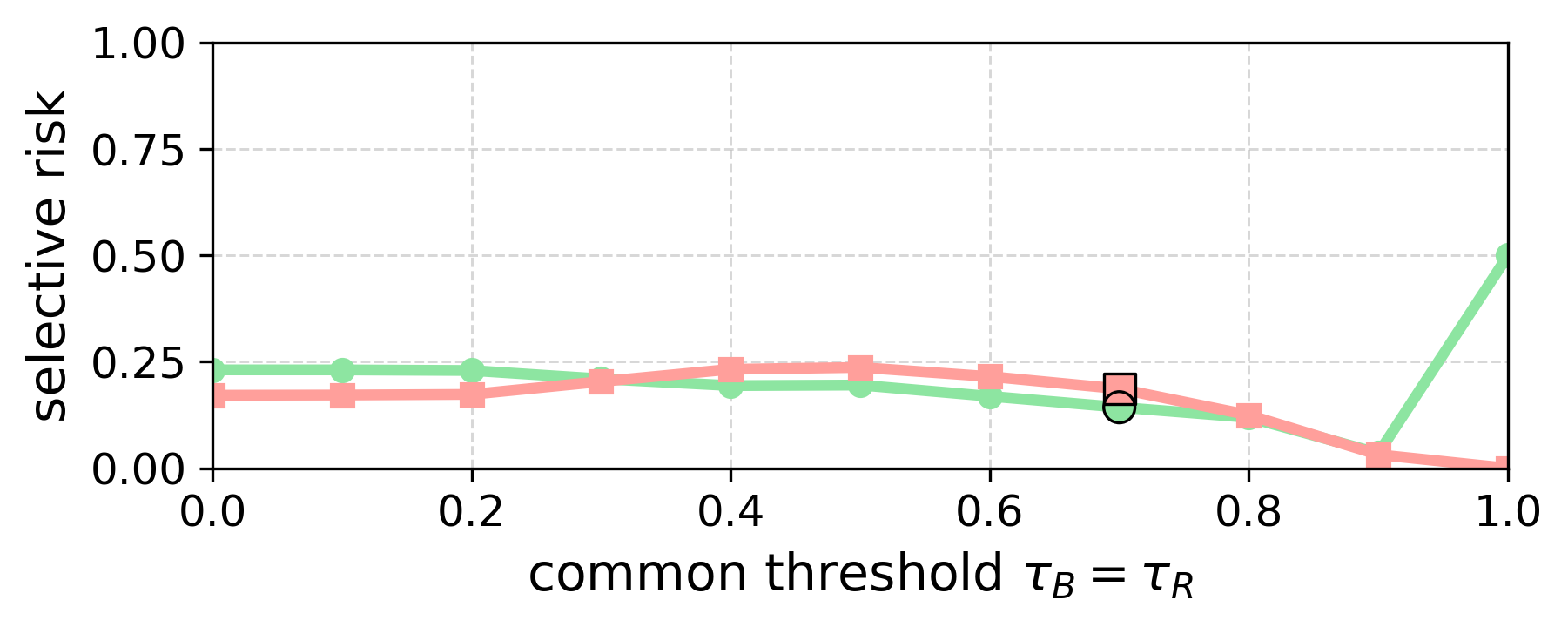}
        \subcaption{\diabetes: selective risk.}
        \label{fig:selector_diagonal_selective_risk_diabetes}
    \end{minipage}
    \\[0.1cm]

    \begin{minipage}{0.48\textwidth}
        \centering
        \includegraphics[width=0.96\linewidth]{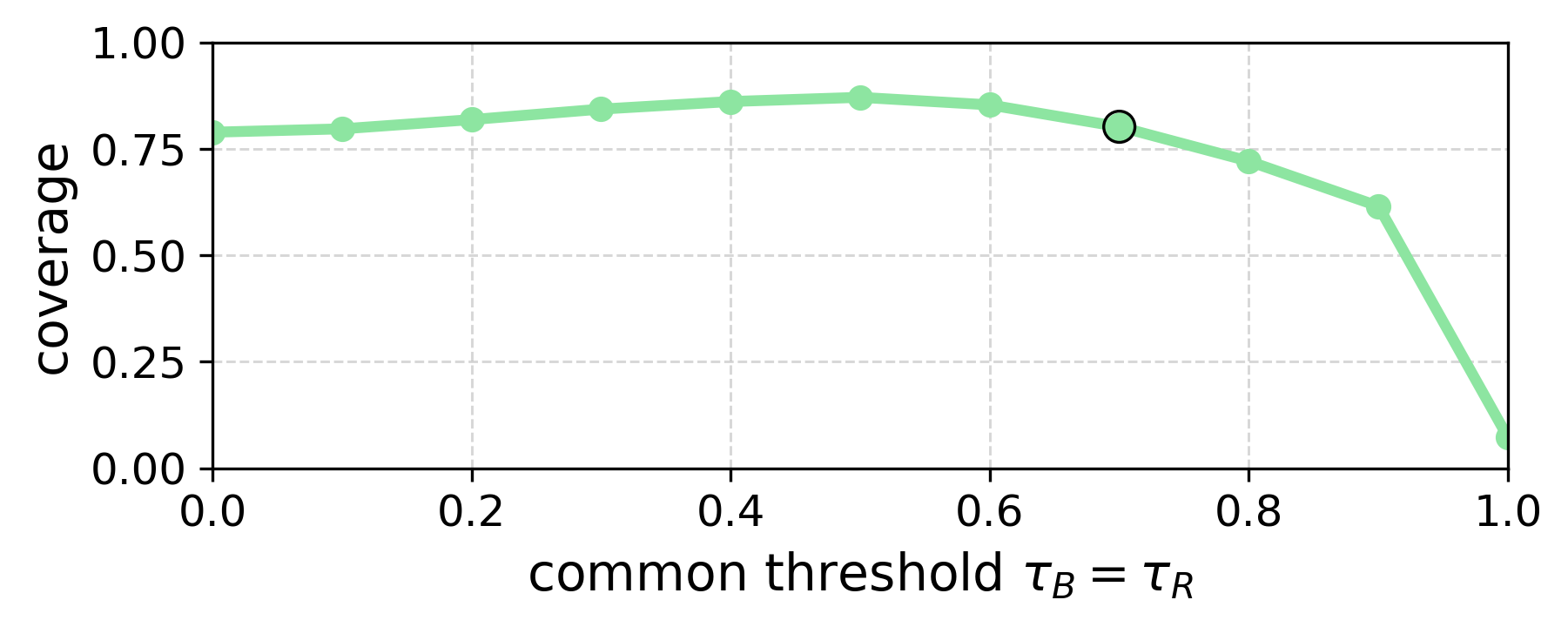}
        \subcaption{\stroke: coverage.}
        \label{fig:selector_diagonal_coverage_stroke}
    \end{minipage}
    \begin{minipage}{0.48\textwidth}
        \centering
        \includegraphics[width=0.96\linewidth]{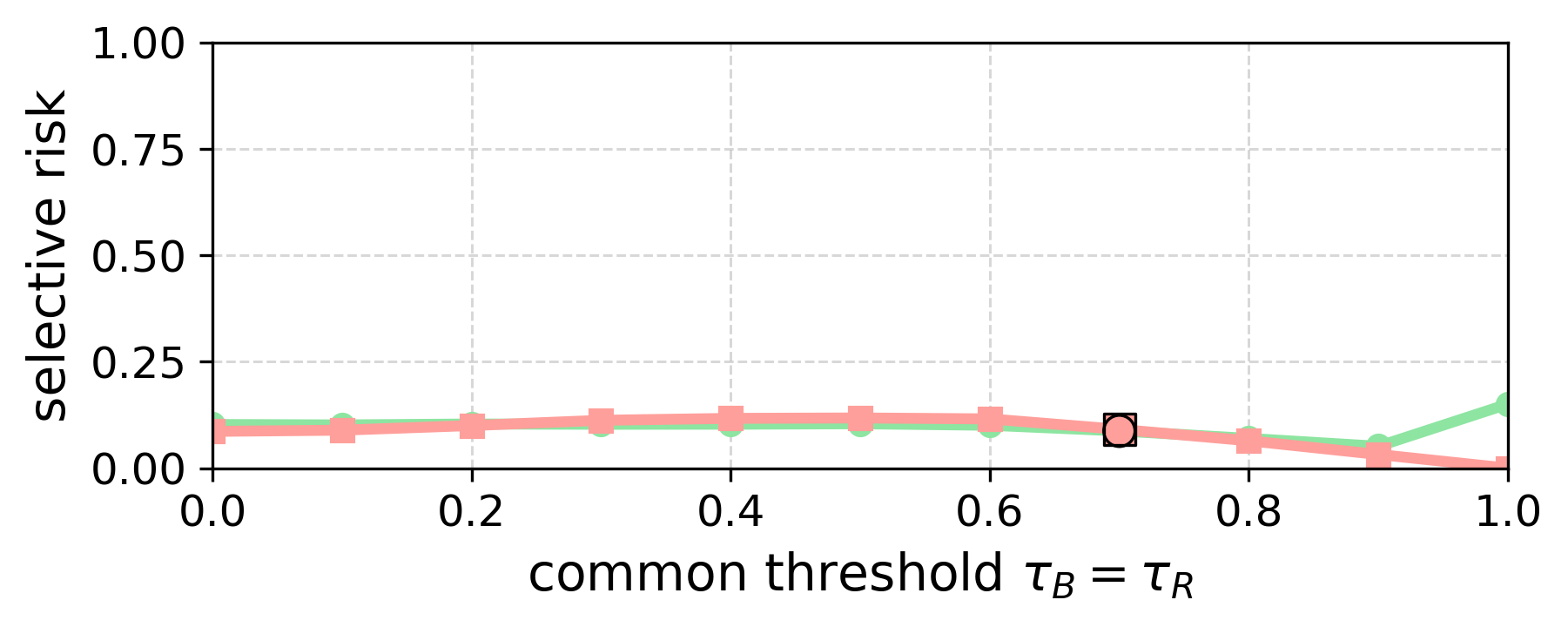}
        \subcaption{\stroke: selective risk.}
        \label{fig:selector_diagonal_selective_risk_stroke}
    \end{minipage}
    \\[0.1cm]

    \begin{minipage}{0.48\textwidth}
        \centering
        \includegraphics[width=0.96\linewidth]{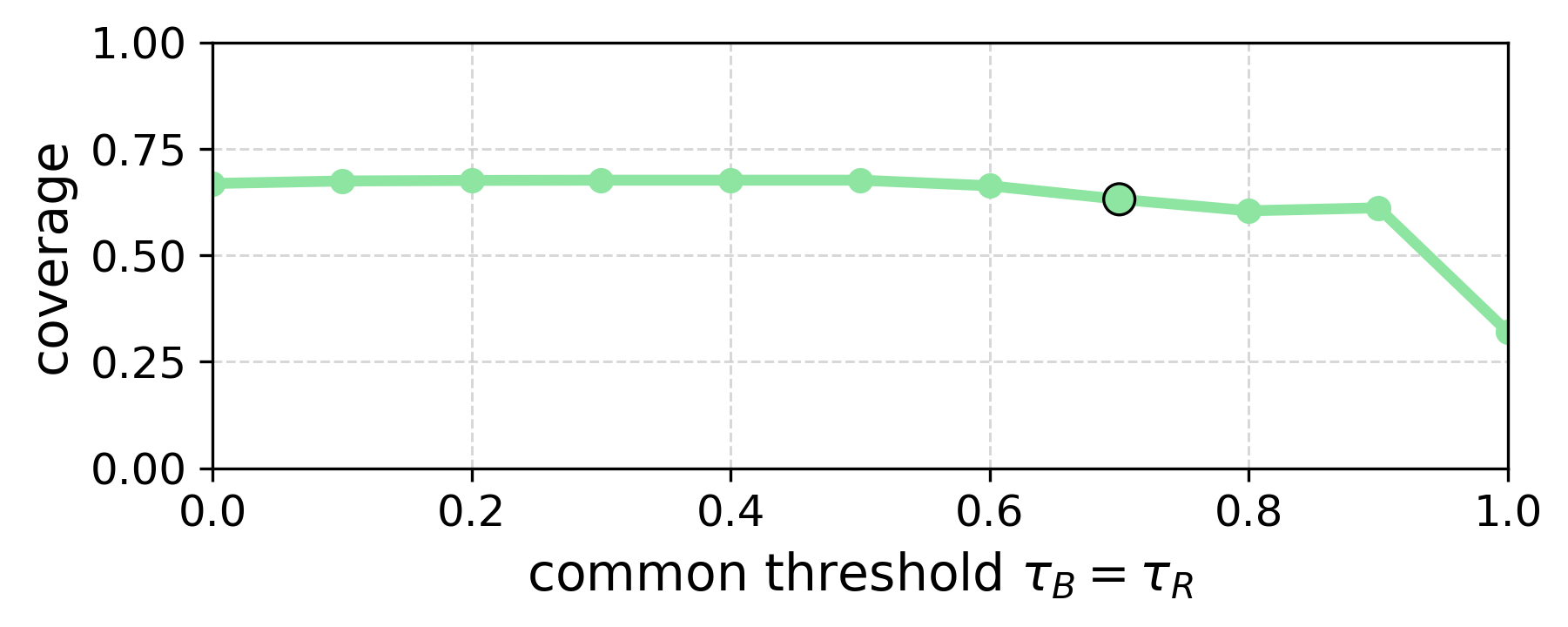}
        \subcaption{\liver: coverage.}
        \label{fig:selector_diagonal_coverage_liver}
    \end{minipage}
    \begin{minipage}{0.48\textwidth}
        \centering
        \includegraphics[width=0.96\linewidth]{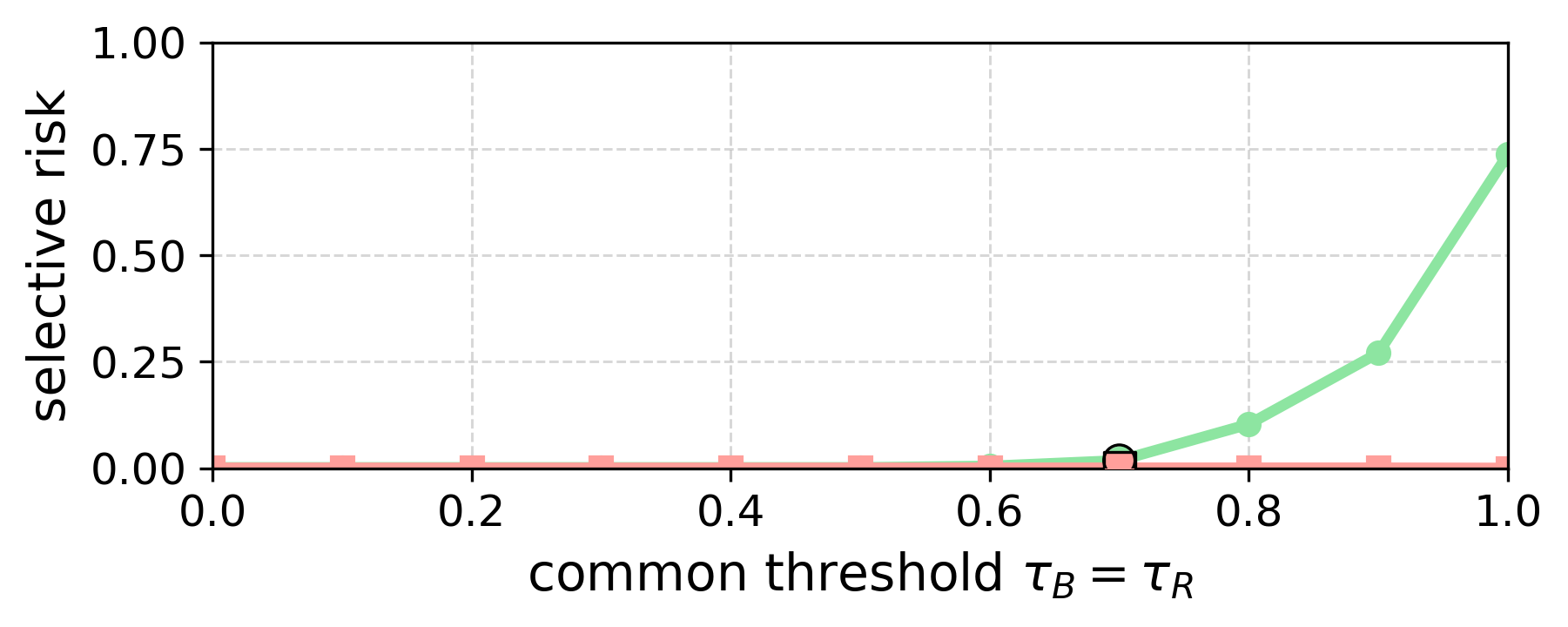}
        \subcaption{\liver: selective risk.}
        \label{fig:selector_diagonal_selective_risk_liver}
    \end{minipage}
    \\[0.1cm]

    \begin{minipage}{0.48\textwidth}
        \centering
        \includegraphics[width=0.96\linewidth]{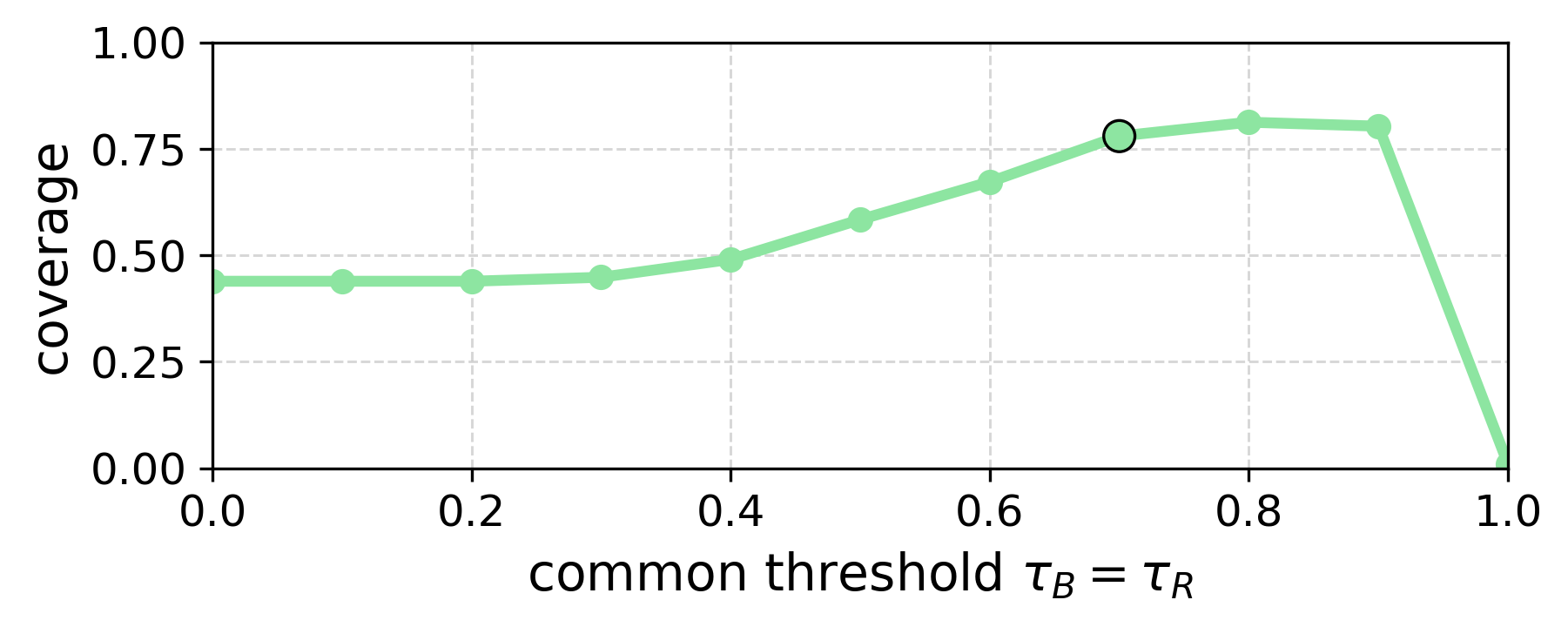}
        \subcaption{\covid: coverage.}
        \label{fig:selector_diagonal_coverage_covid}
    \end{minipage}
    \begin{minipage}{0.48\textwidth}
        \centering
        \includegraphics[width=0.96\linewidth]{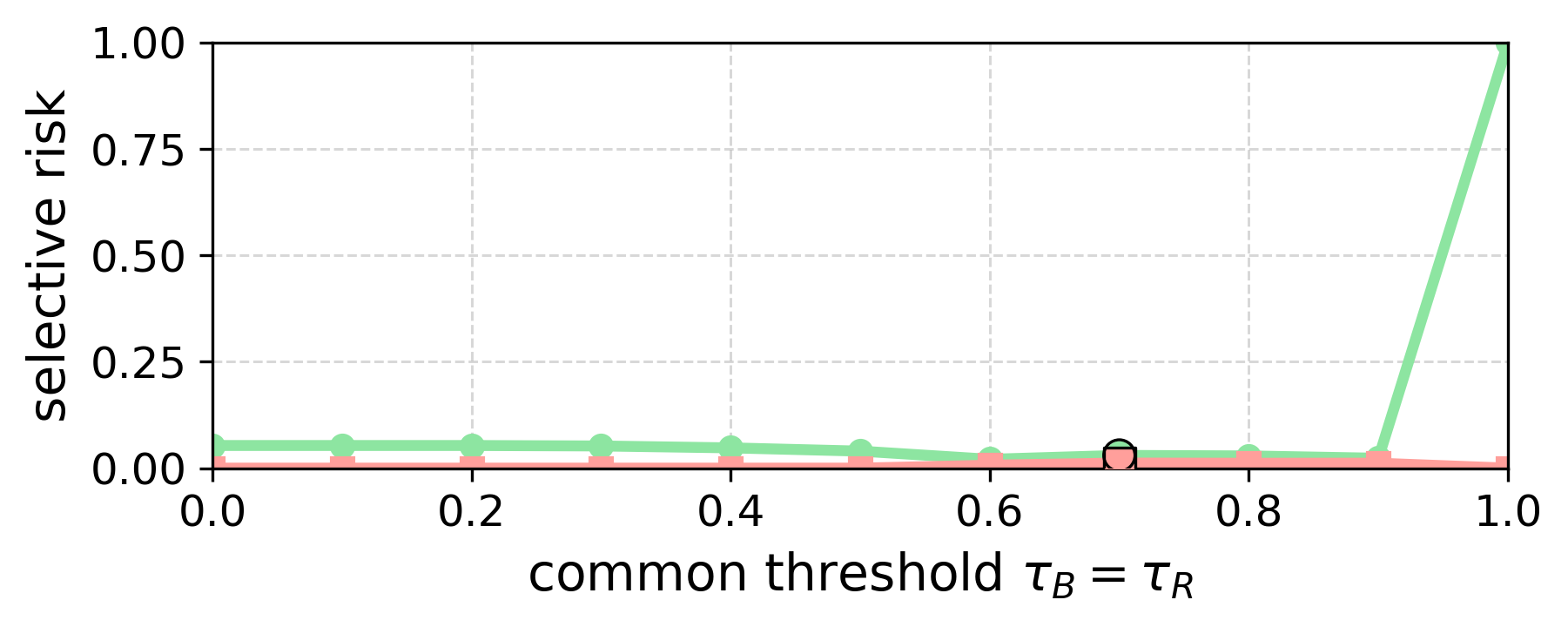}
        \subcaption{\covid: selective risk.}
        \label{fig:selector_diagonal_selective_risk_covid}
    \end{minipage}
    \\[0.1cm]

    \caption{
       \rev{Coverage (left) and selective risk (right) obtained
        by jointly varying the black-box confidence threshold
        $\tau_B$ and the enhancer neighborhood consistency
        threshold $\tau_R$ ($\tau_B=\tau_R$), while keeping
        $\tau_{\mathrm{exp}}=0.7$.
        Coverage is shared by \method and the \textit{matched-coverage}
        black-box baseline, while selective risk is reported
        for both methods.
        The reference configuration $(0.7,0.7,0.7)$ is highlighted.}
    }
    \label{fig:selector_diagonal_threshold}
\end{figure} 

\section{Additional selector sensitivity analysis}
\label{sec:app_selector_sensitivity}

\subsection{Predictive sensitivity to the explanation-agreement threshold}
\label{sec:app_sensitivity_rbo_prediction}
\begin{figure}[pos=H]
    \centering
\includegraphics[width=0.55\columnwidth]{./figure_11_selector_sensitivity_metrics_legend.png}
\begin{subfigure}{\textwidth}
        \centering
        \includegraphics[width=0.45\linewidth]{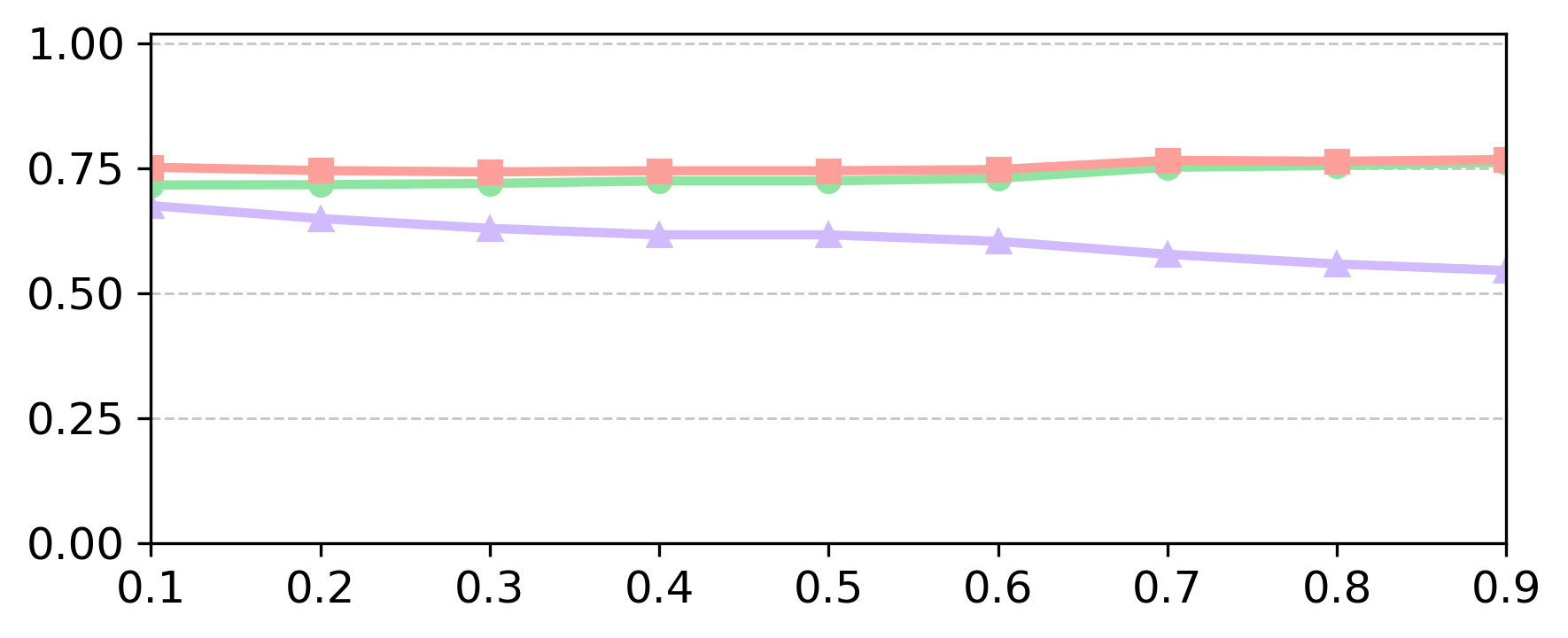}
        \caption{\pima: varying $\tau_{\mathrm{exp}}$.}
        \label{fig:sens_pred_rbo_pima}
    \end{subfigure}

    \begin{subfigure}{\textwidth}
        \centering
        \includegraphics[width=0.45\linewidth]{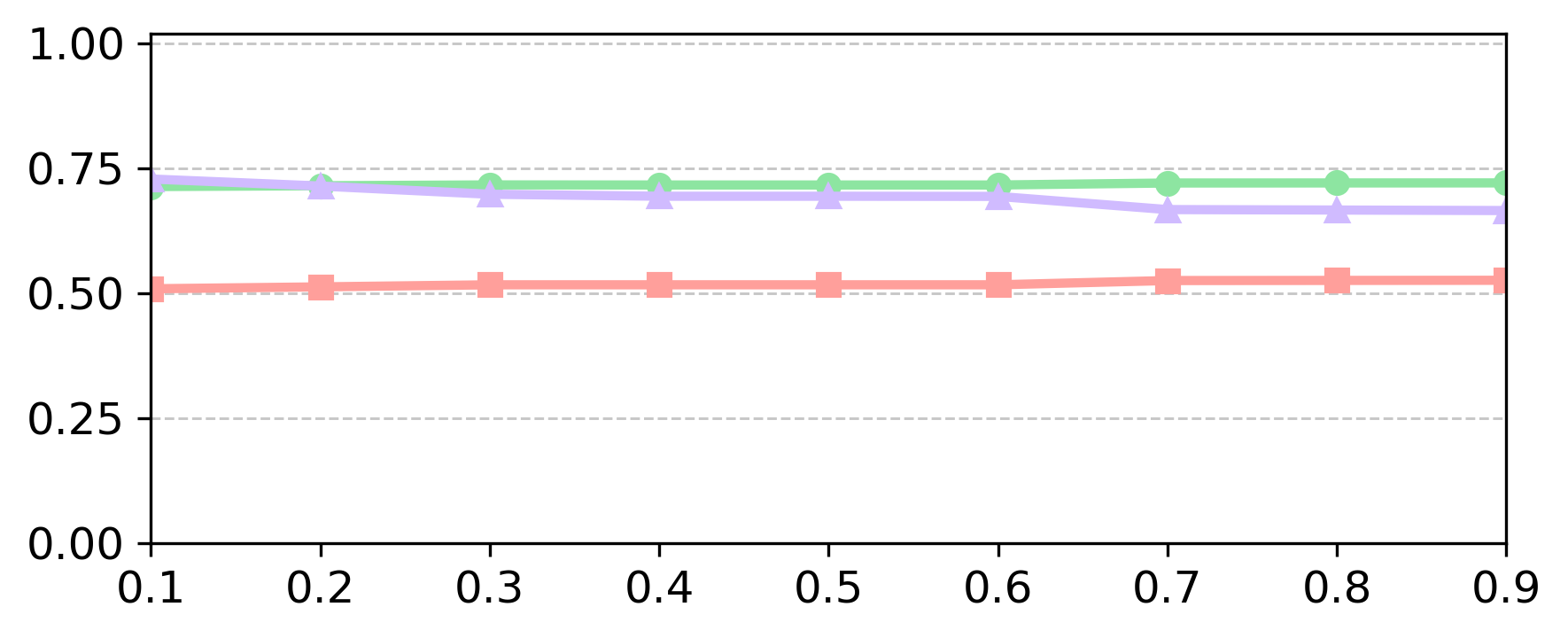}
        \caption{\diabetes: varying $\tau_{\mathrm{exp}}$.}
        \label{fig:sens_pred_rbo_diabetes}
    \end{subfigure}

    \begin{subfigure}{\textwidth}
        \centering
        \includegraphics[width=0.45\linewidth]{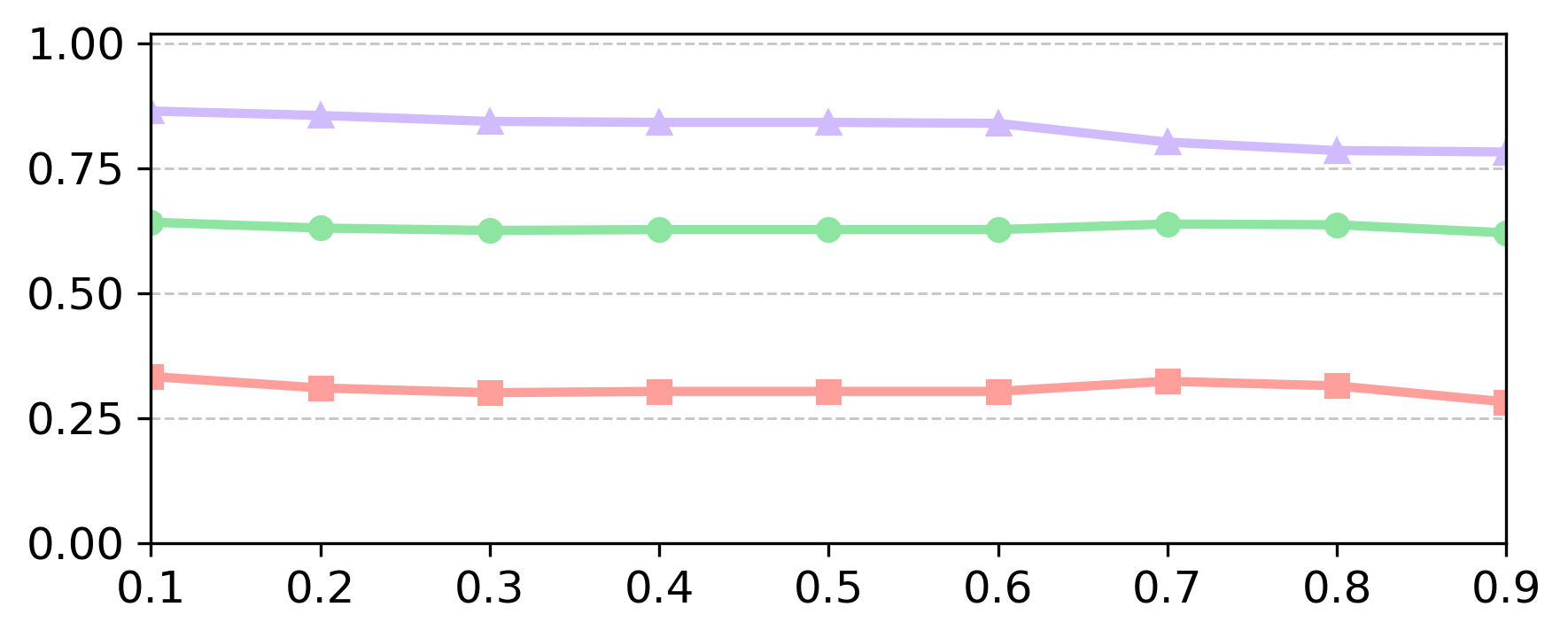}
        \caption{\stroke: varying $\tau_{\mathrm{exp}}$.}
        \label{fig:sens_pred_rbo_stroke}
    \end{subfigure}

    \begin{subfigure}{\textwidth}
        \centering
        \includegraphics[width=0.45\linewidth]{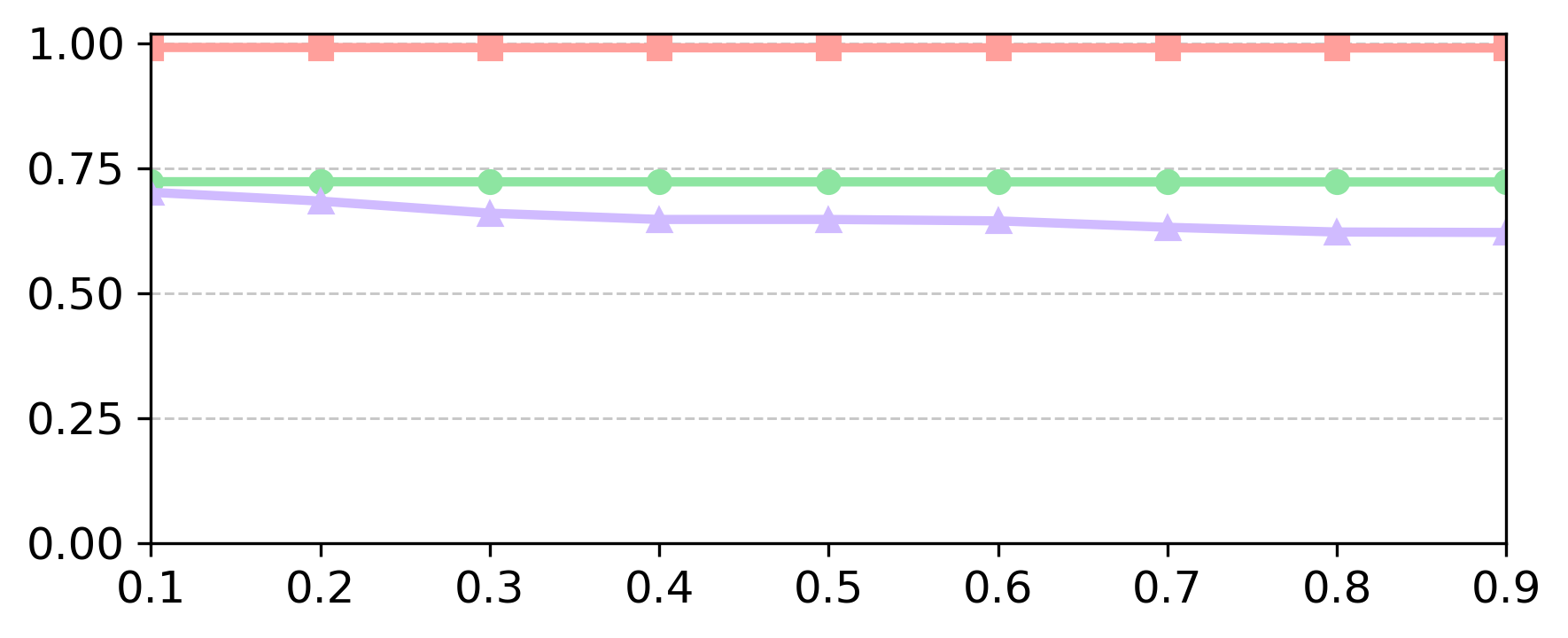}
        \caption{\liver: varying $\tau_{\mathrm{exp}}$.}
        \label{fig:sens_pred_rbo_liver}
    \end{subfigure}

    \begin{subfigure}{\textwidth}
        \centering
        \includegraphics[width=0.45\linewidth]{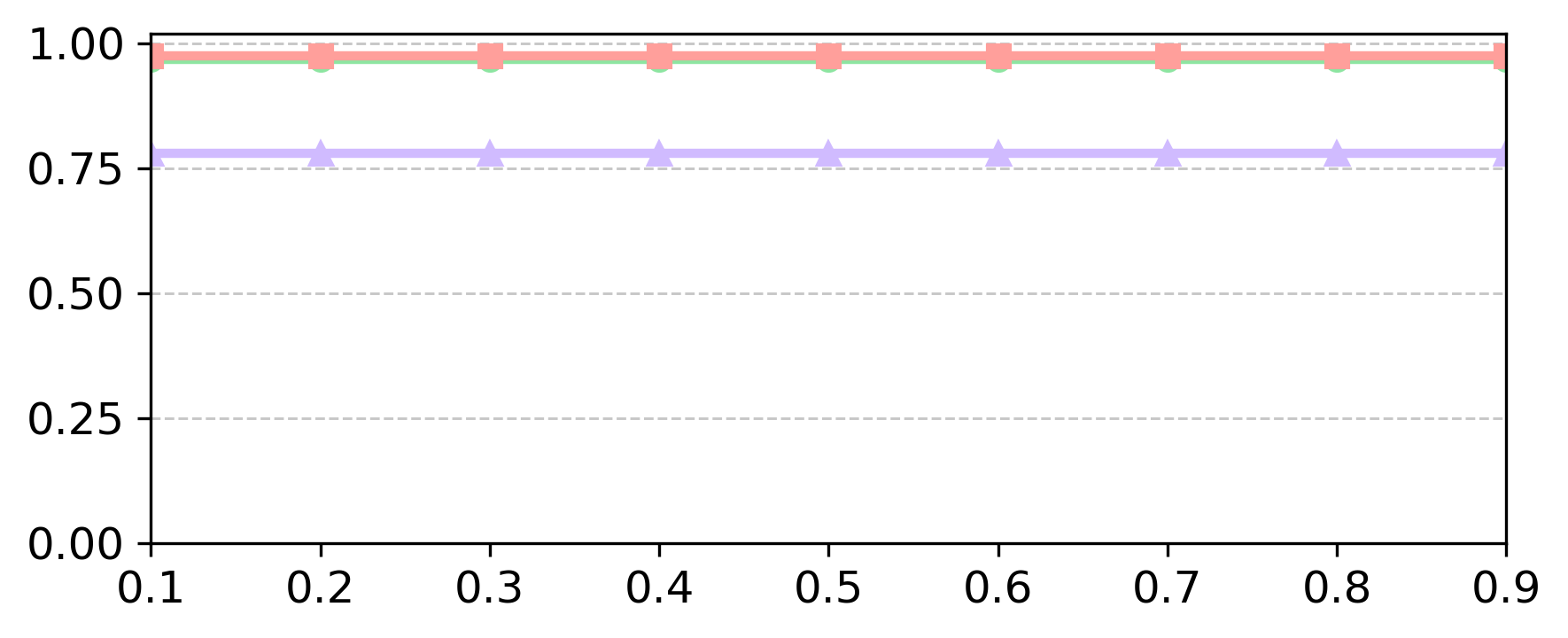}
        \caption{\covid: varying $\tau_{\mathrm{exp}}$.}
        \label{fig:sens_pred_rbo_covid}
    \end{subfigure}

    \caption{
        Sensitivity of the selector predictive performance to the explanation-agreement threshold $\tau_{\mathrm{exp}}$ across datasets.
        Each subplot reports macro-F1, class-$1$ F1-score, and coverage as $\tau_{\mathrm{exp}}$ varies, while the black-box and neighborhood consistency thresholds are fixed to the reference value of $0.7$.
    }
    \label{fig:selector_sensitivity_rbo_prediction}
\end{figure} 
\clearpage
\subsection{Explanation-usage sensitivity to confidence thresholds}
\label{sec:app_sensitivity_explanation_usage}
\begin{figure}[pos=H]
    \centering
\includegraphics[width=0.55\columnwidth]{./figure_12_selector_sensitivity_explanation_usage_legend.png}
\begin{minipage}[b]{0.48\linewidth}
        \centering
        \includegraphics[width=0.95\linewidth]{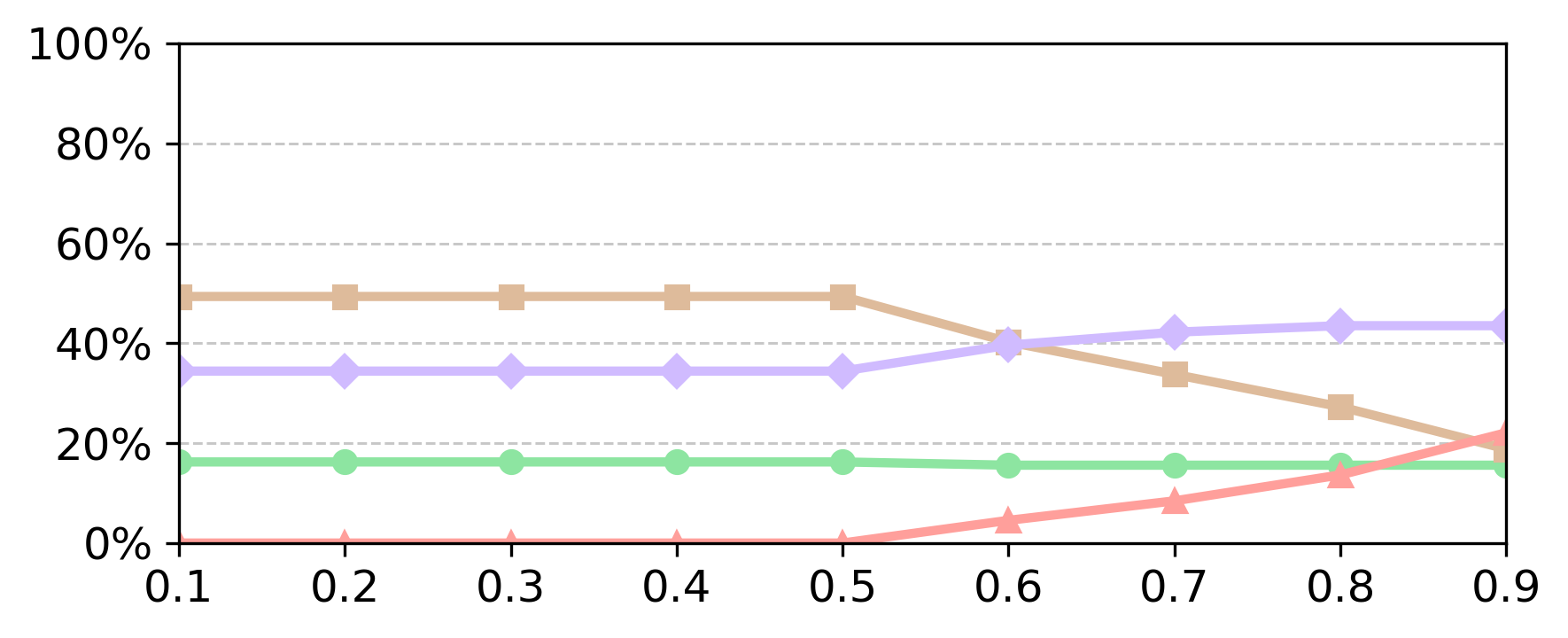}
        \subcaption{\pima: varying $\tau_B$.}
        \label{fig:sens_exp_usage_model_pima}
    \end{minipage}
\begin{minipage}[b]{0.48\linewidth}
        \centering
        \includegraphics[width=0.95\linewidth]{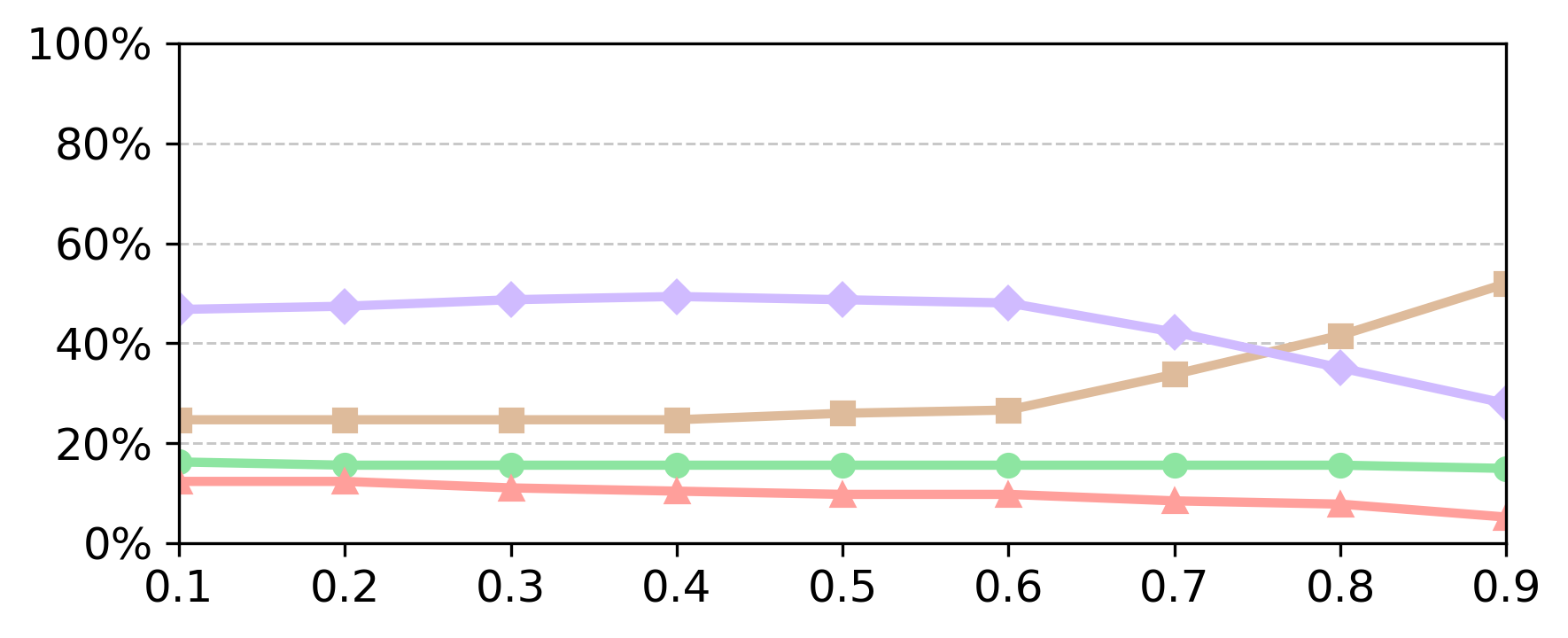}
        \subcaption{\pima: varying $\tau_R$.}
        \label{fig:sens_exp_usage_enhancer_pima}
    \end{minipage}

\begin{minipage}[b]{0.48\linewidth}
        \centering
        \includegraphics[width=0.95\linewidth]{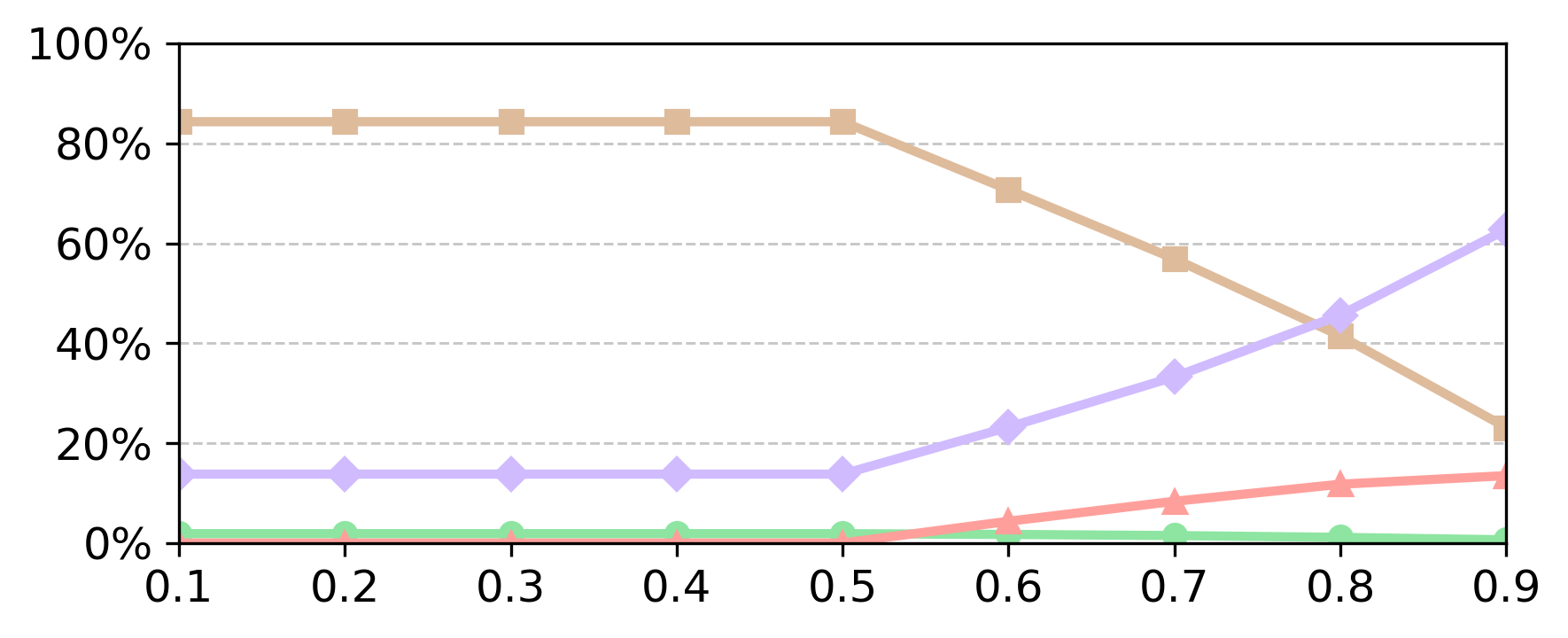}
        \subcaption{\diabetes: varying $\tau_B$.}
        \label{fig:sens_exp_usage_model_diabetes}
    \end{minipage}
\begin{minipage}[b]{0.48\linewidth}
        \centering
        \includegraphics[width=0.95\linewidth]{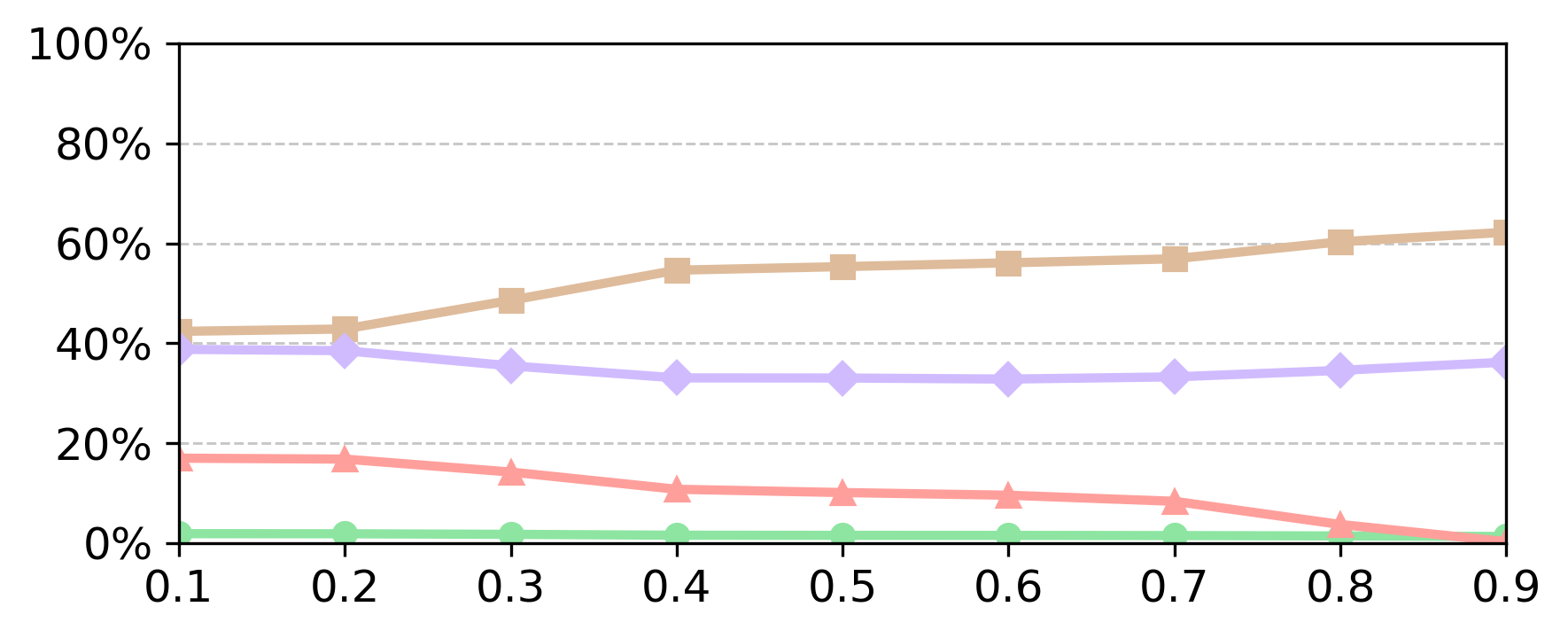}
        \subcaption{\diabetes: varying $\tau_R$.}
        \label{fig:sens_exp_usage_enhancer_diabetes}
    \end{minipage}

\begin{minipage}[b]{0.48\linewidth}
        \centering
        \includegraphics[width=0.95\linewidth]{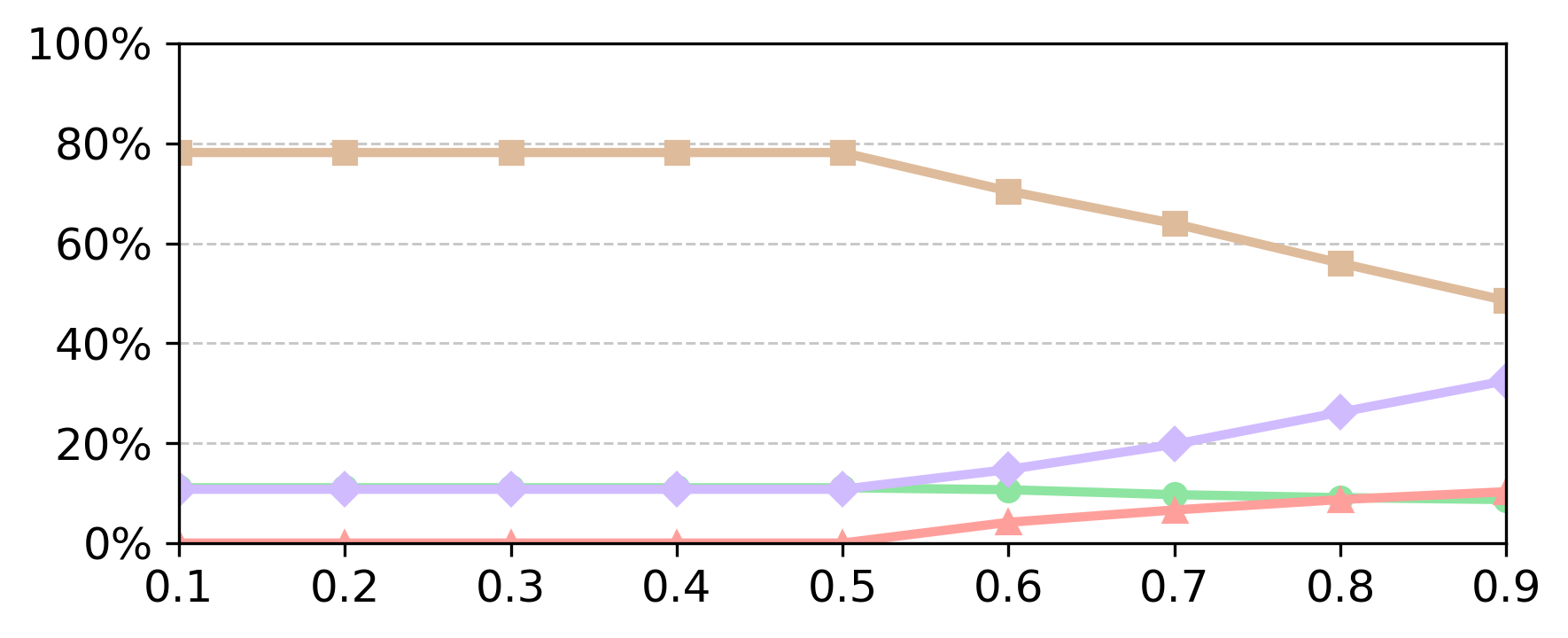}
        \subcaption{\stroke: varying $\tau_B$.}
        \label{fig:sens_exp_usage_model_stroke}
    \end{minipage}
\begin{minipage}[b]{0.48\linewidth}
        \centering
        \includegraphics[width=0.95\linewidth]{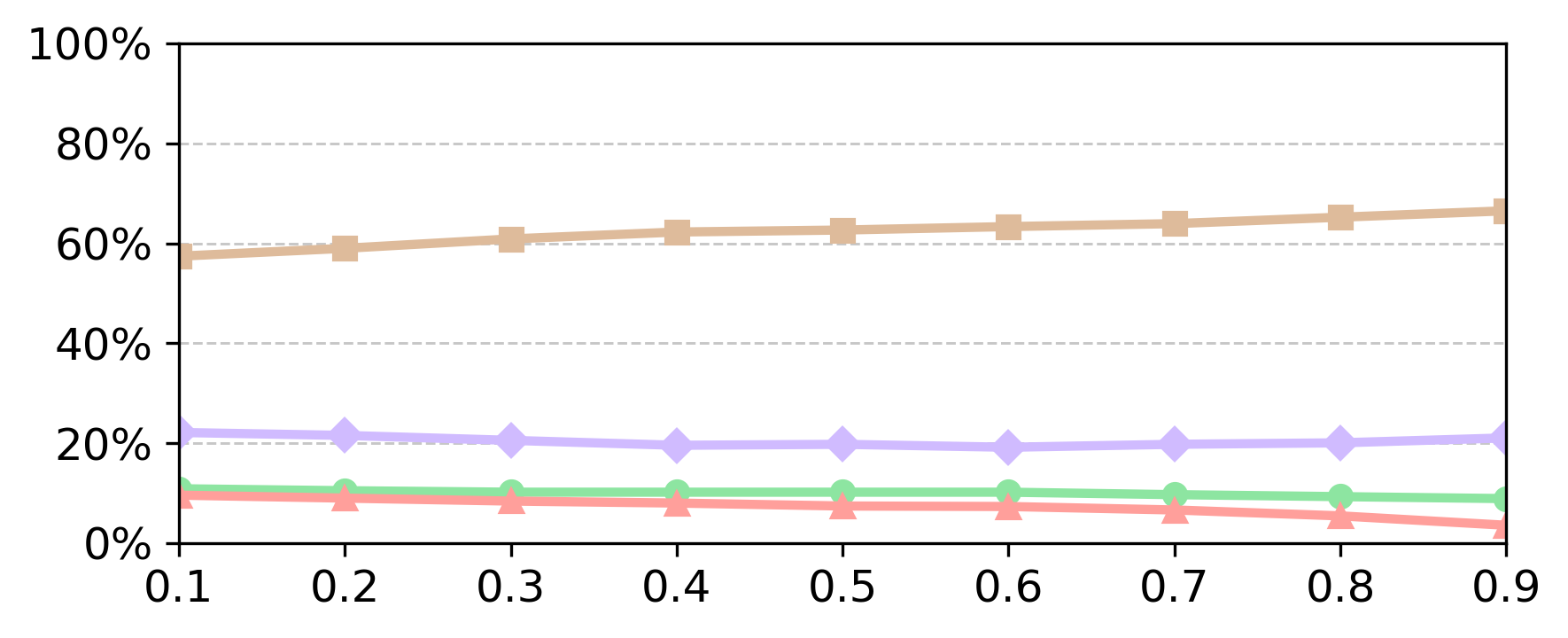}
        \subcaption{\stroke: varying $\tau_R$.}
        \label{fig:sens_exp_usage_enhancer_stroke}
    \end{minipage}

\begin{minipage}[b]{0.48\linewidth}
        \centering
        \includegraphics[width=0.95\linewidth]{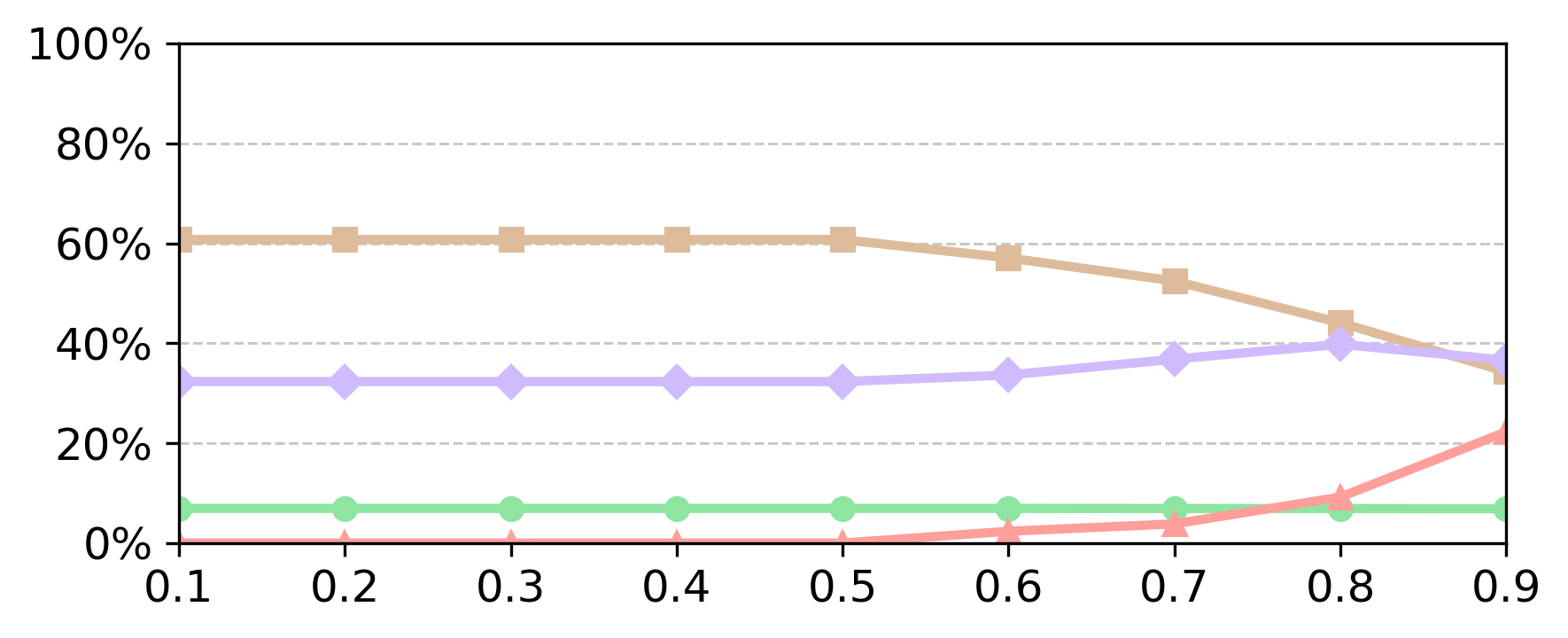}
        \subcaption{\liver: varying $\tau_B$.}
        \label{fig:sens_exp_usage_model_liver}
    \end{minipage}
\begin{minipage}[b]{0.48\linewidth}
        \centering
        \includegraphics[width=0.95\linewidth]{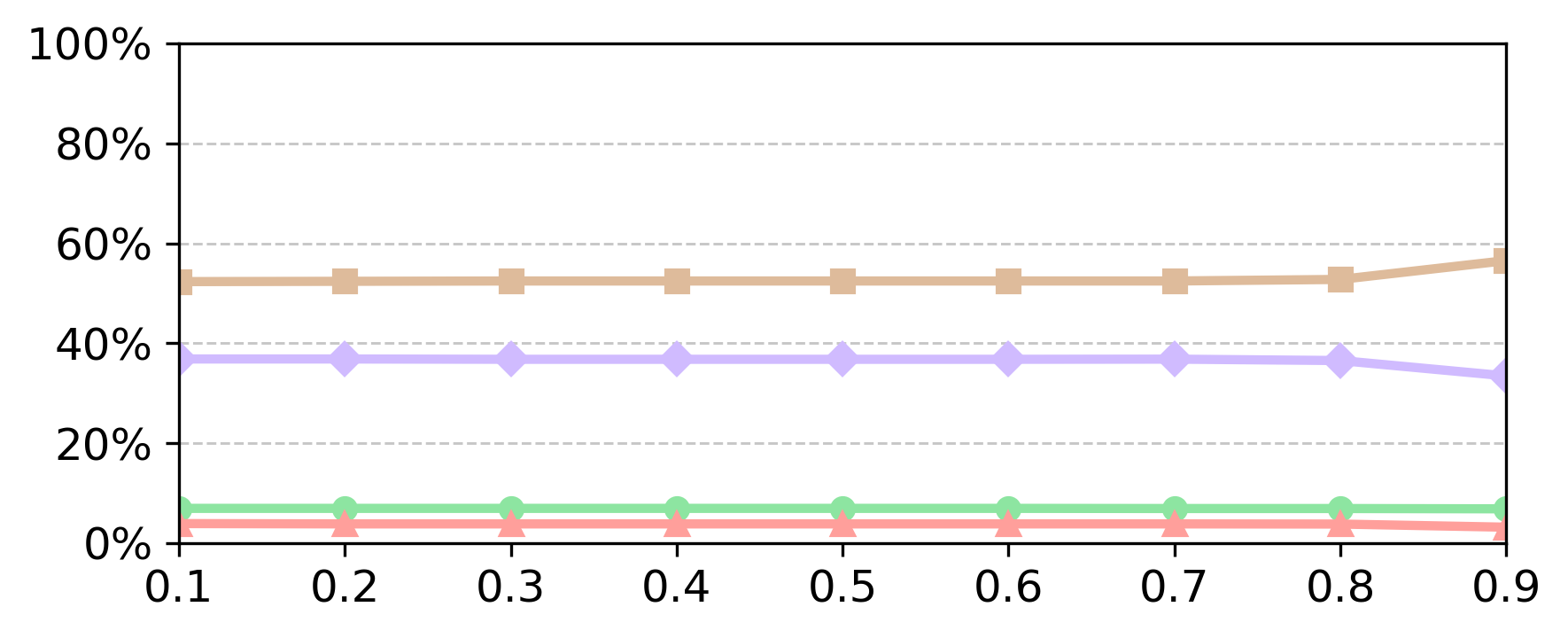}
        \subcaption{\liver: varying $\tau_R$.}
        \label{fig:sens_exp_usage_enhancer_liver}
    \end{minipage}

\begin{minipage}[b]{0.48\linewidth}
        \centering
        \includegraphics[width=0.95\linewidth]{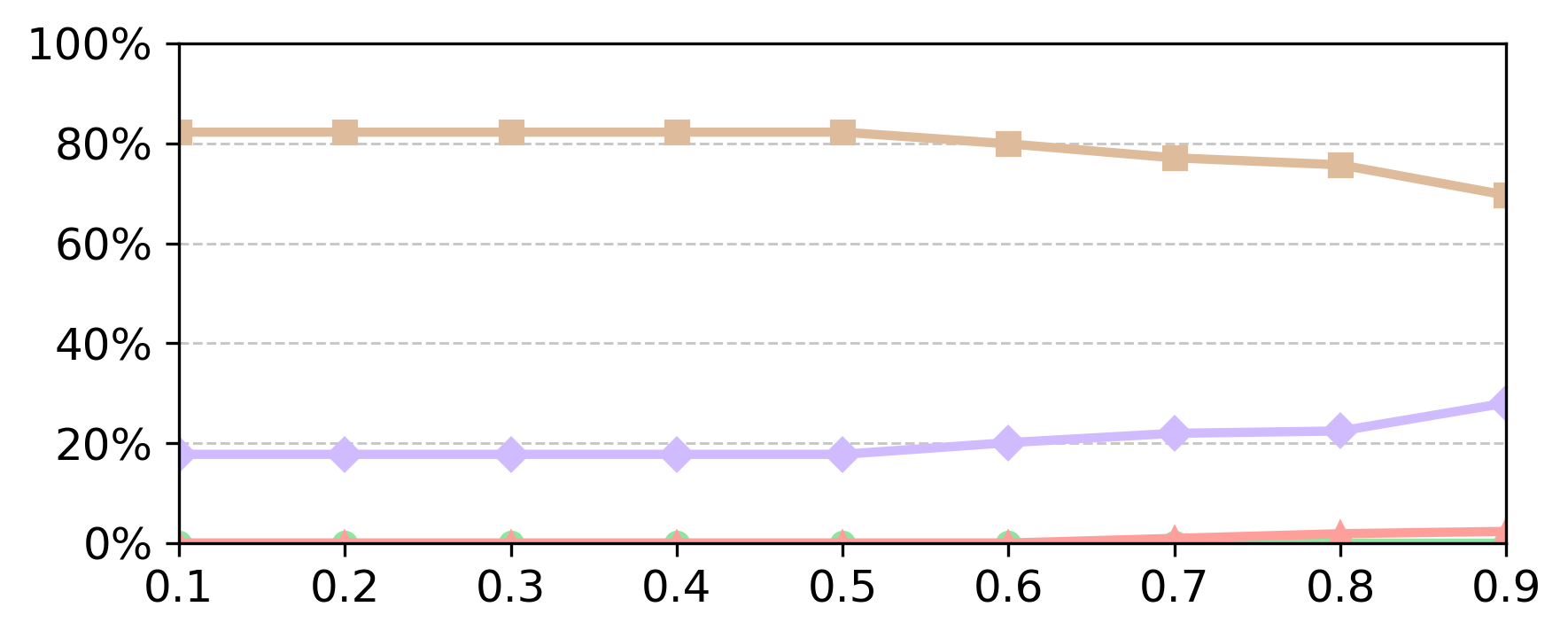}
        \subcaption{\covid: varying $\tau_B$.}
        \label{fig:sens_exp_usage_model_covid}
    \end{minipage}
\begin{minipage}[b]{0.48\linewidth}
        \centering
        \includegraphics[width=0.95\linewidth]{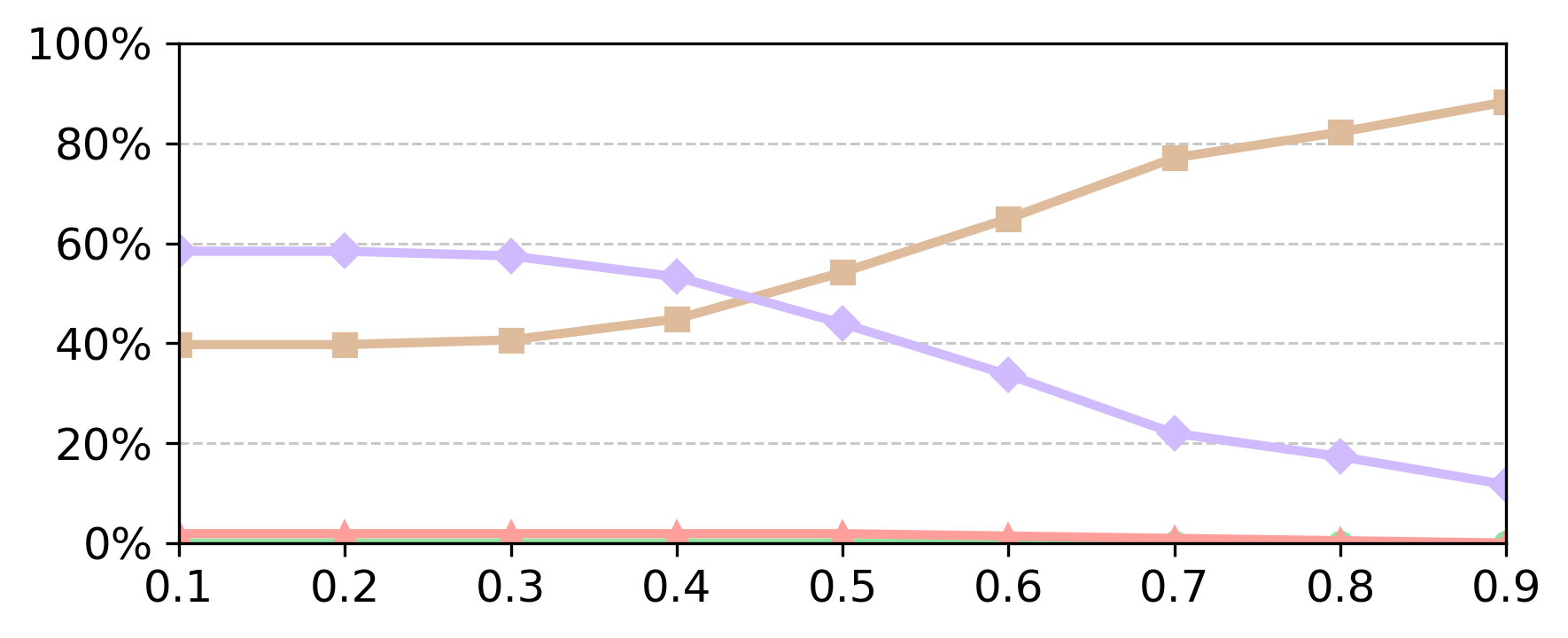}
        \subcaption{\covid: varying $\tau_R$.}
        \label{fig:sens_exp_usage_enhancer_covid}
    \end{minipage}

    \caption{
        Sensitivity of explanation usage to the black-box confidence threshold $\tau_B$ and enhancer neighborhood consistency threshold $\tau_R$ across datasets.
        Each subplot reports the distribution of selector outcomes in terms of the explanation returned: local explainer only, enhancer only, both explanations, or abstention.
        For each analysis, the remaining selector thresholds are fixed to the reference value of $0.7$.
    }
    \label{fig:selector_sensitivity_exp_usage_conf}
\end{figure}

 \end{document}